%% file: colt-features.tex
\documentclass[12pt]{jmlr}
\usepackage{times,mathtools,bm,mathrsfs,booktabs,enumitem,microtype,placeins,titletoc}
\usepackage[T1]{fontenc}
\usepackage{tikz}
\usetikzlibrary{arrows.meta}
\renewenvironment{proof}[1][\proofname]
  {\par\noindent{\bfseries\upshape #1\ }}
  {\jmlrQED}
\allowdisplaybreaks[1]
\newtheorem{assumption}[theorem]{Assumption}
\newcommand{\R}{\mathbb R}
\newcommand{\E}{\mathbb E}
\newcommand{\N}{\mathbb N}
\newcommand{\C}{\mathbb C}
\newcommand{\Var}{\operatorname{Var}}
\newcommand{\Cov}{\operatorname{Cov}}
\newcommand{\Tr}{\operatorname{Tr}}
\DeclareMathOperator{\rank}{rank}
\DeclareMathOperator{\Diag}{Diag}
\newcommand{\he}{\operatorname{He}}
\newcommand{\norm}[1]{\left\lVert #1\right\rVert}
\newcommand{\wick}[1]{\mathopen{:}#1\mathclose{:}}
\title[One-Step Polynomial Features]{One-Step Feature Learning in Two-Layer Networks:\\ Polynomial Features}

\author[Young, Mont\'ufar, and Sonthalia]{%
    \Name{Ethan Young} \Email{ethan.young@ucla.edu}\\
  \addr Department of Statistics and Data Science\\
  University of California, Los Angeles
  \AND
  \Name{Guido Mont\'ufar} \Email{montufar@math.ucla.edu}\\
  \addr Department of Mathematics and Department of Statistics \& Data Science\\
University of California, Los Angeles; and\\
Max Planck Institute for Mathematics in the Sciences\\
Leipzig, Germany
\AND
  \Name{Rishi Sonthalia} \Email{rishi.sonthalia@bc.edu}\\
  \addr Department of Mathematics\\
  Boston College
}
\jmlrproceedings{}{}
\jmlrpages{}
\hypersetup{
  pdftitle={One-Step Feature Learning in Two-Layer Networks: Polynomial Features},
  pdfauthor={Ethan Young, Guido Mont\'ufar, Rishi Sonthalia}
}
\begin{document}
\maketitle
\begin{abstract}
    We analyze the feature matrix of a two-layer network in the proportional regime after one gradient step with weight decay, under both NTK and mean-field scaling, for Gaussian inputs whose covariance has an anisotropic, possibly ill-conditioned bulk plus a rank-one spike. Replacing the activation by a fixed-degree generalized Hermite truncation, we use Wick products to decompose the trained feature matrix into a bulk term plus a polynomial of low-rank terms, up to $o(\sqrt{n})$ operator-norm error. This correction consists of pure powers and mixed products of the input spike and the low-rank gradient directions, together with a constant shift. A single threshold exponent $\kappa$ combining network scaling, spike strength, and step size bounds the polynomial degree and the rank of the correction, and the $\kappa = 0$ boundary corresponds to a maximal-update ($\mu$P) parametrization. We also show that the gradient step shifts each neuron's conditional preactivation variance over bulk inputs, causing higher Hermite terms to contract into lower degrees and creating a constant feature at the $\sqrt{n}$ scale. Omitting this shift can make ordinary-power expansions fail. Finally, when the input-bulk covariance has power-law spectral decay, the preactivation variances shrink with dimension, which removes higher variance contractions and, for sufficiently smooth activations, allows us to extend the $o(\sqrt{n})$ operator-norm approximation from the truncated activation to the full activation.
\end{abstract}

\section{Introduction}\label{sec:introduction} 
\emph{Nonlinear feature learning} is central to the success of neural networks. Training adapts the hidden-layer representations of the data to the task so that a linear outer layer can use nonlinear relationships. Despite this, understanding when and how networks learn features remains challenging. In particular, for networks trained by gradient descent, feature learning depends heavily on the network scaling and the step size. For example, under the maximal-update parametrization ($\mu$P) of \citet{yang2021tensora}, the parametrization and learning rate are chosen so that the hidden-layer preactivations undergo order-one changes during training. 

Analyzing the full gradient descent trajectory of a neural network is difficult because the training objective is generally nonconvex in the weights and the layer updates are coupled. Thus, works that track the entire trajectory have focused on specialized settings. Examples include SGD on two-layer ReLU networks for XOR data and multivariate regression \citep{glasgow2024sgd, liang2026implicit}, and gradient descent on a two-hidden-neuron ReLU network for a linear target \citep{tinaz2026when}. To study wide networks in high dimensions, recent work instead looks at taking one or a few large gradient steps in the proportional regime, where the sample size $n$, width $m$, and input dimension $d$ grow at fixed ratios. Specifically, \citet{ba2022high} showed that after one gradient step, the first-layer weights align with a single-index target and the network can outperform random feature models. Further, \citet{wang2024nonlinear} analyzed how signal spikes propagate through nonlinear random layers. The analysis of \citet{dandi2024how} extends beyond the proportional regime, characterizing which target directions can be learned in a single gradient step as the batch size grows polynomially in the input dimension.

However, most prior one-step analyses assume that the input data are isotropic Gaussian \citep{ba2022high, damian2022neural, cui2024asymptotics, dandi2024how}. This assumption is restrictive if we want to understand deeper networks. Even after a single layer and a single gradient step, the data representation passed to the next layer is no longer isotropic \citep{ba2022high, wang2024nonlinear, moniri2025theory, martin2021implicit}. Instead, its covariance has an anisotropic, possibly ill-conditioned bulk together with low-rank spikes. Since the output of one layer does not satisfy the isotropy assumption, isotropic results cannot be iterated across layers. Moreover, real data typically exhibit this same anisotropic bulk-plus-spike structure \citep{udell2019why, sonthalia2025low, zhang2025concurrence}. 

In order to study feature learning beyond the isotropic setting, we need a theory whose input model already includes an anisotropic bulk and low-rank spikes. \citet{sonthalia2025low} took a first step by showing that for spiked inputs, the first-layer gradient decomposes into a bulk matrix plus low-rank terms aligned with the training residuals and the input spike. However, the learned features are formed only after applying the nonlinear activation to the preactivations computed from the updated weights and the layer inputs. In this paper, we analyze this post-update feature matrix for Gaussian inputs whose covariance has a bounded (possibly anisotropic and ill-conditioned) bulk and a rank-one spike, with weight decay and either NTK or mean-field scaling. We show that the structure of the learned features is governed by a single threshold exponent $\kappa$ that combines the network scaling, the input-spike strength, and the step size. When $\kappa > 1/2$, the update is negligible at the $\sqrt{n}$ bulk spectral scale. When $0 < \kappa \le 1/2$, every entry of the feature matrix still changes by only $n^{-\kappa +o(1)}$, yet these updates combine across neurons and samples to produce low-rank polynomial features at the $\sqrt{n}$ scale. As $\kappa$ decreases, higher polynomial degrees can appear. At the critical boundary \(\kappa=0\), we show in an isotropic-bulk mean-field example with spike-aligned labels that the preactivations undergo an order-one change along the input spike, reaching the \(\mu\)P scale. In this setting, stronger input spikes reduce the step size needed to reach \(\mu\)P.

\medskip 

\noindent \textbf{Our main contributions are as follows.}
\begin{itemize}[leftmargin=1.4em]
    \item \textbf{Finite polynomial hierarchy for structured inputs.} For anisotropic, spiked Gaussian inputs, we use a degree-\(L\) generalized Hermite truncation of the activation to derive an explicit expansion of the trained feature matrix into a bulk term plus a low-rank correction, allowing weight decay under both NTK and mean-field scaling (Theorem~\ref{thm:feature-hierarchy}). The low-rank correction combines a constant shift with pure powers and mixed products of the input spike and the low-rank gradient directions up to total degree $\min\{L, \lfloor (2\kappa)^{-1} \rfloor\}$, with coefficients matched to each neuron's post-update preactivation variance. Both the truncated and full feature matrices differ entrywise from the bulk by at most \(n^{-\kappa+o(1)}\). Our expansion approximates the truncated features with \(o(\sqrt{n})\) operator-norm error.

    \item \textbf{Threshold exponent, rank bound, and $\mu$P scaling.} We identify a threshold exponent $\kappa$ that sets the degree cutoff and gives a combinatorial upper bound on the rank of the low-rank correction (Theorem~\ref{thm:feature-hierarchy}). Under a spectral gap, we show that the leading singular subspaces of the trained features and the expansion align (Corollary~\ref{cor:alignment-main}). We also show that $\kappa = 0$ recovers the $\mu$P scale in an isotropic-bulk mean-field example (Proposition~\ref{prop:inner-layer-mup}).

    \item \textbf{Variance contractions and failure of ordinary-power expansions.} We show that the gradient step shifts each neuron's conditional preactivation variance over bulk inputs, causing higher Hermite orders to contract into lower-degree terms and producing a constant feature at the $\sqrt{n}$ bulk scale even with pure-noise labels. As a result, ordinary-power expansions can fail. Specifically, we present an example to show that the ordinary-power approximation of \citet{moniri2025theory} misses contraction terms that diverge at the $\sqrt{n}$ scale, while the error of our variance-matched proxy shrinks (Proposition~\ref{prop:moniri-counterexample} and Figure~\ref{fig:moniri-operator-norm-comparison}).
    \item \textbf{Power-law bulk spectra and full activations.} When the bulk covariance has power-law spectral decay $\lambda_j(\Sigma_B) \asymp j^{-\alpha_B}$ ($\alpha_B > 0$), the preactivation variances shrink to zero with dimension. We show that increasing $\alpha_B$ removes higher-order variance contractions from the proxy. For sufficiently smooth activations, the $k$-th Hermite coefficient approaches $\sigma^{(k)}(0)/k!$ as the dimension grows, so whenever derivatives of $\sigma$ vanish at zero, the corresponding coefficients shrink and entire polynomial blocks can drop out (Corollary~\ref{cor:power-law-hierarchy-refinement}). Moreover, for smooth activations with bounded derivatives, this variance decay lets us control the change in Hermite truncation error and extend the $o(\sqrt{n})$ operator-norm approximation to the full, untruncated feature matrix $F_1$ (Corollary~\ref{cor:power-law-full-activation}).
\end{itemize}
In Section~\ref{sec:experiments}, we test these predictions empirically on synthetic Gaussian data and observe how one gradient step modifies feature spectra on MNIST, Fashion-MNIST, and deeper networks\footnote{All code is available in our \href{https://github.com/ethanjyoung/colt-features}{GitHub repository}.}.

\subsection{Related Work}

\noindent\textbf{Feature learning with large gradient steps.} Several papers study how one or a few large gradient steps move beyond fixed-feature kernel regimes. \citet{damian2022neural} prove subspace learning for low-dimensional polynomial targets, which improves sample complexity and enables transfer. \citet{dandi2024how} show how batch size and teacher structure determine the directions learned, and \citet{cui2024asymptotics} analyze generalization in the proportional regime through a spiked random-feature model. In the work most closely related to our degree cutoffs, \citet{moniri2025theory} study isotropic, unspiked inputs under mean-field scaling and propose an ordinary-power expansion across open step-size windows. The isotropic mean-field special case of our analysis matches their open windows up to the fixed truncation level $L$. {However, their ordinary-power formula omits variance contractions, through which higher Hermite orders contract into lower degrees and generate a constant term that can exceed the $\sqrt{n}$ bulk scale.} Accounting for these contractions in variance-matched coefficients yields an $o(\sqrt{n})$ operator-norm remainder for each fixed truncation. As shown in Proposition~\ref{prop:moniri-counterexample} and Figure~\ref{fig:moniri-operator-norm-comparison}, omitting this constant shift causes the ordinary-power error to diverge.

\medskip

\noindent\textbf{Input geometry and spectral structure.} Most one-step analyses assume isotropic, well-conditioned inputs, whereas real data and deeper hidden layers are anisotropic and spiked. Generalization error under spiked covariance models has been studied for linear regression \citep{li2024least,li2026risk} and for denoising low-rank signals from Gaussian noise \citep{sonthalia2023training,kausik2024double, cui2023high,ham2025impact}. For neural networks on spiked or anisotropic data, \citet{mousavihosseini2023gradient} relate single-index recovery to spike strength, target alignment, and normalization, and \citet{zhang2025concurrence} show that layer-wise preconditioning helps under anisotropy and poor conditioning. For nonlinear random layers, \citet{wang2024nonlinear} characterize how signal eigenvalues and eigenvectors propagate in nonlinear spiked covariance models. {In this paper, we combine an anisotropic, possibly ill-conditioned bulk and a rank-one spike with a gradient step, showing how the activation mixes the input spike with the learned gradient directions.}

\medskip

\noindent\textbf{Random features and polynomial expansions.} Random features approximate kernels using finitely many randomized coordinates \citep{rahimi2007random}. High-dimensional spectral analyses give linear approximations for smooth kernels \citep{karoui2010spectrum}, limiting spectra for inner-product kernels \citep{cheng2013spectrum}, spectral edges for odd kernels \citep{fan2019spectral}, and resolvent approximations for nonlinear random-feature Gram matrices \citep{louart2018random}. Polynomial and harmonic expansions further connect the polynomial degrees a network fits to its width and sample size \citep{ghorbani2021linearized,mei2022generalizationa,hu2024asymptotics}. {In our analysis, we use generalized Hermite polynomials to handle row-dependent preactivation variances and Wick products to track Gaussian contractions.}

\medskip

\noindent\textbf{Network scaling and hierarchical learning.} \citet{yang2021tensora} introduce $\mu$P to keep feature updates order one in the infinite-width limit. In proportional dimensions, our threshold exponent $\kappa$ links network normalization (NTK or mean-field), step size, and spike strength, showing how polynomial features emerge even when entrywise updates vanish and how the boundary $\kappa = 0$ corresponds to the $\mu$P scale. For multi-step training, staircase and merged-staircase properties describe how gradient methods learn successive features on Boolean and sparse targets \citep{abbe2021staircase,abbe2022merged}. {In contrast, our hierarchy describes the powers and mixed interactions that appear within a single updated representation.}

\section{Model and Training Procedure}\label{sec:setup}

In this section, we detail the network setup and assumptions. 

\subsection{One Gradient Step and Spiked Inputs}
We study a two-layer neural network of width $m$ with input dimension $d$, given by
\[
  f_W(x) = \gamma_m a_{\mathrm{out}}^\top \sigma(Wx), \qquad
  W \in \R^{m \times d}, \quad a_{\mathrm{out}} \in \{-1, 1\}^m.
\]
Here $\sigma : \R \to \R$ is a scalar activation that acts entrywise, and $\gamma_m > 0$ sets the network normalization. We keep the outer weights $a_{\mathrm{out}}$ fixed during the update and initialize the network as follows.

\begin{assumption}[Initialization]\label{assumption:network}
\mbox{}
\begin{enumerate}[leftmargin=1.7em]
  \item \textbf{Outer weights:} The coordinates of $a_{\mathrm{out}}$ are independent Rademacher variables.
  \item \textbf{Inner weights:} The rows $w_i^{(0)}$ of $W_0$ are independent and uniform on $\mathbb{S}^{d-1}$.
  \item \textbf{Scaling parameter:} $\gamma_m \asymp m^{-1/2}$ (NTK scaling) or $\gamma_m \asymp m^{-1}$ (mean-field scaling).
\end{enumerate}
\end{assumption}

We work in the proportional scaling regime, where the sample size $n$, width $m$, and input dimension $d$ jointly tend to $\infty$ at fixed ratios.

\begin{assumption}[Proportional scaling]\label{assumption:scaling-nmd}
As $d \to \infty$,
\begin{equation}\label{eq:proportional}
  \frac{n}{d} \to \psi_1 \in (0, \infty), \qquad
  \frac{m}{d} \to \psi_2 \in (0, \infty).
\end{equation}
\end{assumption}

We draw two independent sample matrices $X, \widetilde{X} \in \R^{n \times d}$ from the same spiked Gaussian model, using $X$ to compute the gradient and $\widetilde{X}$ to evaluate the features:
\[
    X = X_B + n^\nu z q^\top, \qquad
    \widetilde{X} = \widetilde{X}_B + n^\nu \widetilde{z} q^\top.
\]
Here $q \in \mathbb{S}^{d-1}$ is a deterministic spike direction, and $z, \widetilde{z} \sim \mathcal{N}(0, I_n)$ are independent standard Gaussian vectors. The rows of the background (or bulk) matrices $X_B$ and $\widetilde{X}_B$ are i.i.d.\ $\mathcal{N}(0, \Sigma_B)$ with $\|\Sigma_B\|_{\mathrm{op}} = O(1)$, independent of $z$ and $\widetilde{z}$. Note that we place no lower bound on the smallest eigenvalue of $\Sigma_B$, so the bulk can be anisotropic and ill-conditioned. Hence, each row of $X$ and $\widetilde{X}$ has covariance $\Sigma = \Sigma_B + n^{2\nu} q q^\top$, with $0 \le \nu < 1/2$. Taking $\nu = 0$ gives a bounded spike, and dropping the spike term gives the unspiked case.

Given training labels $y = (y_a)_{a=1}^n$ and a differentiable loss $\ell$, we assume that $W_0$, $a_{\mathrm{out}}$, the gradient sample $(X, y)$, and the evaluation inputs $\widetilde{X}$ are mutually independent. Let
\[
    \mathcal{R}_n(W) = n^{-1}\sum_{a=1}^n \ell(y_a, f_W(x_a))
\]
be the empirical risk on $X$ (whose rows are $x_a^\top$). We define the training residuals and negative first-layer gradient at initialization by
\[
    r_a = -\partial_2 \ell(y_a, f_{W_0}(x_a)), \qquad
    r_{\mathrm{tr}} = (r_a)_{a=1}^n, \qquad
    G = -\nabla_W \mathcal{R}_n(W_0).
\]
The \(r_{\mathrm{tr}}\) is a function of \((W_0,a_{\mathrm{out}},X,y)\), and \(\widetilde{X}\) is independent of \((W_0,a_{\mathrm{out}},X,r_{\mathrm{tr}})\). For the squared loss $\ell(y, \hat{y}) = \tfrac{1}{2}(y - \hat{y})^2$, we get $r_a = y_a - f_{W_0}(x_a)$. We take one gradient step with step size $\eta \asymp m^\delta$ and weight decay $\lambda_{\mathrm{wd}}$, which gives the updated weights
\begin{equation}\label{eq:weight-update}
    W_1 = \rho W_0 + \eta G, \qquad
    \rho = 1 - \eta \lambda_{\mathrm{wd}}, \qquad
    \eta \asymp m^\delta.
\end{equation}
We assume that the training residuals have controlled $\ell_2$ norm and do not concentrate on a few entries.

\begin{assumption}[Residual size]\label{assumption:residue}
With probability $1 - o(1)$,
\[
    \|r_{\mathrm{tr}}\|_2 \le n^{1/2 + o(1)}, \qquad
    \|r_{\mathrm{tr}}\|_\infty \le n^{o(1)}.
\]
\end{assumption}

We note that Assumption~\ref{assumption:residue} is a mild condition, and holds, for example, when the residuals $r_a$ are uniformly sub-Gaussian (see \citet[Appendix B.3]{sonthalia2025low} for more details).

\subsection{Hermite Truncation and Variance Matching}

Since the input covariance $\Sigma$ is anisotropic and spiked, the preactivation variance of each neuron depends on the orientation of its weight vector relative to the bulk eigenspaces and the spike direction. For neuron $i$, the initial preactivation variance is $\tau_i^2 = (w_i^{(0)})^\top \Sigma w_i^{(0)}$. To expand the activation $\sigma$ at each row's own scale, we use the generalized probabilists' Hermite polynomials. For $Z \sim \mathcal{N}(0, \tau^2)$, we define
\[
	\he_k^\tau(t) = \tau^k \he_k^1(t/\tau), \qquad
	c_k^\tau = \frac{\E[\sigma(Z)\he_k^\tau(Z)]}{k!\, \tau^{2k}}, \qquad
	\sigma_L^\tau(t) = \sum_{k=0}^L c_k^\tau \he_k^\tau(t),
\]
with the continuous extension $\he_k^0(t) = t^k$ when $\tau = 0$. Note that we compute all coefficients $c_k^{\tau_i}$ at the initial preactivation variance $\tau_i^2$ under the spiked input distribution. See Appendix~\ref{app:hermite} for the Hermite identities used in this paper.

\begin{assumption}[Activation regularity]\label{assumption:activation}\label{assump:herm}
\mbox{}
\begin{enumerate}[leftmargin=2.6em]
	\item[(G)] $\sigma$ is continuously differentiable, and $\sigma'$ is bounded and globally Lipschitz.
	\item[(F)] For each fixed degree $L$, the coefficients exist and satisfy
	\[
		\max_{i \le m,\, 0 \le k \le L} |c_k^{\tau_i}| \le C_L
	\]
	with probability $1 - o(1)$, for a deterministic constant $C_L$.
\end{enumerate}
\end{assumption}

Item (G) controls the regularity of the gradient, while item (F) ensures that the Hermite coefficients remain uniformly bounded even when the preactivation variances shrink with dimension. These conditions hold for smooth activations with bounded derivatives of all positive orders, such as sigmoid, $\tanh$, and softplus. Indeed, Gaussian integration by parts gives $c_k^\tau=\E[\sigma^{(k)}(\tau Z)]/k!$ for $k\geq 1$ and $Z\sim\mathcal N(0,1)$. Moreover, item (G) alone implies item (F) whenever the initial preactivation variances are uniformly bounded away from zero.

To compare the effects of the bulk, the input spike, and the gradient step, we consider three feature matrices:
\[
	F_B = \sigma(\rho W_0 \widetilde{X}_B^\top), \qquad
	F_0 = \sigma(\rho W_0 \widetilde{X}^\top), \qquad
	F_1 = \sigma(W_1 \widetilde{X}^\top).
\]
We refer to $F_B$ as the \emph{bulk reference}, since it evaluates the scaled initial weights on the bulk inputs alone. The matrices $F_0$ and $F_1$ evaluate the scaled initial weights and the trained weights on the full spiked inputs $\widetilde{X}$, respectively. For any of these matrices, we write a superscript $(L, \tau)$ when $\sigma$ is replaced entrywise in row $i$ by the degree-$L$ Hermite truncation $\sigma_L^{\tau_i}$, for example $(F_1^{(L,\tau)})_{ij} = \sigma_L^{\tau_i}((W_1 \widetilde{X}^\top)_{ij})$.

\subsection{The Preactivation Decomposition}
Following \citet{sonthalia2025low}, we split the first-layer gradient $G$ into low-rank terms and a bulk remainder by centering the derivative matrix $\sigma'(X W_0^\top)$ column by column. Let $\mathbf{1}_k \in \R^k$ denote the all-ones vector, let $\circ$ denote the Hadamard product, and let $\mu = (\mu_i)_{i=1}^m \in \R^m$ where $\mu_i = \E[\sigma'(\tau_i Z)] = c_1^{\tau_i}$ for $Z \sim \mathcal{N}(0, 1)$. Expanding $\sigma'(X W_0^\top)$ around its column means $\mathbf{1}_n \mu^\top$ and substituting $X = X_B + n^\nu z q^\top$ gives $G = (S_1 + S_{12} + S_2 + E)^\top$, where
\begin{alignat*}{2}
	S_1 &= \frac{\gamma_m}{n} (X_B^\top r_{\mathrm{tr}})(a_{\mathrm{out}} \circ \mu)^\top, &\quad
	E &= \frac{\gamma_m}{n} X_B^\top \bigl[(r_{\mathrm{tr}} a_{\mathrm{out}}^\top) \circ (\sigma'(X W_0^\top) - \mathbf{1}_n \mu^\top)\bigr], \\
	S_{12} &= \frac{\gamma_m n^\nu}{n} (z^\top r_{\mathrm{tr}})\, q (a_{\mathrm{out}} \circ \mu)^\top, &\quad
	S_2 &= \frac{\gamma_m n^\nu}{n} q z^\top \bigl[(r_{\mathrm{tr}} a_{\mathrm{out}}^\top) \circ (\sigma'(X W_0^\top) - \mathbf{1}_n \mu^\top)\bigr].
\end{alignat*}
Each of $S_1$, $S_{12}$, and $S_2$ has rank at most one, while $E$ is the bulk remainder.

Evaluating the updated weights $W_1 = \rho W_0 + \eta (S_1 + S_{12} + S_2 + E)^\top$ on the fresh inputs $\widetilde{X} = \widetilde{X}_B + n^\nu \widetilde{z} q^\top$ gives the exact preactivation decomposition
\begin{equation}\label{eq:main-preactivation}
	W_1 \widetilde{X}^\top
	= {\color{orange!85!black} U}
	+ {\color{violet!80!black} P_S}
	+ {\color{blue!75!black} P_B}
	+ {\color{red!70!black} Q_B},
\end{equation}
which splits the preactivations into four structurally distinct terms:
\begin{itemize}[leftmargin=1.4em, itemsep=2pt, topsep=3pt]
	\item \textbf{\color{orange!85!black}Bulk reference} $U = \rho W_0 \widetilde{X}_B^\top$: the preactivation of the scaled initial weights on $\widetilde{X}_B$, so $F_B = \sigma(U)$. Conditional on \(W_0\), its entries are centered Gaussian with \(O(1)\) variance.
	\item \textbf{\color{violet!80!black}Input-spike term} $P_S = n^\nu (W_1 q) \widetilde{z}^\top$: the contribution along the spike direction $q$ from both the initial weights and the gradient update. It has rank at most one and depends on $\widetilde{z}$ rather than $\widetilde{X}_B$.
	\item \textbf{\color{blue!75!black}Low-rank bulk update} $P_B = \eta (S_1 + S_{12} + S_2)^\top \widetilde{X}_B^\top$: the low-rank part of the gradient evaluated on $\widetilde{X}_B$, which has rank at most two.
	\item \textbf{\color{red!70!black}Bulk-gradient remainder} $Q_B = \eta E^\top \widetilde{X}_B^\top$: the bulk remainder of the gradient evaluated on $\widetilde{X}_B$. Although $Q_B$ does not produce new low-rank features, it still changes the conditional variance of the preactivations.
\end{itemize}
We denote the $k$-th entrywise (Hadamard) power by $(\cdot)^{\circ k}$, with the convention that the $0$-th power is an all-ones vector or matrix of the same shape. We use $\wick{\cdot}$ for Wick powers (see Appendix~\ref{app:hermite}).

Let $\mathscr{F}_{\mathrm{grad}}$ be the $\sigma$-field generated by $W_0, a_{\mathrm{out}}, X_B, z, y$ (where $y = (y_a)_{a=1}^n$), and let $\mathscr{F}_{\mathrm{fix}}$ be the $\sigma$-field generated by $\mathscr{F}_{\mathrm{grad}}$ and $\widetilde{z}$. Conditional on $\mathscr{F}_{\mathrm{fix}}$, only $\widetilde{X}_B$ remains random, so $P_S$ is deterministic while $U$, $P_B$, and $Q_B$ are centered and jointly Gaussian. We define the conditional standard-deviation vectors $v_A, v_C, v_{\mathrm{tot}} \in \R_{\ge 0}^m$ entrywise by
\begin{equation}\label{eq:hierarchy-variance-vectors}
	\begin{aligned}
		(v_A)_i^2 &= \Var\bigl((P_B)_{ij} \mid \mathscr{F}_{\mathrm{fix}}\bigr), & \qquad
		(v_C)_i^2 &= \Var\bigl(U_{ij} \mid \mathscr{F}_{\mathrm{fix}}\bigr), \\
		(v_{\mathrm{tot}})_i^2 &= \Var\bigl((P_B + Q_B + U)_{ij} \mid \mathscr{F}_{\mathrm{fix}}\bigr).
	\end{aligned}
\end{equation}
These variances do not depend on $j$ since the columns of $\widetilde{X}_B^\top$ are i.i.d., and $v_{\mathrm{tot}}$ includes the cross-covariances among $P_B$, $Q_B$, and $U$.

Recall that $\sigma_L^{\tau_i}$ uses the initial variance $\tau_i^2$, whereas conditional on $\mathscr{F}_{\mathrm{fix}}$, the preactivations in row $i$ have Gaussian variance $(v_{\mathrm{tot}})_i^2$ for $F_1$ and $(v_C)_i^2$ for $F_B$. Re-expanding a generalized Hermite polynomial at a new variance $v_i^2$ causes higher-degree terms to contract into lower degrees of the same parity (Lemma~\ref{lem:hermite_variance_change}, Appendix~\ref{app:hermite}). Writing $\tau = (\tau_i)_{i=1}^m$ and $\mathbf{c}_k^{(\tau)} = (c_k^{\tau_i})_{i=1}^m$, we collect these \emph{variance contractions} for any $v \in \R_{\ge 0}^m$ and integers $a, r \ge 0$ with $a + r \le L$ into $\boldsymbol{\psi}_{a,r}^{[v]} \in \R^m$, defined by
\begin{equation}\label{eq:hierarchy-coefficient-definition}
	\boldsymbol{\psi}_{a,r}^{[v]}
	= \sum_{p=0}^{\lfloor (L - a - r)/2 \rfloor}
		\frac{(a + r + 2p)!}{a!\, r!\, 2^p p!}\,
		\mathbf{c}_{a+r+2p}^{(\tau)} \circ (v^{\circ 2} - \tau^{\circ 2})^{\circ p},
\end{equation}
where $a$ and $r$ correspond to the degrees in $P_S^{\circ a}$ and $\wick{P_B^{\circ r}}$, respectively.

\section{The Finite Polynomial Hierarchy}\label{sec:features}
Fix $\gamma_{\mathrm{sc}}\in\{0,1/2\}$ and use $\gamma_m = m^{-1/2-\gamma_{\mathrm{sc}}}$ for NTK and mean-field normalization, respectively. For fixed step and spike exponents $\delta$ and $\nu$, define
\[
 \kappa=\frac12+\gamma_{\mathrm{sc}}-\delta-2\nu,
 \qquad \chi=\kappa+\nu.
\]
We call the step \emph{subcritical} when $\kappa>0$, or equivalently $\delta<\tfrac12+\gamma_{\mathrm{sc}}-2\nu$. The \emph{critical scale} corresponds to $\kappa=0$. At this scale, the isotropic-bulk mean-field example in Proposition~\ref{prop:inner-layer-mup} realizes the maximal-update criterion of $\mu$P. For subcritical steps, set $\ell_\kappa=\min\{L,\lfloor(2\kappa)^{-1}\rfloor\}$. For $1\le h\le L$, form
\begin{equation}\label{eq:active-polynomial-hierarchy}
	\mathcal{P}_h(P_S, P_B)
	= \bigl(\boldsymbol{\psi}_{0,0}^{[v_{\mathrm{tot}}]} - \boldsymbol{\psi}_{0,0}^{[v_C]}\bigr)\mathbf{1}_n^\top
	+ \sum_{\substack{a,r \ge 0 \\ 1 \le a + r \le h}}
		\Diag\bigl(\boldsymbol{\psi}_{a,r}^{[v_{\mathrm{tot}}]}\bigr)
		\bigl(P_S^{\circ a} \circ \wick{P_B^{\circ r}}\bigr).
\end{equation}
The first term is constant across observations and accounts for the change in conditional means. 

\begin{theorem}[Finite-rank polynomial hierarchy]\label{thm:feature-hierarchy}
Suppose Assumptions~\ref{assumption:network}--\ref{assumption:activation} hold and
\[
    \kappa>0,\quad 0\le\nu<1/2,\quad |\rho|=O(1),\quad
    |\rho|n^{\nu-1/2}\log n\le n^{-\kappa+o(1)}.
\]
With probability $1-o(1)$, the following conclusions hold. 
\begin{enumerate}[leftmargin=1.7em]
    \item For $\kappa>1/2$,
    \begin{equation}\label{eq:hierarchy-no-spike-regime}
        \|F_1^{(L,\tau)}-F_B^{(L,\tau)}\|_{\mathrm{op}}=o(\sqrt n).
    \end{equation}
    \item For $1\le\ell_\kappa\le L$, the proxy $\widehat F_1^{(L,\tau)}=F_B^{(L,\tau)}+\mathcal P_{\ell_\kappa}(P_S,P_B)$ satisfies
    \begin{equation}\label{eq:truncated-polynomial-hierarchy-expansion-main}
        \|F_1^{(L,\tau)}-\widehat F_1^{(L,\tau)}\|_{\mathrm{op}}=o(\sqrt n),\qquad
        \rank\mathcal P_{\ell_\kappa}\le\binom{\ell_\kappa+3}{3}.
    \end{equation}
\end{enumerate}
The full and truncated maps additionally satisfy
\begin{equation}\label{eq:hierarchy-entrywise-convergence}
    \|F_1-F_B\|_{\max},\quad
    \|F_1^{(L,\tau)}-F_B^{(L,\tau)}\|_{\max}
    \le n^{-\kappa+o(1)}=o(1).
\end{equation}
\end{theorem}

\begin{proof}[Proof sketch]

\noindent The proof proceeds in four steps. We give the full details in Appendix~\ref{app:polyproof}.

\medskip

\noindent\textbf{Step 1: Exact Wick expansion.} Conditional on $\mathscr{F}_{\mathrm{fix}}$, the spike term $P_S$ is fixed while $P_B$, $Q_B$, and $U$ are jointly centered Gaussian linear functions of $\widetilde{X}_B$. For each term $\he_k^{\tau_i}\bigl((P_S)_{ij} + (P_B + Q_B + U)_{ij}\bigr)$ in $F_1^{(L,\tau)}$, we first separate $P_S$ using the Hermite binomial identity (Proposition~\ref{prop:binom}), then shift the Hermite variance from $\tau_i^2$ to $(v_{\mathrm{tot}})_i^2$ (Lemma~\ref{lem:hermite_variance_change}), and finally expand the matched Hermite polynomial of $P_B + Q_B + U$ using the multinomial formula for joint Wick products (Lemma~\ref{lem:Wick-multinomial}). Applying the same variance change to $F_B^{(L,\tau)}$ (from $\tau_i^2$ to $(v_C)_i^2$) and subtracting gives the exact decomposition
\[
	F_1^{(L,\tau)} - F_B^{(L,\tau)} = \mathcal{P}_L(P_S, P_B) + \mathcal{E}_{\mathrm{Wick}},
\]
where $\mathcal{E}_{\mathrm{Wick}}$ collects all terms involving $Q_B$, all mixed terms involving $U$ together with $P_S$ or $P_B$, and the positive-degree pure-$U$ terms weighted by $\boldsymbol{\psi}_{0,e}^{[v_{\mathrm{tot}}]} - \boldsymbol{\psi}_{0,e}^{[v_C]}$ for $e \ge 1$ (Lemma~\ref{lem:exact-polynomial-hierarchy-decomposition}).

\medskip

\noindent\textbf{Step 2: Bounding the Wick remainder.} On a high-probability $\mathscr{F}_{\mathrm{fix}}$-measurable event, we show that $\|P_S\|_{\max} \le n^{-\kappa + o(1)}$, while the Gaussian coefficient matrix of $P_B$ has row norms at most $n^{-\chi + o(1)}$, the coefficient matrix of $Q_B$ has operator norm at most $n^{-\chi + o(1)}$, and the coefficient matrix of $U$ has $O(1)$ operator norm (Lemma~\ref{lem:hierarchy-gradient-size-bounds}). Using the cross-copy Wick isometry (Lemma~\ref{lem:joint-Wick-preliminaries}) and the finite-rank structure of $P_B$, we bound the conditional column covariance and, via Gaussian hypercontractivity, the expected maximum squared column norm of each mixed Wick matrix. Applying Vershynin's spectral-norm bound (Lemma~\ref{lem:bound-vershynin}) then shows that any mixed Wick matrix with $r$ factors of $P_B$ and $b$ factors of $Q_B$ has operator norm at most $n^{1/2 - (r+b)\chi + o(1)}$ (Lemma~\ref{lem:mixed-Wick-matrix-bound}). Combining this with a rank-sensitive Hadamard product bound for $P_S^{\circ a}$ (which has rank at most one) and the coefficient-shift bound $\|\boldsymbol{\psi}_{0,e}^{[v_{\mathrm{tot}}]} - \boldsymbol{\psi}_{0,e}^{[v_C]}\|_\infty \le n^{-\chi + o(1)}$ gives $\|\mathcal{E}_{\mathrm{Wick}}\|_{\mathrm{op}} = o(\sqrt{n})$ (Lemma~\ref{lem:excluded-Wick-terms-small}).

\medskip

\noindent\textbf{Step 3: Degree truncation and rank bound.} Inside $\mathcal{P}_L(P_S, P_B)$, entrywise Gaussian tail bounds give $\|\wick{P_B^{\circ r}}\|_{\max} \le n^{-r\chi + o(1)}$, while $\|P_S^{\circ a}\|_{\max} \le n^{-a\kappa + o(1)}$. Bounding the operator norm by the Frobenius norm yields
\[
	\bigl\|\Diag\bigl(\boldsymbol{\psi}_{a,r}^{[v_{\mathrm{tot}}]}\bigr)\bigl(P_S^{\circ a} \circ \wick{P_B^{\circ r}}\bigr)\bigr\|_{\mathrm{op}}
	\le n^{1 - a\kappa - r\chi + o(1)}
\]
(Lemma~\ref{lem:retained-hierarchy-size-rank}). Since $\chi = \kappa + \nu \ge \kappa$, any term with total degree $a + r > \ell_\kappa$ satisfies $a\kappa + r\chi \ge (\ell_\kappa + 1)\kappa > 1/2$, so it is $o(\sqrt{n})$ in operator norm. When $\kappa > 1/2$, we also expand $\boldsymbol{\psi}_{0,0}^{[v_{\mathrm{tot}}]} - \boldsymbol{\psi}_{0,0}^{[v_C]}$ into the five variance and covariance components of $v_{\mathrm{tot}}^{\circ 2} - v_C^{\circ 2}$ to show that the constant term is $o(\sqrt{n})$ as well (Lemmas~\ref{lem:constant-column-sharp-decomposition}--\ref{lem:active-degree-truncation}). For the rank bound, writing $\wick{P_B^{\circ r}}$ as a symmetric tensor inner product in a subspace of dimension $R \le 2$ gives $\rank(\wick{P_B^{\circ r}}) \le \binom{R + r - 1}{r}$ (Lemma~\ref{lem:PB-Wick-rank}). Since $P_S^{\circ a}$ has rank at most one, taking the Hadamard product with $P_S^{\circ a}$ does not increase the rank, and summing over $a + r \le \ell_\kappa$ via the hockey-stick identity gives $\rank(\mathcal{P}_{\ell_\kappa}) \le \binom{\ell_\kappa + 3}{3}$.

\medskip

\noindent\textbf{Step 4: Entrywise bound.} The uniform preactivation bound $\|P_S + P_B + Q_B\|_{\max} \le n^{-\kappa + o(1)}$ and the global Lipschitz continuity of $\sigma$ give the entrywise bound for the full features. For the truncated features, Gaussian tail bounds give $\|U\|_{\max} = O(\sqrt{\log n})$ with high probability. The uniform bounds on $\tau_i$ and $c_k^{\tau_i}$ imply $\max_{i \le m}|(\sigma_L^{\tau_i})'(t)| \le C_L(1+|t|)^{L-1}$, which is $n^{o(1)}$ on the interval containing both sets of preactivations since $L$ is fixed. Applying the mean value theorem entrywise gives \eqref{eq:hierarchy-entrywise-convergence} (Lemma~\ref{lem:entrywise-feature-stability}).
\end{proof}

Theorem~\ref{thm:feature-hierarchy} makes relatively few assumptions compared to prior one-step results. We only require $\|\Sigma_B\|_{\mathrm{op}} = O(1)$, with no lower bound on the smallest eigenvalue of $\Sigma_B$. Hence, the bulk covariance can be anisotropic, ill-conditioned, or even singular. We also do not restrict to squared loss or to a particular target model such as a single-index teacher. Instead, the loss and labels only enter through Assumption~\ref{assumption:residue}, which ensures that the residuals are not too large and not dominated by a few entries. Furthermore, $\sigma$ does not need to be centered, and the theorem applies to both NTK and mean-field scalings and allows weight decay with $|\rho| = O(1)$.

Next, consider the scale condition $|\rho| n^{\nu - 1/2} \log n \le n^{-\kappa + o(1)}$. Since the entries of $\rho n^\nu (W_0 q)\widetilde{z}^\top$ are at most $O(|\rho| n^{\nu - 1/2} \log n)$, this condition keeps the initial spike term no larger than the gradient-update scale $n^{-\kappa + o(1)}$. Hence $\|P_S\|_{\max} \le n^{-\kappa + o(1)}$, and $\kappa$ controls the degree cutoff $\ell_\kappa$. If $|\rho|$ is a nonzero constant, then this requires $\kappa \le 1/2 - \nu$. In particular, when there is a nonzero input spike, the negligible-update regime $\kappa > 1/2$ in item 1 of Theorem~\ref{thm:feature-hierarchy} requires weight decay to make $|\rho|$ small enough. If there is no input spike, then $P_S = 0$ and this condition is not needed.

We also note that the operator-norm bounds \eqref{eq:hierarchy-no-spike-regime} and \eqref{eq:truncated-polynomial-hierarchy-expansion-main} apply to the fixed-degree Hermite truncation $F_1^{(L,\tau)}$. On the other hand, the entrywise bound \eqref{eq:hierarchy-entrywise-convergence} already holds for the full feature matrix $F_1$ as well. To extend the operator-norm approximation to a general non-polynomial activation $\sigma$, we need to control the change in the Hermite truncation error between the bulk reference $F_B$ and the trained features $F_1$. In Section~\ref{sec:power-law-hermite-coefficients}, we show that under power-law bulk spectral decay, this change can be controlled directly, giving the operator-norm approximation for the full feature matrix $F_1$ whenever $\sigma$ is sufficiently smooth and $L$ is chosen large enough (Corollary~\ref{cor:power-law-full-activation}). For general non-decaying bulk spectra, extending the operator-norm bound to full non-polynomial activations remains open. Nevertheless, empirically we see in Figure~\ref{fig:moniri-operator-norm-comparison} and Section~\ref{sec:experiments} that our polynomial proxy still works well for non-polynomial activations.

In the rest of this section, we look more closely at what Theorem~\ref{thm:feature-hierarchy} tells us. We first discuss the degree thresholds in $\kappa$, the rank bound, and singular-subspace alignment. We then connect the critical boundary $\kappa = 0$ to $\mu$P in Section~\ref{sec:maximal-update}, explain the role of variance contractions and the constant term in Section~\ref{sec:variance-contractions}, compare our expansion with \citet{moniri2025theory} in Section~\ref{sec:moniri-comparison}, and separate initialization from update effects in Section~\ref{sec:initialization}. Finally, in Section~\ref{sec:power-law-hermite-coefficients}, we analyze power-law bulk spectra to refine the hierarchy and extend the operator-norm bound to full activations.

\subsection{Degree Thresholds and Collective Feature Change}

\begin{figure}[t]
\centering
\resizebox{0.98\linewidth}{!}{%
\begin{tikzpicture}[x=18cm,y=1cm,>=Latex,font=\small]
  \node[font=\bfseries] at (0.245,1.15)
    {Feature-learning hierarchy as a function of $\kappa$};

  \draw[line width=5pt,red!55] (-0.12,0)--(0,0);
  \draw[line width=5pt,blue!62] (0,0)--(0.125,0);
  \draw[line width=5pt,blue!48] (0.125,0)--({1/6},0);
  \draw[line width=5pt,blue!34] ({1/6},0)--(0.25,0);
  \draw[line width=5pt,blue!20] (0.25,0)--(0.5,0);
  \draw[line width=5pt,gray!55] (0.5,0)--(0.62,0);
  \draw[->,line width=0.7pt] (-0.12,0)--(0.64,0)
    node[right] {$\kappa$};

  \foreach \x/\lab in {
    0/{0},
    0.125/{\frac18},
    {1/6}/{\frac16},
    0.25/{\frac14},
    0.5/{\frac12}}
    {
      \draw (\x,0.12)--(\x,-0.12);
      \node[below] at (\x,-0.13) {$\lab$};
    }

  \filldraw[fill=violet!100,draw=violet!100]
    (0,0) circle[x radius=0.005,y radius=0.1];
  \node[align=center,red!70!black] at (-0.06,0.48)
    {large update};
  \node[align=center,blue!75!black] at (0.0625,0.58)
    {$\ell_\kappa\ge4$};
  \node[align=center,blue!75!black] at (0.14,0.58)
    {$\ell_\kappa=3$};
  \node[align=center,blue!75!black] at (0.225,0.58)
    {$\ell_\kappa=2$};
  \node[align=center,blue!75!black] at (0.375,0.58)
    {$\ell_\kappa=1$};
  \node[align=center,gray!70!black] at (0.56,0.48)
    {bulk-scale\\negligible};
  \node[align=center,violet!80!black] at (0,-0.8)
    {$\mu$P};
\end{tikzpicture}%
}
\caption{Feature-learning phase hierarchy as a function of $\kappa$. For $\kappa > 0$, the correction retains degrees up to $\ell_\kappa = \min\{L, \lfloor (2\kappa)^{-1} \rfloor\}$. The displayed bands assume $L \ge 4$, with degree $j$ retained for $\kappa \le 1/(2j)$, and should be read together with the spike and weight-decay conditions of Theorem~\ref{thm:feature-hierarchy}. For $\kappa > 1/2$, the correction is $o_{\mathrm{op}}(\sqrt{n})$. The violet point marks the $\mu$P boundary illustrated in Proposition~\ref{prop:inner-layer-mup}, while $\kappa \le 0$ corresponds to the maximal- and large-update regimes.}
\label{fig:feature-phase-diagrams}
\end{figure}
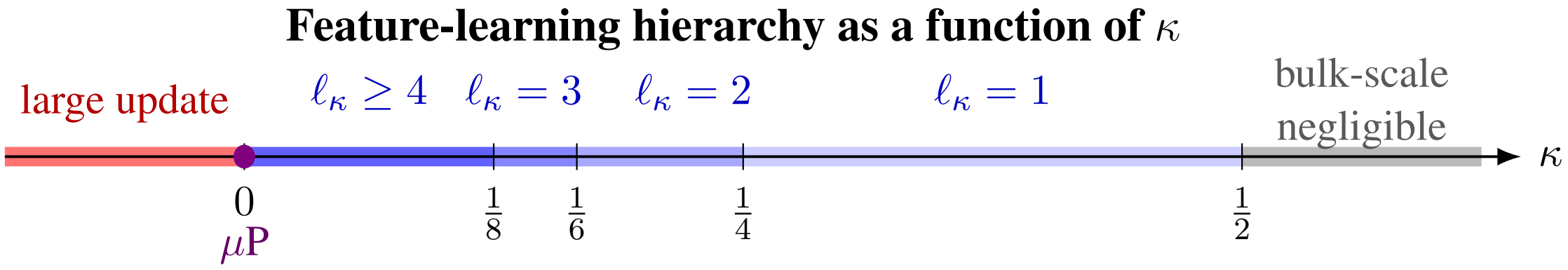

Figure~\ref{fig:feature-phase-diagrams} shows how the degree cutoff $\ell_\kappa$ depends on $\kappa$. For $1 \le j < L$, the polynomial $\mathcal{P}_{\ell_\kappa}$ has degree at most $j$ when $1/(2(j+1)) < \kappa \le 1/(2j)$. Since $\kappa = \tfrac{1}{2} + \gamma_{\mathrm{sc}} - \delta - 2\nu$, increasing the step-size exponent $\delta$ or the spike exponent $\nu$ lowers $\kappa$ and brings in higher-degree terms. At a fixed $\nu$, NTK ($\gamma_{\mathrm{sc}} = 0$) and mean-field ($\gamma_{\mathrm{sc}} = 1/2$) scaling give the same polynomial hierarchy with the step-size windows shifted by a factor of $\sqrt{m}$.

The rank bound $\binom{\ell_\kappa + 3}{3}$ counts all monomials of total degree at most $\ell_\kappa$ in three sample coordinates (one from $P_S$ and at most two from $P_B$), including the constant term, giving at most $4, 10, 20, 35$ directions for $\ell_\kappa = 1, 2, 3, 4$. The actual degree and rank can be smaller if some variance-matched Hermite coefficients vanish (for example, odd degrees vanish for an even activation such as $\sigma(t) = \cos t$) or if the coordinates are linearly dependent. Also, a low-rank term only creates an outlier singular value if it stands out above the bulk spectrum of $F_B^{(L,\tau)}$. When $\widehat{F}_1^{(L,\tau)}$ has a spectral gap after its $k$-th singular value, Theorem~\ref{thm:feature-hierarchy} implies that the top $k$ singular subspaces of $F_1^{(L,\tau)}$ and $\widehat{F}_1^{(L,\tau)}$ align.

\begin{corollary}[Singular-subspace alignment]\label{cor:alignment-main}
Suppose Theorem~\ref{thm:feature-hierarchy} applies, taking $\widehat F_1^{(L,\tau)}=F_B^{(L,\tau)}$ for $\kappa>1/2$. Fix $k$ and assume the singular-value gap of the proxy satisfies
\[
 \frac{\|F_1^{(L,\tau)}-\widehat F_1^{(L,\tau)}\|_{\mathrm{op}}}
 {\sigma_k(\widehat F_1^{(L,\tau)})-\sigma_{k+1}(\widehat F_1^{(L,\tau)})}
 \longrightarrow_P0.
\]
Then the leading left and right rank-$k$ singular-subspace projectors of the trained map and its proxy converge to each other in operator norm. A gap of at least $c\sqrt n$ with probability tending to one is sufficient.
\end{corollary}

\begin{proof} The proof is given in  Appendix~\ref{app:alignment-proof}.
\end{proof}

Corollary~\ref{cor:alignment-main} shows that the operator-norm bound in Theorem~\ref{thm:feature-hierarchy} controls the leading singular subspaces of $F_1^{(L,\tau)}$, not just its singular values. Since $\|F_1^{(L,\tau)} - \widehat{F}_1^{(L,\tau)}\|_{\mathrm{op}} = o_P(\sqrt{n})$, any gap of order $\sqrt{n}$ after $\sigma_k(\widehat{F}_1^{(L,\tau)})$ ensures that both the left (neuron-space) and right (sample-space) top-$k$ singular subspaces of $F_1^{(L,\tau)}$ align with those of $\widehat{F}_1^{(L,\tau)}$. In particular, whenever terms in $\mathcal{P}_{\ell_\kappa}(P_S, P_B)$ produce outlier singular values above the bulk of $F_B^{(L,\tau)}$, the leading right singular subspace aligns with those polynomial features across samples, and the leading left singular subspace aligns with the corresponding directions across neurons. Because only a gap between $\sigma_k$ and $\sigma_{k+1}$ is needed, this alignment holds even if the top $k$ singular values are close or repeated. Finally, for $\kappa > 1/2$, any separated leading singular subspaces of $F_1^{(L,\tau)}$ remain aligned with those of $F_B^{(L,\tau)}$.

\subsection{Maximal-Update Parametrization}\label{sec:maximal-update}

We take $\rho=1$ in the discussion of $\mu$P below. Proposition~\ref{prop:inner-layer-mup} holds more generally for bounded $\rho$. In the subcritical regime $\kappa > 0$, equation~\eqref{eq:hierarchy-entrywise-convergence} in Theorem~\ref{thm:feature-hierarchy} shows that every entry of $F_1 - F_B$ is bounded by $n^{-\kappa + o(1)} = o(1)$. The same entrywise bound holds for the corresponding preactivation difference by Lemma~\ref{lem:entrywise-feature-stability} in Appendix~\ref{app:polyproof}. The maximal-update parametrization ($\mu$P) of \citet{yang2021tensora} is the setting where the network scaling and learning rate are such that the hidden-layer preactivations undergo order-one changes during training and do not blow up as the width grows. Thus we see that, for $\kappa > 0$, the individual coordinates move by $o(1)$, and hence this is not $\mu$P. The following proposition examines an isotropic-bulk mean-field example with labels aligned with the input spike and shows that when $\kappa = 0$ the features have an order-one change.

\begin{proposition}[Maximal inner-layer update scale]\label{prop:inner-layer-mup}
\setlength{\emergencystretch}{1em}
Suppose Assumptions~\ref{assumption:network}, \ref{assumption:scaling-nmd}, and item~\textnormal{(G)} of Assumption~\ref{assumption:activation} hold, with $0 \le \nu < 1/2$ and $c_1^1 \ne 0$. Consider mean-field normalization $\gamma_m = 1/m$ and the isotropic bulk model ($\Sigma_B = I_d$) with squared loss and $y = z$. If $\eta = \eta_0 m n^{-2\nu}$ for a constant $\eta_0 > 0$ and $\rho = O(1)$, then
\begin{equation}\label{eq:inner-layer-mup-witness}
	\frac{\|(W_1 - W_0) n^\nu q\|_2}{\sqrt{m}}
	\longrightarrow_P \eta_0 |c_1^1|.
\end{equation}
On the other hand, for any scaling with fixed $\kappa < 0$, this quantity diverges.
\end{proposition}
For a generic test input $\widetilde{x} = \widetilde{x}_B + n^\nu \widetilde{z} q \sim \mathcal{N}(0, \Sigma)$, note that because $\widetilde{x}_B$ and $\widetilde{z}$ are independent and centered with $\Var(\widetilde{z}) = 1$,
\[
    \frac{1}{m}\E_{\widetilde{x}}\bigl[\|(W_1 - W_0)\widetilde{x}\|_2^2\bigr]
    = \frac{1}{m}\E_{\widetilde{x}_B}\bigl[\|(W_1 - W_0)\widetilde{x}_B\|_2^2\bigr]
    + \frac{1}{m}\|(W_1 - W_0) n^\nu q\|_2^2.
\]
Thus, \eqref{eq:inner-layer-mup-witness} shows that at $\kappa = 0$ the root-mean-square change in preactivations across the $m$ neurons is $\Omega_P(1)$, while the bulk term is $O_P(1)$ (and for $\kappa < 0$ the change diverges). Hence, we get order-one updates and $\mu$P. We see that $\kappa = 0$ gives $\eta \asymp m n^{-2\nu}$ under mean-field scaling and $\eta \asymp m^{1/2} n^{-2\nu}$ under NTK scaling. When $\nu = 0$, this recovers the usual mean-field $\mu$P learning rate $\eta \asymp m$. When $\nu > 0$, the required step size is reduced by a factor of $n^{2\nu}$. The proof is given in Appendix~\ref{app:additional-feature-proofs}.

\subsection{Variance Contractions and the Constant Coordinate}
\label{sec:variance-contractions}
A key subtlety in Theorem~\ref{thm:feature-hierarchy} is that three different preactivation variances appear for each neuron $i$. First, the Hermite truncation $\sigma_L^{\tau_i}$ is expanded at the initial full-input variance $\tau_i^2 = (w_i^{(0)})^\top \Sigma w_i^{(0)}$. Second, the bulk reference $F_B = \sigma(U)$ drops the input spike and scales the weights by $\rho$, so conditional on $\mathscr{F}_{\mathrm{fix}}$ its preactivation $U_{ij}$ has variance $(v_C)_i^2$. Third, after the gradient step, the Gaussian part of the updated preactivation in row $i$ is $(U + P_B + Q_B)_{ij}$, whose conditional variance is $(v_{\mathrm{tot}})_i^2$. Expanding this post-update variance relative to $(v_C)_i^2$ gives
\begin{align*}
	(v_{\mathrm{tot}})_i^2 - (v_C)_i^2
	&= (v_A)_i^2 + \Var\bigl((Q_B)_{ij} \mid \mathscr{F}_{\mathrm{fix}}\bigr) \\
	&\quad + 2\,\Cov\bigl((P_B)_{ij}, (Q_B)_{ij} \mid \mathscr{F}_{\mathrm{fix}}\bigr)
	+ 2\,\Cov\bigl((P_B + Q_B)_{ij}, U_{ij} \mid \mathscr{F}_{\mathrm{fix}}\bigr).
\end{align*}
Although the bulk-gradient remainder $Q_B$ does not produce any low-rank features on its own, its variance and its cross-covariances with $P_B$ and $U$ directly shift the conditional variance from $(v_C)_i^2$ to $(v_{\mathrm{tot}})_i^2$.

To see why these variance shifts matter at the $\sqrt{n}$ bulk scale, consider the quadratic case $L = 2$, where $\he_2^{\tau_i}(t) = t^2 - \tau_i^2$. Evaluating $\he_2^{\tau_i}$ on a centered Gaussian $Z$ with a different variance $v_i^2$ gives
\[
	\he_2^{\tau_i}(Z) = (Z^2 - v_i^2) + (v_i^2 - \tau_i^2) = \he_2^{v_i}(Z) + (v_i^2 - \tau_i^2).
\]
Hence, changing the variance shifts the degree-zero mean by $c_2^{\tau_i}(v_i^2 - \tau_i^2)$. Subtracting the bulk reference $F_B^{(2,\tau)}$ (preactivation variance $(v_C)_i^2$) from $F_1^{(2,\tau)}$ (preactivation variance $(v_{\mathrm{tot}})_i^2$) therefore produces the constant-column correction
\[
	\bigl(\boldsymbol{\psi}_{0,0}^{[v_{\mathrm{tot}}]} - \boldsymbol{\psi}_{0,0}^{[v_C]}\bigr)\mathbf{1}_n^\top
	= \Bigl(\mathbf{c}_2^{(\tau)} \circ \bigl(v_{\mathrm{tot}}^{\circ 2} - v_C^{\circ 2}\bigr)\Bigr)\mathbf{1}_n^\top.
\]
Even when every entry of $v_{\mathrm{tot}}^{\circ 2} - v_C^{\circ 2}$ is $o(1)$, this matrix has rank at most one and is constant across all $n$ samples, so its operator norm is $\sqrt{n}\,\|\boldsymbol{\psi}_{0,0}^{[v_{\mathrm{tot}}]} - \boldsymbol{\psi}_{0,0}^{[v_C]}\|_2$. If a constant fraction of the $m \asymp n$ neurons have $|(v_{\mathrm{tot}})_i^2 - (v_C)_i^2| = \omega(n^{-1/2})$ and $|c_2^{\tau_i}| = \Omega(1)$, then this operator norm is $\omega(\sqrt{n})$ and exceeds the bulk scale. Furthermore, substituting $\wick{P_B^{\circ 2}} = P_B^{\circ 2} - v_A^{\circ 2}\mathbf{1}_n^\top$ into the sum of the quadratic Wick term and the constant correction gives
\begin{align*}
	&\Diag\bigl(\mathbf{c}_2^{(\tau)}\bigr)\wick{P_B^{\circ 2}}
	+ \Bigl(\mathbf{c}_2^{(\tau)} \circ \bigl(v_{\mathrm{tot}}^{\circ 2} - v_C^{\circ 2}\bigr)\Bigr)\mathbf{1}_n^\top \\
	&\qquad\qquad\qquad = \Diag\bigl(\mathbf{c}_2^{(\tau)}\bigr) P_B^{\circ 2}
	+ \Bigl(\mathbf{c}_2^{(\tau)} \circ \bigl(v_{\mathrm{tot}}^{\circ 2} - v_C^{\circ 2} - v_A^{\circ 2}\bigr)\Bigr)\mathbf{1}_n^\top.
\end{align*}
From the variance expansion above, $(v_{\mathrm{tot}})_i^2 - (v_C)_i^2 - (v_A)_i^2$ equals $\Var\bigl((Q_B)_{ij} \mid \mathscr{F}_{\mathrm{fix}}\bigr)$ plus the cross-covariances among $P_B$, $Q_B$, and $U$. An ordinary-power expansion that only keeps $c_2 P_B^{\circ 2}$ drops this remaining constant shift, which is why it can fail at the $\sqrt{n}$ scale (Section~\ref{sec:moniri-comparison}).

For $L \ge 3$, the same effect happens at higher degrees. For example, $\he_3^{\tau_i}(Z) = \he_3^{v_i}(Z) + 3(v_i^2 - \tau_i^2) Z$, so the cubic Hermite term adds a correction to the linear term, and similarly the quartic Hermite term adds corrections to both the quadratic and constant terms. In general, the coefficient vectors $\boldsymbol{\psi}_{a,r}^{[v_{\mathrm{tot}}]}$ in \eqref{eq:hierarchy-coefficient-definition} collect all of these contributions from higher Hermite degrees of the same parity. See Lemma~\ref{lem:constant-column-sharp-decomposition} in Appendix~\ref{app:polyproof} for the general decomposition of the constant term for any fixed $L$.

\subsection{Comparison with \texorpdfstring{\citet{moniri2025theory}}{Moniri et al. (2025)}}
\label{sec:moniri-comparison}
We now compare our expansion with that of \citet{moniri2025theory}, who study isotropic, unspiked Gaussian inputs with $\rho = 1$, mean-field normalization, Gaussian outer weights, and a centered activation. Their learning rate corresponds to $\eta \asymp m^{\alpha + 1/2}$ in our notation, which gives $\kappa = 1/2 - \alpha$. Hence, their step-size windows $(\ell - 1)/(2\ell) < \alpha < \ell/(2\ell + 2)$ match our degree cutoffs $\ell_\kappa$. In this regime, Theorem~3.1 (equation~(4)) of \citet{moniri2025theory} states the ordinary-power approximation
\[
	F_1 = F_B + \sum_{r=1}^{\ell} c_r P_B^{\circ r} + o_{\mathrm{op}}(\sqrt{n}),
	\qquad c_r = c_r^1.
\]
However, as discussed in Section~\ref{sec:variance-contractions}, keeping only ordinary powers of $P_B$ omits the variance shift coming from the bulk-gradient remainder $Q_B$. The next proposition constructs a simple isotropic example in the quadratic window $\ell = 2$ showing that omitting this constant shift causes the normalized approximation error to diverge.

\begin{proposition}[Ordinary-power approximation error]\label{prop:moniri-counterexample}
Consider independent isotropic, unspiked Gaussian gradient and evaluation samples, with spherical inner weights and standard Gaussian outer weights drawn independently of the data and of each other. Take squared loss, $y_i = \varepsilon_i \overset{\mathrm{i.i.d.}}{\sim} \mathcal{N}(0, 1)$ independent of the inputs, $d = m = n$, $\rho = 1$, $\gamma_m = 1/m$, and $\eta = n^{\alpha + 1/2}$ with $1/4 < \alpha < 1/3$. For $\sigma(t) = 0.1t + \cos t - e^{-1/2}$, set
\[
	F_{\mathrm{M},2} = F_B + c_1 P_B + c_2 P_B^{\circ 2}, \qquad
	L_n = n^{-1}\|(F_1 - F_{\mathrm{M},2})\mathbf{1}_n\|_2.
\]
Then, with $C_0 = \frac{\sqrt{3}}{4} e^{-1/2}(1 - e^{-2}) > 0$,
\[
	n^{1/2 - 2\alpha} L_n \longrightarrow_P C_0, \qquad
	\frac{\|F_1 - F_{\mathrm{M},2}\|_{\mathrm{op}}}{\sqrt{n}}
	\ge L_n = \Theta_{\mathbb{P}}(n^{2\alpha - 1/2}).
\]
In particular, the normalized ordinary-power approximation error diverges.
\end{proposition}
The proof is given in Appendix~\ref{app:moniri-counterexample}. Figure~\ref{fig:moniri-operator-norm-comparison} verifies this behavior numerically for the full untruncated activation $\sigma$. We see that the normalized error of the ordinary-power approximation $F_{\mathrm{M},2}$ grows at the predicted rate $C_0 n^{2\alpha - 1/2}$ whenever $\alpha > 1/4$. The error of our variance-matched proxy $F_B + \mathcal{P}_2(0, P_B)$ decreases as $n$ grows.

\begin{figure}[t]
\centering
  \begin{tikzpicture}
    \node[anchor=south west,inner sep=0] (plot) at (0,0) {\includegraphics[width=.78\linewidth]{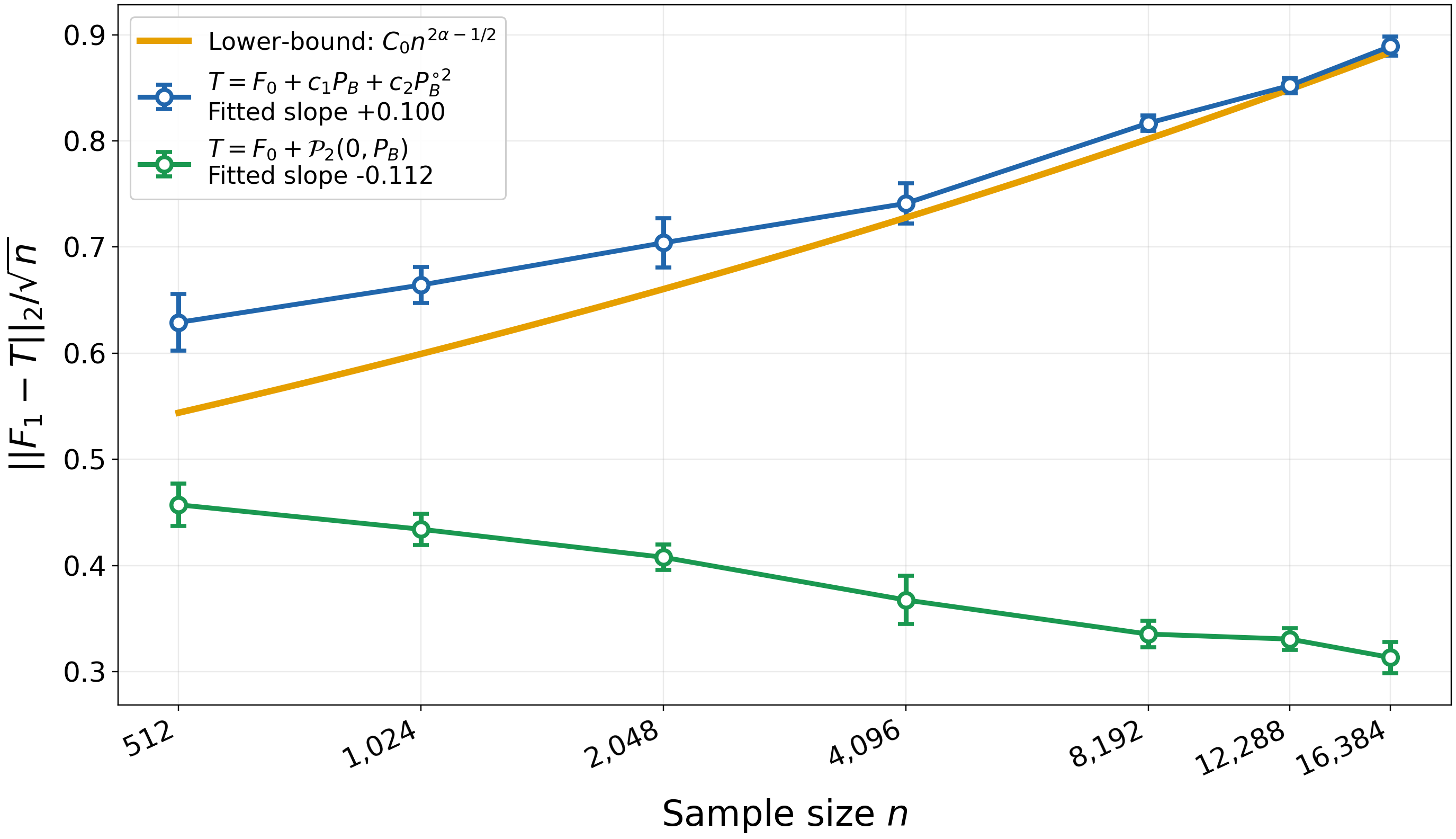}};
    \begin{scope}[x={(plot.south east)},y={(plot.north west)}]
      \begin{scope}
        \clip (0.1829091,0.8869949) rectangle (0.1916364,0.9046717);
        \node[anchor=south west,inner sep=0] at (-0.0552727,0.0000000) {\includegraphics[width=.78\linewidth]{figures/moniri_operator_norm_comparison.png}};
      \end{scope}
      \begin{scope}
        \clip (0.1829091,0.8074495) rectangle (0.1916364,0.8251263);
        \node[anchor=south west,inner sep=0] at (-0.0552727,-0.0795455) {\includegraphics[width=.78\linewidth]{figures/moniri_operator_norm_comparison.png}};
      \end{scope}
    \end{scope}
  \end{tikzpicture}%
\caption{Quadratic approximation error for the untruncated features in Proposition~\ref{prop:moniri-counterexample}, normalized by $\sqrt{n}$. Blue shows the ordinary-power approximation $F_{\mathrm{M},2}$, green shows our variance-matched proxy $F_B + \mathcal{P}_2(0, P_B)$, and orange shows the lower-bound curve $C_0 n^{2\alpha - 1/2}$. Points indicate means and confidence intervals across independent trials. Experimental details are given in Appendix~\ref{app:moniri-experiment}.}
\label{fig:moniri-operator-norm-comparison}
\end{figure}

\subsection{Initialization and the Effect of the Update}\label{sec:initialization}
Theorem~\ref{thm:feature-hierarchy} expands the trained feature matrix $F_1^{(L,\tau)}$ around the bulk reference $F_B^{(L,\tau)}$. In the unspiked setting, $F_B^{(L,\tau)} = F_0^{(L,\tau)}$, so every low-rank term in $\mathcal{P}_{\ell_\kappa}(P_S, P_B)$ comes from the gradient step. However, when the inputs have a spike, the untrained feature matrix $F_0^{(L,\tau)}$ can already contain low-rank nonlinear features before training. To separate what is inherited from the input spike from what the gradient step adds, we first expand $F_0^{(L,\tau)}$ around the same bulk reference $F_B^{(L,\tau)}$. Let $P_{S,0} = \rho n^\nu (W_0 q)\widetilde{z}^\top$ denote the initial spike preactivation.

\begin{corollary}[Initialization hierarchy]\label{cor:untrained-feature-baseline}
\setlength{\emergencystretch}{1em}
Suppose Assumptions~\ref{assumption:network} and~\ref{assumption:scaling-nmd}, together with item~\textnormal{(F)} of Assumption~\ref{assumption:activation}, hold, with $0 \le \nu < 1/2$ and $|\rho| = O(1)$. Set
\[
	\ell_\nu = \min\bigl\{L, \lfloor (1 - 2\nu)^{-1} \rfloor\bigr\}, \qquad
	\widehat{F}_0^{(L,\tau)}
	= F_B^{(L,\tau)} + \sum_{a=1}^{\ell_\nu} \Diag\bigl(\boldsymbol{\psi}_{a,0}^{[v_C]}\bigr) P_{S,0}^{\circ a}.
\]
Then, with probability $1 - o(1)$,
\[
	\bigl\|F_0^{(L,\tau)} - \widehat{F}_0^{(L,\tau)}\bigr\|_{\mathrm{op}} = o(\sqrt{n}), \qquad
	\rank\bigl(\widehat{F}_0^{(L,\tau)} - F_B^{(L,\tau)}\bigr) \le \ell_\nu.
\]
\end{corollary}
The proof is given in Appendix~\ref{app:additional-feature-proofs}.  As in Theorem~\ref{thm:feature-hierarchy}, $\ell_\nu$ is an upper bound on the degree. Subtracting the approximation in Corollary~\ref{cor:untrained-feature-baseline} from that in Theorem~\ref{thm:feature-hierarchy} gives a direct comparison between the trained and untrained features on the full spiked inputs.

\begin{corollary}[Full-input feature comparison]\label{cor:full-input-comparison}
Under the assumptions of Theorem~\ref{thm:feature-hierarchy}, let $1 \le \ell_\kappa \le L$ and $P = P_S + P_B$. Evaluating the generalized Hermite polynomials entrywise with rowwise standard deviation $(v_A)_i$ gives
\begin{equation}\label{eq:full-input-comparison}
\begin{aligned}
	F_1^{(L,\tau)} - F_0^{(L,\tau)}
	= \sum_{k=0}^{\ell_\kappa} \Bigl[
		&\Diag\bigl(\boldsymbol{\psi}_{0,k}^{[v_{\mathrm{tot}}]}\bigr)\he_k^{v_A}(P) \\
		&\qquad- \Diag\bigl(\boldsymbol{\psi}_{0,k}^{[v_C]}\bigr) P_{S,0}^{\circ k}
	\Bigr] + o_{\mathrm{op}}(\sqrt{n}).
\end{aligned}
\end{equation}
\end{corollary}
The proof is given in Appendix~\ref{app:additional-feature-proofs}. Comparing $F_1^{(L,\tau)}$ directly against $F_0^{(L,\tau)}$ separates what is already inherited from the input spike at initialization from what the gradient step adds. Even before training, the input spike creates pure powers $P_{S,0}^{\circ k}$ up to degree $\ell_\nu$. After one gradient step, \eqref{eq:full-input-comparison} shows that the representation changes both through variance shifts (which create the $k = 0$ constant term and move the coefficients from $\boldsymbol{\psi}_{0,k}^{[v_C]}$ to $\boldsymbol{\psi}_{0,k}^{[v_{\mathrm{tot}}]}$) and through the feature directions themselves. Specifically, replacing $P_{S,0}^{\circ k}$ with $\he_k^{v_A}(P_S + P_B)$ updates the spike weights from $\rho W_0 q$ to $W_1 q$, brings in the task-dependent bulk gradient $P_B$, and mixes the input spike with the training residuals. Whenever $\ell_\kappa > \ell_\nu$, the gradient step can also introduce higher polynomial degrees that were absent at the $\sqrt{n}$ scale at initialization. In particular, for a bounded spike ($\nu = 0$), initialization only contributes a linear term ($\ell_\nu = 1$), so all quadratic and higher-degree features in \eqref{eq:full-input-comparison} come from training.

\section{Power-Law Bulk Spectra and Full Activations}
\label{sec:power-law-hermite-coefficients}

In Theorem~\ref{thm:feature-hierarchy}, we only assumed $\|\Sigma_B\|_{\mathrm{op}} = O(1)$, without specifying how the bulk eigenvalues decay. However, real data covariances typically exhibit power-law spectral decay, where the ordered bulk eigenvalues satisfy $\lambda_j(\Sigma_B) \asymp j^{-\alpha_B}$ for $1 \le j \le d$ for some fixed $\alpha_B > 0$. Under power-law decay, a random spherical neuron sees a shrinking preactivation variance $\tau_i^2$. In this section, we show that this shrinking variance has two main consequences. First, it simplifies the variance-matched hierarchy in \eqref{eq:active-polynomial-hierarchy} and, for sufficiently smooth activations, causes each Hermite coefficient $c_k^{\tau_i}$ to approach $\sigma^{(k)}(0)/k!$. Second, for sufficiently smooth activations, it lets us control the change in Hermite truncation error and extend Theorem~\ref{thm:feature-hierarchy} from the fixed-degree truncation $F_1^{(L,\tau)}$ to the full feature matrix $F_1$.

\subsection{Hierarchy Refinement}
Recall from \eqref{eq:hierarchy-coefficient-definition} and \eqref{eq:active-polynomial-hierarchy} that the polynomial proxy in Theorem~\ref{thm:feature-hierarchy} expands as
\begin{equation}
\label{eq:power-law-expanded-proxy}
\begin{aligned}
	\mathcal{P}_{\ell_\kappa}(P_S, P_B)
	&= \bigl(\boldsymbol{\psi}_{0,0}^{[v_{\mathrm{tot}}]} - \boldsymbol{\psi}_{0,0}^{[v_C]}\bigr)\mathbf{1}_n^\top
	+ \sum_{\substack{a, r \ge 0 \\ 1 \le a + r \le \ell_\kappa}}
		\sum_{p=0}^{\lfloor (L - a - r)/2 \rfloor}
		\frac{(a + r + 2p)!}{a!\, r!\, 2^p p!} \\
	&\qquad\qquad \times
		\Diag\Bigl(\mathbf{c}_{a+r+2p}^{(\tau)} \circ \bigl(v_{\mathrm{tot}}^{\circ 2} - \tau^{\circ 2}\bigr)^{\circ p}\Bigr)
		\bigl(P_S^{\circ a} \circ \wick{P_B^{\circ r}}\bigr).
\end{aligned}
\end{equation}
Under power-law bulk decay, the typical row variances $\tau_i^2$ and $(v_{\mathrm{tot}})_i^2$ shrink as $d$ grows, which makes the variance-contraction factors $(v_{\mathrm{tot}}^{\circ 2} - \tau^{\circ 2})^{\circ p}$ smaller as well. The following corollary makes explicit which $(a, r, p)$ terms in \eqref{eq:power-law-expanded-proxy} drop below the $\sqrt{n}$ bulk scale and can be removed from the proxy.

\begin{corollary}[Power-law hierarchy refinement]
\label{cor:power-law-hierarchy-refinement}
Assume the hypotheses of Theorem~\ref{thm:feature-hierarchy} together with $\lambda_j(\Sigma_B) \asymp j^{-\alpha_B}$ uniformly for $1 \le j \le d$ and some fixed $\alpha_B > 0$. Define
\[
	B_{\alpha_B} = \min\{\alpha_B, 1 - 2\nu, 2\chi\}, \qquad
	\chi = \kappa + \nu.
\]
\begin{enumerate}[leftmargin=1.7em]
	\item \textbf{Dropping $(a, r, p)$ summands.} Consider any triple $(a, r, p)$ in \eqref{eq:power-law-expanded-proxy} with $1 \le a + r \le \ell_\kappa$ and $0 \le p \le \lfloor (L - a - r)/2 \rfloor$. Whenever
	\begin{equation}
	\label{eq:power-law-contraction-cutoff}
		a\kappa + r\chi + p B_{\alpha_B} > \tfrac{1}{2},
	\end{equation}
	the corresponding $(a, r, p)$ term in \eqref{eq:power-law-expanded-proxy} has operator norm $o_P(\sqrt{n})$.
	\item \textbf{Derivatives vanish at zero.} Fix $a, r \ge 0$ with $1 \le k = a + r \le \ell_\kappa$. Suppose in addition that for some integer $h \ge 1$, $\sigma \in \mathcal{C}^{k+2h}(\R)$ has bounded positive-order derivatives through order $k + 2h$ and satisfies $\sigma^{(k+2j)}(0) = 0$ for $0 \le j < h$. Then
	\begin{equation}
	\label{eq:power-law-whole-term-cutoff}
		a\kappa + r\chi + h B_{\alpha_B} > \tfrac{1}{2}
		\quad\Longrightarrow\quad
		\left\|
			\Diag\bigl(\boldsymbol{\psi}_{a,r}^{[v_{\mathrm{tot}}]}\bigr)
			\bigl(P_S^{\circ a} \circ \wick{P_B^{\circ r}}\bigr)
		\right\|_{\mathrm{op}}
		= o_P(\sqrt{n}).
	\end{equation}
\end{enumerate}
\end{corollary}
The proof is given in Appendix~\ref{app:power-law-proofs}. By the triangle inequality, we can drop any of these $o_P(\sqrt{n})$ terms from \eqref{eq:power-law-expanded-proxy}  without changing the operator-norm approximation in Theorem~\ref{thm:feature-hierarchy}. Item~1 shows that larger $\alpha_B$ increases $B_{\alpha_B}$, which causes more variance-contraction terms ($p \ge 1$) to drop out of \eqref{eq:power-law-expanded-proxy} until $\alpha_B$ reaches $\min\{1 - 2\nu, 2\chi\}$. In particular, once $a\kappa + r\chi + B_{\alpha_B} > 1/2$, all contractions $p \ge 1$ drop out and $\boldsymbol{\psi}_{a,r}^{[v_{\mathrm{tot}}]}$ reduces to the single $p = 0$ term $\binom{a+r}{a}\mathbf{c}_{a+r}^{(\tau)}$. Similarly, in item~2, since $\tau_i \to 0$, each Hermite coefficient $c_k^{\tau_i} = \E[\sigma^{(k)}(\tau_i Z)]/k!$ approaches its local derivative value $\sigma^{(k)}(0)/k!$. When $\sigma^{(k)}(0) = 0$ and more generally when $\sigma^{(k+2j)}(0) = 0$ for $0 \le j < h$, the coefficients themselves shrink faster as $\alpha_B$ increases, causing the entire $(a, r)$ block to drop out. For example, if $\sigma''(0) = 0$ while $\sigma^{(4)}(0) \ne 0$, the quadratic Hermite coefficient is $O(\tau_i^2)$, so the entire quadratic block drops out whenever $a\kappa + r\chi + B_{\alpha_B} > 1/2$.

\subsection{From the Hermite Truncation to the Full Activation}
In Theorem~\ref{thm:feature-hierarchy}, we approximated the truncated features $F_1^{(L,\tau)}$ relative to $F_B^{(L,\tau)}$. To extend this to the full feature matrix $F_1$, we only need to control how much the Hermite truncation error changes between $W_1\widetilde{X}^\top$ and $\rho W_0\widetilde{X}_B^\top$. Under power-law bulk decay, both the preactivations and the gradient update are small entrywise, so we can bound this difference directly.

\begin{corollary}[Full activation after one step]
\label{cor:power-law-full-activation}
Assume the hypotheses of Theorem~\ref{thm:feature-hierarchy} together with $\lambda_j(\Sigma_B) \asymp j^{-\alpha_B}$ uniformly for $1 \le j \le d$ and some fixed $\alpha_B > 0$. Fix $L \ge 1$ and suppose $\sigma \in \mathcal{C}^{L+1}(\R)$ with $\|\sigma^{(L+1)}\|_\infty < \infty$. Set
\[
	b = \min\bigl\{\kappa, \alpha_B/2, 1/2 - \nu\bigr\}.
\]
Then, with probability $1 - o(1)$,
\begin{equation}
\label{eq:power-law-full-tail-change}
	\bigl\|(F_1 - F_B) - (F_1^{(L,\tau)} - F_B^{(L,\tau)})\bigr\|_{\mathrm{op}}
	\le n^{1 - \kappa - Lb + o(1)}.
\end{equation}
In particular, if $\kappa + Lb > 1/2$, then $\|F_1 - F_B\|_{\mathrm{op}} = o_P(\sqrt{n})$ for $\kappa > 1/2$, and
\begin{equation}
\label{eq:power-law-full-cutoff}
	\bigl\|F_1 - \bigl(F_B + \mathcal{P}_{\ell_\kappa}(P_S, P_B)\bigr)\bigr\|_{\mathrm{op}} = o_P(\sqrt{n})
\end{equation}
for $0 < \kappa \le 1/2$. 
\end{corollary}
The proof is given in Appendix~\ref{app:power-law-proofs}. Notice that for any fixed $\alpha_B > 0$, $\kappa > 0$, and $0 \le \nu < 1/2$, we have $b > 0$. Hence, whenever $\sigma$ has bounded derivatives of all positive orders, such as $\tanh$, sigmoid, or softplus, we can pick a fixed $L > (1/2 - \kappa)/b$ independent of $n$ to get the $o_P(\sqrt{n})$ approximation for the full feature matrix $F_1$. 

\subsection{Relation to Power-Law Random Features}

Recent works also analyze random features under power-law input spectra $\lambda_j(\Sigma_B) \asymp j^{-\alpha_B}$, but for fixed (untrained) features and with different goals.

\citet{paquette2026power} study random features at initialization for unspiked Gaussian inputs with $\alpha_B > 1$ and polynomial activations, showing that the population second-moment matrix inherits the same power-law decay exponent $\alpha_B$ up to logarithmic factors. Our analysis differs in three ways. First, rather than characterizing the bulk eigenvalue decay at initialization, we study how power-law decay simplifies the low-rank polynomial update after one gradient step in Corollary~\ref{cor:power-law-hierarchy-refinement} and allows us to pass from truncated to full smooth activations in Corollary~\ref{cor:power-law-full-activation}. Second, weight normalization changes how preactivation variances scale with $\alpha_B$. For unnormalized Gaussian weights $g \sim \mathcal{N}(0, I_d)$ as in \citet{paquette2026power}, $\E[g^\top \Sigma_B g] = \Tr(\Sigma_B)$ stays $\Theta(1)$ for $\alpha_B > 1$ and grows as $d^{1-\alpha_B}$ for $0 < \alpha_B < 1$. In contrast, our spherical weights $w \sim \mathrm{Unif}(\mathbb{S}^{d-1})$ satisfy $\E[w^\top \Sigma_B w] = \Tr(\Sigma_B)/d$, which shrinks for all $\alpha_B > 0$, scaling as $d^{-\alpha_B}$ for $\alpha_B < 1$, $(\log d)/d$ at $\alpha_B = 1$, and $d^{-1}$ for $\alpha_B > 1$. This variance decay is what causes higher variance contractions and the Hermite truncation remainder to vanish in our results. Third, because $\Tr(\Sigma_B)/d$ is already $O(d^{-1})$ once $\alpha_B > 1$, our contraction exponent $B_{\alpha_B} = \min\{\alpha_B, 1 - 2\nu, 2\chi\}$ only improves with $\alpha_B$ for $0 < \alpha_B < \min\{1 - 2\nu, 2\chi\}$ and saturates throughout the $\alpha_B > 1$ regime of \citet{paquette2026power}, whereas their population spectrum continues to decay faster as $\alpha_B$ increases.

\citet{paquette2024four} also use a power-law model to study one-pass SGD on the outer layer of a fixed linear random-feature map. They take independent $Z_j \sim \mathcal{N}(0, 1)$, set $x_j = j^{-\alpha} Z_j$, and consider a linear target $y = \sum_j b_j x_j$ with $b_j = j^{-\beta}$, so that
\[
	\Var(x_j) = j^{-2\alpha}, \qquad
	\Var(y) = \sum_j b_j^2 \Var(x_j) = \sum_j j^{-(2\alpha + 2\beta)}.
\]
Since their $\alpha$ is the decay exponent of the coordinate standard deviations, we have $\alpha_B = 2\alpha$ in our notation, and their boundary $2\alpha = 1$ matches our threshold $\alpha_B = 1$ where $\Tr(\Sigma_B)$ grows logarithmically. However, their scaling laws depend on both $\alpha_B$ and the target exponent $\alpha_B + 2\beta$ for a fixed feature map. In contrast, we only assume a general residual bound rather than a specific target model, and study which terms survive in the trained hidden-layer features at the $\sqrt{n}$ operator-norm scale.

\section{Numerical Illustrations}\label{sec:experiments}

\begin{figure}[t]
\centering
\includegraphics[width=.91\linewidth]{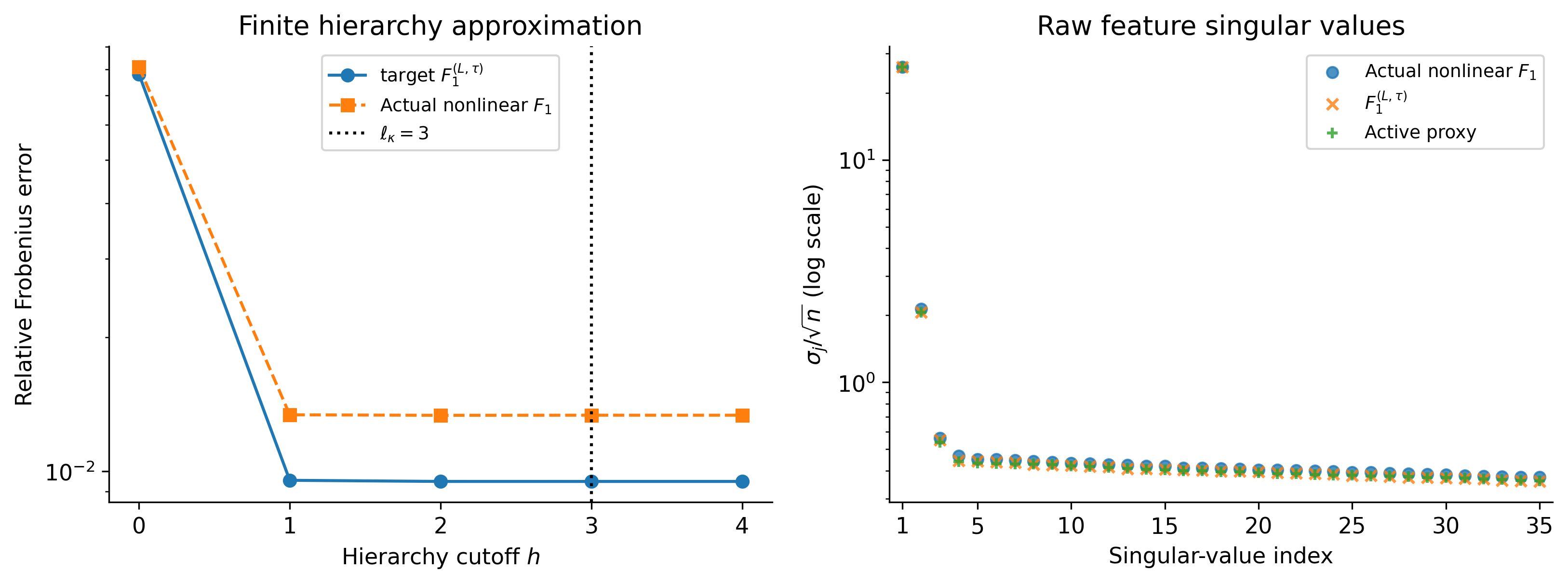}
\caption{Accuracy of the polynomial hierarchy. Left: relative Frobenius error as successive degrees are retained, measured against both the fixed-degree and full nonlinear features. Right: leading singular values of the trained features and their polynomial proxy, normalized by $\sqrt{n}$.}
\label{fig:feature-comparison}
\end{figure}

We first verify our polynomial approximation on synthetic Gaussian data, and then check how one gradient step affects the feature spectra on image datasets and in deeper networks. Throughout our experiments, we use the smooth activation
\begin{equation}\label{eq:activation}
	\sigma(t) = \log(1 + e^t) + \tfrac{1}{2}\tanh t,
\end{equation}
without centering its mean. For the synthetic experiments, we use mean-field normalization and a fixed Hermite truncation, computing the squared-loss gradient with the full activation and evaluating the features on independent samples. All simulation details and additional numerical results are given in Appendix~\ref{app:experiment-details}.

In Figure~\ref{fig:feature-comparison}, we consider Gaussian inputs with a power-law bulk covariance and a noisy polynomial single-index teacher. On the left, we plot the relative Frobenius error as successive degrees are added to $\mathcal{P}_h(P_S, P_B)$, measured against both the truncated features $F_1^{(L,\tau)}$ and the full nonlinear features $F_1$. We see that the linear terms account for the largest drop in error, while the higher degrees further improve the approximation. For both feature matrices, the linear terms account for the largest drop in relative error, with higher-degree terms providing smaller improvements. At the predicted cutoff \(\ell_\kappa=3\), both relative errors are of order \(10^{-2}\), showing that the polynomial proxy also approximates the full nonlinear features accurately in this setting. On the right, we see that at the predicted cutoff $\ell_\kappa$, the leading singular values of the proxy closely match those of the trained features, including the contribution from the common mean. Additional experiments examining how the approximation error varies with step size and dimension are reported in Appendix~\ref{app:stepsize-sweep}.

\begin{figure}[t]
 \centering
 \begin{tikzpicture}
   \node[anchor=south west,inner sep=0] (plot) at (0,0) {\includegraphics[width=.92\linewidth]{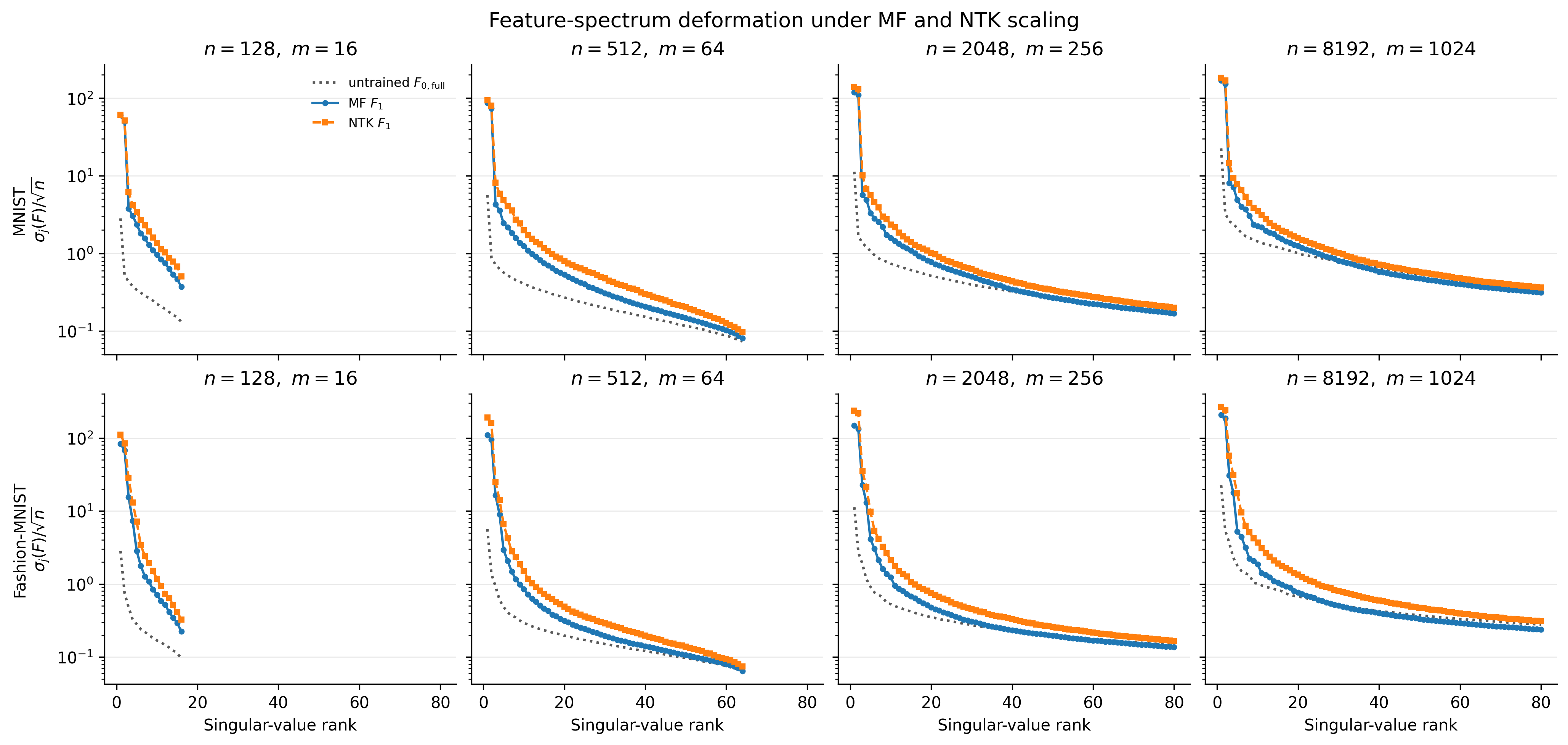}};
   \begin{scope}[x={(plot.south east)},y={(plot.north west)}]
     \fill[white] (0.2722411,0.8781986) rectangle (0.2841517,0.8940635);
   \end{scope}
 \end{tikzpicture}
 \caption{Feature spectra before and after one update on MNIST and Fashion-MNIST. Curves show the mean ordered singular values divided by $\sqrt{n}$ for untrained features and for mean-field and NTK updates at matched nominal scales.}
 \label{fig:realdata-feature-spectra}
\end{figure}

\paragraph{Image data and deeper networks.}
Next, we examine how one gradient step changes the feature spectra on balanced MNIST and Fashion-MNIST tasks. Since the input dimension is fixed for these datasets, we vary the hidden width and compare mean-field and NTK updates at matched nominal update scales (Figure~\ref{fig:realdata-feature-spectra}). For both datasets, the mean-field and NTK updates substantially increase the first two singular values relative to the untrained reference. For MNIST, these two singular values are clearly separated from the remainder of the spectrum. Both scalings produce similar spectral decay across intermediate ranks. The largest absolute differences occur among the leading singular values. See Appendix~\ref{app:realdata-two-layer} for the preprocessing, covariance fits, and scaling details.

We also check whether similar low-rank structure appears in the first layer of deeper networks on these tasks. Across the tested depths, we find that the first-layer update concentrates in a small singular subspace that captures most of the empirical label direction $X^\top y$. See Appendix~\ref{app:deep-first-layer-spectra} for the full spectra and subspace statistics, together with paired shuffled-label controls.

\section{Conclusion and Future Work}\label{sec:conclusion}
In this paper, we derived an explicit polynomial description of the feature matrix at initialization and after one gradient step for spiked, anisotropic Gaussian inputs. Using generalized Hermite polynomials and Wick products, we showed that the maximum polynomial degree and rank of the low-rank correction are upper-bounded through a single threshold exponent $\kappa$ that combines the network scaling (NTK or mean-field), input-spike strength, and step size. Within this hierarchy, the activation can combine the input spike and the low-rank gradient directions into pure powers, mixed products, and a variance-induced constant term, giving the linear outer layer access to nonlinear interactions between the input geometry and the task. Under power-law bulk spectra, the shrinking preactivation variances further prune higher variance contractions and, for sufficiently smooth activations, let us control the change in Hermite truncation error and extend the operator-norm approximation to the full, untruncated activation.

Several open directions remain. Our full-activation operator-norm bound in Corollary~\ref{cor:power-law-full-activation} relies on power-law bulk decay and smoothness of $\sigma$ to bound the change in truncation error, and extending this bound to general non-decaying bulk spectra remains open. It is also interesting to study how the polynomial features formed in the first step influence the directions selected in subsequent gradient steps and across multiple layers. Finally, can the feature hierarchy developed here be combined with Gaussian equivalence to analyze how these learned features affect the test risk under ridge regression?

\section*{Funding}
EY was supported as an RTG Graduate Fellow under NSF grant 2446222. GM was supported in part by the DARPA Artificial Intelligence Quantified (AIQ) program under grant HR00112520014 and by the NSF under grants CCF-2212520 (MoDL), DMS-2145630 (CAREER), 2446222 (RTG), and DMS-2522495 (AIMing). GM was also supported in part by the DFG under project 464109215 within the Priority Programme SPP 2298, ``Theoretical Foundations of Deep Learning,'' and by the BMFTR through DAAD project 57616814 (SECAI).

\section*{Statement on AI use}
We developed the core ideas and overall proof strategy independently of LLMs. LLMs were used for the following purposes. We used OpenAI's GPT Sol (5.6, 6, and 6.2) and Astra (6 and 6.2) to assist in proving lemmas, establishing estimates, checking mathematical arguments, and carrying out calculations. In preparing the manuscript and supplementary material, we used Google's Gemini 4 Neon and Anthropic's Claude Fable 5.2 to organize the writing, correct grammatical errors, improve the presentation, and maintain consistent notation. We also used Fable and Sol to assist with literature searches and reference verification. We verified all references and citations manually and take full responsibility for the content of this manuscript.

\FloatBarrier
\label{main-text-end}
\clearpage
\begingroup
\bibliography{references}
\endgroup
\clearpage
\appendix
\section*{Appendix Contents}
\addcontentsline{toc}{section}{Appendix Contents}
\startcontents[appendices]
\begingroup
\small
\printcontents[appendices]{}{1}{\setcounter{tocdepth}{3}}
\endgroup
\clearpage

\section*{Notation Summary}
\addcontentsline{toc}{section}{Notation Summary}
\begingroup
\footnotesize
\newcommand{\notationrow}[2]{#1 & \raggedright #2\tabularnewline}
\noindent
\begin{tabular}{@{}p{.22\linewidth}@{\hspace{.025\linewidth}}p{.755\linewidth}@{}}
\toprule
\multicolumn{2}{@{}l}{\textbf{Dimensions and scaling}}\\
\notationrow{$n,d,m$}{Sample size, input dimension, hidden width, with $n/d\to\psi_1$ and $m/d\to\psi_2$.}
\notationrow{$\gamma_m,\gamma_{\mathrm{sc}}$}{Output scaling $\gamma_m\asymp m^{-1/2-\gamma_{\mathrm{sc}}}$, with $\gamma_{\mathrm{sc}}=0$ (NTK) or $1/2$ (mean field).}
\notationrow{$\eta,\delta,\lambda_{\mathrm{wd}},\rho$}{Step size $\eta\asymp m^\delta$, weight decay $\lambda_{\mathrm{wd}}$, and carry-over $\rho=1-\eta\lambda_{\mathrm{wd}}$.}
\notationrow{$\nu,\kappa,\chi$}{Input spike amplitude $n^\nu$, $0\le\nu<1/2$. The update exponents are $\kappa=1/2+\gamma_{\mathrm{sc}}-\delta-2\nu$ and $\chi=\kappa+\nu$.}
\notationrow{$L,\ell_\kappa,\ell_\nu$}{Hermite truncation degree $L$. Trained cutoff $\ell_\kappa=\min\{L,\lfloor(2\kappa)^{-1}\rfloor\}$ for $\kappa>0$. Initialization cutoff $\ell_\nu=\min\{L,\lfloor(1-2\nu)^{-1}\rfloor\}$.}
\notationrow{$\alpha_B,B_{\alpha_B},b$}{For $\lambda_j(\Sigma_B)\asymp j^{-\alpha_B}$, $B_{\alpha_B}=\min\{\alpha_B,1-2\nu,2\chi\}$ and $b=\min\{\kappa,\alpha_B/2,1/2-\nu\}$.}
\midrule
\multicolumn{2}{@{}l}{\textbf{Inputs, weights, and preactivations}}\\
\notationrow{$X,\widetilde X,\Sigma_B,\Sigma$}{Gradient and evaluation samples. $X=X_B+n^\nu zq^\top$ with unit spike direction $q$, and likewise for $\widetilde X$. The full covariance is $\Sigma=\Sigma_B+n^{2\nu}qq^\top$.}
\notationrow{$W_0,W_1,a_{\mathrm{out}}$}{One-step update $W_1=\rho W_0+\eta G$ with fixed outer weights $a_{\mathrm{out}}$.}
\notationrow{$r_{\mathrm{tr}},G$}{Training residuals $r_a=-\partial_2\ell(y_a,f_{W_0}(x_a))$ and negative gradient $G=-\nabla_W\mathcal R_n(W_0)=G_{\mathrm{lr}}+E_{\mathrm{bulk}}$.}
\notationrow{$S_1,S_{12},S_2,E$}{Gradient blocks in $\R^{d\times m}$, with $G_{\mathrm{lr}}=(S_1+S_{12}+S_2)^\top$ and $E_{\mathrm{bulk}}=E^\top$.}
\notationrow{$U,P_S,P_{S,0}$}{Bulk reference $U=\rho W_0\widetilde X_B^\top$. Spike preactivations $P_S=n^\nu(W_1q)\widetilde z^\top$ and $P_{S,0}=\rho n^\nu(W_0q)\widetilde z^\top$.}
\notationrow{$P_B,Q_B,P$}{$P_B=\eta G_{\mathrm{lr}}\widetilde X_B^\top$, $Q_B=\eta E_{\mathrm{bulk}}\widetilde X_B^\top$, $P=P_S+P_B$. The trained preactivation is $U+P+Q_B$.}
\midrule
\multicolumn{2}{@{}l}{\textbf{Conditional Gaussian and Hermite expansions}}\\
\notationrow{$\mathscr F_{\mathrm{grad}},\mathscr F_{\mathrm{fix}}$}{$\mathscr F_{\mathrm{grad}}=\sigma(W_0,a_{\mathrm{out}},X_B,z,y)$ and $\mathscr F_{\mathrm{fix}}=\mathscr F_{\mathrm{grad}}\vee\sigma(\widetilde z)$.}
\notationrow{$A,B,C,\mathsf G$}{$A=\eta G_{\mathrm{lr}}\Sigma_B^{1/2}$, $B=\eta E_{\mathrm{bulk}}\Sigma_B^{1/2}$, $C=\rho W_0\Sigma_B^{1/2}$. For $\mathsf G=(g_1,\ldots,g_n)$ with independent $g_j\sim\mathcal N(0,I_d)$, $P_B=A\mathsf G$, $Q_B=B\mathsf G$, and $U=C\mathsf G$.}
\notationrow{$\tau,v_A,v_C,v_{\mathrm{tot}}$}{$\tau_i^2=(w_i^{(0)})^\top\Sigma w_i^{(0)}$. The conditional standard deviations $v_A,v_C,v_{\mathrm{tot}}$ are the row norms of $A,C,A+B+C$, respectively.}
\notationrow{$\beta,\mathcal E_n$}{$\beta_i=(BC^\top)_{ii}$. High-probability event $\mathcal E_n$ from Lemma~\ref{lem:hierarchy-gradient-size-bounds}.}
\notationrow{$\he_k^\tau,c_k^\tau,\sigma_L^\tau,K_j$}{Generalized Hermite polynomials, activation coefficients, and $\sigma_L^\tau=\sum_{k=0}^L c_k^\tau\he_k^\tau$. The map $K_j$ applies the matched degree-$j$ polynomial entrywise in each row.}
\notationrow{$\wick{\cdot},\mathsf W_{r,b,e}$}{Joint Wick product. Entry $(i,j)$ of $\mathsf W_{r,b,e}$ is the Wick product of $r$ copies of $A_{i,:}g_j$, $b$ of $B_{i,:}g_j$, and $e$ of $C_{i,:}g_j$.}
\notationrow{$a,r,p$}{Spike degree, retained bulk Wick degree, and number of variance contractions in \eqref{eq:power-law-expanded-proxy}.}
\notationrow{$\boldsymbol\psi_{a,r}^{[v]},\mathcal P_h,\mathcal E_{\mathrm{Wick}}$}{Rowwise coefficients in \eqref{eq:hierarchy-coefficient-definition}, polynomial correction through degree $h$, and remainder in \eqref{eq:exact-hierarchy-plus-remainder}.}
\notationrow{$F_B,F_0,F_1$}{$\sigma(U)$, $\sigma(U+P_{S,0})$, and $\sigma(U+P+Q_B)$, respectively. Superscript $(L,\tau)$ replaces $\sigma$ in row $i$ by $\sigma_L^{\tau_i}$.}
\notationrow{$\widehat F_1^{(L,\tau)}$}{Proxy $F_B^{(L,\tau)}+\mathcal P_{\ell_\kappa}(P_S,P_B)$ for $\ell_\kappa\ge1$, and $F_B^{(L,\tau)}$ for $\kappa>1/2$.}
\midrule
\multicolumn{2}{@{}l}{\textbf{Matrix operations}}\\
\notationrow{$\|\cdot\|_{\mathrm{op}},\|\cdot\|_2,\|\cdot\|_{\mathrm F}$}{Spectral norm ($\|\cdot\|_{\mathrm{op}}$ or $\|\cdot\|_2$) and Frobenius norm ($\|\cdot\|_{\mathrm F}$). For vectors, $\|\cdot\|_2$ is the Euclidean norm.}
\notationrow{$\|\cdot\|_{\max},\|\cdot\|_{2,\infty}$}{Largest absolute entry and largest Euclidean row norm, respectively.}
\notationrow{$\circ,\ (\cdot)^{\circ k}$}{Entrywise product and power. The zeroth power is the all-ones array of the same shape.}
\bottomrule
\end{tabular}
\par
\endgroup
\clearpage

\input{appendix-hermite}
\input{appendix-proofs}

\input{appendix-experiments}
\end{document}

%% file: appendix-hermite.tex
\section{Hermite and Wick Identities for the Feature Expansion}
\label{app:hermite}

This appendix establishes the polynomial identities used to expand the updated preactivation. We begin with normalization, covariance, and variance-matching identities for the generalized Hermite basis. We then derive the differentiation, translation, mean, tensor, and multinomial formulas that organize the terms in the feature hierarchy.

\subsection{Variance-Matched Hermite Identities}
We use the probabilists' normalization of the Hermite polynomials, in which the standard Gaussian inner product satisfies $\E[\he_r(Z)\he_s(Z)]=r!\mathbf1_{\{r=s\}}$ for $Z\sim N(0,1)$. To handle different preactivation variances, we use the following extension.

\begin{definition}[Generalized Hermite polynomials]\label{def:gen-he}
For $\tau>0$ and each integer $r\ge0$, define
\[
 \he_r^\tau(x)=(-1)^r\tau^{2r}e^{x^2/(2\tau^2)}
              \frac{d^r}{dx^r}e^{-x^2/(2\tau^2)}.
\]
Here $\he_r=\he_r^1$. At zero variance, define $\he_r^0(x)=x^r$. In particular, for $r\ge1$ and $\tau>0$, the definition gives the Rodrigues recurrence
\begin{equation}\label{eq:generalized-Hermite-Rodrigues}
 \he_r^\tau(x)e^{-x^2/(2\tau^2)}
 =-\tau^2\frac{d}{dx}\left[\he_{r-1}^\tau(x)e^{-x^2/(2\tau^2)}\right].
\end{equation}
\end{definition}

\begin{proposition}[Scaling]\label{prop:rel}
For $\tau>0$, $r\ge0$, and $x\in\C$,
\[
 \he_r^\tau(\tau x)=\tau^r\he_r(x).
\]
\end{proposition}
\begin{proof}
Apply the chain rule to the defining formula: $r$ derivatives with respect to $\tau x$ contribute a factor $\tau^{-r}$, while the Gaussian weight becomes $e^{-x^2/2}$. Multiplication by $\tau^{2r}$ then gives the identity.
\end{proof}

The generating function and explicit polynomial formula make the dependence on the variance particularly simple.

\begin{proposition}[Generating function]\label{prop:gen-function}
For $\tau\ge0$ and $x,s\in\C$,
\begin{equation}\label{eq:Hermite-generating-recall}
 e^{xs-\tau^2s^2/2}=\sum_{r=0}^{\infty}\he_r^\tau(x)\frac{s^r}{r!}.
\end{equation}
\end{proposition}
\begin{proof}
For $\tau>0$, expand the entire function $e^{-(x-\tau^2 s)^2/(2\tau^2)}$ in its Taylor series at $x$. Multiplying by $e^{x^2/(2\tau^2)}$ gives
\[
 e^{xs-\tau^2s^2/2}
 =\sum_{r=0}^{\infty}
   \frac{(-\tau^2s)^r}{r!}e^{x^2/(2\tau^2)}
       \frac{d^r}{dx^r}e^{-x^2/(2\tau^2)}.
\]
The coefficient of $s^r/r!$ is the polynomial in Definition~\ref{def:gen-he}. For $\tau=0$, the identity is the ordinary exponential series.
\end{proof}

\begin{proposition}[Explicit polynomial formula]\label{prop:generalized-Hermite-explicit}
For $\tau\ge0$ and $r\ge0$,
\begin{equation}\label{eq:generalized-Hermite-explicit}
 \he_r^\tau(x)=r!\sum_{j=0}^{\lfloor r/2\rfloor}
       \frac{(-\tau^2)^jx^{r-2j}}{2^jj!(r-2j)!},
\end{equation}
with the convention $0^0=1$ in degree-zero formulas.
\end{proposition}
\begin{proof}
Factor the generating function as $e^{xs}e^{-\tau^2s^2/2}$, expand the two exponentials, and collect the coefficient of $s^r$. This gives \eqref{eq:generalized-Hermite-explicit}.
\end{proof}

The explicit formula also shows that $\he_r^0(x)=x^r$ is the continuous polynomial extension at zero variance. In particular, the scaling identity extends to $\tau=0$, and at every variance the polynomials are monic with parity determined by $r$.

\begin{proposition}[Generalized inner product]\label{prop:inner-generalized}
Let $(Z,Z')$ be jointly centered Gaussian with variances $\tau^2,{\tau'}^2$ and covariance $c$. Then, for $r,s\ge0$,
\begin{equation}\label{eq:Hermite-covariance-recall}
 \E[\he_r^\tau(Z)\he_s^{\tau'}(Z')]=r!c^r\mathbf1_{\{r=s\}}.
\end{equation}
The identity also applies to singular Gaussian laws and zero variances.
\end{proposition}
\begin{proof}
The Gaussian moment generating function gives
\[
 \E\!\left[e^{uZ-\tau^2u^2/2}e^{vZ'-{\tau'}^2v^2/2}\right]=e^{cuv}.
\]
Gaussian exponential moments justify differentiating under the expectation near $(u,v)=(0,0)$. By Proposition~\ref{prop:gen-function}, comparing the coefficients of $u^rv^s$ gives \eqref{eq:Hermite-covariance-recall}. The calculation uses only the covariance matrix, so it applies when the Gaussian law is singular.
\end{proof}

Matching each Hermite polynomial to the variance of its argument preserves orthogonality between different degrees, even as the conditional preactivation variances change. The next identity expresses the same polynomial in bases matched to two different variances.

\begin{lemma}[Change of variance]\label{lem:hermite_variance_change}
For $\tau,\bar\tau\ge0$ and every integer $p\ge0$,
\begin{equation}\label{eq:Hermite-variance-change-recall}
 \he_p^\tau(x)=\sum_{a=0}^{\lfloor p/2\rfloor}
 \frac{p!}{2^aa!(p-2a)!}(\bar\tau^2-\tau^2)^a
                       \he_{p-2a}^{\bar\tau}(x).
\end{equation}
\end{lemma}
\begin{proof}
Factor the generating function as
\[
 e^{xs-\tau^2s^2/2}
 =e^{xs-\bar\tau^2s^2/2}e^{(\bar\tau^2-\tau^2)s^2/2}.
\]
Expanding the two factors and comparing the coefficient of $s^p$ proves the identity.
\end{proof}

Changing the variance introduces lower-degree terms, called variance contractions. Their coefficients are collected in the vector \eqref{eq:hierarchy-coefficient-definition}.

Differentiation lowers the polynomial degree by one and multiplies by that degree. Thus $\left\{\he_n^\tau\right\}_{n\ge 0}$ forms an Appell sequence\footnote{That is, the sequence satisfies $\frac{d}{dx}p_n(x)=n p_{n-1}(x)$.}.

\begin{proposition}[Appell sequence] \label{prop:appell}
    Let $\tau\ge0$. For all $n\ge 1$ and $x\in\C$,
    \[
        \frac{d}{dx} \he_n^\tau(x) = n\he_{n-1}^\tau(x) . 
    \]
\end{proposition}
\begin{proof}
    Write the generating function as
    \[
        G(x,t) = \exp\left(-\frac{t^2\tau^2-2xt}{2}\right) = \sum_{n=0}^\infty \he_n^\tau(x) \frac{t^n}{n!},
    \]
    using Proposition~\ref{prop:gen-function} for the series representation. Differentiating with respect to $x$ gives
    \[
        \sum_{n=0}^\infty \frac{d}{dx} \he_n^\tau(x) \frac{t^n}{n!} = t\exp\left(-\frac{t^2\tau^2-2xt}{2}\right) = t\sum_{n=0}^\infty \he_n^\tau(x) \frac{t^n}{n!}.
    \]
    Comparing coefficients gives
    \[
        \frac{d}{dx} \he_n^\tau(x) = n\he_{n-1}^\tau(x).
    \]
\end{proof}

The binomial identity expands a shifted Hermite polynomial in powers of the shift. Applied to the preactivation, it separates the input-spike coordinate from the Gaussian components before we collect their contributions by degree.

\begin{proposition}[Binomial] \label{prop:binom}
    Let $\tau\ge0$. For all $n\ge 0$ and $x,y\in\C$,
    \[
       \he_n^\tau(x+y) = \sum_{j=0}^n \binom{n}{j}x^j \he_{n-j}^\tau(y) . 
    \]
\end{proposition}
\begin{proof}
    Proposition \ref{prop:appell} gives
    \[
        \frac{d}{dx} \he_n^\tau(x) = n\he_{n-1}^\tau(x).
    \]
    Iterating this identity gives
    \[
        \frac{d^j}{dx^j} \he_n^\tau(x) = \frac{n!}{(n-j)!}\he_{n-j}^\tau(x) . 
    \]
    The Taylor expansion of $\he_n^\tau(x+y)$ at $y$ terminates at its degree, giving
    \[
        \he_n^\tau(x+y) = \sum_{j=0}^n \frac{x^j}{j!} \frac{n!}{(n-j)!}\he_{n-j}^\tau(y) = \sum_{j=0}^n \binom{n}{j}x^j \he_{n-j}^\tau(y) . 
    \]
\end{proof}

After the update, the variance of a Gaussian preactivation can differ from the variance used to define its Hermite basis. The following formula computes the resulting mean, which becomes a degree-zero variance contraction in the feature expansion.

\begin{lemma}[Mean of a mismatched generalized Hermite polynomial]
\label{lem:hermite_gaussian_mean}
Let $\sigma,\tau\ge0$ and $Z\sim N(0,\sigma^2)$. With $(-1)!!=1$, for every $k\ge0$,
\[
    \mathbb E\!\left[\he_k^{\tau}(Z)\right]
    =
    \begin{cases}
        0,
        & k\ \text{odd},\\[1mm]
        (k-1)!!\,
        \left(\sigma^2-\tau^2\right)^{k/2},
        & k\ \text{even}.
    \end{cases}
\]
\end{lemma}

\begin{proof}
By the generating function (Proposition~\ref{prop:gen-function}) and the Gaussian moment generating function,
\[
    \sum_{k=0}^\infty
        \mathbb E\!\left[\he_k^\tau(Z)\right]
        \frac{s^k}{k!}
    =
    \mathbb E\!\left[
        \exp\!\left(Zs-\frac{\tau^2s^2}{2}\right)
    \right]
    =
    \exp\!\left(
        \frac{(\sigma^2-\tau^2)s^2}{2}
    \right)
    =
    \sum_{j=0}^\infty
        \frac{(\sigma^2-\tau^2)^j}{2^j\,j!}
        s^{2j}.
\]
Comparing coefficients of \(s^k\) gives \(\mathbb E[\he_k^\tau(Z)]=0\) for odd \(k\) and, for \(k=2j\),
\[
    \mathbb E\!\left[\he_{2j}^\tau(Z)\right]
    =
    \frac{(2j)!}{2^j\,j!}
    (\sigma^2-\tau^2)^j
    =
    (2j-1)!!\,(\sigma^2-\tau^2)^j.
\]
Both sides are entire in \(s\). Gaussian exponential moments justify differentiating under expectation near the origin, so the coefficient comparison involves finitely many Gaussian moments for each fixed \(k\).
\end{proof}

\subsection{Joint Wick Products and Tensor Coordinates}
Joint Wick products extend the variance-matched Hermite basis to several correlated Gaussian arguments. For jointly centered Gaussian variables $X_1,\ldots,X_p$, define
\[
 \wick{\prod_{i=1}^p X_i}
 =\left.\partial_{t_1}\cdots\partial_{t_p}
 e^{\sum_i t_iX_i-\frac12\E[(\sum_i t_iX_i)^2]}\right|_{t=0}.
\]
For linear forms of $g\sim N(0,I_d)$, this gives
\begin{equation}\label{eq:joint-Wick-definition}
 \wick{\prod_{\ell=1}^p\langle x_\ell,g\rangle}
 =\left.\partial_{t_1}\cdots\partial_{t_p}
 e^{\langle\sum_\ell t_\ell x_\ell,g\rangle
       -\frac12\|\sum_\ell t_\ell x_\ell\|_2^2}\right|_{t=0}.
\end{equation}
The empty product equals one. Wick ordering subtracts the covariance contractions among the arguments: in particular, $\wick{Z^2}=Z^2-\E Z^2$ and $\wick{Z^3}=Z^3-3(\E Z^2)Z$ for centered Gaussian $Z$. The same construction applies conditionally by holding the conditional covariances fixed. We write $\mathfrak S_r$ for the set of permutations of $\{1,\ldots,r\}$.

\begin{lemma}[Joint Wick identities]\label{lem:joint-Wick-preliminaries}
Joint Wick products are symmetric and multilinear in their Gaussian arguments. If $X_1,\ldots,X_r,Y_1,\ldots,Y_s$ are jointly centered Gaussian, then
\[
 \E\!\left[\wick{\prod_{i=1}^rX_i}\wick{\prod_{j=1}^sY_j}\right]
 =\begin{cases}
 \displaystyle\sum_{\pi\in\mathfrak S_r}\prod_{i=1}^r\E[X_iY_{\pi(i)}],&r=s,\\
 0,&r\ne s.
 \end{cases}
\]
In particular, for linear forms of $g\sim N(0,I_d)$,
\begin{equation}\label{eq:cross-copy-Wick-isometry}
 \E\!\left[\wick{\prod_{i=1}^r\langle x_i,g\rangle}
             \wick{\prod_{j=1}^s\langle y_j,g\rangle}\right]
 =\mathbf1_{\{r=s\}}\sum_{\pi\in\mathfrak S_r}
              \prod_{i=1}^r\langle x_i,y_{\pi(i)}\rangle,
\end{equation}
where the right-hand side is understood to be zero when $r\ne s$. For a centered Gaussian variable $X$ of variance $\tau^2$, including $\tau=0$, we have $\wick{X^r}=\he_r^\tau(X)$; in particular,
\begin{equation}\label{eq:repeated-endpoint-Wick}
 \wick{\langle x,g\rangle^r}
       =\he_r^{\|x\|_2}(\langle x,g\rangle).
\end{equation}
\end{lemma}
\begin{proof}
Symmetry and multilinearity follow by expanding the defining exponential and collecting the coefficient of $t_1\cdots t_p$. Each argument appears exactly once, either as a linear term or in a covariance factor. The expectation of the product of the two defining generating functions for $X$ and $Y$ is
\[
 \exp\!\left(\sum_{i=1}^r\sum_{j=1}^s u_iv_j\E[X_iY_j]\right).
\]
Gaussian exponential moments justify differentiation under the expectation near the origin. Differentiating once in every $u_i$ and $v_j$ at zero pairs each $X$ argument with a distinct $Y$ argument, giving the first identity. Equation~\eqref{eq:cross-copy-Wick-isometry} follows by evaluating the covariances of the linear forms. For repeated arguments, the defining generating function depends on $t_i$ through their sum. Taking the mixed derivative gives the $r$th derivative of $e^{tX-\tau^2t^2/2}$ at zero, which equals $\he_r^\tau(X)$ by Proposition~\ref{prop:gen-function}.
\end{proof}

In the covariance formula, each pairing connects an argument from the first Wick product to one from the second. The next lemma lets us apply this identity to any fixed-degree polynomial of the Gaussian sources defining the feature coordinates.

\begin{lemma}[Polynomial expansion in joint Wick products]\label{lem:polynomial-Wick-expansion}
\setlength{\emergencystretch}{1em} Let $Y_1,\ldots,Y_R$ be jointly centered Gaussian with $\max_i\E[Y_i^2]\le K$. For every polynomial
\[
 p(y)=\sum_{|\alpha|\le D}a_\alpha\prod_{i=1}^R y_i^{\alpha_i},
\]
there are coefficients $b_\alpha$ satisfying
\[
 p(Y)=\sum_{|\alpha|\le D}b_\alpha\wick{\prod_{i=1}^R Y_i^{\alpha_i}},
 \qquad
 \max_{|\alpha|\le D}|b_\alpha|
 \le C_{R,D,K}\max_{|\alpha|\le D}|a_\alpha|.
\]
The constant is independent of the Gaussian covariance matrix, which may be singular.
\end{lemma}
\begin{proof}
For a monomial $\prod_{\ell=1}^tY_{i_\ell}$, write
\[
 e^{\sum_\ell u_\ell Y_{i_\ell}}
 =e^{\frac12\E[(\sum_\ell u_\ell Y_{i_\ell})^2]}
   e^{\sum_\ell u_\ell Y_{i_\ell}
        -\frac12\E[(\sum_\ell u_\ell Y_{i_\ell})^2]}.
\]
Differentiate once in every $u_\ell$ at zero. Each term is a product of covariances for a collection of disjoint pairs of positions, multiplied by the Wick product of the remaining variables. Each covariance has absolute value at most $K$. Since $t\le D$, the number of terms and their coefficients are bounded in terms of $D$ and $K$. Summing over the finitely many monomials gives the asserted bound, with dependence on $R$ through their number.
\end{proof}

The tensor notation below collects all products of a given degree into one object. It will let us express a Wick power of a linear form as a tensor inner product.

\begin{definition}[Symmetric Wick tensor]\label{def:symmetric-Wick-tensor}
For $h\sim N(0,I_R)$ and $r\ge1$, define the order-$r$ tensor by
\[
 [\wick{h^{\otimes r}}]_{i_1,\ldots,i_r}
       =\wick{h_{i_1}\cdots h_{i_r}},
\]
and set $\wick{h^{\otimes0}}=1$. Symmetry of the joint Wick product makes this tensor symmetric. We use the tensor-product inner product
\begin{equation}\label{eq:tensor-product-inner-product}
 \langle S,T\rangle_{\otimes r}
    =\sum_{i_1,\ldots,i_r=1}^R S_{i_1,\ldots,i_r}T_{i_1,\ldots,i_r}.
\end{equation}
\end{definition}

\begin{lemma}[Wick tensor representation]\label{lem:Wick-tensor-representation}
For $h\sim N(0,I_R)$, $\vartheta\in\R^R$, and $r\ge0$,
\begin{equation}\label{eq:symmetric-tensor-Wick-identity}
 \wick{\langle\vartheta,h\rangle^r}
   =\langle\vartheta^{\otimes r},\wick{h^{\otimes r}}\rangle_{\otimes r}.
\end{equation}
\end{lemma}
\begin{proof}
Expand each copy of the linear form using $\langle\vartheta,h\rangle=\sum_i\vartheta_i h_i$. Multilinearity from Lemma~\ref{lem:joint-Wick-preliminaries} gives
\[
 \wick{\langle\vartheta,h\rangle^r}
 =\sum_{i_1,\ldots,i_r}\vartheta_{i_1}\cdots\vartheta_{i_r}
             \wick{h_{i_1}\cdots h_{i_r}},
\]
which is the tensor inner product. Both sides equal one when $r=0$.
\end{proof}

The multinomial identity expands a Wick power of a sum into pure and mixed Wick products. Each choice of multiplicities specifies how often each Gaussian source appears in a coordinate of the hierarchy.

\begin{lemma}[Multinomial formula for Wick powers]
\label{lem:Wick-multinomial}
Let \(g\sim N(0,I_d)\), let \(p\ge1\) and \(t\ge0\) be integers, and let \(x_1,\ldots,x_p\in\mathbb R^d\).  Then
\begin{equation}
\label{eq:Wick-multinomial}
\begin{aligned}
    \wick{
        \left\langle
            \sum_{\ell=1}^p x_\ell,g
        \right\rangle^t
    }
    =
    \sum_{\substack{r_1,\ldots,r_p\ge0\\
                    r_1+\cdots+r_p=t}}
        \binom{t}{r_1,\ldots,r_p}
        \wick{
            \prod_{\ell=1}^p
            \langle x_\ell,g\rangle^{r_\ell}
        },
\end{aligned}
\end{equation}
where
\[
    \binom{t}{r_1,\ldots,r_p}
    \coloneqq
    \frac{t!}{r_1!\cdots r_p!}.
\]
On the right-hand side, the colons denote the joint Wick product with \(r_\ell\) copies of \(\langle x_\ell,g\rangle\) for every \(\ell\). The identity holds for arbitrary endpoint vectors, including correlated Gaussian linear forms.
\end{lemma}

\begin{proof}
For fixed \(t\), define
\[
    \mathcal W_t(y_1,\ldots,y_t;g)
    \coloneqq\;
    \wick{
        \prod_{k=1}^t\langle y_k,g\rangle
    }.
\]
By Lemma~\ref{lem:joint-Wick-preliminaries}, \(\mathcal W_t\) is symmetric and multilinear in \(y_1,\ldots,y_t\).  Set
\[
    x_{\mathrm{sum}}
    \coloneqq
    \sum_{\ell=1}^p x_\ell.
\]
The left-hand side of \eqref{eq:Wick-multinomial} evaluates this multilinear form with the same vector in every argument:
\[
    \wick{\langle x_{\mathrm{sum}},g\rangle^t}=
    \mathcal W_t(
        x_{\mathrm{sum}},\ldots,x_{\mathrm{sum}};g
    ).
\]

We now expand the sum in each of the \(t\) arguments using multilinearity. Expanding the first argument gives
\[
\begin{aligned}
    \mathcal W_t(
        x_{\mathrm{sum}},\ldots,x_{\mathrm{sum}};g
    )
    =
    \sum_{\ell_1=1}^p
        \mathcal W_t(
            x_{\ell_1},
            x_{\mathrm{sum}},\ldots,x_{\mathrm{sum}};g
        ).
\end{aligned}
\]
Expanding the remaining arguments through the \(t\)-th position gives a sum indexed by ordered choices of sources:
\begin{equation}
\label{eq:ordered-Wick-multinomial-sum}
    \mathcal W_t(
        x_{\mathrm{sum}},\ldots,x_{\mathrm{sum}};g
    )
    =
    \sum_{\ell_1,\ldots,\ell_t=1}^p
        \mathcal W_t(
            x_{\ell_1},\ldots,x_{\ell_t};g
        ).
\end{equation}

For nonnegative integers \(r_1,\ldots,r_p\) satisfying \(r_1+\cdots+r_p=t\), group the terms in \eqref{eq:ordered-Wick-multinomial-sum} for which the index \(j\) appears \(r_j\) times among \(\ell_1,\ldots,\ell_t\). Symmetry of \(\mathcal W_t\) makes every term in this group equal to
\[
    \wick{
        \prod_{\ell=1}^p
        \langle x_\ell,g\rangle^{r_\ell}
    }.
\]
The number of ordered \(t\)-tuples with these multiplicities is
\[
    \frac{t!}{r_1!\cdots r_p!}
    =
    \binom{t}{r_1,\ldots,r_p}.
\]
Multiplying by this count and summing the groups in \eqref{eq:ordered-Wick-multinomial-sum} proves \eqref{eq:Wick-multinomial}. When \(t=0\), both sides equal the empty Wick product \(1\).
\end{proof}

%% file: appendix-proofs.tex
\section{Norm Bounds}

We collect the matrix norm estimates used to control the terms in the polynomial expansion. The first estimates combine row moments with Gaussian hypercontractivity to bound Hermite feature matrices. The subsequent Hadamard product bounds use low rank or covariance structure to control products of preactivation components.

\begin{lemma}[Spectral-norm bound]\label{lem:bound-vershynin}
Let $A\in\R^{m\times n}$ have independent rows $A_1,\ldots,A_m\in\R^n$, each with the same second-moment matrix
\[
    \Sigma_A \coloneqq  \E\left[A_i A_i^\top\right]\in\R^{n\times n}
    \qquad (i=1,\ldots,m).
\]
Fix $c>0$ and assume $m/n \to c \in (0, \infty)$. Let
\[
    M \coloneqq  \E\left[\max_{1\le i\le m}\|A_i\|_2^2\right]=O\left(h(n)\right),
    \qquad
    \|\Sigma_A\|_2 = O\left(g(n)\right),
\]
for some positive functions $g,h:\N\to(0,\infty)$. Then for all sufficiently large $n$,
\[
    \Pr\left[\|A\|_2^2 >
        C\left[n\log n\, g(n) + \log^2 n\, h(n)\right]\right]
    \le \frac{1}{\log n},
\]
where $C>0$ depends only on the limiting aspect ratio and the constants in the displayed bounds.
\end{lemma}
\begin{proof}
We first bound the expected squared operator norm and then convert this estimate into a probability bound. By Theorem 5.48 from \cite{vershynin2012introduction}, applied with $N=m$ rows, second-moment matrix $\Sigma_A$, and
\[
    M = \E\left[\max_{1\le i\le m}\|A_i\|_2^2\right],
\]
there is an absolute constant $C_0>0$ such that
\[
    \left(\E\left[\|A\|_2^2\right]\right)^{1/2}
    \le \|\Sigma_A\|_2^{1/2}\sqrt{m}
    + C_0\sqrt{M\,\log\left(\min(m,n)\right)} .
\]
Squaring and using $(a+b)^2\le 2(a^2+b^2)$ gives
\[
    \E\left[\|A\|_2^2\right]
    \le 2m\,\|\Sigma_A\|_2
       + 2C_0^2 M \log\left(\min(m,n)\right).
\]
The limiting positive aspect ratio bounds the two dimensions above and below by fixed multiples of each other. Thus $\log\left(\min(m,n)\right)\asymp \log n$, and therefore
\[
    \E\left[\|A\|_2^2\right]
    = O\left(n\,g(n) + h(n)\log n\right).
\]
Set
\[
    t^2 \coloneqq  C_1\log n\left[n\,g(n)+h(n)\log n\right],
\]
where $C_1>0$ will be chosen large enough. By Markov's inequality,
\[
    \Pr\left[\|A\|_2^2 \ge t^2\right]
    \le \frac{\E\left[\|A\|_2^2\right]}{t^2}.
\]
Using the bound $\E\left[\|A\|_2^2\right] \le C'\left[n\,g(n)+h(n)\log n\right]$ from above, we obtain
\[
    \Pr\left[\|A\|_2^2 \ge t^2\right]
    \le \frac{C'}{C_1\log n}.
\]
Choosing $C_1\ge C'$ yields, for all large $n$,
\[
    \Pr\left[\|A\|_2^2 \ge t^2\right] \le \frac{1}{\log n}.
\]
\end{proof}

\begin{lemma}[Gaussian hypercontractivity inequality]\label{lem:hypercontractivity}
Let $G \sim \mathcal{N}(0,I_D)$ be a standard Gaussian vector. Let $f: \mathbb{R}^D \to \mathbb{R}$ be a polynomial of degree at most $k$. For any $q \ge 2$, the $L_q$ norm satisfies
\[
    \|f(G)\|_{L_q} \le (q-1)^{k/2} \|f(G)\|_{L_2} , 
\]
where $\|X\|_{L_p} \coloneqq  \left(\E\left[|X|^p\right]\right)^{1/p}$.

In particular, if $z\sim\mathcal{N}(0,\tau^2)$ and $f(z)=\he_k^\tau(z)$, then
\[
    \|\he_k^\tau(z)\|_{L_q} \le (q-1)^{k/2}\,|\tau|^k\sqrt{k!}.
\]
For $\tau=1$ and $Z\sim\mathcal N(0,1)$ this reduces to $\|\he_k(Z)\|_{L_q} \le (q-1)^{k/2}\sqrt{k!}$.
\end{lemma}
\begin{proof} 
    For $q=2$, the inequality is an equality. For $q>2$, write $f=\sum_{j=0}^k f_j$ for its orthogonal Gaussian-chaos decomposition, and put $\rho=(q-1)^{-1/2}$. The Mehler operator
    \[
       (T_\rho h)(g)=\E_{G'}[h(\rho g+\sqrt{1-\rho^2}G')],
       \qquad G'\sim N(0,I_D),
    \]
    multiplies the degree-$j$ chaos by $\rho^j$. Gaussian hypercontractivity gives $\|T_\rho h\|_{L_q}\le\|h\|_{L_2}$ for this choice of $\rho$ \citep[Chapter~5]{janson1997gaussian}. Apply it to $h=\sum_{j=0}^k\rho^{-j}f_j$. Orthogonality yields
    \[
       \|f\|_{L_q}^2\le\|h\|_{L_2}^2
       =\sum_{j=0}^k\rho^{-2j}\|f_j\|_{L_2}^2
       \le\rho^{-2k}\|f\|_{L_2}^2,
    \]
    proving the polynomial bound with a constant independent of the Gaussian dimension.

    For the Hermite specialization, let $z=\tau G$ with $G\sim\mathcal{N}(0,1)$. By Proposition~\ref{prop:rel} and its continuous extension at zero variance,
    \[
        \he_k^\tau(z)=\he_k^\tau(\tau G)=\tau^k \he_k(G).
    \]
    Hence
    \[
        \|\he_k^\tau(z)\|_{L_q} = |\tau|^k \|\he_k(G)\|_{L_q}
        \le |\tau|^k (q-1)^{k/2}\|\he_k(G)\|_{L_2}.
    \]
    Finally, $\|\he_k(G)\|_{L_2}=\sqrt{\E[\he_k(G)^2]}=\sqrt{k!}$ by Proposition~\ref{prop:inner-generalized} (take $\tau=\tau'=1$ and $c=1$). Combining the scaling identity with this norm gives the inequality.
\end{proof}

For a matrix whose entries in row \(k\) are centered Gaussian with variance \(\tau_k^2\), define the rowwise matched Hermite transform by
\begin{equation}\label{eq:he-k}
    [K_j(M)]_{ki}\coloneqq \he_j^{\tau_k}(M_{ki}).
\end{equation}
For each application, the Hermite variance is chosen to equal the variance of the corresponding matrix entry. For $M=DX^\top$ with Gaussian input covariance $\Sigma$, we use $\tau_k^2=D_{k,:}\Sigma D_{k,:}^\top$, including every scale factor in $D$.

The next lemma bounds the largest feature-vector norm across the samples. Hypercontractivity controls each coordinate, and choosing the moment order to grow logarithmically with sample size controls the maximum.

\begin{lemma}[Maximal row norm] 
\label{lem:maxbound}
Let $x_1,\ldots,x_n\in\R^N$ be i.i.d.\ samples from $\mathcal{N}(0,\Sigma)$ for some $\Sigma\succeq 0$, and let $W=[w_1,\ldots,w_m]^\top\in\R^{m\times N}$ be fixed. The same conclusions hold conditionally on a random $W$ independent of the samples. For each $k\in[m]$ set
\[
    \tau_k^2 \coloneqq  w_k^\top \Sigma w_k,
    \qquad\text{so that}\qquad
    w_k^\top x_i \sim \mathcal{N}(0,\tau_k^2).
\]
Let $K_j$ be as in \eqref{eq:he-k}. For any fixed $j\ge 1$ and any $n > 2$,
\[
    M_j
    \coloneqq  \E\left[\max_{1\le i\le n}\|K_j(Wx_i)\|_2^2\right]
    \le
    e\, j!\,\left(2\log n-1\right)^j
    \sum_{k=1}^m \tau_k^{2j}.
\]
In particular, if $\tau_k\le \tau_{\max}$ for all $k$, then
\[
    M_j \le e\, m\, j!\,\left(2\log n-1\right)^j \tau_{\max}^{2j}.
\]
\end{lemma}

\begin{proof} 
For each $i\in[n]$ define the nonnegative random variable
\[
    Z_i \coloneqq  \|K_j(Wx_i)\|_2^2
    = \sum_{k=1}^m \left[\he_j^{\tau_k}(w_k^\top x_i)\right]^2 .
\]
Fix any $p\ge 1$. By Lyapunov's inequality,
\[
    \E\left[\max_{1\le i\le n} Z_i\right]
    \le \left\|\max_{1\le i\le n} Z_i\right\|_{L_p}.
\]
Since $Z_i\ge 0$,
\[
    \left(\max_{1\le i\le n} Z_i\right)^p
    = \max_{1\le i\le n} Z_i^p
    \le \sum_{i=1}^n Z_i^p,
\]
and therefore, using the identical distribution of the samples,
\[
    \left\|\max_{1\le i\le n} Z_i\right\|_{L_p}
    \le \left(\sum_{i=1}^n \E\left[Z_i^p\right]\right)^{1/p}
    = \left(\sum_{i=1}^n \|Z_i\|_{L_p}^p \right)^{1/p} = \left(n\|Z_1\|_{L_p}^p \right)^{1/p} = n^{1/p}\|Z_1\|_{L_p}.
\]
To bound $\|Z_1\|_{L_p}$, apply Minkowski's inequality:
\begin{align*}
    \|Z_1\|_{L_p}
    &= \left\|\sum_{k=1}^m \left[\he_j^{\tau_k}(w_k^\top x_1)\right]^2\right\|_{L_p} \\
    &\le \sum_{k=1}^m
        \left\|\left[\he_j^{\tau_k}(w_k^\top x_1)\right]^2\right\|_{L_p}.
\end{align*}
For each fixed $k$, let $Y_k\coloneqq w_k^\top x_1\sim\mathcal{N}(0,\tau_k^2)$. Then
\[
    \left\|\left[\he_j^{\tau_k}(Y_k)\right]^2\right\|_{L_p}
    = \left(\E\left[\left|\he_j^{\tau_k}(Y_k)\right|^{2p}\right]\right)^{1/p}
    = \|\he_j^{\tau_k}(Y_k)\|_{L_{2p}}^2 .
\]
By Lemma \ref{lem:hypercontractivity} (with $q=2p$),
\[
    \|\he_j^{\tau_k}(Y_k)\|_{L_{2p}}
    \le (2p-1)^{j/2}\,|\tau_k|^j\sqrt{j!},
\]
so
\[
    \left\|\left[\he_j^{\tau_k}(Y_k)\right]^2\right\|_{L_p}
    \le (2p-1)^j\,\tau_k^{2j}\,j!.
\]
Substituting into the Minkowski bound yields
\[
    \|Z_1\|_{L_p}
    \le (2p-1)^j\,j!\sum_{k=1}^m \tau_k^{2j}.
\]
Combining the moment bound with the estimate for the maximum gives
\[
    \E\left[\max_{1\le i\le n} Z_i\right]
    \le n^{1/p}\,(2p-1)^j\,j!\sum_{k=1}^m \tau_k^{2j}.
\]
This holds for every $p\ge 1$.  Since $n>e$, choose $p=\log n$, so that $n^{1/p}=e$, giving
\[
    \E\left[\max_{1\le i\le n} Z_i\right]
    \le e\,j!\,\left(2\log n-1\right)^j\sum_{k=1}^m \tau_k^{2j},
\]
which is the stated bound.
\end{proof}

The next calculation identifies the second-moment matrix of the matched Hermite features. The Hermite covariance identity expresses it as an entrywise power of the preactivation covariance.

\begin{proposition}\label{prop:covbound}
    Let $X=\begin{bmatrix}x_1^\top\\ \vdots\\ x_n^\top\end{bmatrix}\in\R^{n\times d}$ with rows $x_i$ i.i.d.\ from $\mathcal{N}(0,\Sigma)$, and let $W\in\R^{m\times d}$ be fixed. For $j\ge 1$, define
    \[
        A \coloneqq  K_j\left((1-\eta\lambda_{\mathrm{wd}})W X^\top\right)\in\R^{m\times n},
    \]
    so that the $i$-th column of $A$ equals $K_j\left((1-\eta\lambda_{\mathrm{wd}})W x_i\right)$. Then the columns of $A$ are independent and identically distributed, and
    \[
        \left\|\frac{1}{n}\E_X\left[AA^\top\right]\right\|_2
        \le
        j!\,(1-\eta\lambda_{\mathrm{wd}})^{2j}\,\|W\Sigma W^\top\|_2^j
        \le
        j!\,(1-\eta\lambda_{\mathrm{wd}})^{2j}\,\|W\|_2^{2j}\,\|\Sigma\|_2^j .
    \]
    For $j=0$, the matrix is $A=\mathbf1_m\mathbf1_n^\top$, so $n^{-1}\E_X[AA^\top]=\mathbf1_m\mathbf1_m^\top$ has operator norm $m$. We use this value for degree zero.
\end{proposition}
\begin{proof}
    Since the $x_i$ are independent and identically distributed and $W$ is fixed, the columns $K_j\left((1-\eta\lambda_{\mathrm{wd}})W x_i\right)$ are also independent and identically distributed. Thus
    \[
        \frac{1}{n}\E_X\left[AA^\top\right]
        = \E_{x\sim\mathcal{N}(0,\Sigma)}
          \left[K_j\left((1-\eta\lambda_{\mathrm{wd}})W x\right)
                K_j\left((1-\eta\lambda_{\mathrm{wd}})W x\right)^\top\right].
    \]
    Write the rows of $W$ as $w_1,\ldots,w_m\in\R^d$ and set
    \[
        \rho_{ab} \coloneqq  w_a^\top\Sigma w_b,
        \qquad
        \tau_a^2 \coloneqq  w_a^\top\Sigma w_a .
    \]
    For $x\sim\mathcal{N}(0,\Sigma)$, define the scalar projections $z_a \coloneqq  w_a^\top x$ and $z_b \coloneqq  w_b^\top x$. Then $z_a\sim\mathcal{N}(0,\tau_a^2)$, $z_b\sim\mathcal{N}(0,\tau_b^2)$, and $\Cov(z_a,z_b)=\rho_{ab}$. Moreover,
    \[
        (1-\eta\lambda_{\mathrm{wd}})z_a \sim \mathcal{N}\left(0,(1-\eta\lambda_{\mathrm{wd}})^2\tau_a^2\right),
        \qquad
        (1-\eta\lambda_{\mathrm{wd}})z_b \sim \mathcal{N}\left(0,(1-\eta\lambda_{\mathrm{wd}})^2\tau_b^2\right),
    \]
    with covariance $(1-\eta\lambda_{\mathrm{wd}})^2\rho_{ab}$. By Proposition~\ref{prop:inner-generalized},
    \[
        \E_x\left[
            \he_j^{|1-\eta\lambda_{\mathrm{wd}}|\tau_a}\left((1-\eta\lambda_{\mathrm{wd}})z_a\right)\,
            \he_j^{|1-\eta\lambda_{\mathrm{wd}}|\tau_b}\left((1-\eta\lambda_{\mathrm{wd}})z_b\right)
        \right]
        =
        j!\,\left((1-\eta\lambda_{\mathrm{wd}})^2\rho_{ab}\right)^j .
    \]
    Therefore, letting $B\coloneqq W\Sigma W^\top\in\R^{m\times m}$,
    \[
        \E_x\left[
            K_j\left((1-\eta\lambda_{\mathrm{wd}})W x\right)
            K_j\left((1-\eta\lambda_{\mathrm{wd}})W x\right)^\top
        \right]
        =
        j!\,(1-\eta\lambda_{\mathrm{wd}})^{2j}\, B^{\circ j},
    \]
where $B^{\circ j}$ denotes the entrywise $j$-th power. Taking norms yields
    \[ 
        \left\|\frac{1}{n}\mathbb{E}_X\left[AA^\top\right]\right\|_2 \le j! (1-\eta\lambda_{\mathrm{wd}})^{2j} \left\|W\Sigma W^\top\right\|_2^j.
    \]
    Finally, $\|W\Sigma W^\top\|_2\le \|W\|_2^2\|\Sigma\|_2$ yields the second inequality.
\end{proof}

We can now combine the maximal feature-vector norm and second-moment bounds to control the operator norm of the full Hermite feature matrix.

\begin{proposition}[Operator norm bound]\label{prop:op}
    Let $x_1,\ldots,x_n \sim \mathcal{N}(0,\Sigma)$ be i.i.d., let $X=\begin{bmatrix}x_1^\top\\ \vdots\\ x_n^\top\end{bmatrix}\in\R^{n\times d}$, and let $W\in\R^{m\times d}$ be fixed with $m=cn$ for a constant $c>0$. Fix $j\ge 1$, step size $\eta>0$, and regularization $\lambda_{\mathrm{wd}}\ge 0$, and set
    \[
        A \coloneqq  K_j\left((1-\eta\lambda_{\mathrm{wd}})W X^\top\right)\in\R^{m\times n}.
    \]
    Then, in the proportional regime $d,m,n\to\infty$ with $m=cn$, we have with probability at least $1-\frac{1}{\log n}$ for all large $n$,
    \[
        \|A\|_2^2
        \le
        C_j\,j!\,(1-\eta\lambda_{\mathrm{wd}})^{2j}\,\|W\Sigma W^\top\|_2^{\,j}
        \left(n\log n + m\log^{j+2} n\right).
    \]
    The constant $C_j$ may depend on $j$ and the limiting aspect ratio. Consequently,
    \[
        \|A\|_2
        = O\left(
            \sqrt{
                j!\,(1-\eta\lambda_{\mathrm{wd}})^{2j}\,\|W\Sigma W^\top\|_2^{\,j}\,
                n\log^{j+2} n
            }
        \right).
    \]
\end{proposition}
\begin{proof}
    Set $B\coloneqq A^\top\in\R^{n\times m}$.  The $i$-th row of $B$ equals
    \[
        B_i = K_j\left((1-\eta\lambda_{\mathrm{wd}})W x_i\right)\in\R^m.
    \]
    Since the $x_i$ are i.i.d.\ and $W$ is fixed, the rows $B_1,\ldots,B_n$ are independent and identically distributed. Moreover,
    \[
        \|B\|_2 = \|A\|_2.
    \]
    This transposition puts the independent samples in the rows, as required by Lemma \ref{lem:bound-vershynin}. For $B$, we bound the two inputs in turn.

    \medskip\noindent
    \textbf{Step 1: Controlling $M$.} Lemma \ref{lem:bound-vershynin} uses
    \[
        M \coloneqq  \E\left[\max_{1\le i\le n}\|B_i\|_2^2\right]
        = \E\left[\max_{1\le i\le n}
            \bigl\|K_j\left((1-\eta\lambda_{\mathrm{wd}})W x_i\right)\bigr\|_2^2
          \right].
    \]
    Applying Lemma \ref{lem:maxbound} with $W$ replaced by $(1-\eta\lambda_{\mathrm{wd}})W$ and noting $\Var(w_k^\top x_i)=\tau_k^2$, we obtain for $n>e$,
    \[
        M
        \le
        e\,j!\,(1-\eta\lambda_{\mathrm{wd}})^{2j}\left(2\log n-1\right)^j
        \sum_{k=1}^m \tau_k^{2j}.
    \]
    Thus, we may take
    \[
        h(n) \coloneqq  e\,j!\,(1-\eta\lambda_{\mathrm{wd}})^{2j}\left(2\log n-1\right)^j
                \sum_{k=1}^m \tau_k^{2j},
    \]
    so that $M\le h(n)$.

    \medskip\noindent
    \textbf{Step 2: Controlling the second moment.} Let $\Sigma_{\mathrm{row}} \coloneqq  \E\left[B_i B_i^\top\right]\in\R^{m\times m}$ be the common second-moment matrix of the rows of $B$.  By Proposition \ref{prop:covbound},
    \[
        \|\Sigma_{\mathrm{row}}\|_2
        \le
        j!\,(1-\eta\lambda_{\mathrm{wd}})^{2j}\,\|W\Sigma W^\top\|_2^{\,j}.
    \]
    Hence we may take
    \[
        g(n) \coloneqq  j!\,(1-\eta\lambda_{\mathrm{wd}})^{2j}\,\|W\Sigma W^\top\|_2^{\,j}.
    \]

    \medskip\noindent
    \textbf{Step 3: Applying Lemma~\ref{lem:bound-vershynin}.} Lemma \ref{lem:bound-vershynin} yields, for $m$ and $n$ proportional and all large $n$, with probability at least $1-\frac{1}{\log n}$,
    \[
        \|B\|_2^2
        \le
        C\left[n\log n\, g(n) + \log^2 n\, h(n)\right],
    \]
    for a constant $C>0$ depending only on the aspect ratio. Substituting the bounds on $g(n)$ and $h(n)$ gives
    \begin{align*}
        \|B\|_2^2
        &\le
        C\, n\log n\,
            j!\,(1-\eta\lambda_{\mathrm{wd}})^{2j}\,\|W\Sigma W^\top\|_2^{\,j} \\
        &\quad\;\; + C\,\log^2 n \cdot
            \Bigl[
                e\,j!\,(1-\eta\lambda_{\mathrm{wd}})^{2j}\left(2\log n-1\right)^j
                \sum_{k=1}^m \tau_k^{2j}
            \Bigr].
    \end{align*}
    Since $\tau_k^2=(W\Sigma W^\top)_{kk}\le \|W\Sigma W^\top\|_2$ for all $k$,
    \[
        \sum_{k=1}^m \tau_k^{2j}
        \le m\,\|W\Sigma W^\top\|_2^{\,j}.
    \]
    Using also $\left(2\log n-1\right)^j\le 2^j\log^j n$ for fixed $j$ and large $n$, we obtain
    \begin{align*}
        \|B\|_2^2
        &\le
        C_j\,j!\,(1-\eta\lambda_{\mathrm{wd}})^{2j}\,\|W\Sigma W^\top\|_2^{\,j}
        \left[n\log n + m\log^{j+2} n\right].
    \end{align*}
Since $\|A\|_2=\|B\|_2$, this proves the bound on $\|A\|_2^2$. Taking square roots yields the bound on $\|A\|_2$.
\end{proof}

The next bound uses the rank of one factor to control an entrywise product. This is useful when a retained low-rank preactivation component multiplies a matrix whose operator norm is already controlled.

\begin{lemma}[Rank-sensitive Hadamard product bound]\label{lem:hadamard-rank}
\mbox{}\par Let $A,B\in\mathbb{R}^{m\times n}$, and let $r=\rank(A)$. Then
\[
    \|A\circ B\|_2
    \le
    \sqrt r\,\|A\|_{\max}\,\|B\|_2,
\]
where $\|A\|_{\max}\coloneqq \max_{i,j}|A_{ij}|$ and $\circ$ denotes the Hadamard product.
\end{lemma}

\begin{proof}
By the variational characterization of the spectral norm,
\[
    \|A\circ B\|_2
    =
    \sup_{\substack{x\in\mathbb{R}^m,\ y\in\mathbb{R}^n\\
                    \|x\|_2=\|y\|_2=1}}
    \left|
    \sum_{i=1}^m\sum_{j=1}^n x_i A_{ij}B_{ij}y_j
    \right|.
\]
For fixed such $x,y$, define
\[
    D_x=\operatorname{Diag}(x_1,\ldots,x_m),
    \qquad
    D_y=\operatorname{Diag}(y_1,\ldots,y_n).
\]
Then
\[
    \sum_{i,j}x_iA_{ij}B_{ij}y_j
    =
    \operatorname{Tr}\bigl((D_x A D_y)^\top B\bigr)
    =
    \langle D_x A D_y,B\rangle_F.
\]
Nuclear--spectral norm duality separates the two matrices:
\[
    \left|\langle D_x A D_y,B\rangle_F\right|
    \le
    \|D_x A D_y\|_*\,\|B\|_2.
\]
Moreover,
\[
    \rank(D_x A D_y)\le \rank(A)=r,
\]
and hence
\[
    \|D_x A D_y\|_*
    \le
    \sqrt{\rank(D_x A D_y)}\,\|D_x A D_y\|_F
    \le
    \sqrt r\,\|D_x A D_y\|_F.
\]
Finally,
\[
    \|D_x A D_y\|_F^2
    =
    \sum_{i,j} x_i^2 A_{ij}^2 y_j^2
    \le
    \|A\|_{\max}^2
    \sum_{i,j}x_i^2y_j^2
    =
    \|A\|_{\max}^2.
\]
Therefore
\[
    \left|\langle D_x A D_y,B\rangle_F\right|
    \le
    \sqrt r\,\|A\|_{\max}\,\|B\|_2.
\]
Taking the supremum over all unit vectors $x,y$ gives the result.
\end{proof}

For a factor written as a cross-Gram matrix, the row norms of its two factors provide another useful bound. The following lemma applies to rectangular matrices as well.

\begin{lemma}[Cross-Gram Hadamard bound]
\label{lem:cross_gram_hadamard}
Let \(X\in\mathbb R^{m\times d_1}\), \(Y\in\mathbb R^{n\times d_1}\), and \(N\in\mathbb R^{m\times n}\). Then
\[
    \|(XY^\top)\circ N\|_2
    \le
    \|X\|_{2,\infty}
    \|Y\|_{2,\infty}
    \|N\|_2,
\]
where
\[
    \|X\|_{2,\infty}
    \coloneqq
    \max_i\|X_{i,:}\|_2.
\]
\end{lemma}

\begin{proof}
Writing \(X_{:,k}\) and \(Y_{:,k}\) for the \(k\)-th columns,
\[
    (XY^\top)\circ N
    =
    \sum_{k=1}^{d_1}
        \operatorname{Diag}(X_{:,k})
        N
        \operatorname{Diag}(Y_{:,k}).
\]
Hence, for unit vectors \(u\in\mathbb R^m\) and \(v\in\mathbb R^n\),
\[
\begin{aligned}
    \left|
        u^\top\bigl((XY^\top)\circ N\bigr)v
    \right|
    &\le
    \|N\|_2
    \sum_{k=1}^{d_1}
        \|\operatorname{Diag}(X_{:,k})u\|_2
        \|\operatorname{Diag}(Y_{:,k})v\|_2 \\
    &\le
    \|N\|_2
    \left(
        \sum_{k=1}^{d_1}
        \|\operatorname{Diag}(X_{:,k})u\|_2^2
    \right)^{1/2} \cdot
    \left(
        \sum_{k=1}^{d_1}
        \|\operatorname{Diag}(Y_{:,k})v\|_2^2
    \right)^{1/2}.
\end{aligned}
\]
Moreover,
\[
\begin{aligned}
    \sum_{k=1}^{d_1}
    \|\operatorname{Diag}(X_{:,k})u\|_2^2
    &=
    \sum_{i=1}^m
        u_i^2\|X_{i,:}\|_2^2 \\
    &\le
    \|X\|_{2,\infty}^2,
\end{aligned}
\]
and similarly for \(Y\). Taking the supremum over unit \(u,v\) proves the claim.
\end{proof}

When the multiplying matrix is positive semidefinite, its largest diagonal entry controls the Hadamard multiplication operator. We use this form for covariance matrices.

\begin{lemma}[Positive-semidefinite Schur multiplier bound]
\label{lem:psd_schur_multiplier}
Let \(H,M\in\mathbb R^{m\times m}\), and suppose that \(H\succeq0\). Then
\[
    \|H\circ M\|_2
    \le
    \left(\max_{1\le i\le m}H_{ii}\right)\|M\|_2.
\]
\end{lemma}

\begin{proof}
Since \(H\succeq0\), there exist vectors \(v_1,\ldots,v_m\in\mathbb R^r\) such that
\[
    H_{ij}=\langle v_i,v_j\rangle.
\]
Write
\[
    v_i=(v_{i1},\ldots,v_{ir}),
\]
and, for \(1\le k\le r\), define
\[
    D_k
    \coloneqq
    \operatorname{Diag}(v_{1k},\ldots,v_{mk}).
\]
Then
\[
    H\circ M
    =
    \sum_{k=1}^r D_k M D_k.
\]

Define \(V:\mathbb R^m\to\mathbb R^r\otimes\mathbb R^m\) by
\[
    Vx
    \coloneqq
    \sum_{k=1}^r e_k\otimes D_kx.
\]
This map collects the diagonal factors into the representation
\[
    H\circ M
    =
    V^\top(I_r\otimes M)V.
\]
Therefore,
\[
\begin{aligned}
    \|H\circ M\|_2
    &\le
    \|V\|_2^2\|M\|_2.
\end{aligned}
\]
Moreover,
\[
\begin{aligned}
    \|V\|_2^2
    &=
    \|V^\top V\|_2 \\
    &=
    \left\|
        \sum_{k=1}^r D_k^2
    \right\|_2 \\
    &=
    \max_i\sum_{k=1}^r v_{ik}^2 \\
    &=
    \max_i H_{ii}.
\end{aligned}
\]
Hence
\[
    \|H\circ M\|_2
    \le
    \left(\max_i H_{ii}\right)\|M\|_2.
\]
\end{proof}

Finally, the multinomial expansion gives a rank bound for each Hadamard power of a low-rank matrix. Counting its monomials will yield the coordinate count in the feature hierarchy.

\begin{lemma}[Rank of Hadamard powers]
\label{lem:hadamard_power_rank}
Let $r\ge1$ be an integer, and let \(P\in\mathbb R^{m\times n}\) satisfy
\[
    \rank(P)\le r.
\]
Then, for every integer \(k\ge1\),
\[
    \rank(P^{\circ k})
    \le
    \binom{k+r-1}{r-1}.
\]
For $P=0$, every positive Hadamard power also has rank zero.
\end{lemma}

\begin{proof}
Write
\[
    P
    =
    \sum_{s=1}^r u_s v_s^\top.
\]
By the multinomial theorem,
\[
\begin{aligned}
    P^{\circ k}
    &=
    \left(
        \sum_{s=1}^r u_s v_s^\top
    \right)^{\circ k} \\
    &=
    \sum_{\substack{
        \alpha\in\mathbb Z_{\ge0}^r\\
        |\alpha|=k
    }}
        \binom{k}{\alpha_1,\ldots,\alpha_r}
        \left(
            \mathop{\circ}_{s=1}^r
            u_s^{\circ\alpha_s}
        \right)
        \left(
            \mathop{\circ}_{s=1}^r
            v_s^{\circ\alpha_s}
        \right)^\top.
\end{aligned}
\]
Each summand has rank at most one. The number of multi-indices \(\alpha\in\mathbb Z_{\ge0}^r\) satisfying \(|\alpha|=k\) is
\[
    \binom{k+r-1}{r-1}.
\]
Therefore,
\[
    \rank(P^{\circ k})
    \le
    \binom{k+r-1}{r-1}.
\]
\end{proof}

\section{Finite-Rank Polynomial Hierarchy}
\label{app:polynomial-hierarchy}

\paragraph*{Proof roadmap.}
The proof of Theorem~\ref{thm:feature-hierarchy} in Appendix~\ref{app:polyproof} starts with the exact Wick expansion of \(F_1^{(L,\tau)}-F_B^{(L,\tau)}\) in Lemma~\ref{lem:exact-polynomial-hierarchy-decomposition}. Lemma~\ref{lem:excluded-Wick-terms-small} bounds the operator norm of the Wick remainder by \(o(\sqrt n)\). Lemmas~\ref{lem:retained-hierarchy-size-rank} and~\ref{lem:active-degree-truncation} bound the rank of the retained polynomial and determine which degrees can contribute at the \(\sqrt n\) scale. For the entrywise conclusion, Lemma~\ref{lem:entrywise-feature-stability} transfers a uniform bound on the preactivation difference to the full and truncated features.

Two supporting results are proved at the end of Appendix~\ref{app:polyproof}. Lemma~\ref{lem:tau_uniform_bound} bounds the initial Hermite scales used in \textnormal{(H3)}, and Lemma~\ref{lem:linear_residual_size_bounds} provides the gradient and spike estimates used to construct the high-probability event in Lemma~\ref{lem:hierarchy-gradient-size-bounds}. Appendix~\ref{app:additional-feature-proofs} treats the untrained features, the full-input comparison, and the maximal-update scale. Appendix~\ref{app:moniri-counterexample} gives the counterexample for the ordinary-power approximation.

Throughout, set
\[
    \rho\coloneqq1-\eta\lambda_{\mathrm{wd}},
    \qquad
    \chi\coloneqq\kappa+\nu,
\]
and write \(r_{\mathrm{tr}}\) for the training residual vector and \(a_{\mathrm{out}}\) for the output-weight vector. Define the centered derivative matrix
\[
    \sigma'_\perp(XW_0^\top)
    \coloneqq \sigma'(XW_0^\top)-\mathbf1_n\mu^\top.
\]
Recall the gradient decomposition, in the \(d\times m\) convention,
\begin{equation}
\label{eq:hierarchy-gradient-decomposition}
\begin{aligned}
    S_1
    &\coloneqq
    \frac{\gamma_m}{n}
    (X_B^\top r_{\mathrm{tr}})
    (a_{\mathrm{out}}\circ\mu)^\top,\\
    S_{12}
    &\coloneqq
    \gamma_m n^\nu
    \frac{z^\top r_{\mathrm{tr}}}{n}\,
    q(a_{\mathrm{out}}\circ\mu)^\top,\\
    S_2
    &\coloneqq
    \frac{\gamma_m n^\nu}{n}\,
    q\left[
        z^\top
        \left(
            (r_{\mathrm{tr}}a_{\mathrm{out}}^\top)
            \circ
            \sigma'_\perp(XW_0^\top)
        \right)
    \right],\\
    E
    &\coloneqq
    \frac{\gamma_m}{n}
    X_B^\top
    \left(
        (r_{\mathrm{tr}}a_{\mathrm{out}}^\top)
        \circ
        \sigma'_\perp(XW_0^\top)
    \right).
\end{aligned}
\end{equation}
To write the update in the \(m\times d\) convention used in this proof, define
\[
    G_{\mathrm{lr}}
    \coloneqq(S_1+S_{12}+S_2)^\top,
    \qquad
    E_{\mathrm{bulk}}\coloneqq E^\top.
\]
Thus, the gradient appearing in the weight update is \(G_{\mathrm{lr}}+E_{\mathrm{bulk}}\).

Let \(\widetilde X_S=n^\nu\widetilde zq^\top\) denote the spike component of the fresh inputs. The preactivation components are
\[
    U=\rho W_0\widetilde X_B^\top,
    \qquad
    P=P_S+P_B,
    \qquad
    Q_B=\eta E_{\mathrm{bulk}}\widetilde X_B^\top,
\]
where
\[
    P_S=W_1\widetilde X_S^\top
       =n^\nu(W_1q)\widetilde z^\top,
    \qquad
    P_B=\eta G_{\mathrm{lr}}\widetilde X_B^\top.
\]
For each row \(i\), let
\[
    \sigma_L^{\tau_i}(x)
    =\sum_{k=0}^L c_k^{\tau_i}\he_k^{\tau_i}(x).
\]
Then, entrywise,
\[
    [F_B^{(L,\tau)}]_{ij}
    =\sigma_L^{\tau_i}(U_{ij}),
    \qquad
    [F_1^{(L,\tau)}]_{ij}
    =\sigma_L^{\tau_i}
       \bigl(
           U_{ij}
           +P_{ij}
           +(Q_B)_{ij}
       \bigr).
\]
We use
\[
    M^{\circ0}=\mathbf1_m\mathbf1_n^\top.
\]

We condition on $\mathscr F_{\mathrm{fix}}=\mathscr F_{\mathrm{grad}}\vee\sigma(\widetilde z)$ from Section~\ref{sec:setup}. This fixes the latent gradient variables $X_B,z$, gradient responses, initialization, remaining first-stage randomness, and evaluation spike coordinates $\widetilde z$. The fresh bulk observations retain their independent Gaussian law under this conditioning.

Conditional on \(\mathscr F_{\mathrm{fix}}\), write
\[
    \widetilde x_{B,j}
    =
    \Sigma_B^{1/2}g_j,
    \qquad
    g_1,\ldots,g_n
    \overset{\mathrm{i.i.d.}}{\sim}N(0,I_d).
\]
Define
\begin{equation*}
    A\coloneqq\eta G_{\mathrm{lr}}\Sigma_B^{1/2},
    \qquad
    B\coloneqq\eta E_{\mathrm{bulk}}\Sigma_B^{1/2},
    \qquad
    C\coloneqq\rho W_0\Sigma_B^{1/2}.
\end{equation*}
The diagonal cross-covariance profile is
\[
    \beta\coloneqq\operatorname{Diag}(BC^\top).
\]
Collect the fresh Gaussian vectors as
\[
    \mathsf G\coloneqq(g_1,\ldots,g_n).
\]
The matrices \(A\), \(B\), and \(C\), as well as \(P_S\), are \(\mathscr F_{\mathrm{fix}}\)-measurable. Conditional on \(\mathscr F_{\mathrm{fix}}\), these coefficients are fixed and all remaining randomness is represented by \(\mathsf G\). In particular,
\[
    P_B=A\mathsf G,
    \qquad
    Q_B=B\mathsf G,
    \qquad
    U=C\mathsf G.
\]

\paragraph*{Assumptions used in the structural proof.}
We collect the assumptions used throughout this proof.
\begin{enumerate}
\item[\textnormal{(H1)}] The truncation degree $L$ is fixed. Assumptions \ref{assumption:network} and \ref{assumption:scaling-nmd} hold, and we use the Gaussian bulk-plus-spike model of Section \ref{sec:setup}, with deterministic $q\in\mathbb S^{d-1}$, $\|\Sigma_B\|_{\operatorname{op}}=O(1)$, and mutually independent $W_0$, $a_{\mathrm{out}}$, gradient sample $(X, y)$, and fresh evaluation inputs $\widetilde{X}$.
\item[\textnormal{(H2)}] The gradient regularity condition \textnormal{(G)} of Assumption \ref{assumption:activation} and the residual concentration and scale bounds of Assumption \ref{assumption:residue} hold. In particular, $\sigma'$ and $\mu$ are uniformly bounded and, with probability $1-o(1)$, $\|r_{\mathrm{tr}}\|_\infty\le n^{o(1)}$ and $\|r_{\mathrm{tr}}\|_2\le n^{1/2+o(1)}$.
\item[\textnormal{(H3)}] The fixed-degree coefficient condition \textnormal{(F)} of Assumption \ref{assumption:activation} holds. Together with Lemma \ref{lem:tau_uniform_bound}, it gives, with probability $1-o(1)$,
\[
 \max_{i\le m}\tau_i+
 \max_{\substack{i\le m\\0\le k\le L}}|c_k^{\tau_i}|\le C_L,
\]
for a deterministic constant $C_L$.
\item[\textnormal{(H4)}] The scale parameters obey
\[
 \begin{gathered}
 \kappa>0,\qquad 0\le\nu<\tfrac12,\qquad
 \chi=\kappa+\nu,\qquad |\rho|=O(1),\\
 |\rho|n^{\nu-1/2}\log n\le n^{-\kappa+o(1)}.
 \end{gathered}
\]
The definitions of the network normalization and step size give $\eta\gamma_m=n^{-\kappa-2\nu+o(1)}$ under proportional scaling.
\end{enumerate}

\subsection{Proof of Theorem \ref{thm:feature-hierarchy}}
\label{app:polyproof}

The proof of Theorem~\ref{thm:feature-hierarchy} uses the variance contractions in Lemma~\ref{lem:hermite_variance_change} and the cross-copy pairings in Lemma~\ref{lem:joint-Wick-preliminaries}. We first express the activation in a Wick basis matched to the conditional Gaussian variance. This collects the contractions within each polynomial into powers of the variance mismatch and the coefficient vectors in \eqref{eq:hierarchy-coefficient-definition}. We then estimate covariances by pairing Gaussian factors from the two polynomial copies. The first step identifies the exact coefficients; the second controls the matrix remainder.

\subsubsection{Exact Wick Decomposition}

To organize the Gaussian factors by their source, for \(r,b,e\ge0\), define \(\mathsf W_{r,b,e}(A,B,C;\mathsf G)\in\R^{m\times n}\) entrywise by
\begin{equation}
\label{eq:mixed-Wick-matrix-definition}
\begin{aligned}
    &[\mathsf W_{r,b,e}(A,B,C;\mathsf G)]_{ij} \coloneqq \quad 
    \wick{
        (A_{i,:}g_j)^r
        (B_{i,:}g_j)^b
        (C_{i,:}g_j)^e
    }.
\end{aligned}
\end{equation}
The right-hand side denotes the joint Wick product with \(r\) copies of \(A_{i,:}g_j\), \(b\) copies of \(B_{i,:}g_j\), and \(e\) copies of \(C_{i,:}g_j\), as defined by \eqref{eq:joint-Wick-definition}. We call each occurrence of a linear Gaussian factor an endpoint. The convention for the empty Wick product gives
\[
    \mathsf W_{0,0,0}=\mathbf1_m\mathbf1_n^\top.
\]
Since \(P_B=A\mathsf G\), collecting only \(A\)-endpoints gives the entrywise Wick powers of \(P_B\):
\begin{equation*}
    \mathsf W_{r,0,0}(A,B,C;\mathsf G)
    = \wick{P_B^{\circ r}}.
\end{equation*}

\begin{lemma}[Exact Wick expansion and hierarchy decomposition]
\label{lem:exact-polynomial-hierarchy-decomposition}
Conditional on \(\mathscr F_{\mathrm{fix}}\), the following identities hold entrywise.  First,
\begin{equation}
\label{eq:F1-full-Wick-expansion}
\begin{aligned}
    F_1^{(L,\tau)}
    =
    \sum_{\substack{a,r,b,e\ge0\\a+r+b+e\le L}}
        \binom{r+b+e}{r,b,e}
        \operatorname{Diag}\!\left(
            \boldsymbol\psi_{a,r+b+e}^{[v_{\mathrm{tot}}]}
        \right)
        \left(
            P_S^{\circ a}\circ\mathsf W_{r,b,e}
        \right).
\end{aligned}
\end{equation}
Second,
\begin{equation}
\label{eq:FB-Wick-expansion}
    F_B^{(L,\tau)}
    =
    \sum_{e=0}^L
        \operatorname{Diag}\!\left(
            \boldsymbol\psi_{0,e}^{[v_C]}
        \right)
        \mathsf W_{0,0,e}.
\end{equation}
Consequently,
\begin{equation}
\label{eq:exact-hierarchy-plus-remainder}
    F_1^{(L,\tau)}-F_B^{(L,\tau)}
    =\mathcal P_L(P_S,P_B)+\mathcal E_{\mathrm{Wick}},
\end{equation}
where the remainder is the explicit finite sum
\begin{equation}
\label{eq:explicit-Wick-remainder}
\begin{aligned}
    \mathcal E_{\mathrm{Wick}}
    &\coloneqq
    \sum_{\substack{a,r,b,e\ge0\\
                     a+r+b+e\le L\\b\ge1}}
        \binom{r+b+e}{r,b,e}
        \operatorname{Diag}\!\left(
            \boldsymbol\psi_{a,r+b+e}^{[v_{\mathrm{tot}}]}
        \right)
        \left(
            P_S^{\circ a}\circ\mathsf W_{r,b,e}
        \right)\\
    &\quad+
    \sum_{\substack{a,r,e\ge0\\
                     a+r+e\le L\\e\ge1,\ a+r\ge1}}
        \binom{r+e}{r,e}
        \operatorname{Diag}\!\left(
            \boldsymbol\psi_{a,r+e}^{[v_{\mathrm{tot}}]}
        \right)
        \left(
            P_S^{\circ a}\circ\mathsf W_{r,0,e}
        \right)\\
    &\quad+
    \sum_{e=1}^L
        \operatorname{Diag}\!\left(
            \boldsymbol\psi_{0,e}^{[v_{\mathrm{tot}}]}
            -\boldsymbol\psi_{0,e}^{[v_C]}
        \right)
        \mathsf W_{0,0,e}.
\end{aligned}
\end{equation}
\end{lemma}

\begin{proof}
The entry of \(F_1^{(L,\tau)}\) in row \(i\) and test column \(j\) is
\[
    [F_1^{(L,\tau)}]_{ij}
    =
    \sigma_L^{\tau_i}\!\left(
        U_{ij}
        +(P_S)_{ij}
        +(P_B)_{ij}
        +(Q_B)_{ij}
    \right).
\]
Conditional on \(\mathscr F_{\mathrm{fix}}\), we have
\[
    (P_B)_{ij}=A_{i,:}g_j,
    \qquad
    (Q_B)_{ij}=B_{i,:}g_j,
    \qquad
    U_{ij}=C_{i,:}g_j.
\]
Therefore,
\begin{equation}
\label{eq:F1-entry-before-Wick-expansion}
\begin{aligned}
    [F_1^{(L,\tau)}]_{ij}
    &=
    \sigma_L^{\tau_i}\!\left(
        (P_S)_{ij}
        +(A_{i,:}+B_{i,:}+C_{i,:})g_j
    \right)\\
    &=
    \sum_{k=0}^L
        c_k^{\tau_i}
        \he_k^{\tau_i}\!\left(
            (P_S)_{ij}
            +(A_{i,:}+B_{i,:}+C_{i,:})g_j
        \right).
\end{aligned}
\end{equation}

Fix \(k\in\{0,\ldots,L\}\), and set
\[
    x\coloneqq(P_S)_{ij},
    \qquad
    Z_i\coloneqq(A_{i,:}+B_{i,:}+C_{i,:})g_j.
\]
Under the conditioning, \(x\) is fixed and \(Z_i\) is centered Gaussian. The definition of \(v_{\mathrm{tot}}\) gives
\[
    \operatorname{Var}\bigl(
        Z_i\mid\mathscr F_{\mathrm{fix}}
    \bigr)
    =
    (v_{\mathrm{tot}})_i^2.
\]

We first separate the fixed spike term \(x\) from the Gaussian part. By Proposition~\ref{prop:binom},
\begin{equation}
\label{eq:F1-Hermite-binomial-step}
    \he_k^{\tau_i}(x+Z_i)
    =
    \sum_{a=0}^k
        \binom{k}{a}
        x^a
        \he_{k-a}^{\tau_i}(Z_i).
\end{equation}
The polynomial \(\he_{k-a}^{\tau_i}\) uses the reference variance \(\tau_i^2\). The conditional variance of \(Z_i\) equals \((v_{\mathrm{tot}})_i^2\). Lemma~\ref{lem:hermite_variance_change} therefore gives
\begin{equation}
\label{eq:F1-Hermite-variance-change-step}
\begin{aligned}
    \he_{k-a}^{\tau_i}(Z_i)
    =
    \sum_{p=0}^{\lfloor(k-a)/2\rfloor}
        &\frac{(k-a)!}
             {2^p p!(k-a-2p)!}
        \bigl((v_{\mathrm{tot}})_i^2-\tau_i^2\bigr)^p\,\cdot \,
        \he_{k-a-2p}^{(v_{\mathrm{tot}})_i}(Z_i).
\end{aligned}
\end{equation}
Substituting \eqref{eq:F1-Hermite-variance-change-step} into \eqref{eq:F1-Hermite-binomial-step}, we get
\begin{align*}
    \he_{k}^{\tau_i}(x+Z_i) &= \sum_{a=0}^k \binom{k}{a}x^a\, \sum_{p=0}^{\lfloor(k-a)/2\rfloor} \frac{(k-a)!}{2^p p!(k-a-2p)!} \bigl((v_{\mathrm{tot}})_i^2-\tau_i^2\bigr)^p\,\cdot \, \he_{k-a-2p}^{(v_{\mathrm{tot}})_i}(Z_i) \\
    &= \sum_{a=0}^k  \sum_{p=0}^{\lfloor(k-a)/2\rfloor}
        \binom{k}{a}x^a\,\frac{(k-a)!}
             {2^p p!(k-a-2p)!}
        \bigl((v_{\mathrm{tot}})_i^2-\tau_i^2\bigr)^p\,\cdot \,
        \he_{k-a-2p}^{(v_{\mathrm{tot}})_i}(Z_i) \\
    &= \sum_{a=0}^k  \sum_{p=0}^{\lfloor(k-a)/2\rfloor}
        x^a\,\frac{k!}
             {2^p a!p!(k-a-2p)!}
        \bigl((v_{\mathrm{tot}})_i^2-\tau_i^2\bigr)^p\,\cdot \,
        \he_{k-a-2p}^{(v_{\mathrm{tot}})_i}(Z_i) 
\end{align*}

Then writing
\[
    t\coloneqq k-a-2p
\]
gives
\begin{equation}
\label{eq:F1-Hermite-matched-variance-step}
\begin{aligned}
    \he_k^{\tau_i}(x+Z_i)
    =
    \sum_{\substack{a,t,p\ge0\\a+t+2p=k}}
        \frac{k!}{a!\,t!\,2^p p!}
        x^a
        \bigl((v_{\mathrm{tot}})_i^2-\tau_i^2\bigr)^p
        \he_t^{(v_{\mathrm{tot}})_i}(Z_i).
\end{aligned}
\end{equation}
If \((v_{\mathrm{tot}})_i=0\), we use the convention \(\he_t^0(Z_i)=Z_i^t\).

To express the matched Hermite polynomial through the three Gaussian components, apply the repeated-endpoint identity of Lemma~\ref{lem:joint-Wick-preliminaries}, \eqref{eq:repeated-endpoint-Wick}:
\[
    \he_t^{(v_{\mathrm{tot}})_i}(Z_i)
    = \quad \wick{Z_i^t}\quad = \quad \wick{\prod_{\ell=1}^t
    \left\langle
    A_{i,:}+B_{i,:}+C_{i,:},
    g_j
    \right\rangle}.
\]
Multilinearity, as given by Lemma~\ref{lem:Wick-multinomial}, yields
\begin{equation}
\label{eq:joint-Wick-multinomial}
\begin{aligned}
    \he_t^{(v_{\mathrm{tot}})_i}(Z_i)
    &=
    \, \, \wick{
        \left\langle
        A_{i,:}+B_{i,:}+C_{i,:},
        g_j
        \right\rangle^t
    }\\
    &=
    \sum_{\substack{r,b,e\ge0\\r+b+e=t}}
        \binom{t}{r,b,e}
        [\mathsf W_{r,b,e}]_{ij}.
\end{aligned}
\end{equation}

Substituting \eqref{eq:joint-Wick-multinomial} into \eqref{eq:F1-Hermite-matched-variance-step}, we get
\begin{align*}
    \he_k^{\tau_i}(x+Z_i)
    &=
    \sum_{\substack{a,t,p\ge0\\a+t+2p=k}}
        \frac{k!}{a!\,t!\,2^p p!}
        x^a
        \bigl((v_{\mathrm{tot}})_i^2-\tau_i^2\bigr)^p
        \he_t^{(v_{\mathrm{tot}})_i}(Z_i) \\
    &= \sum_{\substack{a,t,p\ge0\\a+t+2p=k}}
        \frac{k!}{a!\,t!\,2^p p!}
        x^a
        \bigl((v_{\mathrm{tot}})_i^2-\tau_i^2\bigr)^p \sum_{\substack{r,b,e\ge0\\r+b+e=t}}
        \binom{t}{r,b,e}
        [\mathsf W_{r,b,e}]_{ij} \\
     &= \sum_{\substack{a,t,p\ge0\\a+t+2p=k}} \sum_{\substack{r,b,e\ge0\\r+b+e=t}}
        \frac{k!}{a!\,t!\,2^p p!}
        x^a
        \bigl((v_{\mathrm{tot}})_i^2-\tau_i^2\bigr)^p 
        \frac{t!}{r! b! e!}
        [\mathsf W_{r,b,e}]_{ij} \\
    &= \sum_{\substack{a,t,p\ge0\\a+t+2p=k}} \sum_{\substack{r,b,e\ge0\\r+b+e=t}}
        \frac{k!}{a!\,r!\,b!\,e!\,2^p p!}
        x^a
        \bigl((v_{\mathrm{tot}})_i^2-\tau_i^2\bigr)^p 
        [\mathsf W_{r,b,e}]_{ij}.
\end{align*}
With $x = (P_S)_{ij}$, substitution into \eqref{eq:F1-entry-before-Wick-expansion} gives
\begin{equation}
\label{eq:F1-entry-expanded-before-collecting}
\begin{aligned}
    [F_1^{(L,\tau)}]_{ij}
    &= \sum_{\substack{0\le k\le L\\a,t,p,r,b,e\ge0\\a+t+2p=k,\ r+b+e=t}} c_k^{\tau_i}\!
        \frac{k!}{a!\,r!\,b!\,e!\,2^p p!}
        x^a
        \bigl((v_{\mathrm{tot}})_i^2-\tau_i^2\bigr)^p 
        [\mathsf W_{r,b,e}]_{ij} \\
    &= \sum_{\substack{0\le k\le L\\a,t,p,r,b,e\ge0\\a+t+2p=k,\ r+b+e=t}}    c_k^{\tau_i}\!
        \frac{k!}{a!\,r!\,b!\,e!\,2^p p!}
        (P_S)_{ij}^a
        \bigl((v_{\mathrm{tot}})_i^2-\tau_i^2\bigr)^p 
        [\mathsf W_{r,b,e}]_{ij} \\
    &= \sum_{\substack{a,r,b,e,p\ge0\\
                    a+r+b+e+2p\le L}}
        c_{a+r+b+e+2p}^{\tau_i}\!
        \frac{(a+r+b+e+2p)!}
             {a!\,r!\,b!\,e!\,2^p p!}
        (P_S)_{ij}^a
        \bigl((v_{\mathrm{tot}})_i^2-\tau_i^2\bigr)^p
        [\mathsf W_{r,b,e}]_{ij}.
\end{aligned}
\end{equation}

The indices in \eqref{eq:F1-entry-expanded-before-collecting} have the following meanings:
\begin{center}
\begin{tabular}{c|l}
\(k\) & original Hermite degree,\\
\(a\) & number of spike factors \(P_S\),\\
\(r\) & number of \(A\)-endpoints, hence \(P_B\)-endpoints,\\
\(b\) & number of \(B\)-endpoints, hence \(Q_B\)-endpoints,\\
\(e\) & number of \(C\)-endpoints, hence \(U\)-endpoints,\\
\(p\) & number of contracted pairs absorbed into the variance mismatch.
\end{tabular}
\end{center}
The auxiliary index
\[
    t=r+b+e
\]
is the total number of uncontracted Gaussian endpoints.  Thus, the original Hermite degree is divided as
\[
    k
    =
    \underbrace{a}_{\text{spike factors}}
    +
    \underbrace{r+b+e}_{\text{uncontracted Gaussian endpoints}}
    +
    \underbrace{2p}_{\text{contracted Gaussian endpoints}}.
\]
Fix \(a,r,b,e\). The factor
\[
    (P_S)_{ij}^a
    [\mathsf W_{r,b,e}]_{ij}
\]
is fixed as \(p\) varies. Changing \(p\) changes the original Hermite degree
\[
    k=a+r+b+e+2p
\]
and the accompanying scalar coefficient. Thus, all values of \(p\) contribute to the same product of a spike power and a Wick polynomial. The index counts how many Gaussian pairs were contracted. For fixed \(a,r,b,e\), the allowed range is
\[
    0\le p\le
    \left\lfloor
        \frac{L-a-r-b-e}{2}
    \right\rfloor.
\]
We combine these contributions into a single coefficient for that product.

To identify this coefficient, set \(t=r+b+e\).  The factorial in \eqref{eq:F1-entry-expanded-before-collecting} factorizes as
\[
\begin{aligned}
    &\frac{(a+t+2p)!}
          {a!\,r!\,b!\,e!\,2^p p!} = 
    \binom{t}{r,b,e}
    \frac{(a+t+2p)!}
         {a!\,t!\,2^p p!}.
\end{aligned}
\]
The multinomial coefficient counts the ways to divide the \(t\) uncontracted endpoints among the \(A\), \(B\), and \(C\) components. After removing this factor, the remaining coefficient depends on \(a,t,p\) and is shared across the splits \(t=r+b+e\). Therefore, after summing over all admissible \(p\), the coefficient of
\[
    (P_S)_{ij}^a
    [\mathsf W_{r,b,e}]_{ij}
\]
is
\[
\begin{aligned}
    \binom{t}{r,b,e}
    \sum_{p=0}^{\lfloor(L-a-t)/2\rfloor}
        c_{a+t+2p}^{\tau_i}
        \frac{(a+t+2p)!}
             {a!\,t!\,2^p p!}
        \bigl((v_{\mathrm{tot}})_i^2-\tau_i^2\bigr)^p.
\end{aligned}
\]
The inner sum is common to every split of the \(t\) uncontracted endpoints. It defines the coefficient vector \(\boldsymbol\psi_{a,t}^{[v]}\): for a general standard-deviation profile \(v\), its rowwise formula is
\[
\begin{aligned}
    \bigl(\boldsymbol\psi_{a,t}^{[v]}\bigr)_i
    \coloneqq
    \sum_{p=0}^{\lfloor(L-a-t)/2\rfloor}
        c_{a+t+2p}^{\tau_i}
        \frac{(a+t+2p)!}
             {a!\,t!\,2^p p!}
        \bigl(v_i^2-\tau_i^2\bigr)^p.
\end{aligned}
\]
Taking \(v=v_{\mathrm{tot}}\), the coefficient of \((P_S)_{ij}^a[\mathsf W_{r,b,e}]_{ij}\) is therefore
\[
    \binom{t}{r,b,e}
    \bigl(
        \boldsymbol\psi_{a,t}^{[v_{\mathrm{tot}}]}
    \bigr)_i.
\]

Using \(t=r+b+e\) in \eqref{eq:F1-entry-expanded-before-collecting}, we obtain
\[
\begin{aligned}
    [F_1^{(L,\tau)}]_{ij}
    =
    \sum_{\substack{a,r,b,e\ge0\\a+r+b+e\le L}}
        &\binom{r+b+e}{r,b,e}
        \bigl(
            \boldsymbol\psi_{a,r+b+e}^{[v_{\mathrm{tot}}]}
        \bigr)_i\, \cdot \, 
        (P_S)_{ij}^a
        [\mathsf W_{r,b,e}]_{ij}.
\end{aligned}
\]
Since this holds for every \(i\) and \(j\), it is exactly the matrix identity \eqref{eq:F1-full-Wick-expansion}.

The reference \(F_B^{(L,\tau)}\) has a simpler expansion. For every row \(i\) and test column \(j\),
\begin{equation}
\label{eq:FB-entry-before-Wick-expansion}
\begin{aligned}
    [F_B^{(L,\tau)}]_{ij}
    &=
    \sigma_L^{\tau_i}(U_{ij})\\
    &=
    \sum_{k=0}^L
        c_k^{\tau_i}
        \he_k^{\tau_i}(U_{ij})\\
    &=
    \sum_{k=0}^L
        c_k^{\tau_i}
        \he_k^{\tau_i}(C_{i,:}g_j).
\end{aligned}
\end{equation}
Set
\[
    Z_{0,i}\coloneqq C_{i,:}g_j.
\]
Conditional on \(\mathscr F_{\mathrm{fix}}\), this is a centered Gaussian random variable, and the definition of \(v_C\) gives
\[
    \operatorname{Var}\bigl(
        Z_{0,i}\mid\mathscr F_{\mathrm{fix}}
    \bigr)
    =
    (v_C)_i^2.
\]

Fix \(k\in\{0,\ldots,L\}\).  The polynomial \(\he_k^{\tau_i}\) uses the reference variance \(\tau_i^2\). The conditional variance of \(Z_{0,i}\) equals \((v_C)_i^2\). Therefore, Lemma~\ref{lem:hermite_variance_change} gives
\begin{equation*}
\begin{aligned}
    \he_k^{\tau_i}(Z_{0,i})
    =
    \sum_{p=0}^{\lfloor k/2\rfloor}
        \frac{k!}{2^p p!(k-2p)!}
        \bigl((v_C)_i^2-\tau_i^2\bigr)^p
        \he_{k-2p}^{(v_C)_i}(Z_{0,i}).
\end{aligned}
\end{equation*}
Writing
\[
    e\coloneqq k-2p
\]
gives
\begin{equation}
\label{eq:FB-Hermite-matched-variance-step}
\begin{aligned}
    \he_k^{\tau_i}(Z_{0,i})
    =
    \sum_{\substack{e,p\ge0\\e+2p=k}}
        \frac{k!}{e!\,2^p p!}
        \bigl((v_C)_i^2-\tau_i^2\bigr)^p
        \he_e^{(v_C)_i}(Z_{0,i}).
\end{aligned}
\end{equation}
If \((v_C)_i=0\), we use the convention \(\he_e^0(Z_{0,i})=Z_{0,i}^e\).

The repeated-endpoint identity in Lemma~\ref{lem:joint-Wick-preliminaries}, \eqref{eq:repeated-endpoint-Wick}, identifies this matched Hermite polynomial as
\[
\begin{aligned}
    \he_e^{(v_C)_i}(Z_{0,i})
    &=
    \wick{Z_{0,i}^e}\\
    &=
    \wick{
        \prod_{\ell=1}^e
        \left\langle C_{i,:}^{\top},g_j\right\rangle
    }\\
    &=
    [\mathsf W_{0,0,e}]_{ij}.
\end{aligned}
\]
Substituting this identity into \eqref{eq:FB-Hermite-matched-variance-step}, we obtain
\[
\begin{aligned}
    \he_k^{\tau_i}(Z_{0,i})
    =
    \sum_{\substack{e,p\ge0\\e+2p=k}}
        \frac{k!}{e!\,2^p p!}
        \bigl((v_C)_i^2-\tau_i^2\bigr)^p
        [\mathsf W_{0,0,e}]_{ij}.
\end{aligned}
\]

Substituting into \eqref{eq:FB-entry-before-Wick-expansion}, we obtain
\begin{align*}
    [F_B^{(L,\tau)}]_{ij}
    &=
    \sum_{k=0}^L
        c_k^{\tau_i}
        \sum_{\substack{e,p\ge0\\e+2p=k}}
            \frac{k!}{e!\,2^p p!}
            \bigl((v_C)_i^2-\tau_i^2\bigr)^p
            [\mathsf W_{0,0,e}]_{ij}\\
    &=
    \sum_{\substack{e,p\ge0\\e+2p\le L}}
        c_{e+2p}^{\tau_i}
        \frac{(e+2p)!}{e!\,2^p p!}
        \bigl((v_C)_i^2-\tau_i^2\bigr)^p
        [\mathsf W_{0,0,e}]_{ij}\\
    &=
    \sum_{e=0}^L
        \left[
            \sum_{p=0}^{\lfloor(L-e)/2\rfloor}
                c_{e+2p}^{\tau_i}
                \frac{(e+2p)!}{e!\,2^p p!}
                \bigl((v_C)_i^2-\tau_i^2\bigr)^p
        \right]
        [\mathsf W_{0,0,e}]_{ij}.
\end{align*}
The indices have the same interpretation as in the \(F_1\) expansion.  Since \(F_B^{(L,\tau)}\) contains only the \(C\)-Gaussian component, the spike count and the numbers of \(A\)- and \(B\)-endpoints are all zero:
\[
    a=r=b=0.
\]
Thus, \(e\) is the total uncontracted Wick degree, \(p\) is the number of contracted pairs, and
\[
    k=e+2p.
\]
For fixed \(e\), the Wick factor \([\mathsf W_{0,0,e}]_{ij}\) is shared across all \(p\). Therefore, just as for \(F_1^{(L,\tau)}\), we collect all values of \(p\) that produce the same Wick factor.

By the definition of \(\boldsymbol\psi_{a,r}^{[v]}\), with \(a=0\), \(r=e\), and \(v=v_C\),
\[
\begin{aligned}
    \bigl(\boldsymbol\psi_{0,e}^{[v_C]}\bigr)_i
    =
    \sum_{p=0}^{\lfloor(L-e)/2\rfloor}
        c_{e+2p}^{\tau_i}
        \frac{(e+2p)!}{e!\,2^p p!}
        \bigl((v_C)_i^2-\tau_i^2\bigr)^p.
\end{aligned}
\]
Consequently,
\[
    [F_B^{(L,\tau)}]_{ij}
    =
    \sum_{e=0}^L
        \bigl(\boldsymbol\psi_{0,e}^{[v_C]}\bigr)_i
        [\mathsf W_{0,0,e}]_{ij}.
\]
Since this holds for every \(i\) and \(j\), we conclude that
\[
    F_B^{(L,\tau)}
    =
    \sum_{e=0}^L
        \operatorname{Diag}\!\left(
            \boldsymbol\psi_{0,e}^{[v_C]}
        \right)
        \mathsf W_{0,0,e}.
\]

To subtract the two expansions, recall that \(a\) counts spike factors, and \(r\), \(b\), and \(e\) count endpoints coming from \(P_B\), \(Q_B\), and \(U\), respectively. The expansion of \(F_B^{(L,\tau)}\) contains only \(U\), and hence only \(C\)-endpoints.  Within the expansion \eqref{eq:F1-full-Wick-expansion}, the corresponding pure \(C\)-terms are precisely those with
\[
    a=r=b=0.
\]
Using  \(P_S^{\circ0}=\mathbf1_m\mathbf1_n^\top\), the coefficient of \(\mathsf W_{0,0,e}\) in \eqref{eq:F1-full-Wick-expansion} is \(\boldsymbol\psi_{0,e}^{[v_{\mathrm{tot}}]}\), and the complete pure \(C\)-contribution to \(F_1^{(L,\tau)}\) is
\begin{equation*}
    \sum_{e=0}^L
        \operatorname{Diag}\!\left(
            \boldsymbol\psi_{0,e}^{[v_{\mathrm{tot}}]}
        \right)
        \mathsf W_{0,0,e}.
\end{equation*}
The reference has the exact expansion \eqref{eq:FB-Wick-expansion}:
\[
    F_B^{(L,\tau)}
    =
    \sum_{e=0}^L
        \operatorname{Diag}\!\left(
            \boldsymbol\psi_{0,e}^{[v_C]}
        \right)
        \mathsf W_{0,0,e}.
\]
Subtracting \(F_B^{(L,\tau)}\) from the pure \(C\)-part of \(F_1^{(L,\tau)}\) gives
\begin{equation}
\label{eq:pure-C-coefficient-difference}
    \sum_{e=0}^L
        \operatorname{Diag}\!\left(
            \boldsymbol\psi_{0,e}^{[v_{\mathrm{tot}}]}
            -\boldsymbol\psi_{0,e}^{[v_C]}
        \right)
        \mathsf W_{0,0,e}.
\end{equation}

We separate the \(e=0\) term from the terms with \(e\ge1\).  Since
\[
    \mathsf W_{0,0,0}
    =\mathbf1_m\mathbf1_n^\top,
\]
the \(e=0\) term in \eqref{eq:pure-C-coefficient-difference} is
\begin{equation}
\label{eq:constant-variance-profile-difference}
    \operatorname{Diag}\!\left(
        \boldsymbol\psi_{0,0}^{[v_{\mathrm{tot}}]}
        -\boldsymbol\psi_{0,0}^{[v_C]}
    \right)
    \mathbf1_m\mathbf1_n^\top.
\end{equation}
This is the constant-column term in \(\mathcal P_L(P_S,P_B)\).  The remaining terms in \eqref{eq:pure-C-coefficient-difference} are
\begin{equation*}
    \sum_{e=1}^L
        \operatorname{Diag}\!\left(
            \boldsymbol\psi_{0,e}^{[v_{\mathrm{tot}}]}
            -\boldsymbol\psi_{0,e}^{[v_C]}
        \right)
        \mathsf W_{0,0,e},
\end{equation*}
which is the third sum in \eqref{eq:explicit-Wick-remainder}.

After removing the pure \(C\)-terms from \eqref{eq:F1-full-Wick-expansion}, every remaining term satisfies
\begin{equation}
\label{eq:non-pure-C-index-condition}
    a+r+b\ge1.
\end{equation}
We partition the remaining terms according to whether they contain endpoints from \(Q_B\) or \(U\).

First consider the terms with
\[
    b=e=0.
\]
In view of \eqref{eq:non-pure-C-index-condition}, these indices necessarily satisfy \(a+r\ge1\).  Moreover, their total Wick degree is \(r\), and
\[
    \binom{r}{r,0,0}=1,
    \qquad
    \mathsf W_{r,0,0}
    =\wick{P_B^{\circ r}}.
\]
Their complete contribution is therefore
\begin{equation}
\label{eq:F1-positive-retained-Wick-terms}
    \sum_{\substack{a,r\ge0\\1\le a+r\le L}}
        \operatorname{Diag}\!\left(
            \boldsymbol\psi_{a,r}^{[v_{\mathrm{tot}}]}
        \right)
        \left(
            P_S^{\circ a}\circ
            \bigl(\wick{P_B^{\circ r}}\bigr)
        \right).
\end{equation}
Combining this expression with the constant-column term \eqref{eq:constant-variance-profile-difference} gives exactly \(\mathcal P_L(P_S,P_B)\) as defined in \eqref{eq:active-polynomial-hierarchy}.

It remains to consider the terms for which \(b+e\ge1\).  There are two cases.  First, if \(b\ge1\), then the term contains at least one endpoint from \(Q_B\).  The complete contribution of these terms is
\begin{equation}
\label{eq:Wick-remainder-case-B}
    \sum_{\substack{a,r,b,e\ge0\\
                     a+r+b+e\le L\\b\ge1}}
        \binom{r+b+e}{r,b,e}
        \operatorname{Diag}\!\left(
            \boldsymbol\psi_{a,r+b+e}^{[v_{\mathrm{tot}}]}
        \right)
        \left(
            P_S^{\circ a}\circ\mathsf W_{r,b,e}
        \right),
\end{equation}
which is the first sum in \eqref{eq:explicit-Wick-remainder}.

Second, suppose that \(b=0\).  Since \(b+e\ge1\), we must have \(e\ge1\). Since the pure \(C\)-terms have already been removed, \eqref{eq:non-pure-C-index-condition} gives \(a+r\ge1\).  Thus, these terms contain at least one \(C\)-endpoint and also at least one spike factor or \(A\)-endpoint.  Their multinomial coefficient satisfies
\[
    \binom{r+e}{r,0,e}
    =\binom{r+e}{r,e},
\]
so their complete contribution is
\begin{equation}
\label{eq:Wick-remainder-case-mixed-C}
    \sum_{\substack{a,r,e\ge0\\
                     a+r+e\le L\\e\ge1,\ a+r\ge1}}
        \binom{r+e}{r,e}
        \operatorname{Diag}\!\left(
            \boldsymbol\psi_{a,r+e}^{[v_{\mathrm{tot}}]}
        \right)
        \left(
            P_S^{\circ a}\circ\mathsf W_{r,0,e}
        \right),
\end{equation}
which is the second sum in \eqref{eq:explicit-Wick-remainder}.

This partition includes every term exactly once. We first subtracted all terms with \(a=r=b=0\), which are exactly the terms occurring in the same Wick basis as \(F_B^{(L,\tau)}\).  Every remaining term satisfies \(a+r+b\ge1\).  Such a term either has \(b=e=0\), and therefore belongs to \(\mathcal P_L(P_S,P_B)\), or it has \(b+e\ge1\).  In the latter case, either \(b\ge1\), giving \eqref{eq:Wick-remainder-case-B}, or \(b=0\) and \(e\ge1\), giving \eqref{eq:Wick-remainder-case-mixed-C}.  Hence every term from the two exact expansions has been included exactly once.  Combining \eqref{eq:constant-variance-profile-difference}, \eqref{eq:F1-positive-retained-Wick-terms}, and the three remainder sums proves \eqref{eq:exact-hierarchy-plus-remainder} and \eqref{eq:explicit-Wick-remainder}.
\end{proof}

\subsubsection{High-Probability Event}
The next lemma collects bounds on the Gaussian coefficient matrices and the spike entries. These bounds hold on an event determined by the variables already fixed in the conditioning, so they can be used in the conditional moment estimates that follow.
\begin{lemma}[High-probability bounds]
\label{lem:hierarchy-gradient-size-bounds}
Under \textnormal{(H1)}--\textnormal{(H4)}, there is an \(\mathscr F_{\mathrm{fix}}\)-measurable event \(\mathcal E_n\) of probability \(1-o(1)\) such that, on \(\mathcal E_n\), there exist an integer \(R \le 2\) and vectors \(u_1,\ldots,u_R\in\R^m\) and \(\xi_1,\ldots,\xi_R\in\R^d\) for which
\begin{equation}
\label{eq:hierarchy-ABC-bounds}
\begin{gathered}
    \operatorname{rank}(A)\le R,\qquad
    A=\sum_{t=1}^R u_t\xi_t^\top,\qquad
    \|\xi_t\|_2=1,\qquad
    \max_{t\le R}\|u_t\|_\infty
         \le n^{-\chi+o(1)},\\
    \|A\|_{2,\infty}\le n^{-\chi+o(1)},\qquad
    \|B\|_2\le n^{-\chi+o(1)},\\
    \|B\|_{2,\infty}
        \le\eta\gamma_m n^{o(1)}
        =n^{-\kappa-2\nu+o(1)},\qquad
    \|C\|_2=O(1),
\end{gathered}
\end{equation}
and
\begin{equation}
\label{eq:hierarchy-spike-entry-bound}
    \|P_S\|_{\max}\le n^{-\kappa+o(1)}.
\end{equation}
Moreover,
\begin{equation}
\label{eq:hierarchy-beta-bound}
    \bigl\|\operatorname{Diag}(BC^\top)\bigr\|_\infty
    \le |\rho|n^{-\kappa-2\nu+o(1)}.
\end{equation}
\end{lemma}

\begin{proof}
Item~1 of Lemma \ref{lem:linear_residual_size_bounds} gives
\[
    \|B\|_2\le n^{-\chi+o(1)},
\]
and item~2 gives
\[
    \|C\|_2=O(1).
\]
Item~3 gives an integer \(R \le 2\) and a normalized decomposition
\[
    A=\sum_{t=1}^R u_t\xi_t^\top,
    \qquad
    \|\xi_t\|_2=1,
    \qquad
    \max_{t\le R}\|u_t\|_\infty
        \le n^{-\chi+o(1)}.
\]
The same item also gives
\[
    \operatorname{rank}(A)\le R,
    \qquad
    \|A\|_{2,\infty}\le n^{-\chi+o(1)}.
\]
Finally, item~5 gives
\[
    \|P_S\|_{\max}\le n^{-\kappa+o(1)}.
\]

We now derive the two sharper rowwise estimates involving \(B\). They control the contribution of the residual gradient to the conditional variance profile. From the definition of \(E\) in \eqref{eq:hierarchy-gradient-decomposition}, the \(i\)-th row of \(B\) is
\begin{equation}
\label{eq:hierarchy-B-row-identity}
    B_{i,:}
    =
    \frac{\eta\gamma_m(a_{\mathrm{out}})_i}{n}
    \bigl(
        r_{\mathrm{tr}}
        \circ
        [\sigma'_\perp(XW_0^\top)]_{:,i}
    \bigr)^\top
    X_B\Sigma_B^{1/2}.
\end{equation}
Since \(\sigma'\) is bounded, there is a constant \(C_{\sigma'}<\infty\), independent of \(i\) and \(n\), such that
\[
    \max_{i\le m}
    \bigl\|[\sigma'_\perp(XW_0^\top)]_{:,i}\bigr\|_2
    \le C_{\sigma'}\sqrt n.
\]
Using the preliminary bound \(\|r_{\mathrm{tr}}\|_\infty\le n^{o(1)}\), we therefore have, uniformly in \(i\),
\[
\begin{aligned}
    \bigl\|
        r_{\mathrm{tr}}
        \circ[\sigma'_\perp(XW_0^\top)]_{:,i}
    \bigr\|_2
    &\le
    \|r_{\mathrm{tr}}\|_\infty
    \bigl\|[\sigma'_\perp(XW_0^\top)]_{:,i}\bigr\|_2 \\
    &\le n^{1/2+o(1)}.
\end{aligned}
\]
Likewise, the preliminary bounds \(\|X_B\|_2\le n^{1/2+o(1)}\) and \(\|\Sigma_B^{1/2}\|_2=O(1)\) imply
\[
\begin{aligned}
    \|X_B\Sigma_B^{1/2}\|_2
    &\le
    \|X_B\|_2\|\Sigma_B^{1/2}\|_2 \\
    &\le n^{1/2+o(1)}.
\end{aligned}
\]
Since \(|(a_{\mathrm{out}})_i|=1\), the row identity \eqref{eq:hierarchy-B-row-identity}, Cauchy--Schwarz, and the two preceding estimates give, for every \(i\),
\[
\begin{aligned}
    \|B_{i,:}\|_2
    &\le
    \frac{\eta\gamma_m}{n}
    \bigl\|
        r_{\mathrm{tr}}
        \circ[\sigma'_\perp(XW_0^\top)]_{:,i}
    \bigr\|_2
    \|X_B\Sigma_B^{1/2}\|_2 \\
    &\le
    \frac{\eta\gamma_m}{n}
    n^{1/2+o(1)}n^{1/2+o(1)} \\
    &=\eta\gamma_m n^{o(1)}.
\end{aligned}
\]
Taking the maximum over \(i\) and using \(\eta\gamma_m=n^{-\kappa-2\nu+o(1)}\), we conclude that
\[
\begin{aligned}
    \|B\|_{2,\infty}
    &=\max_{i\le m}\|B_{i,:}\|_2 \\
    &\le \eta\gamma_m n^{o(1)} \\
    &=n^{-\kappa-2\nu+o(1)}.
\end{aligned}
\]

Finally,
\[
\begin{aligned}
    \left|\bigl[\operatorname{Diag}(BC^\top)\bigr]_i\right|
    &\le\|B_{i,:}\|_2\|C_{i,:}\|_2\\
    &\le \|B\|_{2,\infty}\|C_{i,:}\|_2\\
    &\le n^{-\kappa-2\nu+o(1)}\|C_{i,:}\|_2.
\end{aligned}
\]
Since \(C_{i,:}=\rho w_i^{(0)\top}\Sigma_B^{1/2}\) has norm \(O(|\rho|)\), this proves \eqref{eq:hierarchy-beta-bound}.
\end{proof}

\bigskip

We work on \(\mathcal E_n\) throughout the remaining estimates. The feature entries to be compared are
\[
    [F_B^{(L,\tau)}]_{ij}
    =\sigma_L^{\tau_i}(U_{ij}),
    \qquad
    [F_1^{(L,\tau)}]_{ij}
    =\sigma_L^{\tau_i}
       \bigl(
           U_{ij}
           +P_{ij}
           +(Q_B)_{ij}
       \bigr).
\]

The next bounds describe the size of each Gaussian component and the covariance profiles obtained by collecting its contributions across rows.
\begin{lemma}[Conditional variance and covariance bounds]
\label{lem:hierarchy-conditional-variance-bounds}
Uniformly over \(i\le m\) and \(j\le n\), conditional on \(\mathscr F_{\mathrm{fix}}\), the variables \((P_B)_{ij}\), \((Q_B)_{ij}\), and \(U_{ij}\) are centered and jointly Gaussian.  Their variances satisfy
\begin{equation}
\label{eq:hierarchy-individual-variance-bounds}
\begin{aligned}
    \operatorname{Var}\bigl((P_B)_{ij}\mid
        \mathscr F_{\mathrm{fix}}\bigr)
        &\le n^{-2\chi+o(1)},\\
    \operatorname{Var}\bigl((Q_B)_{ij}\mid
        \mathscr F_{\mathrm{fix}}\bigr)
        &\le n^{-2\kappa-4\nu+o(1)},\\
    \operatorname{Var}\bigl(U_{ij}\mid
        \mathscr F_{\mathrm{fix}}\bigr)
        &=O(1),\\
    \operatorname{Var}\bigl(
        (P_B)_{ij}+(Q_B)_{ij}+U_{ij}
        \mid\mathscr F_{\mathrm{fix}}\bigr)
        &=O(1).
\end{aligned}
\end{equation}
The conditional variance of the post-update Gaussian part differs from that of the pre-update Gaussian part by at most
\begin{equation}
\label{eq:hierarchy-variance-difference}
\begin{aligned}
    \Big|
        &\operatorname{Var}\bigl(
            (P_B)_{ij}+(Q_B)_{ij}+U_{ij}
            \mid\mathscr F_{\mathrm{fix}}\bigr)
        -\operatorname{Var}\bigl(
            U_{ij}\mid\mathscr F_{\mathrm{fix}}\bigr)
    \Big|
    \le n^{-\chi+o(1)}.
\end{aligned}
\end{equation}
Finally, the variance and covariance profiles satisfy
\begin{equation}
\label{eq:hierarchy-aggregate-variance-bounds}
\begin{aligned}
    \left(
        \sum_{i=1}^m
        \operatorname{Cov}\bigl(
            (P_B)_{ij},U_{ij}\mid
            \mathscr F_{\mathrm{fix}}
        \bigr)^2
    \right)^{1/2}
        &\le n^{-\chi+o(1)},\\
    \left(
        \sum_{i=1}^m
        \operatorname{Cov}\bigl(
            (P_B)_{ij},(Q_B)_{ij}\mid
            \mathscr F_{\mathrm{fix}}
        \bigr)^2
    \right)^{1/2}
        &\le n^{-2\chi+o(1)},\\
    \left(
        \sum_{i=1}^m
        \operatorname{Var}\bigl(
            (P_B)_{ij}\mid\mathscr F_{\mathrm{fix}}
        \bigr)^2
    \right)^{1/2}
        &\le n^{1/2-2\chi+o(1)},\\
    \left(
        \sum_{i=1}^m
        \operatorname{Var}\bigl(
            (Q_B)_{ij}\mid\mathscr F_{\mathrm{fix}}
        \bigr)^2
    \right)^{1/2}
        &\le n^{1/2-2\kappa-4\nu+o(1)},\\
    \left(
        \sum_{i=1}^m
        \operatorname{Cov}\bigl(
            (Q_B)_{ij},U_{ij}\mid
            \mathscr F_{\mathrm{fix}}
        \bigr)^2
    \right)^{1/2}
        &\le |\rho|n^{1/2-\kappa-2\nu+o(1)}.
\end{aligned}
\end{equation}
\end{lemma}

\begin{proof}
Conditional on \(\mathscr F_{\mathrm{fix}}\),
\[
    (P_B)_{ij}=A_{i,:}g_j,\qquad
    (Q_B)_{ij}=B_{i,:}g_j,\qquad
    U_{ij}=C_{i,:}g_j.
\]
Because \(g_j\sim N(0,I_d)\), these variables are centered and jointly Gaussian, with
\[
\begin{aligned}
    \operatorname{Var}\bigl((P_B)_{ij}\mid
        \mathscr F_{\mathrm{fix}}\bigr)
        &=\|A_{i,:}\|_2^2,\\
    \operatorname{Var}\bigl((Q_B)_{ij}\mid
        \mathscr F_{\mathrm{fix}}\bigr)
        &=\|B_{i,:}\|_2^2,\\
    \operatorname{Var}\bigl(U_{ij}\mid
        \mathscr F_{\mathrm{fix}}\bigr)
        &=\|C_{i,:}\|_2^2,
\end{aligned}
\]
and the corresponding conditional covariances are the row inner products \(\langle A_{i,:},B_{i,:}\rangle\), \(\langle A_{i,:},C_{i,:}\rangle\), and \(\langle B_{i,:},C_{i,:}\rangle\).

Lemma \ref{lem:hierarchy-gradient-size-bounds} gives
\[
    \|A_{i,:}\|_2\le n^{-\chi+o(1)},\qquad
    \|B_{i,:}\|_2\le n^{-\kappa-2\nu+o(1)}
        \le n^{-\chi+o(1)},\qquad
    \|C_{i,:}\|_2=O(1),
\]
uniformly in \(i\), where the middle inequality uses \(\nu\ge0\). Squaring these estimates proves the first three bounds in \eqref{eq:hierarchy-individual-variance-bounds}. For the fourth,
\[
\begin{aligned}
    \operatorname{Var}\bigl(
        (P_B)_{ij}+(Q_B)_{ij}+U_{ij}
        \mid\mathscr F_{\mathrm{fix}}\bigr) &= \|A_{i,:}+B_{i,:}+C_{i,:}\|_2^2\\
    &\le
    \bigl(
        \|A_{i,:}\|_2+\|B_{i,:}\|_2+\|C_{i,:}\|_2
    \bigr)^2 \\
    &=O(1).
\end{aligned}
\]

Using the same conditional variance identities, the difference in \eqref{eq:hierarchy-variance-difference} is
\[
\begin{aligned}
    &\operatorname{Var}\bigl(
        (P_B)_{ij}+(Q_B)_{ij}+U_{ij}
        \mid\mathscr F_{\mathrm{fix}}\bigr)
    -\operatorname{Var}\bigl(
        U_{ij}\mid\mathscr F_{\mathrm{fix}}\bigr)\\
    &\qquad=
    \|A_{i,:}+B_{i,:}+C_{i,:}\|_2^2-\|C_{i,:}\|_2^2\\
    &\qquad=
    2\langle C_{i,:},A_{i,:}+B_{i,:}\rangle
    +\|A_{i,:}+B_{i,:}\|_2^2.
\end{aligned}
\]
Its absolute value is at most
\[
\begin{aligned}
    2\|C_{i,:}\|_2
        \bigl(\|A_{i,:}\|_2+\|B_{i,:}\|_2\bigr)
    +\bigl(\|A_{i,:}\|_2+\|B_{i,:}\|_2\bigr)^2
    &\le
    O(1)\bigl(
        n^{-\chi+o(1)}+n^{-\kappa-2\nu+o(1)}
    \bigr)\\
    &\quad+
    \bigl(
        n^{-\chi+o(1)}+n^{-\kappa-2\nu+o(1)}
    \bigr)^2\\
    &\le n^{-\chi+o(1)}+n^{-2\chi+o(1)}\\
    &\le n^{-\chi+o(1)},
\end{aligned}
\]
which proves \eqref{eq:hierarchy-variance-difference}. This uses \(\kappa+2\nu\ge\chi=\kappa+\nu\).

To bound the profiles across rows, we use \((P_B)_{ij}=A_{i,:}g_j\), \((Q_B)_{ij}=B_{i,:}g_j\), and \(U_{ij}=C_{i,:}g_j\) to obtain
\[
\begin{aligned}
    \operatorname{Cov}\bigl(
        (P_B)_{ij},U_{ij}\mid
        \mathscr F_{\mathrm{fix}}
    \bigr)
        &=\langle A_{i,:},C_{i,:}\rangle,\\
    \operatorname{Cov}\bigl(
        (P_B)_{ij},(Q_B)_{ij}\mid
        \mathscr F_{\mathrm{fix}}
    \bigr)
        &=\langle A_{i,:},B_{i,:}\rangle,\\
    \operatorname{Cov}\bigl(
        (Q_B)_{ij},U_{ij}\mid
        \mathscr F_{\mathrm{fix}}
    \bigr)
        &=\langle B_{i,:},C_{i,:}\rangle.
\end{aligned}
\]
For the first two covariance bounds, the finite-rank decomposition of the retained gradient gives the useful row structure. The relevant conclusions of Lemma \ref{lem:hierarchy-gradient-size-bounds} are
\[
\begin{gathered}
    A=\sum_{t=1}^R u_t\xi_t^\top,\qquad
    R \le 2,\\
    \|\xi_t\|_2=1,\qquad
    \|u_t\|_\infty\le n^{-\chi+o(1)},\qquad
    \|B\|_2\le n^{-\chi+o(1)},\qquad
    \|C\|_2=O(1).
\end{gathered}
\]
It follows that
\[
\begin{aligned}
    \left(
        \sum_{i=1}^m
        \operatorname{Cov}\bigl(
            (P_B)_{ij},U_{ij}\mid
            \mathscr F_{\mathrm{fix}}
        \bigr)^2
    \right)^{1/2}
    &=
    \left\|\operatorname{Diag}(AC^\top)\right\|_2 \\
    &=
    \left\|
        \sum_{t=1}^R u_t\circ(C\xi_t)
    \right\|_2\\
    &\le
    \sum_{t=1}^R
        \|u_t\|_\infty\|C\xi_t\|_2\\
    &\le n^{-\chi+o(1)}.
\end{aligned}
\]
Here the final inequality uses \(R \le 2\), \(\|u_t\|_\infty\le n^{-\chi+o(1)}\), and
\[
    \|C\xi_t\|_2\le\|C\|_2\|\xi_t\|_2=O(1).
\]
Similarly,
\[
\begin{aligned}
    \left(
        \sum_{i=1}^m
        \operatorname{Cov}\bigl(
            (P_B)_{ij},(Q_B)_{ij}\mid
            \mathscr F_{\mathrm{fix}}
        \bigr)^2
    \right)^{1/2}
    &=
    \left\|\operatorname{Diag}(AB^\top)\right\|_2\\
    &=
    \left\|
        \sum_{t=1}^R u_t\circ(B\xi_t)
    \right\|_2\\
    &\le
    \sum_{t=1}^R
        \|u_t\|_\infty\|B\xi_t\|_2\\
    &\le n^{-2\chi+o(1)},
\end{aligned}
\]
where the final inequality uses \(\|B\xi_t\|_2\le\|B\|_2\|\xi_t\|_2 \le n^{-\chi+o(1)}\).

For the two variance bounds, recall that
\[
    \operatorname{Var}\bigl(
        (P_B)_{ij}\mid\mathscr F_{\mathrm{fix}}
    \bigr)
    =\|A_{i,:}\|_2^2,
    \qquad
    \operatorname{Var}\bigl(
        (Q_B)_{ij}\mid\mathscr F_{\mathrm{fix}}
    \bigr)
    =\|B_{i,:}\|_2^2.
\]
Therefore, squaring the variances produces fourth powers of the row norms.  Using \(m\asymp n\) together with \(\|A\|_{2,\infty}\le n^{-\chi+o(1)}\) and \(\|B\|_{2,\infty}\le n^{-\kappa-2\nu+o(1)}\) from Lemma \ref{lem:hierarchy-gradient-size-bounds}, we obtain
\[
\begin{aligned}
    \left(
        \sum_{i=1}^m
        \operatorname{Var}\bigl(
            (P_B)_{ij}\mid\mathscr F_{\mathrm{fix}}
        \bigr)^2
    \right)^{1/2}
    &=
    \left(\sum_{i=1}^m\|A_{i,:}\|_2^4\right)^{1/2}
    \\
    &\le\sqrt m\,\|A\|_{2,\infty}^2\\
    &\le n^{1/2-2\chi+o(1)},
\end{aligned}
\]
and
\[
\begin{aligned}
    \left(
        \sum_{i=1}^m
        \operatorname{Var}\bigl(
            (Q_B)_{ij}\mid\mathscr F_{\mathrm{fix}}
        \bigr)^2
    \right)^{1/2}
    &=
    \left(\sum_{i=1}^m\|B_{i,:}\|_2^4\right)^{1/2}
    \\
    &\le\sqrt m\,\|B\|_{2,\infty}^2\\
    &\le n^{1/2-2\kappa-4\nu+o(1)}.
\end{aligned}
\]
Finally, using \(m\asymp n\) and \(\|\operatorname{Diag}(BC^\top)\|_\infty \le|\rho|n^{-\kappa-2\nu+o(1)}\) from \eqref{eq:hierarchy-beta-bound},
\[
\begin{aligned}
    \left(
        \sum_{i=1}^m
        \operatorname{Cov}\bigl(
            (Q_B)_{ij},U_{ij}\mid
            \mathscr F_{\mathrm{fix}}
        \bigr)^2
    \right)^{1/2}
    &=
    \|\operatorname{Diag}(BC^\top)\|_2
    \\
    &\le\sqrt m\,\|\operatorname{Diag}(BC^\top)\|_\infty\\
    &\le|\rho|n^{1/2-\kappa-2\nu+o(1)}.
\end{aligned}
\]
\end{proof}

\subsubsection{The Wick Remainder}

We next estimate the mixed Wick matrices in the exact remainder. The argument combines the finite-rank structure of the retained gradient with independence of the fresh evaluation columns.
\begin{lemma}[Operator norm of mixed Wick matrices]
\label{lem:mixed-Wick-matrix-bound}
Fix \(r,b,e\ge0\) such that
\[
    r+b+e\le L,\qquad r+b\ge1,\qquad b+e\ge1.
\]
Then, simultaneously over all such triples,
\begin{equation}
\label{eq:mixed-Wick-matrix-bound}
    \|\mathsf W_{r,b,e}(A,B,C;\mathsf G)\|_2
    \le n^{1/2-(r+b)\chi+o(1)}
\end{equation}
with probability \(1-o(1)\).
\end{lemma}

To prove Lemma \ref{lem:mixed-Wick-matrix-bound}, we first factor each column, then bound its covariance and the expected largest squared column norm. These are the two moment estimates needed for the final random-matrix bound. Throughout, we work on the event \(\mathcal E_n\) from Lemma \ref{lem:hierarchy-gradient-size-bounds}, and every expectation is conditional on \(\mathscr F_{\mathrm{fix}}\).

\begin{lemma}[Finite-rank factorization of a mixed Wick column]
\label{lem:mixed-Wick-column-factorization}
Fix \(r,b,e\ge0\) satisfying the conditions of Lemma \ref{lem:mixed-Wick-matrix-bound}. For every evaluation column \(j\), the vector
\[
    w_j
    \coloneqq
    [\mathsf W_{r,b,e}]_{:,j}
\]
admits the exact factorization
\begin{equation}
\label{eq:mixed-Wick-column-factorization-statement}
    w_j
    =
    \sum_{\mathbf t\in[R]^r}
        D_{\mathbf t}y_{\mathbf t,j},
\end{equation}
where
\[
    D_{\mathbf t}
    =
    \operatorname{Diag}\!\left(
        u_{t_1}\circ\cdots\circ u_{t_r}
    \right)
\]
and
\[
    (y_{\mathbf t,j})_i
    =
    \wick{
        \prod_{k=1}^r\langle\xi_{t_k},g_j\rangle
        (B_{i,:}g_j)^b
        (C_{i,:}g_j)^e
    }.
\]
Moreover,
\begin{equation}
\label{eq:mixed-Wick-column-diagonal-bound-statement}
    \|D_{\mathbf t}\|_2
    \le n^{-r\chi+o(1)}.
\end{equation}
The vectors \(w_1,\ldots,w_n\) are centered and identically distributed, and they are independent across \(j\).
\end{lemma}

\begin{proof}
We work on the \(\mathscr F_{\mathrm{fix}}\)-measurable event \(\mathcal E_n\) from Lemma \ref{lem:hierarchy-gradient-size-bounds}.  Conditional on \(\mathscr F_{\mathrm{fix}}\), the matrices \(A\), \(B\), and \(C\) are fixed, and the columns of \(\mathsf W_{r,b,e}\) are independent because they are functions of the independent vectors \(g_1,\ldots,g_n\).  All expectations below are with respect to these Gaussian vectors, conditional on \(\mathscr F_{\mathrm{fix}}\).

By \eqref{eq:mixed-Wick-matrix-definition}, the \((i,j)\)-th entry of the matrix to be bounded is
\begin{equation*}
    [\mathsf W_{r,b,e}]_{ij}
    =
    \wick{
        (A_{i,:}g_j)^r
        (B_{i,:}g_j)^b
        (C_{i,:}g_j)^e
    }.
\end{equation*}
Substitute the normalized finite-rank decomposition of \(A\) from \eqref{eq:hierarchy-ABC-bounds}:
\[
    A=\sum_{t=1}^R u_t\xi_t^\top,
    \qquad
    R \le 2,
    \qquad
    \|\xi_t\|_2=1,
    \qquad
    \max_{t\le R}\|u_t\|_\infty
        \le n^{-\chi+o(1)}.
\]
Therefore,
\begin{equation}
\label{eq:mixed-Wick-A-factorization}
\begin{aligned}
    [\mathsf W_{r,b,e}]_{ij}
    &=
    \wick{
        (A_{i,:}g_j)^r
        (B_{i,:}g_j)^b
        (C_{i,:}g_j)^e
    }\\
    &=
    \wick{
        \left(
            \sum_{t=1}^R
                (u_t)_i\langle\xi_t,g_j\rangle
        \right)^r
        (B_{i,:}g_j)^b
        (C_{i,:}g_j)^e
    }\\
    &=
    \sum_{t_1,\ldots,t_r=1}^R
        \left(
            \prod_{k=1}^r (u_{t_k})_i
        \right)
        \wick{
            \left(
                \prod_{k=1}^r
                    \langle\xi_{t_k},g_j\rangle
            \right)
            (B_{i,:}g_j)^b
            (C_{i,:}g_j)^e
        }.
\end{aligned}
\end{equation}
The second equality substitutes
\[
    A_{i,:}g_j
    =
    \sum_{t=1}^R
        (u_t)_i\langle\xi_t,g_j\rangle.
\]
The third equality follows directly from multilinearity of the joint Wick product, applied once to each of its \(r\) \(A\)-endpoints. The indices \(t_1,\ldots,t_r\) specify which rank-one term of \(A\) is selected at each endpoint. We write these indices as the multi-index \(\mathbf t=(t_1,\ldots,t_r)\in[R]^r\). For each such multi-index, define \(y_{\mathbf t,j}\in\R^m\) entrywise by
\begin{equation}
\label{eq:mixed-Wick-reduced-chaos}
    (y_{\mathbf t,j})_i
    \coloneqq
    \wick{
        \prod_{k=1}^r\langle\xi_{t_k},g_j\rangle
        (B_{i,:}g_j)^b
        (C_{i,:}g_j)^e
    }.
\end{equation}
With this definition, the last line of \eqref{eq:mixed-Wick-A-factorization} becomes
\[
    [\mathsf W_{r,b,e}]_{ij}
    =
    \sum_{\mathbf t\in[R]^r}
        \left(\prod_{k=1}^r(u_{t_k})_i\right)
        (y_{\mathbf t,j})_i.
\]
When \(r=0\), the set \([R]^0\) contains one empty multi-index, the empty product in \eqref{eq:mixed-Wick-A-factorization} equals one, and \eqref{eq:mixed-Wick-reduced-chaos} contains only the \(B\)- and \(C\)-endpoints.

For \(\mathbf t=(t_1,\ldots,t_r)\), define the diagonal matrix
\[
    D_{\mathbf t}
    \coloneqq
    \operatorname{Diag}\!\left(
        u_{t_1}\circ\cdots\circ u_{t_r}
    \right).
\]
When \(r=0\), we use the empty-product convention \(D_{\varnothing}=I_m\). The bound on the vectors \(u_t\) in \eqref{eq:hierarchy-ABC-bounds} gives
\begin{equation*}
\begin{aligned}
    \|D_{\mathbf t}\|_2
    &=
    \|u_{t_1}\circ\cdots\circ u_{t_r}\|_\infty\\
    &\le
    \prod_{k=1}^r\|u_{t_k}\|_\infty
    \\
    &\le n^{-r\chi+o(1)}.
\end{aligned}
\end{equation*}

Now fix an evaluation column \(j\), and write the entire column as
\begin{equation*}
    w_j
    \coloneqq
    [\mathsf W_{r,b,e}]_{:,j}
    =
    \begin{pmatrix}
        [\mathsf W_{r,b,e}]_{1j}\\
        \vdots\\
        [\mathsf W_{r,b,e}]_{mj}
    \end{pmatrix}
    \in\R^m.
\end{equation*}
Equation \eqref{eq:mixed-Wick-A-factorization} then gives the column factorization
\begin{equation}
\label{eq:mixed-Wick-column-A-factorization}
    w_j
    =
    \sum_{\mathbf t\in[R]^r}
        D_{\mathbf t}y_{\mathbf t,j}.
\end{equation}

The factorization extracts the size of the finite-rank coefficients and leaves Gaussian polynomial vectors whose moments we can estimate. We use these moments to bound the operator norm of \(\mathsf W_{r,b,e}\). There are $r+b+e$ linear Gaussian factors in each entry of \(w_j\). Since $r+b+e > 0$, the cross-copy Wick isometry in Lemma~\ref{lem:joint-Wick-preliminaries}, equation~\eqref{eq:cross-copy-Wick-isometry}, applied against the empty Wick product, gives
\[
    \E[(w_j)_i]
    =
    \E\!\left[
        [\mathsf W_{r,b,e}]_{ij}\cdot1
    \right]
    =0.
\]
Thus, \(w_j\) is centered. 

The entries within \(w_j\) share the Gaussian vector \(g_j\). The columns
\[
    w_1,\ldots,w_n
\]
are independent and identically distributed, because \(g_1,\ldots,g_n\) are independent and identically distributed.
\end{proof}

\begin{lemma}[Exact factorization of the column covariance]
\label{lem:mixed-Wick-covariance-factorization}
\mbox{}\par Under the conditions of Lemma \ref{lem:mixed-Wick-matrix-bound}, let
\begin{equation}
\label{eq:mixed-Wick-column-second-moment-definition}
    \Gamma_{r,b,e}
    \coloneqq
    \E[w_j w_j^\top].
\end{equation}
For \(\mathbf t,\mathbf t'\in[R]^r\), define
\[
    M_{\mathbf t,\mathbf t'}
    \coloneqq
    \E\!\left[
        y_{\mathbf t,j}
        y_{\mathbf t',j}^\top
    \right].
\]
Then
\begin{equation}
\label{eq:mixed-Wick-covariance-factorization-statement}
    \Gamma_{r,b,e}
    =
    \sum_{\mathbf t,\mathbf t'\in[R]^r}
        D_{\mathbf t}
        M_{\mathbf t,\mathbf t'}
        D_{\mathbf t'}.
\end{equation}
\end{lemma}

\begin{proof}
By Lemma \ref{lem:mixed-Wick-column-factorization}, the vectors \(w_j\) are centered and have the exact representation \eqref{eq:mixed-Wick-column-factorization-statement}. Since \(w_j\) is centered, \(\Gamma_{r,b,e}\) is also its conditional covariance matrix.  Its \((i,i')\)-th entry is
\begin{equation*}
\begin{aligned}
    [\Gamma_{r,b,e}]_{ii'}
    &=
    \E\!\left[
        (w_j)_i(w_j)_{i'}
    \right]\\
    &=
    \E\!\left[
        [\mathsf W_{r,b,e}]_{ij}
        [\mathsf W_{r,b,e}]_{i'j}
    \right].
\end{aligned}
\end{equation*}
Thus, \(\Gamma_{r,b,e}\) describes the dependence between rows \(i\) and \(i'\) within the same evaluation column. Its operator norm measures how these row correlations can accumulate.

To calculate the second-moment matrix in \eqref{eq:mixed-Wick-column-second-moment-definition}, substitute \eqref{eq:mixed-Wick-column-A-factorization} into both copies of \(w_j\):
\[
\begin{aligned}
    \Gamma_{r,b,e}
    &=
    \E\!\left[
        \left(
            \sum_{\mathbf t\in[R]^r}
                D_{\mathbf t}y_{\mathbf t,j}
        \right)
        \left(
            \sum_{\mathbf t'\in[R]^r}
                D_{\mathbf t'}y_{\mathbf t',j}
        \right)^\top
    \right]\\
    &=
    \sum_{\mathbf t,\mathbf t'\in[R]^r}
        D_{\mathbf t}
        \E\!\left[
            y_{\mathbf t,j}
            y_{\mathbf t',j}^\top
        \right]
        D_{\mathbf t'}.
\end{aligned}
\]
Recall that
\[
    M_{\mathbf t,\mathbf t'}
    \coloneqq
    \E\!\left[
        y_{\mathbf t,j}
        y_{\mathbf t',j}^\top
    \right].
\]
Its \((i,i')\)-th entry is
\[
    [M_{\mathbf t,\mathbf t'}]_{ii'}
    =
    \E\!\left[
        (y_{\mathbf t,j})_i
        (y_{\mathbf t',j})_{i'}
    \right].
\]
We have therefore obtained the exact factorization
\begin{equation*}
    \Gamma_{r,b,e}
    =
    \sum_{\mathbf t,\mathbf t'\in[R]^r}
        D_{\mathbf t}
        M_{\mathbf t,\mathbf t'}
        D_{\mathbf t'}.
\end{equation*}
\end{proof}

The next lemma bounds the covariance matrices left after extracting the finite-rank coefficients. Wick pairings express each such matrix through Gram matrices and diagonal multipliers, whose operator norms are already controlled.
\begin{lemma}[Covariance of the reduced mixed Wick columns]
\label{lem:mixed-Wick-reduced-covariance}
Under the conditions of Lemma \ref{lem:mixed-Wick-matrix-bound}, for every \(\mathbf t,\mathbf t'\in[R]^r\),
\begin{equation}
\label{eq:mixed-Wick-reduced-covariance-statement}
    \|M_{\mathbf t,\mathbf t'}\|_2
    \le
    L!\,\|B\|_2^{2b}\|C\|_2^{2e}
    \le
    n^{-2b\chi+o(1)}.
\end{equation}
\end{lemma}

\begin{proof}
Set \(s=r+b+e\), and fix \(\mathbf t,\mathbf t'\in[R]^r\).  For row \(i\), the endpoint list defining \((y_{\mathbf t,j})_i\) consists of
\[
    \xi_{t_1},\ldots,\xi_{t_r},
    \quad
    \underbrace{B_{i,:}^\top,\ldots,B_{i,:}^\top}_{b\text{ copies}},
    \quad
    \underbrace{C_{i,:}^\top,\ldots,C_{i,:}^\top}_{e\text{ copies}}.
\]
The corresponding list defining \((y_{\mathbf t',j})_{i'}\) has the same form, with \(\mathbf t'\) and row \(i'\).  Both lists have length \(s\). The cross-copy Wick isometry in Lemma~\ref{lem:joint-Wick-preliminaries}, equation~\eqref{eq:cross-copy-Wick-isometry}, gives
\begin{equation}
\label{eq:mixed-Wick-pairing-expansion}
    [M_{\mathbf t,\mathbf t'}]_{ii'}
    =
    \sum_{\pi\in\mathfrak S_s}
        \prod_{k=1}^s
        \left\langle
            x_{i,k}^{\mathbf t},
            x_{i',\pi(k)}^{\mathbf t'}
        \right\rangle,
\end{equation}
where \((x_{i,1}^{\mathbf t},\ldots,x_{i,s}^{\mathbf t})\) denotes the first endpoint list above.  Thus, every factor in \eqref{eq:mixed-Wick-pairing-expansion} joins one endpoint from the first Wick product to one endpoint from the second.

Fix \(\pi\in\mathfrak S_s\), and consider the matrix whose \((i,i')\)-th entry is the corresponding summand in \eqref{eq:mixed-Wick-pairing-expansion}.  Each pairing in this summand has one of the following forms.
\begin{enumerate}
    \item A pairing of \(\xi_t\) with \(\xi_{t'}\) contributes
    \[
        \langle\xi_t,\xi_{t'}\rangle.
    \]
    Since \(\|\xi_t\|_2=\|\xi_{t'}\|_2=1\),
    \[
        |\langle\xi_t,\xi_{t'}\rangle|\le1.
    \]

    \item A pairing of \(B_{i,:}^\top\) or \(C_{i,:}^\top\) with \(B_{i',:}^\top\) or \(C_{i',:}^\top\) contributes one of
    \[
        (BB^\top)_{ii'},\qquad
        (BC^\top)_{ii'},\qquad
        (CB^\top)_{ii'},\qquad
        (CC^\top)_{ii'}.
    \]

    \item A pairing of \(B_{i,:}^\top\) or \(C_{i,:}^\top\) with \(\xi_{t'}\) contributes one of
    \[
        (B\xi_{t'})_i,\qquad (C\xi_{t'})_i.
    \]
    Similarly, a pairing of \(\xi_t\) with \(B_{i',:}^\top\) or \(C_{i',:}^\top\) contributes one of
    \[
        (B\xi_t)_{i'},\qquad (C\xi_t)_{i'}.
    \]
\end{enumerate}

Suppose first that at least one pairing is between a \(B\)- or \(C\)-endpoint from the first Wick product and a \(B\)- or \(C\)-endpoint from the second.  This pairing gives one of the four cross-Gram matrices
\[
    BB^\top,\qquad BC^\top,\qquad
    CB^\top,\qquad CC^\top.
\]
Every additional pairing of the same type contributes another cross-Gram matrix. These matrices are multiplied together through a Hadamard product. A factor depending only on \(i\), such as \((B\xi_t)_i\), acts by left multiplication with \(\operatorname{Diag}(B\xi_t)\).  A factor depending only on \(i'\), such as \((C\xi_t)_{i'}\), acts by right multiplication with \(\operatorname{Diag}(C\xi_t)\).

The matrix contributed by this permutation is a Hadamard product of factors of the following forms:
\[
    \langle\xi_t,\xi_{t'}\rangle
        \mathbf1_m\mathbf1_m^\top,
\]
\[
    BB^\top,\qquad BC^\top,\qquad
    CB^\top,\qquad CC^\top,
\]
\[
    (B\xi_t)\mathbf1_m^\top,\qquad
    (C\xi_t)\mathbf1_m^\top,
\]
and
\[
    \mathbf1_m(B\xi_t)^\top,\qquad
    \mathbf1_m(C\xi_t)^\top.
\]
Because the Hadamard product is associative and commutative, we may collect the factors according to their dependence on \(i\) and \(i'\).  Let \(\theta\) be the product of all scalars \(\langle\xi_t,\xi_{t'}\rangle\).  Let \(f\) be the entrywise product of all vectors \(B\xi_t\) and \(C\xi_t\) arising from factors that depend only on \(i\), and let \(g\) be the corresponding entrywise product of the factors that depend only on \(i'\).  Finally, let \(H\) be the Hadamard product of all factors among
\[
    BB^\top,\qquad BC^\top,\qquad
    CB^\top,\qquad CC^\top.
\]
We use the value \(\mathbf1_m\) when the product defining \(f\) or \(g\) is empty, and we set
\[
    H=\mathbf1_m\mathbf1_m^\top
\]
when the cross-Gram product is empty.

The matrix contributed by \(\pi\) is therefore
\begin{equation}
\label{eq:mixed-Wick-pairing-matrix-factorization}
    \theta
    \bigl(f\mathbf1_m^\top\bigr)
    \circ H
    \circ\bigl(\mathbf1_mg^\top\bigr)
    =
    \theta\operatorname{Diag}(f)
        H
        \operatorname{Diag}(g).
\end{equation}

The norm bound depends on whether a cross-Gram factor is present.

\paragraph*{Case 1: A cross-Gram factor is present.}
In this case, \(H\) contains at least one factor among
\[
    BB^\top,\qquad BC^\top,\qquad
    CB^\top,\qquad CC^\top.
\]
For the first such factor,
\[
\begin{aligned}
    \|BB^\top\|_2&\le\|B\|_2^2,\\
    \|BC^\top\|_2&\le\|B\|_2\|C\|_2,\\
    \|CB^\top\|_2&\le\|C\|_2\|B\|_2,\\
    \|CC^\top\|_2&\le\|C\|_2^2.
\end{aligned}
\]
Lemma \ref{lem:cross_gram_hadamard} applied successively to the remaining cross-Gram factors shows that every additional \(BB^\top\) contributes at most \(\|B\|_2^2\), every additional \(BC^\top\) or \(CB^\top\) contributes at most \(\|B\|_2\|C\|_2\), and every additional \(CC^\top\) contributes at most \(\|C\|_2^2\).

For the diagonal multipliers, the normalization \(\|\xi_t\|_2=1\) gives
\[
\begin{aligned}
    \|\operatorname{Diag}(B\xi_t)\|_2
        &=\|B\xi_t\|_\infty
          \le\|B\|_2,\\
    \|\operatorname{Diag}(C\xi_t)\|_2
        &=\|C\xi_t\|_\infty
          \le\|C\|_2.
\end{aligned}
\]
Moreover, \(|\theta|\le1\). Since \(f\) is the entrywise product of all \(B\xi_t\) and \(C\xi_t\) factors depending only on \(i\),
\[
\begin{aligned}
    \|\operatorname{Diag}(f)\|_2
    &=\|f\|_\infty\\
    &\le
    \prod_{\substack{B\xi_t\text{ is a}\\\text{factor of }f}}
        \|B\xi_t\|_\infty
    \prod_{\substack{C\xi_t\text{ is a}\\\text{factor of }f}}
        \|C\xi_t\|_\infty\\
    &\le
    \prod_{\substack{B\xi_t\text{ is a}\\\text{factor of }f}}
        \|B\|_2
    \prod_{\substack{C\xi_t\text{ is a}\\\text{factor of }f}}
        \|C\|_2.
\end{aligned}
\]
The same argument gives
\[
\begin{aligned}
    \|\operatorname{Diag}(g)\|_2
    &=\|g\|_\infty\\
    &\le
    \prod_{\substack{B\xi_t\text{ is a}\\\text{factor of }g}}
        \|B\|_2
    \prod_{\substack{C\xi_t\text{ is a}\\\text{factor of }g}}
        \|C\|_2.
\end{aligned}
\]
When either entrywise product is empty, the corresponding vector is \(\mathbf1_m\), and its diagonal matrix has operator norm one.

Multiplying these bounds yields
\[
\begin{aligned}
    \left\|
        \theta\operatorname{Diag}(f)
        H
        \operatorname{Diag}(g)
    \right\|_2
    &\le
    |\theta|\,
    \|\operatorname{Diag}(f)\|_2
    \|H\|_2
    \|\operatorname{Diag}(g)\|_2\\
    &\le
    \|B\|_2^{2b}\|C\|_2^{2e}.
\end{aligned}
\]

Every \(B\)-endpoint appears exactly once, either in a cross-Gram factor or in a diagonal multiplier, as does every \(C\)-endpoint. The two Wick products contain altogether \(2b\) \(B\)-endpoints and \(2e\) \(C\)-endpoints.

\paragraph*{Case 2: The cross-Gram product is empty.}
In this case,
\[
    H=\mathbf1_m\mathbf1_m^\top,
\]
and \eqref{eq:mixed-Wick-pairing-matrix-factorization} becomes
\[
    \theta\operatorname{Diag}(f)
    \mathbf1_m\mathbf1_m^\top
    \operatorname{Diag}(g)
    =
    \theta fg^\top.
\]
Thus, the matrix contributed by \(\pi\) has rank at most one.

Every \(B\)- and \(C\)-endpoint from the first Wick product is paired with a \(\xi_t\)-endpoint from the second Wick product.  Therefore, for some unit vectors
\[
    \zeta_1,\ldots,\zeta_b,
    \qquad
    \omega_1,\ldots,\omega_e
\]
chosen from \(\{\xi_1,\ldots,\xi_R\}\), we have
\[
    f
    =
    (B\zeta_1)\circ\cdots\circ(B\zeta_b)
    \circ
    (C\omega_1)\circ\cdots\circ(C\omega_e).
\]
Similarly, for some unit vectors
\[
    \zeta_1',\ldots,\zeta_b',
    \qquad
    \omega_1',\ldots,\omega_e',
\]
we have
\[
    g
    =
    (B\zeta_1')\circ\cdots\circ(B\zeta_b')
    \circ
    (C\omega_1')\circ\cdots\circ(C\omega_e').
\]

We first bound \(f\).  Suppose \(b\ge1\).  Then
\[
\begin{aligned}
    \|f\|_2^2
    &=
    \sum_{i=1}^m
    \left(
        \prod_{\ell=1}^b |(B\zeta_\ell)_i|^2
    \right)
    \left(
        \prod_{k=1}^e |(C\omega_k)_i|^2
    \right)\\
    &\le
    \|B\zeta_1\|_2^2
    \prod_{\ell=2}^b\|B\zeta_\ell\|_\infty^2
    \prod_{k=1}^e\|C\omega_k\|_\infty^2\\
    &\le
    \|B\|_2^{2b}\|C\|_2^{2e}.
\end{aligned}
\]
Here we used
\[
    \|B\zeta_\ell\|_2\le\|B\|_2,
    \qquad
    \|B\zeta_\ell\|_\infty\le\|B\|_2,
    \qquad
    \|C\omega_k\|_\infty\le\|C\|_2,
\]
because all the vectors \(\zeta_\ell\) and \(\omega_k\) have unit norm. Taking square roots gives
\[
    \|f\|_2
    \le
    \|B\|_2^b\|C\|_2^e.
\]
If \(b=0\), then \(e\ge1\) because \(b+e\ge1\). In this case,
\[
\begin{aligned}
    \|f\|_2^2
    &=
    \sum_{i=1}^m
        \prod_{k=1}^e |(C\omega_k)_i|^2\\
    &\le
    \|C\omega_1\|_2^2
    \prod_{k=2}^e\|C\omega_k\|_\infty^2\\
    &\le
    \|C\|_2^{2e}.
\end{aligned}
\]
Thus, the bound
\[
    \|f\|_2
    \le
    \|B\|_2^b\|C\|_2^e
\]
holds in both cases. Applying the identical calculation to \(g\) gives
\[
    \|g\|_2
    \le
    \|B\|_2^b\|C\|_2^e.
\]

Since
\[
    \theta\operatorname{Diag}(f)
    \mathbf1_m\mathbf1_m^\top
    \operatorname{Diag}(g)
    =
    \theta fg^\top,
\]
and \(|\theta|\le1\), we conclude that
\[
\begin{aligned}
    \|\theta fg^\top\|_2
    &=
    |\theta|\,\|f\|_2\|g\|_2\\
    &\le
    \|B\|_2^{2b}\|C\|_2^{2e}.
\end{aligned}
\]
Thus, every permutation in \eqref{eq:mixed-Wick-pairing-expansion} contributes a matrix with operator norm at most \(\|B\|_2^{2b}\|C\|_2^{2e}\). Since \(M_{\mathbf t,\mathbf t'}\) is the sum of these matrices and \(s!\le L!\), the triangle inequality gives
\[
\begin{aligned}
    \|M_{\mathbf t,\mathbf t'}\|_2
    &\le
    L!\,\|B\|_2^{2b}\|C\|_2^{2e}\\
    &\le
    n^{-2b\chi+o(1)},
\end{aligned}
\]
where the last inequality uses the estimates in Lemma \ref{lem:hierarchy-gradient-size-bounds}, \eqref{eq:hierarchy-ABC-bounds}. This proves \eqref{eq:mixed-Wick-reduced-covariance-statement}.
\end{proof}

We now restore the diagonal finite-rank coefficients to obtain the covariance bound for the original mixed Wick column.
\begin{lemma}[Covariance of a mixed Wick column]
\label{lem:mixed-Wick-column-covariance}
Under the conditions of Lemma \ref{lem:mixed-Wick-matrix-bound},
\begin{equation*}
    \|\Gamma_{r,b,e}\|_2
    \le n^{-2(r+b)\chi+o(1)}.
\end{equation*}
\end{lemma}

\begin{proof}
Lemma \ref{lem:mixed-Wick-covariance-factorization} gives the exact factorization \eqref{eq:mixed-Wick-covariance-factorization-statement}.  There are at most \(2^{2r}=O_L(1)\) pairs of multi-indices because \(R \le 2\) and \(r\le L\).  Combining \eqref{eq:mixed-Wick-column-diagonal-bound-statement} and \eqref{eq:mixed-Wick-reduced-covariance-statement} gives
\begin{equation*}
\begin{aligned}
    \|\Gamma_{r,b,e}\|_2
    &\le
    \sum_{\mathbf t,\mathbf t'\in[R]^r}
        \|D_{\mathbf t}\|_2
        \|M_{\mathbf t,\mathbf t'}\|_2
        \|D_{\mathbf t'}\|_2\\
    &\le
    n^{-2r\chi+o(1)}n^{-2b\chi+o(1)}\\
    &=
    n^{-2(r+b)\chi+o(1)}.
\end{aligned}
\end{equation*}
\end{proof}

The covariance estimate controls the mean squared column size. Hypercontractivity upgrades this control to the expected maximum over all evaluation columns.
\begin{lemma}[Largest mixed Wick column]
\label{lem:mixed-Wick-largest-column}
Under the conditions of Lemma \ref{lem:mixed-Wick-matrix-bound},
\begin{equation*}
    \E\max_{j\le n}\|w_j\|_2^2
    \le
    n^{1-2(r+b)\chi+o(1)}.
\end{equation*}
\end{lemma}

\begin{proof}
Set \(s=r+b+e\), and choose \(p_{\mathrm{mom}}=\lceil\log n\rceil\).  The columns are identically distributed by Lemma \ref{lem:mixed-Wick-column-factorization}, so
\begin{equation*}
\begin{aligned}
    \E\max_{j\le n}\|w_j\|_2^2
    &\le
    \left(
        \E\max_{j\le n}\|w_j\|_2^{2p_{\mathrm{mom}}}
    \right)^{1/p_{\mathrm{mom}}}\\
    &\le
    n^{1/p_{\mathrm{mom}}}
    \left(
        \E\|w_1\|_2^{2p_{\mathrm{mom}}}
    \right)^{1/p_{\mathrm{mom}}}.
\end{aligned}
\end{equation*}
For the last factor, Minkowski's inequality gives
\begin{equation}
\label{eq:mixed-Wick-max-column-Minkowski}
\begin{aligned}
    \left(
        \E\|w_1\|_2^{2p_{\mathrm{mom}}}
    \right)^{1/p_{\mathrm{mom}}}
    &=
    \left\|
        \sum_{i=1}^m(w_1)_i^2
    \right\|_{L_{p_{\mathrm{mom}}}}\\
    &\le
    \sum_{i=1}^m
        \|(w_1)_i^2\|_{L_{p_{\mathrm{mom}}}}\\
    &=
    \sum_{i=1}^m
        \|(w_1)_i\|_{L_{2p_{\mathrm{mom}}}}^2.
\end{aligned}
\end{equation}
Conditional on \(\mathscr F_{\mathrm{fix}}\), the random variable \((w_1)_i\) depends on \(g_1\) only through its projection onto
\[
    \operatorname{span}\left\{
        A_{i,:}^{\top},B_{i,:}^{\top},C_{i,:}^{\top}
    \right\},
\]
whose dimension is at most three.  It is a polynomial of total degree \(s=r+b+e\le L\) in the corresponding independent standard Gaussian coordinates.  Its coefficients are deterministic under the conditioning.  Therefore, Lemma~\ref{lem:hypercontractivity} gives
\[
    \|(w_1)_i\|_{L_{2p_{\mathrm{mom}}}}
    \le
    (2p_{\mathrm{mom}}-1)^{s/2}
    \|(w_1)_i\|_{L_2}.
\]
Substituting this into \eqref{eq:mixed-Wick-max-column-Minkowski}, and observing that \(n^{1/p_{\mathrm{mom}}}=O(1)\) and \((2p_{\mathrm{mom}}-1)^s=n^{o(1)}\) because \(s\le L\), yields
\begin{equation*}
\begin{aligned}
    \E\max_{j\le n}\|w_j\|_2^2
    &\le
    n^{o(1)}
    \sum_{i=1}^m\E[(w_1)_i^2]\\
    &=
    n^{o(1)}\Tr(\Gamma_{r,b,e})\\
    &\le
    n^{1-2(r+b)\chi+o(1)}.
\end{aligned}
\end{equation*}
In the final inequality, we used \(m\asymp n\) and
\[
    \Tr(\Gamma_{r,b,e})
    \le m\|\Gamma_{r,b,e}\|_2
    \le n^{1-2(r+b)\chi+o(1)}.
\]
\end{proof}

\begin{proof}[Proof of Lemma~\ref{lem:mixed-Wick-matrix-bound}]
Apply Lemma \ref{lem:bound-vershynin} to \(\mathsf W_{r,b,e}^\top\).  Its rows are the independent vectors \(w_1^\top,\ldots,w_n^\top\), their common second-moment matrix is \(\Gamma_{r,b,e}\), and the dimensions are proportional. Lemma \ref{lem:mixed-Wick-column-covariance} and Lemma \ref{lem:mixed-Wick-largest-column} verify the two moment bounds required by Lemma \ref{lem:bound-vershynin}.  Therefore, with probability \(1-o(1)\),
\[
\begin{aligned}
    \|\mathsf W_{r,b,e}\|_2^2
    &=\|\mathsf W_{r,b,e}^\top\|_2^2\\
    &\le
    n^{1-2(r+b)\chi+o(1)}.
\end{aligned}
\]
Taking square roots proves \eqref{eq:mixed-Wick-matrix-bound}.  Since there are only finitely many triples \((r,b,e)\) with \(r+b+e\le L\), a union bound makes the estimate simultaneous over all triples in the statement.  Finally, \(\mathbb P(\mathcal E_n)=1-o(1)\), so removing the conditioning preserves the probability \(1-o(1)\).
\end{proof}

\subsubsection{Coefficient Control and the Operator Remainder}

We now combine the exact Wick expansion with the matrix estimates proved above. The coefficient vectors multiply the feature matrices row by row, so uniform coefficient bounds control their effect on the operator norm. We also estimate how these coefficients change with the conditional variance. This allows us to keep the variance contractions explicitly and bound the remaining terms at the bulk spectral scale.

\begin{lemma}[Bounds for the Wick-expansion coefficients]
\label{lem:hierarchy-coefficient-bounds}
Under \textnormal{(H1)}--\textnormal{(H4)}, with probability \(1-o(1)\),
\begin{equation}
\label{eq:hierarchy-coefficient-bound}
    \max_{\substack{a,r\ge0\\a+r\le L}}
    \left\|
        \boldsymbol\psi_{a,r}^{[v_{\mathrm{tot}}]}
    \right\|_\infty
    \le C_L,
\end{equation}
where \(C_L<\infty\) is independent of \(n\). Moreover,
\begin{equation}
\label{eq:hierarchy-coefficient-difference}
    \max_{0\le r\le L}
    \left\|
        \boldsymbol\psi_{0,r}^{[v_{\mathrm{tot}}]}
        -
        \boldsymbol\psi_{0,r}^{[v_C]}
    \right\|_\infty
    \le n^{-\chi+o(1)}.
\end{equation}
\end{lemma}

\begin{proof}
Each coefficient is a polynomial of fixed degree in the row variance. The proof therefore has two steps: bound the variance profiles on a common bounded range, then use the polynomial formula to control both the coefficients and their differences. Lemma \ref{lem:hierarchy-conditional-variance-bounds} gives
\[
    \|v_{\mathrm{tot}}\|_\infty=O(1),
    \qquad
    \|v_C\|_\infty=O(1),
\]
and
\begin{equation}
\label{eq:coefficient-proof-variance-difference}
    \left\|
        v_{\mathrm{tot}}^{\circ2}-v_C^{\circ2}
    \right\|_\infty
    \le n^{-\chi+o(1)}.
\end{equation}
Assumption \textnormal{(H3)} also gives
\[
    \|\tau\|_\infty\le C_L,
    \qquad
    \max_{0\le k\le L}
    \|\mathbf c_k^{(\tau)}\|_\infty\le C_L.
\]
Consequently,
\[
\begin{aligned}
    \left\|
        v_{\mathrm{tot}}^{\circ2}-\tau^{\circ2}
    \right\|_\infty
    &\le
    \|v_{\mathrm{tot}}\|_\infty^2+\|\tau\|_\infty^2
    =O(1),\\
    \left\|
        v_C^{\circ2}-\tau^{\circ2}
    \right\|_\infty
    &\le
    \|v_C\|_\infty^2+\|\tau\|_\infty^2
    =O(1).
\end{aligned}
\]
Recall that
\[
    \boldsymbol\psi_{a,r}^{[v_{\mathrm{tot}}]}
    =
    \sum_{p=0}^{\lfloor(L-a-r)/2\rfloor}
        \frac{(a+r+2p)!}{a!\,r!\,2^p p!}
        \left(
            \mathbf c_{a+r+2p}^{(\tau)}
            \circ
            \bigl(
                v_{\mathrm{tot}}^{\circ2}
                -\tau^{\circ2}
            \bigr)^{\circ p}
        \right).
\]
Therefore,
\[
\begin{aligned}
    \left\|
        \boldsymbol\psi_{a,r}^{[v_{\mathrm{tot}}]}
    \right\|_\infty
    &\le
    \sum_{p=0}^{\lfloor(L-a-r)/2\rfloor}
        \frac{(a+r+2p)!}{a!\,r!\,2^p p!}
        \left\|
            \mathbf c_{a+r+2p}^{(\tau)}
        \right\|_\infty
        \left\|
            v_{\mathrm{tot}}^{\circ2}
            -\tau^{\circ2}
        \right\|_\infty^p\\
    &\le C_L.
\end{aligned}
\]
Here \(L\) is fixed. Thus the number of terms and the factorial coefficients are bounded by constants depending on \(L\), which makes the estimate uniform in the dimensions. This proves \eqref{eq:hierarchy-coefficient-bound}.

For the difference estimate, fix \(0\le r\le L\). From the definition,
\[
\begin{aligned}
    &\boldsymbol\psi_{0,r}^{[v_{\mathrm{tot}}]}
    -
    \boldsymbol\psi_{0,r}^{[v_C]}\\
    &\quad=
    \sum_{p=1}^{\lfloor(L-r)/2\rfloor}
        \frac{(r+2p)!}{r!\,2^p p!}
        \mathbf c_{r+2p}^{(\tau)}
        \circ
        \left[
            \bigl(
                v_{\mathrm{tot}}^{\circ2}
                -\tau^{\circ2}
            \bigr)^{\circ p}
            -
            \bigl(
                v_C^{\circ2}
                -\tau^{\circ2}
            \bigr)^{\circ p}
        \right].
\end{aligned}
\]
The \(p=0\) terms agree, so their difference vanishes and the sum begins at \(p=1\). Each remaining term contains the change in the variance profile as a factor. The following elementary inequality makes that dependence explicit.

For any real numbers \(x,y\) and integer \(p\ge1\),
\[
    |x^p-y^p|
    \le
    p\max\{|x|,|y|\}^{p-1}|x-y|.
\]
Applying this entrywise with
\[
    x=(v_{\mathrm{tot}})_i^2-\tau_i^2,
    \qquad
    y=(v_C)_i^2-\tau_i^2,
\]
and using the uniform boundedness established above, we obtain
\[
\begin{aligned}
    &\left|
        \bigl((v_{\mathrm{tot}})_i^2-\tau_i^2\bigr)^p
        -
        \bigl((v_C)_i^2-\tau_i^2\bigr)^p
    \right| \le
    C_L
    \left|
        (v_{\mathrm{tot}})_i^2-(v_C)_i^2
    \right|
    \le n^{-\chi+o(1)}
\end{aligned}
\]
by \eqref{eq:coefficient-proof-variance-difference}. Since \(L\) is fixed and the Hermite coefficients are uniformly bounded, summing over \(p\) gives
\[
    \left\|
        \boldsymbol\psi_{0,r}^{[v_{\mathrm{tot}}]}
        -
        \boldsymbol\psi_{0,r}^{[v_C]}
    \right\|_\infty
    \le n^{-\chi+o(1)}
\]
uniformly over \(0\le r\le L\). This proves \eqref{eq:hierarchy-coefficient-difference}.
\end{proof}

The next estimate sets the operator scale for positive-degree Hermite features evaluated on the bulk initialization. It will be used whenever a small spike factor or a small coefficient difference multiplies one of these matrices.

\begin{lemma}[Operator norm of the pure-\(C\) Wick matrices]
\label{lem:pure-C-Wick-operator-bound}
For every \(1\le e\le L\),
\begin{equation*}
    \|\mathsf W_{0,0,e}\|_2
    \le n^{1/2+o(1)}
\end{equation*}
with probability \(1-o(1)\), uniformly over the finitely many degrees \(e\le L\).
\end{lemma}

\begin{proof}
By the definition of the mixed Wick matrices,
\[
    [\mathsf W_{0,0,e}]_{ij}
    =
    \wick{(C_{i,:}g_j)^e}.
\]
Conditional on \(\mathscr F_{\mathrm{fix}}\),
\[
    C_{i,:}g_j=U_{ij}
\]
is centered Gaussian with variance
\[
    \operatorname{Var}\bigl(
        U_{ij}\mid\mathscr F_{\mathrm{fix}}
    \bigr)
    =(v_C)_i^2.
\]
The repeated-endpoint identity of Lemma~\ref{lem:joint-Wick-preliminaries}, \eqref{eq:repeated-endpoint-Wick}, gives
\[
    [\mathsf W_{0,0,e}]_{ij}
    =
    \he_e^{(v_C)_i}(U_{ij}).
\]
Recall that
\[
    U
    =
    \rho W_0\widetilde X_B^\top,
    \qquad
    \widetilde x_{B,j}
    =
    \Sigma_B^{1/2}g_j.
\]
Hence
\[
    \mathsf W_{0,0,e}
    =
    K_e\!\left(
        \rho W_0\widetilde X_B^\top
    \right),
\]
where \(K_e\) applies the degree-\(e\) Hermite polynomial matched to the variance of each row. This identifies \(\mathsf W_{0,0,e}\) with the matched Hermite matrix in Proposition \ref{prop:op}.

Conditional on \(\mathscr F_{\mathrm{fix}}\), the matrix \(W_0\) and the covariance \(\Sigma_B\) are fixed. The columns of \(\widetilde X_B^\top\) are independent \(N(0,\Sigma_B)\) vectors. Proposition \ref{prop:op} therefore gives
\[
\begin{aligned}
    \|\mathsf W_{0,0,e}\|_2^2
    &\le
    C_{\mathrm{op}}\,e!\,|\rho|^{2e}
    \left\|
        W_0\Sigma_B W_0^\top
    \right\|_2^e
    \left(
        n\log n+m\log^{e+2}n
    \right).
\end{aligned}
\]
Since
\[
    C=\rho W_0\Sigma_B^{1/2},
\]
we have
\[
\begin{aligned}
    |\rho|^{2e}
    \left\|
        W_0\Sigma_B W_0^\top
    \right\|_2^e
    &=
    \|CC^\top\|_2^e\\
    &=
    \|C\|_2^{2e}\\
    &=
    O(1),
\end{aligned}
\]
where the final equality follows from Lemma \ref{lem:hierarchy-gradient-size-bounds}. The covariance factor is therefore bounded uniformly in the dimensions. Moreover, \(m\asymp n\) by \textnormal{(H1)}, and \(e\le L\) is fixed. The logarithmic factors can consequently be absorbed into the subpolynomial factor in the following estimate:
\[
\begin{aligned}
    \|\mathsf W_{0,0,e}\|_2^2
    &\le
    C_L\left(
        n\log n+n\log^{e+2}n
    \right)\\
    &\le n^{1+o(1)}.
\end{aligned}
\]
Taking square roots gives
\[
    \|\mathsf W_{0,0,e}\|_2
    \le n^{1/2+o(1)}.
\]

Proposition \ref{prop:op} holds with probability \(1-o(1)\) for each fixed \(e\). Since there are only \(L\) degrees and \(L\) is fixed, a union bound proves the result simultaneously for every \(1\le e\le L\).
\end{proof}

We can now estimate the three groups in the Wick remainder. Their smallness comes from a residual-update factor, a spike factor coupled to the bulk initialization, or a change in the matched coefficients. The proof identifies the corresponding positive decay exponent in each group.

\begin{lemma}[Operator bound for the Wick remainder]
\label{lem:excluded-Wick-terms-small}
Under \textnormal{(H1)}--\textnormal{(H4)},
\begin{equation}
\label{eq:excluded-Wick-terms-small}
    \|\mathcal E_{\mathrm{Wick}}\|_2=o(\sqrt n)
\end{equation}
with probability \(1-o(1)\).
\end{lemma}

\begin{proof}
We work on the intersection of the high-probability events on which Lemmas \ref{lem:hierarchy-coefficient-bounds}, \ref{lem:mixed-Wick-matrix-bound}, and \ref{lem:pure-C-Wick-operator-bound} hold.  Since \(L\) is fixed, this intersection still has probability \(1-o(1)\).

We bound the three sums in \eqref{eq:explicit-Wick-remainder} separately, using a common bound for their coefficients. Whenever \(a+r+b+e\le L\),
\[
    \left\|
        \boldsymbol\psi_{a,r+b+e}^{[v_{\mathrm{tot}}]}
    \right\|_\infty
    \le C_L
\]
by \eqref{eq:hierarchy-coefficient-bound}. The multinomial coefficients in \eqref{eq:explicit-Wick-remainder} are also bounded by a constant depending only on \(L\). Thus these coefficients preserve the dimension-dependent decay supplied by the matrix estimates.

The rank-one structure of \(P_S\) makes the rank factor in the Hadamard product bound constant. Recall that
\[
    P_S
    =
    n^\nu(W_1q)\widetilde z^\top.
\]
Therefore, for every \(a\ge1\),
\[
    P_S^{\circ a}
    =
    n^{a\nu}
    (W_1q)^{\circ a}
    (\widetilde z^{\circ a})^\top,
\]
and hence
\[
    \operatorname{rank}(P_S^{\circ a})\le1.
\]
The same conclusion holds for \(a=0\), since
\[
    P_S^{\circ0}
    =
    \mathbf1_m\mathbf1_n^\top.
\]
Furthermore, \eqref{eq:hierarchy-spike-entry-bound} gives, uniformly over the finitely many \(a\le L\),
\begin{equation}
\label{eq:excluded-Wick-spike-power-bound}
    \|P_S^{\circ a}\|_{\max}
    \le
    n^{-a\kappa+o(1)},
\end{equation}
where the right-hand side is interpreted as one when \(a=0\).

\paragraph*{Terms involving the residual bulk update: \(b\ge1\).}
Fix \(a,r,b,e\ge0\) satisfying
\[
    a+r+b+e\le L,
    \qquad
    b\ge1.
\]
The corresponding term in the first sum of \eqref{eq:explicit-Wick-remainder} is
\[
    \binom{r+b+e}{r,b,e}
    \operatorname{Diag}\!\left(
        \boldsymbol\psi_{a,r+b+e}^{[v_{\mathrm{tot}}]}
    \right)
    \left(
        P_S^{\circ a}\circ\mathsf W_{r,b,e}
    \right).
\]
Its operator norm is at most
\begin{align*}
    C_L
    \left\|
        P_S^{\circ a}\circ\mathsf W_{r,b,e}
    \right\|_2&\le
    C_L
    \sqrt{\operatorname{rank}(P_S^{\circ a})}\,
    \|P_S^{\circ a}\|_{\max}
    \|\mathsf W_{r,b,e}\|_2\\
    &\le
    n^{-a\kappa+o(1)}
    n^{1/2-(r+b)\chi+o(1)}\\
    &=
    n^{1/2-a\kappa-(r+b)\chi+o(1)}.
\end{align*}
Here the second inequality uses Lemma \ref{lem:hadamard-rank}, and the third uses \eqref{eq:excluded-Wick-spike-power-bound} and Lemma \ref{lem:mixed-Wick-matrix-bound}.  Because \(b\ge1\),
\[
    a\kappa+(r+b)\chi
    \ge\chi>0.
\]
This strictly positive decay exponent makes every term in the first sum \(o(\sqrt n)\).

\paragraph*{Products involving the bulk initialization: \(e\ge1\) and \(a+r\ge1\).}
Fix \(a,r,e\ge0\) satisfying
\[
    a+r+e\le L,
    \qquad
    e\ge1,
    \qquad
    a+r\ge1.
\]
We group the terms according to whether \(r\ge1\) or \(r=0\). The first group gains decay from the Gaussian update factor; the second gains it from the input-spike factor.

Suppose first that \(r\ge1\).  Lemma \ref{lem:mixed-Wick-matrix-bound} applies to \(\mathsf W_{r,0,e}\), because
\[
    r+0\ge1,
    \qquad
    0+e\ge1.
\]
The corresponding term, up to the bounded multinomial coefficient, has operator norm at most
\[
\begin{aligned}
    \left\|
        \operatorname{Diag}\!\left(
            \boldsymbol\psi_{a,r+e}^{[v_{\mathrm{tot}}]}
        \right)
        \left(
            P_S^{\circ a}\circ\mathsf W_{r,0,e}
        \right)
    \right\|_2
    &\le
    C_L
    \sqrt{\operatorname{rank}(P_S^{\circ a})}\,
    \|P_S^{\circ a}\|_{\max}
    \|\mathsf W_{r,0,e}\|_2\\
    &\le
    n^{-a\kappa+o(1)}
    n^{1/2-r\chi+o(1)}\\
    &=
    n^{1/2-a\kappa-r\chi+o(1)}.
\end{aligned}
\]
Here we used Lemma \ref{lem:hadamard-rank}, \eqref{eq:excluded-Wick-spike-power-bound}, and Lemma \ref{lem:mixed-Wick-matrix-bound}.  Since \(r\ge1\),
\[
    a\kappa+r\chi\ge\chi>0,
\]
so every such term is \(o(\sqrt n)\).

It remains to consider \(r=0\).  The condition \(a+r\ge1\) then forces \(a\ge1\), and the Wick factor is \(\mathsf W_{0,0,e}\). The corresponding term, again up to the bounded multinomial coefficient, satisfies
\[
\begin{aligned}
    \left\|
        \operatorname{Diag}\!\left(
            \boldsymbol\psi_{a,e}^{[v_{\mathrm{tot}}]}
        \right)
        \left(
            P_S^{\circ a}\circ\mathsf W_{0,0,e}
        \right)
    \right\|_2
    &\le
    C_L
    \sqrt{\operatorname{rank}(P_S^{\circ a})}\,
    \|P_S^{\circ a}\|_{\max}
    \|\mathsf W_{0,0,e}\|_2\\
    &\le
    n^{-a\kappa+o(1)}
    n^{1/2+o(1)}\\
    &=
    n^{1/2-a\kappa+o(1)},
\end{aligned}
\]
where we used Lemma \ref{lem:hadamard-rank}, \eqref{eq:excluded-Wick-spike-power-bound}, and Lemma \ref{lem:pure-C-Wick-operator-bound}.  Because \(a\ge1\) and \(\kappa>0\), this is \(o(\sqrt n)\).

\paragraph*{Coefficient changes for the bulk initialization \(C\).}
Fix \(1\le e\le L\).  The corresponding term is
\[
    \operatorname{Diag}\!\left(
        \boldsymbol\psi_{0,e}^{[v_{\mathrm{tot}}]}
        -
        \boldsymbol\psi_{0,e}^{[v_C]}
    \right)
    \mathsf W_{0,0,e}.
\]
By submultiplicativity,
\[
\begin{aligned}
    \left\|
        \operatorname{Diag}\!\left(
            \boldsymbol\psi_{0,e}^{[v_{\mathrm{tot}}]}
            -
            \boldsymbol\psi_{0,e}^{[v_C]}
        \right)
        \mathsf W_{0,0,e}
    \right\|_2&\le
    \left\|
        \boldsymbol\psi_{0,e}^{[v_{\mathrm{tot}}]}
        -
        \boldsymbol\psi_{0,e}^{[v_C]}
    \right\|_\infty
    \|\mathsf W_{0,0,e}\|_2\\
    &\le
    n^{-\chi+o(1)}
    n^{1/2+o(1)}\\
    &=
    n^{1/2-\chi+o(1)}
    =o(\sqrt n),
\end{aligned}
\]
where we used Lemmas \ref{lem:hierarchy-coefficient-bounds} and \ref{lem:pure-C-Wick-operator-bound}, together with \(\chi>0\).

Each group therefore has a positive decay exponent relative to the bulk spectral scale: the first two obtain it from their feature factors, and the third obtains it from the coefficient difference. Every term defining \(\mathcal E_{\mathrm{Wick}}\) is thus \(o(\sqrt n)\). Since \(L\) is fixed, the total number of terms is \(O_L(1)\). Summing these bounds proves
\[
    \|\mathcal E_{\mathrm{Wick}}\|_2=o(\sqrt n).
\]
\end{proof}

\subsubsection{Truncation and Rank}

The remaining hierarchy consists of powers of the scalar input spike and matched Wick powers of the retained Gaussian update. We first bound their entries, then count the sample coordinates needed to represent them. The entry bounds determine the degree cutoff. The coordinate count gives the rank bound.

\begin{lemma}[Entrywise size of the matched bulk powers]
\label{lem:PB-Wick-entrywise-size}
Under \textnormal{(H1)}--\textnormal{(H4)}, simultaneously for every \(0\le r\le L\), with probability \(1-o(1)\),
\begin{equation}
\label{eq:PB-Wick-max-bound}
    \bigl\|\wick{P_B^{\circ r}}\bigr\|_{\max}
    \le n^{-r\chi+o(1)}.
\end{equation}
\end{lemma}

\begin{proof}
The variance of each Gaussian update entry supplies its scale. Because the Wick polynomial uses that same variance, every term in its explicit formula has the corresponding degree-dependent scale. To prove \eqref{eq:PB-Wick-max-bound}, work on the event \(\mathcal E_n\) from Lemma \ref{lem:hierarchy-gradient-size-bounds}, and condition on \(\mathscr F_{\mathrm{fix}}\).  For every row \(i\) and test column \(j\),
\[
    (P_B)_{ij}=A_{i,:}g_j
\]
is centered Gaussian with standard deviation
\[
    (v_A)_i=\|A_{i,:}\|_2.
\]
The row-norm estimate of Lemma \ref{lem:hierarchy-gradient-size-bounds} in \eqref{eq:hierarchy-ABC-bounds} yields
\begin{equation}
\label{eq:retained-hierarchy-vA-bound}
\begin{aligned}
    \max_{i\le m}(v_A)_i
    &=\|A\|_{2,\infty}\\
    &\le n^{-\chi+o(1)}.
\end{aligned}
\end{equation}

If \((v_A)_i>0\), the Gaussian tail bound gives
\[
\begin{aligned}
    \mathbb P\!\left(
        |(P_B)_{ij}|
        >(v_A)_i\sqrt{6\log n}
        \;\middle|\;
        \mathscr F_{\mathrm{fix}}
    \right)
    &\le 2\exp(-3\log n)\\
    &=2n^{-3}.
\end{aligned}
\]
If \((v_A)_i=0\), then \((P_B)_{ij}=0\) almost surely, so the same conclusion follows directly.  Since \(m\asymp n\), a union bound over all \(mn\) entries shows that, with conditional probability \(1-O(n^{-1})\),
\begin{equation}
\label{eq:retained-hierarchy-PB-Gaussian-maximum}
    |(P_B)_{ij}|
    \le
    (v_A)_i\sqrt{6\log n}
\end{equation}
simultaneously for every \(i\le m\) and \(j\le n\).

By the repeated-argument identity \eqref{eq:repeated-endpoint-Wick} in Lemma~\ref{lem:joint-Wick-preliminaries}, the Wick powers used in Theorem~\ref{thm:feature-hierarchy} satisfy
\[
    \bigl[\wick{P_B^{\circ r}}\bigr]_{ij}
    =
    \he_r^{(v_A)_i}\bigl((P_B)_{ij}\bigr).
\]
The explicit polynomial formula in Proposition~\ref{prop:generalized-Hermite-explicit}, \eqref{eq:generalized-Hermite-explicit}, therefore gives
\[
\begin{aligned}
    \left|
        \bigl[\wick{P_B^{\circ r}}\bigr]_{ij}
    \right|
    &\le
    r!\sum_{p=0}^{\lfloor r/2\rfloor}
        \frac{(v_A)_i^{2p}|(P_B)_{ij}|^{r-2p}}
        {2^p p!(r-2p)!}\\
    &\le
    r!\sum_{p=0}^{\lfloor r/2\rfloor}
        \frac{(v_A)_i^r(6\log n)^{(r-2p)/2}}
        {2^p p!(r-2p)!}\\
    &\le
    C_L(v_A)_i^r(1+\log n)^{r/2}\\
    &\le
    n^{-r\chi+o(1)}.
\end{aligned}
\]
The second inequality uses \eqref{eq:retained-hierarchy-PB-Gaussian-maximum}, and the final inequality uses \eqref{eq:retained-hierarchy-vA-bound} and the fact that \(r\le L\) is fixed.  Taking the maximum over \(i,j\) proves \eqref{eq:PB-Wick-max-bound}.  The estimate holds simultaneously for all \(0\le r\le L\) because there are only finitely many such degrees.  Removing the conditioning and intersecting with \(\mathcal E_n\) preserves probability \(1-o(1)\).
\end{proof}

To count the rank of a Wick power, we express the Gaussian update in coordinates spanning its retained directions. Symmetric tensors then provide a finite set of row and sample factors for each degree.

\begin{lemma}[Rank of the matched bulk powers]
\label{lem:PB-Wick-rank}
On the event \(\mathcal E_n\) from Lemma \ref{lem:hierarchy-gradient-size-bounds}, where \(R\) is the integer in \eqref{eq:hierarchy-ABC-bounds}, for every \(0\le r\le L\),
\begin{equation}
\label{eq:PB-Wick-rank-bound}
    \operatorname{rank}\bigl(\wick{P_B^{\circ r}}\bigr)
    \le\binom{R+r-1}{r}.
\end{equation}
For \(r=0\), the right-hand side equals one. For \(R=0,r\ge1\), it is interpreted as zero.
\end{lemma}

\begin{proof}
The case \(r=0\) is immediate because
\[
    \wick{P_B^{\circ0}}
    =\mathbf1_m\mathbf1_n^\top
\]
has rank one.  If \(R=0\) and \(r\ge1\), then \(A=0\), so \(P_B=0\) and
\[
    \wick{P_B^{\circ r}}=0.
\]
Thus, its rank is zero.  It remains to consider \(R\ge1\) and \(r\ge1\).

Choose \(V\in\R^{d\times R}\) with orthonormal columns whose span contains the row space of \(A\). This basis expresses every retained Gaussian update in the same coordinate system. Set
\[
    \mathsf D\coloneqq AV.
\]
Then
\[
    A=\mathsf D V^\top.
\]
Define
\[
    \mathsf Z\coloneqq V^\top\mathsf G\in\R^{R\times n}.
\]
Because the columns of \(V\) are orthonormal, the columns \(\mathsf Z_{:,j}\) are independent \(N(0,I_R)\) vectors.  Moreover,
\[
    P_B=A\mathsf G=\mathsf D\mathsf Z,
\]
so
\[
    (P_B)_{ij}
    =
    \left\langle
        \mathsf D_{i,:}^\top,\mathsf Z_{:,j}
    \right\rangle.
\]
Since \(A_{i,:}=\mathsf D_{i,:}V^\top\) and \(V^\top V=I_R\),
\[
    \|\mathsf D_{i,:}\|_2=\|A_{i,:}\|_2=(v_A)_i.
\]
Lemma~\ref{lem:joint-Wick-preliminaries} and Lemma~\ref{lem:Wick-tensor-representation}, in the forms \eqref{eq:repeated-endpoint-Wick} and \eqref{eq:symmetric-tensor-Wick-identity}, identify this Wick product as
\begin{equation}
\label{eq:retained-hierarchy-Wick-tensor-factorization}
\begin{aligned}
    \bigl[\wick{P_B^{\circ r}}\bigr]_{ij}
    &=
    \wick{\left\langle
        \mathsf D_{i,:}^\top,\mathsf Z_{:,j}
    \right\rangle^r}\\
    &=
    \left\langle
        \mathsf D_{i,:}^{\otimes r},
        \wick{\mathsf Z_{:,j}^{\otimes r}}
    \right\rangle_{\otimes r}.
\end{aligned}
\end{equation}

The space of order-\(r\) symmetric tensors on \(\R^R\) has dimension
\[
    N_r\coloneqq\binom{R+r-1}{r}.
\]
Let \(\mathsf T_1,\ldots,\mathsf T_{N_r}\) be an orthonormal basis of this space. Expanding the tensor inner product in \eqref{eq:retained-hierarchy-Wick-tensor-factorization} in this basis gives
\[
\begin{aligned}
    \bigl[\wick{P_B^{\circ r}}\bigr]_{ij}
    =
    \sum_{k=1}^{N_r}
        \left\langle
            \mathsf D_{i,:}^{\otimes r},\mathsf T_k
        \right\rangle_{\otimes r}
        \left\langle
            \mathsf T_k,\wick{\mathsf Z_{:,j}^{\otimes r}}
        \right\rangle_{\otimes r}.
\end{aligned}
\]
For each \(k\), the first factor depends only on the row index \(i\), and the second depends only on the column index \(j\). Each basis tensor therefore contributes one row factor and one sample factor, giving a matrix of rank at most one. The matched Wick matrix is a sum of \(N_r\) such matrices, and hence
\[
\begin{aligned}
    \operatorname{rank}\bigl(\wick{P_B^{\circ r}}\bigr)
    &\le N_r\\
    &=\binom{R+r-1}{r}.
\end{aligned}
\]
This proves \eqref{eq:PB-Wick-rank-bound}.
\end{proof}

We next combine the spike and Gaussian factors. The entry bounds give a direct Frobenius estimate for each matrix term. This estimate is sufficient to identify degrees whose operator contribution is below the bulk scale. The rank calculation keeps the shared sample coordinates visible throughout the sum.

\begin{lemma}[Size and rank of the finite hierarchy]
\label{lem:retained-hierarchy-size-rank}
Under \textnormal{(H1)}--\textnormal{(H4)}, with probability \(1-o(1)\), for every \(a,r\ge0\) satisfying \(1\le a+r\le L\),
\begin{equation}
\label{eq:hierarchy-term-size}
\begin{aligned}
\left\|
    \operatorname{Diag}\!\left(
        \boldsymbol\psi_{a,r}^{[v_{\mathrm{tot}}]}
    \right)
    \left(
        P_S^{\circ a}\circ
        \bigl(\wick{P_B^{\circ r}}\bigr)
    \right)
\right\|_2
&\le n^{1-a\kappa-r\chi+o(1)}.
\end{aligned}
\end{equation}
Moreover, for every \(1\le h\le L\),
\begin{equation}
\label{eq:hierarchy-rank-bound}
    \operatorname{rank}(\mathcal P_h(P_S,P_B))
    \le\binom{R+h+1}{R+1}.
\end{equation}
\end{lemma}

\begin{proof}
We first prove the operator-norm estimate \eqref{eq:hierarchy-term-size}.  Intersect the events in Lemmas \ref{lem:PB-Wick-entrywise-size} and \ref{lem:hierarchy-gradient-size-bounds} with the event in Lemma \ref{lem:hierarchy-coefficient-bounds}.  For every \(a,r\ge0\) satisfying \(1\le a+r\le L\), the operator norm is at most the Frobenius norm, and therefore
\[
\begin{aligned}
\left\|
    \operatorname{Diag}\!\left(
        \boldsymbol\psi_{a,r}^{[v_{\mathrm{tot}}]}
    \right)
    \left(
        P_S^{\circ a}\circ
        \bigl(\wick{P_B^{\circ r}}\bigr)
    \right)
\right\|_2
&\le
\left\|
    \operatorname{Diag}\!\left(
        \boldsymbol\psi_{a,r}^{[v_{\mathrm{tot}}]}
    \right)
    \left(
        P_S^{\circ a}\circ
        \bigl(\wick{P_B^{\circ r}}\bigr)
    \right)
\right\|_F\\
&\le
    \sqrt{mn}\,
    \left\|
        \boldsymbol\psi_{a,r}^{[v_{\mathrm{tot}}]}
    \right\|_\infty
    \|P_S^{\circ a}\|_{\max}
    \bigl\|\wick{P_B^{\circ r}}\bigr\|_{\max}.
\end{aligned}
\]
By \textnormal{(H1)}, \(\sqrt{mn}=O(n)\). The coefficient estimate from Lemma \ref{lem:hierarchy-coefficient-bounds} in \eqref{eq:hierarchy-coefficient-bound}, the spike estimate from Lemma \ref{lem:hierarchy-gradient-size-bounds} in \eqref{eq:hierarchy-spike-entry-bound}, and the Wick-power estimate from Lemma \ref{lem:PB-Wick-entrywise-size} in \eqref{eq:PB-Wick-max-bound} give
\[
\begin{aligned}
    \left\|
        \boldsymbol\psi_{a,r}^{[v_{\mathrm{tot}}]}
    \right\|_\infty
        &\le C_L,\\
    \|P_S^{\circ a}\|_{\max}
        &\le n^{-a\kappa+o(1)},\\
    \bigl\|\wick{P_B^{\circ r}}\bigr\|_{\max}
        &\le n^{-r\chi+o(1)}.
\end{aligned}
\]
Here the middle bound is interpreted as one when \(a=0\), and the last is one when \(r=0\).  Substituting these estimates gives
\[
\begin{aligned}
\left\|
    \operatorname{Diag}\!\left(
        \boldsymbol\psi_{a,r}^{[v_{\mathrm{tot}}]}
    \right)
    \left(
        P_S^{\circ a}\circ
        \bigl(\wick{P_B^{\circ r}}\bigr)
    \right)
\right\|_2
&\le
    n\,n^{-a\kappa+o(1)}n^{-r\chi+o(1)}\\
&=
    n^{1-a\kappa-r\chi+o(1)},
\end{aligned}
\]
which proves \eqref{eq:hierarchy-term-size}.

For the rank bound, multiplication by a spike power can be written as diagonal multiplication on the two sides of a matched Wick matrix. This preserves its rank upper bound. For every \(a\ge0\), the matrix \(P_S^{\circ a}\) has rank at most one.  Write it as
\[
    P_S^{\circ a}=xy^\top.
\]
Then
\[
    P_S^{\circ a}\circ\bigl(\wick{P_B^{\circ r}}\bigr)
    =
    \operatorname{Diag}(x)
    \bigl(\wick{P_B^{\circ r}}\bigr)
    \operatorname{Diag}(y).
\]
Therefore,
\[
\begin{aligned}
    \operatorname{rank}\!\left(
        \operatorname{Diag}\!\left(
            \boldsymbol\psi_{a,r}^{[v_{\mathrm{tot}}]}
        \right)
        \left(
            P_S^{\circ a}\circ
            \bigl(\wick{P_B^{\circ r}}\bigr)
        \right)
    \right)
    &\le
    \operatorname{rank}\bigl(\wick{P_B^{\circ r}}\bigr)\\
    &\le
    \binom{R+r-1}{r}.
\end{aligned}
\]
The last inequality uses the rank bound of Lemma \ref{lem:PB-Wick-rank} in \eqref{eq:PB-Wick-rank-bound}.

The hierarchy of Theorem \ref{thm:feature-hierarchy} is defined by \eqref{eq:active-polynomial-hierarchy}. For each \(1\le r\le h\), \(\mathcal P_h\) includes the terms with \(a=0,\ldots,h-r\), giving \(h-r+1\) terms.  For \(r=0\), the \(h\) terms with \(a=1,\ldots,h\), together with the constant-column term, give \(h+1\) contributions of rank at most one. Hence, by subadditivity of rank,
\begin{equation}
\label{eq:retained-hierarchy-rank-sum}
    \operatorname{rank}(\mathcal P_h)
    \le
    \sum_{r=0}^h
        (h-r+1)\binom{R+r-1}{r}.
\end{equation}
If \(R=0\), the conventions in Lemma~\ref{lem:PB-Wick-rank} make the sum in \eqref{eq:retained-hierarchy-rank-sum} equal to \(h+1\), which is also
\[
    \binom{R+h+1}{R+1}
    =\binom{h+1}{1}.
\]
Suppose now that \(R\ge1\).  To evaluate the sum, count the factor \(h-r+1\) by introducing a second summation index:
\[
\begin{aligned}
    \sum_{r=0}^h
        (h-r+1)\binom{R+r-1}{r}
    &=
    \sum_{s=0}^h\sum_{r=0}^s
        \binom{R+r-1}{r}\\
    &=
    \sum_{s=0}^h
        \binom{R+s}{s}\\
    &=
    \binom{R+h+1}{h}\\
    &=
    \binom{R+h+1}{R+1}.
\end{aligned}
\]
The second and third equalities apply the hockey-stick identity. The resulting binomial coefficient counts the polynomial sample coordinates through the chosen total degree, including the constant coordinate. Combining this calculation with \eqref{eq:retained-hierarchy-rank-sum} proves \eqref{eq:hierarchy-rank-bound}.
\end{proof}

The constant-column term requires a separate calculation. Its entries arise from changes in conditional variance, and repetition across the sample columns can give it a substantial operator norm. We first factor its coefficient by the variance change, then estimate the contribution of each covariance term.

\begin{lemma}[Sharp decomposition of the constant-column coefficient]
\label{lem:constant-column-sharp-decomposition}
\mbox{}\par Under \textnormal{(H1)}--\textnormal{(H4)}, with probability \(1-o(1)\), there exists a vector \(\boldsymbol\lambda\in\R^m\) satisfying
\begin{equation}
\label{eq:constant-divided-difference-bound}
    \|\boldsymbol\lambda\|_\infty\le C_L
\end{equation}
such that
\begin{equation}
\label{eq:constant-coefficient-sharp-decomposition}
\begin{aligned}
    \boldsymbol\psi_{0,0}^{[v_{\mathrm{tot}}]}
    -\boldsymbol\psi_{0,0}^{[v_C]}
    &=
    \boldsymbol\lambda\circ
    \bigl(v_{\mathrm{tot}}^{\circ2}-v_C^{\circ2}\bigr)\\
    &=
    \boldsymbol\lambda\circ
    \bigl(
        v_A^{\circ2}
        +\operatorname{Diag}(BB^\top)
        +2\operatorname{Diag}(AB^\top)\\
    &\hspace{42mm}
        +2\operatorname{Diag}(AC^\top)
        +2\beta
    \bigr).
\end{aligned}
\end{equation}
Consequently,
\begin{equation}
\label{eq:constant-column-sharp-decomposition}
\begin{aligned}
    \operatorname{Diag}\!\left(
        \boldsymbol\psi_{0,0}^{[v_{\mathrm{tot}}]}
        -\boldsymbol\psi_{0,0}^{[v_C]}
    \right)
    \mathbf1_m\mathbf1_n^\top
    &=
    \Bigl[
        \boldsymbol\lambda\circ v_A^{\circ2}
        +\boldsymbol\lambda\circ\operatorname{Diag}(BB^\top)
        +2\boldsymbol\lambda\circ\operatorname{Diag}(AB^\top)\\
    &\hspace{27mm}
        +2\boldsymbol\lambda\circ\operatorname{Diag}(AC^\top)
        +2\boldsymbol\lambda\circ\beta
    \Bigr]\mathbf1_n^\top.
\end{aligned}
\end{equation}
\end{lemma}

\begin{proof}
We express the change in the constant coefficient as a polynomial in the two conditional variances. The definition in \eqref{eq:hierarchy-coefficient-definition} gives, for every row \(i\),
\[
\begin{aligned}
    \bigl(
        \boldsymbol\psi_{0,0}^{[v_{\mathrm{tot}}]}
        -\boldsymbol\psi_{0,0}^{[v_C]}
    \bigr)_i
    &=
    \sum_{p=1}^{\lfloor L/2\rfloor}
        \frac{(2p)!}{2^p p!}c_{2p}^{\tau_i}
        \left[
            \bigl((v_{\mathrm{tot}})_i^2-\tau_i^2\bigr)^p
            -
            \bigl((v_C)_i^2-\tau_i^2\bigr)^p
        \right].
\end{aligned}
\]
The equal \(p=0\) terms cancel, so the sum begins at \(p=1\). Factoring each remaining difference of powers isolates the change in conditional variance. Using
\[
    x^p-y^p
    =
    (x-y)\sum_{s=0}^{p-1}x^{p-1-s}y^s,
\]
define \(\boldsymbol\lambda\in\R^m\) rowwise by
\begin{equation}
\label{eq:constant-divided-difference}
\begin{aligned}
    \lambda_i
    \coloneqq
    \sum_{p=1}^{\lfloor L/2\rfloor}
       \frac{(2p)!}{2^p p!}c_{2p}^{\tau_i}
       \sum_{s=0}^{p-1}
       \bigl((v_{\mathrm{tot}})_i^2-\tau_i^2\bigr)^{p-1-s}
       \bigl((v_C)_i^2-\tau_i^2\bigr)^s.
\end{aligned}
\end{equation}
Assumption \textnormal{(H3)} and the variance estimates of Lemma \ref{lem:hierarchy-conditional-variance-bounds} in \eqref{eq:hierarchy-individual-variance-bounds} imply that the Hermite coefficients, \(\tau_i\), \((v_{\mathrm{tot}})_i\), and \((v_C)_i\) are uniformly bounded.  Since \(L\) is fixed, every summand in \eqref{eq:constant-divided-difference} is uniformly bounded and there are only \(O_L(1)\) summands.  Hence \(\|\boldsymbol\lambda\|_\infty\le C_L\), which proves \eqref{eq:constant-divided-difference-bound}.  Factoring the difference of powers now gives the first exact identity
\[
    \boldsymbol\psi_{0,0}^{[v_{\mathrm{tot}}]}
    -\boldsymbol\psi_{0,0}^{[v_C]}
    =
    \boldsymbol\lambda\circ
    \bigl(v_{\mathrm{tot}}^{\circ2}-v_C^{\circ2}\bigr).
\]

We next expand the variance difference in this expression.  By the definitions of the conditional standard-deviation profiles,
\[
    (v_{\mathrm{tot}})_i^2
    =\|A_{i,:}+B_{i,:}+C_{i,:}\|_2^2,
    \qquad
    (v_C)_i^2=\|C_{i,:}\|_2^2.
\]
Therefore, row by row,
\[
\begin{aligned}
    (v_{\mathrm{tot}})_i^2-(v_C)_i^2
    &=
    \|A_{i,:}\|_2^2+\|B_{i,:}\|_2^2
    +2\langle A_{i,:},B_{i,:}\rangle\\
    &\quad+
    2\langle A_{i,:},C_{i,:}\rangle
    +2\langle B_{i,:},C_{i,:}\rangle.
\end{aligned}
\]
Recalling that
\[
    (v_A)_i^2=\|A_{i,:}\|_2^2,
    \qquad
    \beta=\operatorname{Diag}(BC^\top),
\]
substitution proves \eqref{eq:constant-coefficient-sharp-decomposition}.  Multiplying that vector identity by \(\mathbf1_n^\top\) proves \eqref{eq:constant-column-sharp-decomposition}. The five displayed terms separate the variances of the two update components and their covariances with each other and with the initialization.
\end{proof}

\begin{lemma}[Size of the constant-column components]
\label{lem:constant-column-component-bounds}
Under \textnormal{(H1)}--\textnormal{(H4)}, let \(\boldsymbol\lambda\) be the vector from Lemma \ref{lem:constant-column-sharp-decomposition}.  With probability \(1-o(1)\),
\begin{equation}
\label{eq:constant-column-component-scales}
\begin{aligned}
    \|(\boldsymbol\lambda\circ v_A^{\circ2})\mathbf1_n^\top\|_2
        &\le n^{1-2\chi+o(1)},\\
    \|\bigl(\boldsymbol\lambda\circ
        \operatorname{Diag}(BB^\top)\bigr)\mathbf1_n^\top\|_2
        &\le n^{1-2\kappa-4\nu+o(1)},\\
    \|\bigl(2\boldsymbol\lambda\circ
        \operatorname{Diag}(AB^\top)\bigr)\mathbf1_n^\top\|_2
        &\le n^{1/2-2\chi+o(1)},\\
    \|\bigl(2\boldsymbol\lambda\circ
        \operatorname{Diag}(AC^\top)\bigr)\mathbf1_n^\top\|_2
        &\le n^{1/2-\chi+o(1)},\\
    \|(2\boldsymbol\lambda\circ\beta)\mathbf1_n^\top\|_2
        &\le
        |\rho|n^{1-\kappa-2\nu+o(1)}.
\end{aligned}
\end{equation}
\end{lemma}

\begin{proof}
For a constant-column matrix, the operator norm is the Euclidean norm of its row coefficient multiplied by the norm of the common sample vector. This converts the earlier aggregate variance bounds directly into matrix bounds. For any vector \(x\in\R^m\),
\begin{equation}
\label{eq:constant-column-vector-bound}
\begin{aligned}
    \|(\boldsymbol\lambda\circ x)\mathbf1_n^\top\|_2
    &=
    \|\boldsymbol\lambda\circ x\|_2\|\mathbf1_n\|_2\\
    &\le
    C_L\sqrt n\,\|x\|_2,
\end{aligned}
\end{equation}
where the coefficient is bounded by Lemma \ref{lem:constant-column-sharp-decomposition}, \eqref{eq:constant-divided-difference-bound}. Applying \eqref{eq:constant-column-vector-bound} to the five estimates in Lemma \ref{lem:hierarchy-conditional-variance-bounds}, as given in \eqref{eq:hierarchy-aggregate-variance-bounds}, proves \eqref{eq:constant-column-component-scales}.
\end{proof}

We now compare the size of each degree with the bulk spectral scale. The positive-degree terms are controlled by their total decay exponent. The constant-column term is treated using its covariance decomposition, so its contribution is accounted for throughout the truncation argument.

\begin{lemma}[Active-degree truncation]
\label{lem:active-degree-truncation}
Under \textnormal{(H1)}--\textnormal{(H4)}, the following hold with probability \(1-o(1)\).
\begin{enumerate}
    \item If \(\kappa>1/2\), then
    \begin{equation}
    \label{eq:full-hierarchy-small-large-kappa}
        \|\mathcal P_L(P_S,P_B)\|_2=o(\sqrt n).
    \end{equation}

    \item If \(1\le\ell_\kappa\le L\), then
    \begin{equation}
    \label{eq:active-degree-tail-small}
        \left\|
            \mathcal P_L(P_S,P_B)
            -\mathcal P_{\ell_\kappa}(P_S,P_B)
        \right\|_2
        =o(\sqrt n).
    \end{equation}
\end{enumerate}
\end{lemma}

\begin{proof}
Suppose first that \(\kappa>1/2\). We show that the full hierarchy is below the bulk scale, beginning with its positive-degree terms. Every nonconstant term in \(\mathcal P_L\) is indexed by \(a,r\ge0\) with \(a+r\ge1\).  Since \(\chi=\kappa+\nu\ge\kappa\),
\[
\begin{aligned}
    a\kappa+r\chi
    &\ge (a+r)\kappa\\
    &\ge \kappa\\
    &>\frac12.
\end{aligned}
\]
The degree estimate in Lemma \ref{lem:retained-hierarchy-size-rank}, \eqref{eq:hierarchy-term-size}, therefore bounds each such term by
\[
\begin{aligned}
    \left\|
        \operatorname{Diag}\!\left(
            \boldsymbol\psi_{a,r}^{[v_{\mathrm{tot}}]}
        \right)
        \left(
            P_S^{\circ a}\circ \wick{P_B^{\circ r}}
        \right)
    \right\|_2
    &\le n^{1-a\kappa-r\chi+o(1)}\\
    &=o(\sqrt n).
\end{aligned}
\]
There are only \(O_L(1)\) nonconstant terms, so their sum is also \(o(\sqrt n)\).

For the constant column, we estimate the variance change component by component. Lemma \ref{lem:constant-column-component-bounds} gives the five bounds in \eqref{eq:constant-column-component-scales}.  Each exponent is strictly less than \(1/2\).  Indeed, using \(\chi=\kappa+\nu\), \(\nu\ge0\), and \(\kappa>1/2\),
\[
\begin{aligned}
    1-2\chi&<0,\\
    1-2\kappa-4\nu&\le1-2\kappa\\
    &<0,\\
    \frac12-2\chi&<-\frac12,\\
    \frac12-\chi&<0,\\
    1-\kappa-2\nu&<\frac12.
\end{aligned}
\]
The decomposition in Lemma \ref{lem:constant-column-sharp-decomposition}, \eqref{eq:constant-column-sharp-decomposition}, writes the constant-column term as the sum of these five components.  Since \(|\rho|=O(1)\), each component is \(o(\sqrt n)\).  Therefore, the entire constant-column term is \(o(\sqrt n)\). Adding the constant and nonconstant contributions gives
\[
    \|\mathcal P_L(P_S,P_B)\|_2=o(\sqrt n).
\]
This proves \eqref{eq:full-hierarchy-small-large-kappa}.

Suppose next that \(1\le\ell_\kappa\le L\). We compare the complete hierarchy with its degree-truncated form. The constant-column term is the same in \(\mathcal P_L\) and \(\mathcal P_{\ell_\kappa}\), so it cancels in their difference. The hierarchy of Theorem \ref{thm:feature-hierarchy} is defined in \eqref{eq:active-polynomial-hierarchy}, which gives
\[
\begin{aligned}
    \mathcal P_L(P_S,P_B)
    -\mathcal P_{\ell_\kappa}(P_S,P_B)
    &=
    \sum_{\substack{a,r\ge0\\
                    \ell_\kappa+1\le a+r\le L}}
        \operatorname{Diag}\!\left(
            \boldsymbol\psi_{a,r}^{[v_{\mathrm{tot}}]}
        \right)
        \left(
            P_S^{\circ a}\circ \wick{P_B^{\circ r}}
        \right).
\end{aligned}
\]
If \(\ell_\kappa=L\), this sum is empty and \(\mathcal P_L=\mathcal P_{\ell_\kappa}\). For the remaining case, suppose that \(\ell_\kappa<L\).  The definition
\[
    \ell_\kappa
    =
    \min\!\left\{
        L,\left\lfloor\frac{1}{2\kappa}\right\rfloor
    \right\}
\]
then implies
\[
\begin{aligned}
    \ell_\kappa
    &=\left\lfloor\frac{1}{2\kappa}\right\rfloor,\\
    (\ell_\kappa+1)\kappa
    &>\frac12.
\end{aligned}
\]
For every term in the preceding difference, \(\chi\ge\kappa\) and \(a+r\ge\ell_\kappa+1\), so
\[
\begin{aligned}
    a\kappa+r\chi
    &\ge(a+r)\kappa\\
    &\ge(\ell_\kappa+1)\kappa\\
    &>\frac12.
\end{aligned}
\]
The strict inequality gives a positive power of decay relative to the bulk scale. The estimate from Lemma \ref{lem:retained-hierarchy-size-rank} in \eqref{eq:hierarchy-term-size} makes each term in \(\mathcal P_L-\mathcal P_{\ell_\kappa}\) \(o(\sqrt n)\).  Since \(L\) is fixed, there are only \(O_L(1)\) such terms, and hence
\[
    \left\|
        \mathcal P_L(P_S,P_B)
        -\mathcal P_{\ell_\kappa}(P_S,P_B)
    \right\|_2
    =o(\sqrt n).
\]
This conclusion also holds when \(\ell_\kappa=L\), because the difference is then zero.  This proves \eqref{eq:active-degree-tail-small}.
\end{proof}

\begin{proof}[Proof of Theorem~\ref{thm:feature-hierarchy}]
We assemble the result from the exact expansion, the Wick-remainder bound, and the degree truncation. These steps also preserve a finite factorization from which the rank bound follows. We work on the intersection of the high-probability events in Lemmas \ref{lem:excluded-Wick-terms-small}, \ref{lem:retained-hierarchy-size-rank}, and \ref{lem:active-degree-truncation}.  Since this is a finite intersection, it has probability \(1-o(1)\).

Lemma \ref{lem:exact-polynomial-hierarchy-decomposition} gives \eqref{eq:exact-hierarchy-plus-remainder}, the exact decomposition
\[
    F_1^{(L,\tau)}
    =
    F_B^{(L,\tau)}
    +\mathcal P_L(P_S,P_B)
    +\mathcal E_{\mathrm{Wick}}.
\]
Lemma \ref{lem:excluded-Wick-terms-small} bounds the remainder in \eqref{eq:excluded-Wick-terms-small}: \(\|\mathcal E_{\mathrm{Wick}}\|_2=o(\sqrt n)\).  Therefore,
\begin{equation}
\label{eq:full-polynomial-hierarchy-expansion}
    F_1^{(L,\tau)}
    =
    F_B^{(L,\tau)}
    +\mathcal P_L(P_S,P_B)
    +o(\sqrt n)
\end{equation}
in operator norm.

If \(\kappa>1/2\), Item~1 of Lemma \ref{lem:active-degree-truncation} gives \eqref{eq:full-hierarchy-small-large-kappa}, which together with \eqref{eq:full-polynomial-hierarchy-expansion} yields
\[
    \|F_1^{(L,\tau)}-F_B^{(L,\tau)}\|_2=o(\sqrt n),
\]
which proves \eqref{eq:hierarchy-no-spike-regime}.

Suppose now that \(1\le\ell_\kappa\le L\).  Substituting the estimate from Item~2 of Lemma \ref{lem:active-degree-truncation}, \eqref{eq:active-degree-tail-small}, into \eqref{eq:full-polynomial-hierarchy-expansion} gives
\[
    F_1^{(L,\tau)}
    =
    F_B^{(L,\tau)}
    +\mathcal P_{\ell_\kappa}(P_S,P_B)
    +o(\sqrt n)
\]
as desired.

For the rank, Lemma \ref{lem:retained-hierarchy-size-rank} gives \eqref{eq:hierarchy-rank-bound}:
\[
    \operatorname{rank}\bigl(
        \mathcal P_{\ell_\kappa}(P_S,P_B)
    \bigr)
    \le
    \binom{R+\ell_\kappa+1}{R+1}.
\]
Lemma \ref{lem:hierarchy-gradient-size-bounds} bounds the source rank in \eqref{eq:hierarchy-ABC-bounds} by \(R\le 2\). For fixed \(\ell_\kappa\), the quantity
\[
\begin{aligned}
    \binom{R+\ell_\kappa+1}{R+1}
    &=
    \binom{R+\ell_\kappa+1}{\ell_\kappa}
\end{aligned}
\]
is nondecreasing in \(R\).  Therefore,
\[
\begin{aligned}
    \binom{R+\ell_\kappa+1}{R+1}
    &\le \binom{\ell_\kappa+3}{\ell_\kappa}\\
    &=\binom{\ell_\kappa+3}{3}.
\end{aligned}
\]

The entrywise bounds in \eqref{eq:hierarchy-entrywise-convergence} follow from Lemma~\ref{lem:entrywise-feature-stability}. That lemma transfers uniform preactivation bounds through the full activation and its fixed-degree truncation. This completes the proof.
\end{proof}

\begin{lemma}[Entrywise convergence to the bulk reference]
    \label{lem:entrywise-feature-stability}
    Suppose Assumptions~\ref{assumption:network}, \ref{assumption:scaling-nmd}, \ref{assumption:residue}, and~\ref{assumption:activation} hold, with
    \[
        \kappa>0,\qquad 0\le\nu<\frac12,\qquad |\rho|=O(1),\qquad
        |\rho|n^{\nu-1/2}\log n\le n^{-\kappa+o(1)}.
    \]
    For fixed \(L\), with probability \(1-o(1)\),
    \begin{equation}
        \label{eq:preactivation-entrywise-bound}
        \bigl\|W_1\widetilde X^\top
              -\rho W_0\widetilde X_B^\top\bigr\|_{\max}
        \le n^{-\kappa+o(1)},
    \end{equation}
    and
    \begin{equation}
        \label{eq:feature-entrywise-bound}
        \max\left\{
            \|F_1-F_B\|_{\max},\,
            \bigl\|F_1^{(L,\tau)}-F_B^{(L,\tau)}\bigr\|_{\max}
        \right\}
        \le n^{-\kappa+o(1)}=o(1).
    \end{equation}
\end{lemma}

\begin{proof}
Recall the exact decomposition \(W_1\widetilde X^\top=U+P_S+P_B+Q_B\), where \(U=\rho W_0\widetilde X_B^\top\). On the event of Lemma~\ref{lem:hierarchy-gradient-size-bounds}, equations~\eqref{eq:hierarchy-ABC-bounds} and~\eqref{eq:hierarchy-spike-entry-bound} give
\[
    \begin{gathered}
        \|P_S\|_{\max}\le n^{-\kappa+o(1)},\qquad
        \|A\|_{2,\infty}\le n^{-\chi+o(1)},\\
        \|B\|_{2,\infty}\le n^{-\kappa-2\nu+o(1)},\qquad
        \|C\|_{\mathrm{op}}=O(1),
    \end{gathered}
\]
where \(\chi=\kappa+\nu\). Intersect this event with the events on which Lemma~\ref{lem:tau_uniform_bound} and item~\textnormal{(F)} of Assumption~\ref{assumption:activation} bound \(\tau_i\) and \(c_k^{\tau_i}\), uniformly over \(i\le m\) and \(k\le L\). All of these bounds therefore hold together with probability \(1-o(1)\).

Conditional on \(\mathscr F_{\mathrm{fix}}\), \((P_B)_{ij}=A_{i,:}g_j\), \((Q_B)_{ij}=B_{i,:}g_j\), and \(U_{ij}=C_{i,:}g_j\), where \(g_j\) are independent standard Gaussian vectors. For each \(M\in\{A,B,C\}\), Gaussian tail bounds and a union bound over the \(3mn\) entries give
\[
    |M_{i,:}g_j|\le\sqrt{6\log n}\,\|M_{i,:}\|_2
\]
simultaneously, with conditional probability at least \(1-6mn\,n^{-3}=1-O(n^{-1})\). Consequently,
\[
    \|P_B\|_{\max}\le n^{-\chi+o(1)},\qquad
    \|Q_B\|_{\max}\le n^{-\kappa-2\nu+o(1)},\qquad
    \|U\|_{\max}\le C\sqrt{\log n}.
\]
Since \(\nu\ge0\) and \(P=P_S+P_B\),
\[
    \|P+Q_B\|_{\max}
    \le\|P_S\|_{\max}+\|P_B\|_{\max}+\|Q_B\|_{\max}
    \le n^{-\kappa+o(1)}.
\]
This proves~\eqref{eq:preactivation-entrywise-bound}. Lipschitz continuity of \(\sigma\) transfers the preactivation bound to the full feature map:
\[
    \|F_1-F_B\|_{\max}
    \le\operatorname{Lip}(\sigma)\,\|P+Q_B\|_{\max}
    \le n^{-\kappa+o(1)}.
\]

For the truncated features, the uniform bounds on \(\tau_i\) and \(c_k^{\tau_i}\), together with Proposition~\ref{prop:generalized-Hermite-explicit}, specifically equation~\eqref{eq:generalized-Hermite-explicit}, imply
\[
    \max_{i\le m}\bigl|(\sigma_L^{\tau_i})'(t)\bigr|
    \le C_L(1+|t|)^{L-1},\qquad t\in\mathbb R.
\]
Because \(\kappa>0\), we have \(\|P+Q_B\|_{\max}\le1\) for all sufficiently large \(n\) on the event above. Every point between \(U_{ij}\) and \(U_{ij}+P_{ij}+(Q_B)_{ij}\) therefore has absolute value at most \(C\sqrt{\log n}+1\). Applying the mean value theorem entrywise yields
\[
    \begin{aligned}
        \bigl\|F_1^{(L,\tau)}-F_B^{(L,\tau)}\bigr\|_{\max}
        &\le C_L(1+\sqrt{\log n})^{L-1}\|P+Q_B\|_{\max}\\
        &\le n^{-\kappa+o(1)}=o(1),
    \end{aligned}
\]
where the logarithmic factor is absorbed into \(n^{o(1)}\) because \(L\) is fixed. Averaging over the conditioning variables preserves probability \(1-o(1)\), completing the proof.
\end{proof}

\subsubsection{Supporting Preactivation Estimates}

The following estimates provide the bounded variance parameters, small residual update, and finite set of retained directions used in the hierarchy argument. Their proofs trace each estimate to the Gaussian design, spherical initialization, and stated scale conditions.

\begin{lemma}[Uniform bound on the Hermite parameters]
\label{lem:tau_uniform_bound}
\mbox{}\par Suppose the rows \(w_1^{(0)},\ldots,w_m^{(0)}\) of \(W_0\) are i.i.d.\ uniform on \(\mathbb S^{d-1}\), suppose that \(\|\Sigma_B\|_2=O(1)\), \(m\asymp n\asymp d\), and \(0\le\nu<1/2\). Then, with probability \(1-o(1)\),
\[
    \max_{1\le i\le m}\tau_i=O(1).
\]
\end{lemma}

\begin{proof}
Recall that
\[
    \tau_i^2
    =
    w_i^{(0)\top}\Sigma_B w_i^{(0)}
    +
    n^{2\nu}
    \bigl(w_i^{(0)\top}q\bigr)^2.
\]
Since \(\|w_i^{(0)}\|_2=1\),
\[
    w_i^{(0)\top}\Sigma_B w_i^{(0)}
    \le
    \|\Sigma_B\|_2
    =
    O(1).
\]
Moreover, spherical concentration and a union bound over \(m\asymp n\) rows give
\[
    \max_{1\le i\le m}
    \left|
        w_i^{(0)\top}q
    \right|
    \le
    n^{-1/2+o(1)}
\]
with probability \(1-o(1)\). Therefore,
\[
    n^{2\nu}
    \max_{1\le i\le m}
    \bigl(w_i^{(0)\top}q\bigr)^2
    \le
    n^{2\nu-1+o(1)}
    =
    o(1),
\]
because \(\nu<1/2\). Combining the bounded bulk contribution with this vanishing spike contribution gives the asserted uniform variance bound.
\end{proof}

\begin{lemma}[Size bounds for the residual analysis]
\label{lem:linear_residual_size_bounds}
Set \( \chi\coloneqq\kappa+\nu, \quad \rho\coloneqq1-\eta\lambda_{\mathrm{wd}}, \) and define \( \|M\|_{2,\infty} \coloneqq \max_i\|M_{i,:}\|_2. \) Assume \textnormal{(H1)}--\textnormal{(H4)}. Then, with probability \(1-o(1)\), the following hold.
\begin{enumerate}
    \item   \(\displaystyle \left\| \eta E_{\mathrm{bulk}}\Sigma_B^{1/2} \right\|_2 \le n^{-\chi+o(1)} \)
    \item  \(\displaystyle \left\| \rho W_0\Sigma_B^{1/2} \right\|_2 = O(1). \)
    \item Let
            \[
                A\coloneqq
                \eta G_{\mathrm{lr}}\Sigma_B^{1/2}.
            \]
            There exist an integer \(R \le 2\), vectors \(u_1,\ldots,u_R\in\R^m\), and unit vectors \(\xi_1,\ldots,\xi_R\in\R^d\) such that
            \[
                A=\sum_{t=1}^R u_t\xi_t^\top,
                \qquad
                \|\xi_t\|_2=1,
                \qquad
                \max_{t\le R}\|u_t\|_\infty
                \le n^{-\chi+o(1)}.
            \]
            Consequently,
            \[
                \operatorname{rank}(A)\le R \le 2,
                \qquad
                \|A\|_{2,\infty}
                \le n^{-\chi+o(1)}.
            \]
    \item \(\displaystyle n^\nu\|W_1q\|_\infty \le n^{-\kappa+o(1)}. \)
    \item \(\displaystyle \|P_S\|_{\max} \le n^{-\kappa+o(1)}. \)
    \item \(\displaystyle \|P_B\|_{\max} \le n^{-\chi+o(1)}. \)
    \item \(\displaystyle \|P\|_{\max} \le n^{-\kappa+o(1)}. \) In addition, \( \rank(P) \le 3. \)
\end{enumerate}
\end{lemma}
\begin{proof}
We establish the seven bounds in the order in which their inputs become available. The first two control the residual update and the bulk initialization. The next bound identifies finitely many gradient directions with small row coefficients. We then evaluate these components on the spike and on fresh Gaussian observations to obtain the entrywise bounds. Condition \textnormal{(H2)} gives, with probability $1-o(1)$, $\|r_{\mathrm{tr}}\|_2\le n^{1/2+o(1)}$ and $\|r_{\mathrm{tr}}\|_\infty \le n^{o(1)}$. We intersect this event with the Gaussian design and spherical initialization events so that the following size bounds hold together:
\[
    \|X_B\|_2\le n^{1/2+o(1)},
    \quad
    \|r_{\mathrm{tr}}\|_\infty\le n^{o(1)},
    \quad
    \|z\|_2\le n^{1/2+o(1)},
\]
\[
    \|\widetilde z\|_\infty\le n^{o(1)},
    \quad
    \|W_0\|_2=O(1),
    \quad
    \|\Sigma_B^{1/2}\|_2=O(1).
\]
Since \(r_{\mathrm{tr}} \in \mathbb{R}^n\),
\[
    \|r_{\mathrm{tr}}\|_2
    \le
    \sqrt n\,\|r_{\mathrm{tr}}\|_\infty
    \le
    n^{1/2+o(1)}.
\]

\medskip

\paragraph*{Item 1: $\|\eta E_{\mathrm{bulk}}\Sigma_B^{1/2}\|_2$.}
We first bound the operator norm of the centered derivative matrix
\[
    D_\partial
    = \sigma'(XW_0^\top)-\mathbf{1}_n\mu^\top
    \in \mathbb{R}^{n\times m}.
\]
Condition on $W_0$. The inputs have the representation $x_k=\Sigma^{1/2}g_k$ in distribution, with independent $g_k\sim\mathcal{N}(0,I_d)$. Since $\mu=\E[\sigma'(W_0x_k)\mid W_0]$, the rows of $D_\partial$ are conditionally independent and centered.

Fix a unit vector $u\in\mathbb{R}^m$ and set $f_u(g)=u^\top\sigma'(W_0\Sigma^{1/2}g)$. By Cauchy--Schwarz and the coordinatewise Lipschitz bound from Assumption~\ref{assumption:activation}\textnormal{(G)},
\[
    \begin{aligned}
        |f_u(g)-f_u(h)|
        &\le \bigl\|\sigma'(W_0\Sigma^{1/2}g)
                    -\sigma'(W_0\Sigma^{1/2}h)\bigr\|_2\\
        &\le \operatorname{Lip}(\sigma')\,
             \|W_0\Sigma^{1/2}(g-h)\|_2
         \le K\|g-h\|_2,
    \end{aligned}
\]
Here $K=\operatorname{Lip}(\sigma')\,\|W_0\Sigma^{1/2}\|_{\mathrm{op}}$ is fixed conditional on $W_0$. Each $(D_\partial u)_k$ has the conditional law of $f_u(g_k)-\E[f_u(g_k)\mid W_0]$. Gaussian concentration therefore gives $\E[\exp(s(D_\partial u)_k)\mid W_0]\le\exp(s^2K^2/2)$ for every $s\in\mathbb{R}$. For a unit vector $v\in\mathbb{R}^n$, conditional row independence therefore gives
\[
    \begin{aligned}
        \E\!\left[\exp(sv^\top D_\partial u)\mid W_0\right]
        &= \prod_{k=1}^n
           \E\!\left[\exp\!\bigl(sv_k(D_\partial u)_k\bigr)\mid W_0\right]\\
        &\le \exp\!\left(\frac{s^2K^2}{2}\sum_{k=1}^n v_k^2\right)
         = \exp(s^2K^2/2).
    \end{aligned}
\]

To pass from a fixed pair $(u,v)$ to the operator norm, take $1/4$-nets $\mathcal{N}_m$ and $\mathcal{N}_n$ of the respective unit spheres, with $|\mathcal{N}_m|\le 9^m$ and $|\mathcal{N}_n|\le 9^n$. For unit $u,v$, take net points $u_0,v_0$ within distance $1/4$. Then
\[
    \begin{aligned}
        |v^\top D_\partial u-v_0^\top D_\partial u_0|
        &\le |(v-v_0)^\top D_\partial u|
             +|v_0^\top D_\partial(u-u_0)|\\
        &\le \tfrac12\|D_\partial\|_{\mathrm{op}}.
    \end{aligned}
\]
Taking the supremum over $u,v$ and moving the last term to the left gives
\[
    \|D_\partial\|_{\mathrm{op}}
    \le 2\max_{u_0\in\mathcal{N}_m,\,v_0\in\mathcal{N}_n}
             |v_0^\top D_\partial u_0|.
\]
If $K=0$, each centered projection vanishes and $D_\partial=0$. For $K>0$, the two-sided subgaussian tail and a union bound give
\[
    \Pr\!\left(\|D_\partial\|_{\mathrm{op}}>2t \,\middle|\, W_0\right)
    \le 2\cdot 9^{m+n}\exp\!\left(-\frac{t^2}{2K^2}\right).
\]
Taking $t=CK\sqrt{m+n}$ with a sufficiently large constant $C$ makes the right-hand side at most $2e^{-(m+n)}$. On the initialization event above, $\|W_0\|_{\mathrm{op}}=O(1)$. Also, $\|\Sigma^{1/2}\|_{\mathrm{op}}^2 \le \|\Sigma_B\|_{\mathrm{op}}+n^{2\nu}=O(n^{2\nu})$. It follows that $K=O(n^\nu)$ on this event. Since $m\asymp n$, we obtain $\|D_\partial\|_{\mathrm{op}}\le C'n^{1/2+\nu}$ with probability $1-o(1)$.

We now intersect this event with the design and residual bounds at the start of the proof. In the gradient decomposition \eqref{eq:hierarchy-gradient-decomposition}, multiplying $D_\partial$ on the left and right by the two diagonal matrices gives
\[
    E=\frac{\gamma_m}{n}
      X_B^\top\operatorname{Diag}(r_{\mathrm{tr}})
      D_\partial\operatorname{Diag}(a_{\mathrm{out}}),
    \qquad E_{\mathrm{bulk}}=E^\top.
\]
Since $\|a_{\mathrm{out}}\|_\infty=1$, submultiplicativity yields
\[
    \begin{aligned}
        \|E_{\mathrm{bulk}}\|_{\mathrm{op}}
        &\le \frac{\gamma_m}{n}\,
             \|X_B\|_{\mathrm{op}}\,\|r_{\mathrm{tr}}\|_\infty\,
             \|D_\partial\|_{\mathrm{op}}\\
        &\le \frac{\gamma_m}{n}\,
             n^{1/2+o(1)}\,n^{o(1)}\,C'n^{1/2+\nu}
         \le \gamma_m n^{\nu+o(1)}.
    \end{aligned}
\]
Finally, $\|\Sigma_B^{1/2}\|_{\mathrm{op}}=O(1)$, and \textnormal{(H4)} gives $\eta\gamma_m=n^{-\kappa-2\nu+o(1)}$. Hence
\[
    \|\eta E_{\mathrm{bulk}}\Sigma_B^{1/2}\|_{\mathrm{op}}
    \le \eta\gamma_m n^{\nu+o(1)}
    = n^{-\kappa-\nu+o(1)}
    = n^{-\chi+o(1)}.
\]

\medskip

\paragraph*{Item 2: $\left\|\rho W_0 \Sigma_B^{\frac{1}{2}}\right\|_2$.}
The bulk initialization retains bounded operator norm because the carry-over factor, spherical weight matrix, and bulk covariance factor are all bounded. In particular, the assumption \(|\rho|=O(1)\) gives
\[
    \begin{aligned}
        \left\|
            \rho W_0\Sigma_B^{1/2}
        \right\|_2
        &\le
        |\rho|\,
        \|W_0\|_2
        \|\Sigma_B^{1/2}\|_2 \\
        &=
        O(1).
    \end{aligned}
\]

\medskip

\paragraph*{Item 3: \(\eta G_{\mathrm{lr}}\Sigma_B^{1/2}\).} We factor the retained gradient source by source. Normalizing each source direction gives unit right factors, and the size estimates then apply to the corresponding hidden-unit coefficients. Recall that
\[
    G_{\mathrm{lr}}
    =
    (S_1+S_{12}+S_2)^\top,
\]
where
\[
\begin{aligned}
    S_1
    &=
    \frac{\gamma_m}{n}
    (X_B^\top r_{\mathrm{tr}})
    (a_{\mathrm{out}}\circ\mu)^\top,\\
    S_{12}
    &=
    \gamma_m n^\nu
    \frac{z^\top r_{\mathrm{tr}}}{n}\,
    q(a_{\mathrm{out}}\circ\mu)^\top,\\
    S_2
    &=
    \frac{\gamma_m n^\nu}{n}
    q\left[
        z^\top
        \left(
            (r_{\mathrm{tr}}a_{\mathrm{out}}^\top)
            \circ
            \sigma'_\perp(XW_0^\top)
        \right)
    \right].
\end{aligned}
\]
Set
\[
    b_1
    \coloneqq
    \Sigma_B^{1/2}X_B^\top r_{\mathrm{tr}},
    \qquad
    b_q
    \coloneqq
    \Sigma_B^{1/2}q.
\]
Whenever one of these vectors is zero, we omit the corresponding rank-one terms. Otherwise, define
\[
    \xi_1
    \coloneqq
    \frac{b_1}{\|b_1\|_2},
    \qquad
    \xi_q
    \coloneqq
    \frac{b_q}{\|b_q\|_2}.
\]

For the \(S_1\) contribution, define
\[
    u_1
    \coloneqq
    \frac{\eta\gamma_m}{n}
    (a_{\mathrm{out}}\circ\mu)\|b_1\|_2.
\]
Then
\[
    \eta S_1^\top\Sigma_B^{1/2}
    =
    u_1\xi_1^\top.
\]
Since \((a_{\mathrm{out}})_i\in\{\pm1\}\), the entries of \(\mu\) are uniformly bounded, and
\[
\begin{aligned}
    \|b_1\|_2
    &\le
    \|\Sigma_B^{1/2}\|_2
    \|X_B\|_2
    \|r_{\mathrm{tr}}\|_2\\
    &\le
    n^{1+o(1)},
\end{aligned}
\]
we obtain
\[
\begin{aligned}
    \|u_1\|_\infty
    &\le
    \frac{\eta\gamma_m}{n}
    \|a_{\mathrm{out}}\circ\mu\|_\infty
    \|b_1\|_2\\
    &\le
    \eta\gamma_m n^{o(1)}\\
    &=
    n^{-\kappa-2\nu+o(1)}
    \le
    n^{-\chi+o(1)}.
\end{aligned}
\]

For the \(S_{12}\) contribution, define
\[
    u_{12}
    \coloneqq
    \eta\gamma_m n^\nu
    \frac{z^\top r_{\mathrm{tr}}}{n}
    (a_{\mathrm{out}}\circ\mu)\|b_q\|_2.
\]
Then
\[
    \eta S_{12}^\top\Sigma_B^{1/2}
    =
    u_{12}\xi_q^\top.
\]
Using
\[
    |z^\top r_{\mathrm{tr}}|
    \le
    \|z\|_2\|r_{\mathrm{tr}}\|_2
    \le n^{1+o(1)}
\]
and
\[
    \|b_q\|_2
    \le
    \|\Sigma_B^{1/2}\|_2\|q\|_2
    =
    O(1),
\]
we obtain
\[
\begin{aligned}
    \|u_{12}\|_\infty
    &\le
    \eta\gamma_m n^{\nu+o(1)}\\
    &=
    n^{-\chi+o(1)}.
\end{aligned}
\]

For the \(S_2\) contribution, set
\[
    s
    \coloneqq
    \left[
        z^\top
        \left(
            (r_{\mathrm{tr}}a_{\mathrm{out}}^\top)
            \circ
            \sigma'_\perp(XW_0^\top)
        \right)
    \right]^\top
    \in\R^m
\]
and define
\[
    u_2
    \coloneqq
    \frac{\eta\gamma_m n^\nu}{n}
    s\|b_q\|_2.
\]
Then
\[
    \eta S_2^\top\Sigma_B^{1/2}
    =
    u_2\xi_q^\top.
\]
For every \(i\),
\[
    s_i
    =
    (a_{\mathrm{out}})_i
    z^\top\operatorname{Diag}(r_{\mathrm{tr}})
    [\sigma'_\perp(XW_0^\top)]_{:,i}.
\]
Since \(\sigma'\) is bounded,
\[
    \max_i
    \|[\sigma'_\perp(XW_0^\top)]_{:,i}\|_2
    \le C_{\sigma'}\sqrt n
\]
for a constant \(C_{\sigma'}<\infty\). Therefore,
\[
\begin{aligned}
    |s_i|
    &\le
    |(a_{\mathrm{out}})_i|\,
    \|z\|_2
    \|r_{\mathrm{tr}}\|_\infty
    \|[\sigma'_\perp(XW_0^\top)]_{:,i}\|_2\\
    &\le
    n^{1+o(1)}
\end{aligned}
\]
uniformly in \(i\). Hence
\[
\begin{aligned}
    \|u_2\|_\infty
    &\le
    \frac{\eta\gamma_m n^\nu}{n}
    \|s\|_\infty
    \|b_q\|_2\\
    &\le
    \eta\gamma_m n^{\nu+o(1)}\\
    &=
    n^{-\chi+o(1)}.
\end{aligned}
\]

The \(S_{12}\) and \(S_2\) contributions share the right factor \(\xi_q\), so their sum is \((u_{12}+u_2)\xi_q^\top\). The preceding estimates give
\[
    \|u_{12}+u_2\|_\infty
    \le \|u_{12}\|_\infty+\|u_2\|_\infty
    \le n^{-\chi+o(1)}.
\]
Omitting zero terms and relabeling the remaining factors, we have
\[
    \eta G_{\mathrm{lr}}\Sigma_B^{1/2}
    =
    \sum_{t=1}^R u_t\xi_t^\top,
    \qquad
    R \le 2,
\]
where
\[
    \|\xi_t\|_2=1,
    \qquad
    \max_{t\le R}\|u_t\|_\infty
    \le n^{-\chi+o(1)}.
\]
In particular,
\[
    \operatorname{rank}
    \left(
        \eta G_{\mathrm{lr}}\Sigma_B^{1/2}
    \right)
    \le R \le 2,
\]
and, for every row \(i\),
\[
\begin{aligned}
    \left\|
        \left(
            \eta G_{\mathrm{lr}}
            \Sigma_B^{1/2}
        \right)_{i,:}
    \right\|_2
    &\le
    \sum_{t=1}^R
        |(u_t)_i|\,\|\xi_t\|_2\\
    &\le
    R\max_{t\le R}\|u_t\|_\infty\\
    &\le
    n^{-\chi+o(1)}.
\end{aligned}
\]
Therefore,
\[
    \left\|
        \eta G_{\mathrm{lr}}\Sigma_B^{1/2}
    \right\|_{2,\infty}
    \le
    n^{-\chi+o(1)}.
\]

\medskip

\paragraph*{Item 4: $n^\nu \|W_1q\|_\infty$.}
We now evaluate the updated weights on the input-spike direction. The action of \(W_1\) on \(q\) has an inherited initialization component, a retained gradient component, and a residual component. The scale condition controls the inherited term, and the preceding gradient estimates control the two update terms. Recall that
\[
    W_1
    =
    \rho W_0
    +
    \eta G_{\mathrm{lr}}
    +
    \eta E_{\mathrm{bulk}}.
\]

For the initialization contribution, spherical concentration and a union bound over the \(m\asymp n\) rows give
\[
    \|W_0q\|_\infty
    \le n^{-1/2}\log n
\]
with probability \(1-o(1)\). Therefore,
\[
\begin{aligned}
    n^\nu|\rho|\|W_0q\|_\infty
    &\le
    |\rho|\,n^{\nu-\frac12}\log n \\
    &\le
    n^{-\kappa+o(1)}
\end{aligned}
\]
by the inherited-spike scale condition in \textnormal{(H4)}.

For the \(S_1\) contribution,
\[
\begin{aligned}
    |(S_1^\top q)_i|
    &=
    \frac{\gamma_m}{n}
    |(a_{\mathrm{out}})_i\mu_i|
    |q^\top X_B^\top r_{\mathrm{tr}}| \\
    &\le
    \frac{\gamma_m}{n}
    |(a_{\mathrm{out}})_i\mu_i|
    \|q\|_2
    \|X_B^\top r_{\mathrm{tr}}\|_2 \\
    &\le
    \gamma_m n^{o(1)}.
\end{aligned}
\]
Therefore,
\[
    \|\eta S_1^\top q\|_\infty
    \le
    \eta\gamma_m n^{o(1)}
    =
    n^{-\kappa-2\nu+o(1)}.
\]

For the \(S_{12}\) contribution,
\[
\begin{aligned}
    |(S_{12}^\top q)_i|
    &=
    \gamma_m n^\nu
    \frac{|z^\top r_{\mathrm{tr}}|}{n}
    |(a_{\mathrm{out}})_i\mu_i|
    \|q\|_2^2 \\
    &\le
    \gamma_m n^{\nu+o(1)}.
\end{aligned}
\]
Hence
\[
    \|\eta S_{12}^\top q\|_\infty
    \le
    n^{-\chi+o(1)}.
\]

Finally,
\[
    S_2^\top q
    =
    \frac{\gamma_m n^\nu}{n}
    \left(
        z^\top\bigl(
            (r_{\mathrm{tr}}a_{\mathrm{out}}^\top)
            \circ \sigma'_\perp(XW_0^\top)
        \bigr)
    \right)^\top\|q\|_2^2.
\]
Using
\[
    \left\|
        z^\top\bigl(
            (r_{\mathrm{tr}}a_{\mathrm{out}}^\top)
            \circ \sigma'_\perp(XW_0^\top)
        \bigr)
    \right\|_\infty
    \le n^{1+o(1)},
\]
we obtain
\[
    \|\eta S_2^\top q\|_\infty
    \le
    \eta\gamma_m n^{\nu+o(1)}
    =
    n^{-\chi+o(1)}.
\]
Combining these three estimates gives
\[
    \|\eta G_{\mathrm{lr}}q\|_\infty
    \le
    n^{-\chi+o(1)}.
\]
Therefore,
\[
    n^\nu\|\eta G_{\mathrm{lr}}q\|_\infty
    \le
    n^{-\kappa+o(1)}.
\]

For the residual contribution, the operator estimate in Item~1 also bounds its action on the unit spike direction:
\[
    \eta\|E_{\mathrm{bulk}}\|_2
    \le
    n^{-\chi+o(1)}.
\]
Thus
\[
\begin{aligned}
    n^\nu\|\eta E_{\mathrm{bulk}}q\|_\infty
    &\le
    n^\nu\|\eta E_{\mathrm{bulk}}q\|_2 \\
    &\le
    n^\nu
    \eta\|E_{\mathrm{bulk}}\|_2
    \|q\|_2 \\
    &\le
    n^\nu n^{-\chi+o(1)} \\
    &=
    n^{-\kappa+o(1)}.
\end{aligned}
\]

Adding the initialization, low-rank-gradient, and residual contributions yields
\[
    n^\nu\|W_1q\|_\infty
    \le
    n^{-\kappa+o(1)}.
\]

\medskip

\paragraph*{Item 5: $P_S$.}
The input-spike preactivation is a rank-one product. Its maximum entry is therefore the product of the two factor maxima. Since
\[
    P_S
    =
    W_1\widetilde X_S^\top
    =
    n^\nu(W_1q)\widetilde z^\top,
\]
we obtain
\[
\begin{aligned}
    \|P_S\|_{\max}
    &=
    n^\nu
    \|W_1q\|_\infty
    \|\widetilde z\|_\infty \\
    &\le
    n^{-\kappa+o(1)}.
\end{aligned}
\]

\medskip

\paragraph*{Item 6: $P_B$.}
The retained bulk update is evaluated on fresh Gaussian inputs. Conditional on the gradient-stage information, its row norms determine the variance of every evaluated entry. We use this to control
\[
    P_B
    =
    \eta G_{\mathrm{lr}}\widetilde X_B^\top.
\]
Conditional on \(\mathscr F_{\mathrm{fix}}\), write
\[
    \widetilde x_{B,j}
    =
    \Sigma_B^{1/2}g_j,
    \quad
    g_j\overset{\mathrm{i.i.d.}}{\sim}N(0,I_d).
\]
Then
\[
    (P_B)_{ij}
    =
    \left(\eta G_{\mathrm{lr}}\Sigma_B^{1/2}\right)_{i,:}g_j.
\]
The rowwise estimate proved above gives
\[
    \max_i\left\|\left(\eta G_{\mathrm{lr}}\Sigma_B^{1/2}\right)_{i,:}\right\|_2
    \le
    n^{-\chi+o(1)}.
\]
Thus, conditionally on \(\mathscr F_{\mathrm{fix}}\), each \((P_B)_{ij}\) is centered Gaussian with variance at most \(n^{-2\chi+o(1)}\). For every fixed \(\varepsilon>0\), the Gaussian tail bound and a union bound over \(m n=O(n^2)\) entries give
\[
\begin{aligned}
    \mathbb P\!\left(
        \|P_B\|_{\max}>n^{-\chi+\varepsilon}
        \mathrel{\big|}\mathscr F_{\mathrm{fix}}
    \right)
    &\le
    2mn\exp\!\left(-n^{2\varepsilon-o(1)}/2\right)\\
    &=o(1).
\end{aligned}
\]
Choosing a sequence \(\varepsilon\downarrow0\) slowly enough that these probability bounds remain valid gives
\[
    \|P_B\|_{\max}
    \le
    n^{-\chi+o(1)}
\]
with probability \(1-o(1)\).

\medskip

\paragraph*{Item 7: $P$.}
We combine the spike and Gaussian update bounds to control the full retained preactivation. Since \(\chi=\kappa+\nu\ge\kappa\),
\[
\begin{aligned}
    \|P\|_{\max}
    &\le
    \|P_S\|_{\max}
    +
    \|P_B\|_{\max} \\
    &\le
    n^{-\kappa+o(1)}.
\end{aligned}
\]

Finally,
\[
    \rank(P_S)\le1.
\]
Moreover,
\[
\begin{aligned}
    \rank(P_B)
    &=
    \rank\!\left(
        \eta G_{\mathrm{lr}}\widetilde X_B^\top
    \right) \\
    &\le
    \rank(G_{\mathrm{lr}}) \\
    &\le
    \rank(S_1)+\rank(S_{12}+S_2) \\
    &\le
    2.
\end{aligned}
\]
Therefore,
\[
    \rank(P)
    \le
    \rank(P_S)+\rank(P_B)
    \le
    3.
\]
The entrywise estimate follows from the larger of the two component scales, and the rank estimate counts their retained source factors. This proves all seven items.
\end{proof}

\subsection{Additional Proofs}
\label{app:additional-feature-proofs}

\begin{proof}[Proof of Corollary~\ref{cor:untrained-feature-baseline}]
We apply the Hermite expansion and operator-norm estimates from the proof of Theorem~\ref{thm:feature-hierarchy} to the full-input untrained features. The argument has three steps: expand the features exactly, bound the mixed terms involving the Gaussian background, and retain the pure input-spike powers through degree \(\ell_\nu\). This calculation applies for every learning-rate sequence.

For this proof, write
\[
    P_{S,0}\coloneqq\rho W_0\widetilde X_S^\top
        =\rho n^\nu(W_0q)\widetilde z^\top,
    \qquad
    C\coloneqq\rho W_0\Sigma_B^{1/2}.
\]
As in the main theorem, \(U=\rho W_0\widetilde X_B^\top\). Conditional on \(\mathscr F_{\mathrm{fix}}\), the initialization, the training variables, and \(\widetilde z\) are fixed. The background inputs \(\widetilde x_{B,j}=\Sigma_B^{1/2}g_j\), \(j\in[n]\), are generated by independent \(g_j\sim\mathcal N(0,I_d)\). In particular, \(P_{S,0}\) is fixed under this conditioning and
\[
    U_{ij}=C_{i,:}g_j,
    \qquad
    \operatorname{Var}(U_{ij}\mid\mathscr F_{\mathrm{fix}})
       =\|C_{i,:}\|_2^2=(v_C)_i^2.
\]
All polynomial identities below include zero variances through the convention \(\he_k^0(t)=t^k\).

Starting from the definition of the truncated features,
\[
    [F_0^{(L,\tau)}]_{ij}
    =\sum_{k=0}^L c_k^{\tau_i}
        \he_k^{\tau_i}\bigl(U_{ij}+(P_{S,0})_{ij}\bigr).
\]
Proposition~\ref{prop:binom}  separates the fixed shift:
\[
    \he_k^{\tau_i}\bigl(U_{ij}+(P_{S,0})_{ij}\bigr)
    =\sum_{a=0}^k\binom{k}{a}(P_{S,0})_{ij}^{a}
        \he_{k-a}^{\tau_i}(U_{ij}).
\]
Lemma~\ref{lem:hermite_variance_change} then expresses the remaining polynomial at the conditional bulk variance:
\[
    \he_{k-a}^{\tau_i}(U_{ij})
    =\sum_{p=0}^{\lfloor(k-a)/2\rfloor}
        \frac{(k-a)!}{2^pp!(k-a-2p)!}
        \bigl((v_C)_i^2-\tau_i^2\bigr)^p
        \he_{k-a-2p}^{(v_C)_i}(U_{ij}).
\]
Here \(a\) counts powers of the fixed input spike and \(p\) counts variance contractions. Set \(e=k-a-2p\), the remaining bulk Wick degree. Since
\[
    \binom{k}{a}\frac{(k-a)!}{2^pp!(k-a-2p)!}
    =\frac{(a+e+2p)!}{a!\,e!\,2^pp!},
\]
substitution and reindexing give
\[
\begin{aligned}
    [F_0^{(L,\tau)}]_{ij}
    &=\sum_{\substack{a,e\ge0\\a+e\le L}}
        \left[
        \sum_{p=0}^{\lfloor(L-a-e)/2\rfloor}
            \frac{(a+e+2p)!c_{a+e+2p}^{\tau_i}}
                 {a!\,e!\,2^pp!}
            \bigl((v_C)_i^2-\tau_i^2\bigr)^p
        \right]
        (P_{S,0})_{ij}^{a}\he_e^{(v_C)_i}(U_{ij})\\
    &=\sum_{\substack{a,e\ge0\\a+e\le L}}
        (\boldsymbol\psi_{a,e}^{[v_C]})_i
        (P_{S,0})_{ij}^{a}\he_e^{(v_C)_i}(U_{ij}).
\end{aligned}
\]
The second equality is exactly the coefficient definition \eqref{eq:hierarchy-coefficient-definition}. Write \([\wick{U^{\circ e}}]_{ij}=\he_e^{(v_C)_i}(U_{ij})\), with \(\wick{U^{\circ0}}=\mathbf1_m\mathbf1_n^\top\). By Lemma~\ref{lem:exact-polynomial-hierarchy-decomposition}, specifically~\eqref{eq:FB-Wick-expansion},
\[
    F_B^{(L,\tau)}
    =
    \sum_{e=0}^L
        \operatorname{Diag}\!\left(
            \boldsymbol\psi_{0,e}^{[v_C]}
        \right)\wick{U^{\circ e}},
\]
where we used \(\mathsf W_{0,0,e}=\wick{U^{\circ e}}\). These are precisely the terms with \(a=0\) in the expansion of \(F_0^{(L,\tau)}\). Subtracting cancels them exactly and gives
\begin{equation}
\label{eq:untrained-exact-expansion}
\begin{aligned}
    F_0^{(L,\tau)}-F_B^{(L,\tau)}
    &=
    \sum_{a=1}^L
        \operatorname{Diag}\!\left(
            \boldsymbol\psi_{a,0}^{[v_C]}
        \right)P_{S,0}^{\circ a} +
    \sum_{\substack{a,e\ge1\\a+e\le L}}
        \operatorname{Diag}\!\left(
            \boldsymbol\psi_{a,e}^{[v_C]}
        \right)
        \bigl(P_{S,0}^{\circ a}\circ \wick{U^{\circ e}}\bigr).
\end{aligned}
\end{equation}
The first sum contains the pure input-spike powers. Each term in the second combines an input-spike power with a positive-degree Wick polynomial of the Gaussian background. The degree-zero variance terms cancel because both expansions use the same conditional bulk variance \(v_C^{\circ2}\). \\

\noindent \emph{Bounds for the initialization and coefficient profiles.} We next bound the entries of the input-spike matrix and the coefficients that multiply its powers. By standard spherical and Gaussian concentration bounds, with probability \(1-o(1)\),
\begin{equation}
\label{eq:untrained-initialization-maxima}
    \|W_0q\|_\infty
    \le C\sqrt{\frac{\log n}{d}},
    \qquad
    \|\widetilde z\|_\infty\le C\sqrt{\log n},
    \qquad
    \|W_0\|_{\mathrm{op}}\le C.
\end{equation}
Since \(d\asymp n\) and \(|\rho|=O(1)\), the factorization \(P_{S,0}=\rho n^\nu(W_0q)\widetilde z^\top\) gives
\begin{equation}
\label{eq:untrained-spike-max}
    \|P_{S,0}\|_{\max}
    \le |\rho|n^\nu
        \|W_0q\|_\infty\|\widetilde z\|_\infty
    \le C n^{\nu-1/2}\log n.
\end{equation}
Moreover, \(C=\rho W_0\Sigma_B^{1/2}\) satisfies
\[
    \|C\|_{\mathrm{op}}
    \le |\rho|\,\|W_0\|_{\mathrm{op}}
        \|\Sigma_B\|_{\mathrm{op}}^{1/2}
    =O(1),
    \qquad
    \|v_C\|_\infty
    =\max_i\|C_{i,:}\|_2
    \le\|C\|_{\mathrm{op}}=O(1).
\]
Lemma~\ref{lem:tau_uniform_bound} also gives \(\|\tau\|_\infty=O(1)\), and item~\textnormal{(F)} of Assumption~\ref{assumption:activation} bounds the Hermite coefficients uniformly through degree \(L\). Since \(L\) is fixed, the coefficient definition \eqref{eq:hierarchy-coefficient-definition} therefore yields
\[
    \max_{\substack{a,e\ge0\\a+e\le L}}
    \|\boldsymbol\psi_{a,e}^{[v_C]}\|_\infty
    \le C_L.
\]
We work on the common event of probability \(1-o(1)\) on which these bounds hold. Here and below, \(C_L\) denotes a deterministic constant independent of \(n\), which may change between estimates.

The conditional Gaussian background and the bound \(\|C\|_{\mathrm{op}}=O(1)\) allow us to apply the argument of Lemma~\ref{lem:pure-C-Wick-operator-bound}. It gives, with probability \(1-o(1)\),
\begin{equation}
\label{eq:untrained-bulk-Wick-bound}
    \|\wick{U^{\circ e}}\|_{\mathrm{op}}
    \le n^{1/2+o(1)},
    \qquad 1\le e\le L,
\end{equation}
simultaneously over the finitely many degrees. We collect this event and the preceding initialization and coefficient events into a common event on which all estimates hold together.

For \(a,e\ge1\) with \(a+e\le L\), \(P_{S,0}^{\circ a}\) has rank at most one. Lemma~\ref{lem:hadamard-rank}, the coefficient bound, and \eqref{eq:untrained-spike-max} therefore imply
\[
\begin{aligned}
    \left\|
        \operatorname{Diag}\!\left(
            \boldsymbol\psi_{a,e}^{[v_C]}
        \right)
        \bigl(P_{S,0}^{\circ a}\circ \wick{U^{\circ e}}\bigr)
    \right\|_{\mathrm{op}}
    &\le C_L\|P_{S,0}\|_{\max}^a
        \|\wick{U^{\circ e}}\|_{\mathrm{op}}\\
    &\le n^{1/2-a(1/2-\nu)+o(1)}
    =o(\sqrt n),
\end{aligned}
\]
because \(a\ge1\) and \(\nu<1/2\). Since \(L\) is fixed, summing these bounds yields
\begin{equation}
\label{eq:untrained-mixed-remainder}
    \left\|
        \sum_{\substack{a,e\ge1\\a+e\le L}}
            \operatorname{Diag}\!\left(
                \boldsymbol\psi_{a,e}^{[v_C]}
            \right)
            \bigl(P_{S,0}^{\circ a}\circ \wick{U^{\circ e}}\bigr)
    \right\|_{\mathrm{op}}
    =o(\sqrt n).
\end{equation}

\noindent \emph{Degree cutoff and rank.} The remaining terms are pure powers of the input spike. Their entrywise size determines which degrees can reach the reference spectral scale. For \(1\le a\le L\), the Frobenius norm bound and \eqref{eq:untrained-spike-max} give
\[
\begin{aligned}
    \left\|
        \operatorname{Diag}\!\left(
            \boldsymbol\psi_{a,0}^{[v_C]}
        \right)P_{S,0}^{\circ a}
    \right\|_{\mathrm{op}}
    &\le \sqrt{mn}\,
        \|\boldsymbol\psi_{a,0}^{[v_C]}\|_\infty
        \|P_{S,0}\|_{\max}^a\\
    &\le n^{1-a(1/2-\nu)+o(1)}.
\end{aligned}
\]
Each term with \(a(1/2-\nu)>1/2\) is \(o(\sqrt n)\) in operator norm. Since \(L\) is fixed, their sum is also \(o(\sqrt n)\).
\begin{equation}
\label{eq:untrained-degree-tail}
    \left\|
        \sum_{\substack{1\le a\le L\\a(1/2-\nu)>1/2}}
            \operatorname{Diag}\!\left(
                \boldsymbol\psi_{a,0}^{[v_C]}
            \right)P_{S,0}^{\circ a}
    \right\|_{\mathrm{op}}
    =o(\sqrt n).
\end{equation}
Combining the exact decomposition \eqref{eq:untrained-exact-expansion} with \eqref{eq:untrained-mixed-remainder} and~\eqref{eq:untrained-degree-tail} proves
\[
    \left\|
        F_0^{(L,\tau)}
        -\widehat F_0^{(L,\tau)}
    \right\|_{\mathrm{op}}
    =o(\sqrt n).
\]
Finally, each retained summand factors as
\[
    \operatorname{Diag}\!\left(
        \boldsymbol\psi_{a,0}^{[v_C]}
    \right)P_{S,0}^{\circ a}
    =
    (\rho n^\nu)^a
    \left[
        \boldsymbol\psi_{a,0}^{[v_C]}
        \circ(W_0q)^{\circ a}
    \right]
    (\widetilde z^{\circ a})^\top,
\]
so it has rank at most one. Summing over the \(\ell_\nu\) retained degrees yields
\[
    \operatorname{rank}\!\left(
        \widehat F_0^{(L,\tau)}
        -F_B^{(L,\tau)}
    \right)\le\ell_\nu.
\]
All estimates hold on the common event of probability \(1-o(1)\), completing the proof.
\end{proof}

\begin{proof}[Proof of Corollary~\ref{cor:full-input-comparison}]
We first replace the initialization cutoff \(\ell_\nu\) by \(\ell_\kappa\), then combine terms of the same total degree in the trained hierarchy.

Write \(P_{S,0}=\rho W_0\widetilde X_S^\top\). The initialization estimate \eqref{eq:untrained-spike-max} and the initialization condition in Theorem~\ref{thm:feature-hierarchy} give, respectively,
\[
    \|P_{S,0}\|_{\max}
    \le n^{-(1/2-\nu)+o(1)},
    \qquad
    \|P_{S,0}\|_{\max}
    \le n^{-\kappa+o(1)}.
\]
The coefficient bounds in Lemma~\ref{lem:hierarchy-coefficient-bounds} and the Frobenius norm bound therefore imply, for \(1\le k\le L\),
\[
\begin{aligned}
    \left\|
        \operatorname{Diag}\!\left(
            \boldsymbol\psi_{0,k}^{[v_C]}
        \right)P_{S,0}^{\circ k}
    \right\|_{\mathrm{op}}
    &\le C_L\sqrt{mn}\,\|P_{S,0}\|_{\max}^k\\
    &\le n^{1-k\max\{\kappa,\,1/2-\nu\}+o(1)}.
\end{aligned}
\]
If \(\ell_\kappa>\ell_\nu\), the added degrees satisfy \(k>\ell_\nu\), hence \(k(1/2-\nu)>1/2\). If \(\ell_\kappa<\ell_\nu\), the removed degrees satisfy \(k>\ell_\kappa\), hence \(k\kappa>1/2\). Thus every term added or removed is \(o_{\mathrm{op}}(\sqrt n)\). Since \(L\) is fixed, Corollary~\ref{cor:untrained-feature-baseline} consequently gives
\[
    F_0^{(L,\tau)}-F_B^{(L,\tau)}
    =
    \sum_{k=1}^{\ell_\kappa}
        \operatorname{Diag}\!\left(
            \boldsymbol\psi_{0,k}^{[v_C]}
        \right)P_{S,0}^{\circ k}
    +o_{\mathrm{op}}(\sqrt n).
\]

Next, the coefficient definition \eqref{eq:hierarchy-coefficient-definition} gives \(\boldsymbol\psi_{a,r}^{[v]} =\binom{a+r}{a}\boldsymbol\psi_{0,a+r}^{[v]}\). By Proposition~\ref{prop:binom}, applied rowwise,
\[
    \he_k^{v_A}(P)
    =
    \sum_{a+r=k}\binom{k}{a}
        P_S^{\circ a}\circ \wick{P_B^{\circ r}}.
\]
Grouping the terms in \eqref{eq:active-polynomial-hierarchy} by \(k=a+r\) therefore yields the exact identity
\[
    \mathcal P_{\ell_\kappa}(P_S,P_B)
    =
    \sum_{k=0}^{\ell_\kappa}
        \operatorname{Diag}\!\left(
            \boldsymbol\psi_{0,k}^{[v_{\mathrm{tot}}]}
        \right)\he_k^{v_A}(P)
    -
    \boldsymbol\psi_{0,0}^{[v_C]}\mathbf1_n^\top.
\]
Substituting this identity into Theorem~\ref{thm:feature-hierarchy} and subtracting the initialization expansion above proves \eqref{eq:full-input-comparison}.
\end{proof}

\begin{lemma}[Inner-layer coordinate bound]
    \label{lem:inner-layer-coordinate-bound}
    Suppose Assumptions~\ref{assumption:network}, \ref{assumption:scaling-nmd} and item~\textnormal{(G)} of Assumption~\ref{assumption:activation} hold, and \(\|r_{\mathrm{tr}}\|_2=O_P(\sqrt n)\). For an independent \(\widetilde x\sim\mathcal N(0,\Sigma)\),
    \[
        \left(
        \frac1m\mathbb E_{\widetilde x}
        \bigl\|(W_1-\rho W_0)\widetilde x\bigr\|_2^2
        \right)^{1/2}
        =O_P(n^{-\kappa}),
    \]
    where the expectation averages over \(\widetilde x\) with the first-stage variables fixed.
\end{lemma}
\begin{proof}
We bound the mean squared preactivation change by expressing each gradient row as a weighted sum of the gradient inputs. For \(i\in[m]\), set
\[
    d_i\coloneqq
    r_{\mathrm{tr}}\circ\sigma'(Xw_i^{(0)})\in\mathbb R^n.
\]
The \(i\)-th row of the gradient is
\[
    G_{i,:}
    =
    \frac{\gamma_m(a_{\mathrm{out}})_i}{n}d_i^\top X.
\]
Since \(\sigma\) is Lipschitz, \(\|\sigma'\|_\infty<\infty\), and hence
\[
    \|d_i\|_2
    \le
    \|\sigma'\|_\infty\|r_{\mathrm{tr}}\|_2.
\]
Holding the gradient sample and the initialization fixed, we obtain
\[
    \begin{aligned}
        \frac1m\mathbb E_{\widetilde x}
        \bigl\|(W_1-\rho W_0)\widetilde x\bigr\|_2^2
        &=
        \frac{\eta^2}{m}\|G\Sigma^{1/2}\|_{\mathrm F}^2\\
        &\le
        \frac{\eta^2\gamma_m^2\|\sigma'\|_\infty^2}{n^2}
        \|r_{\mathrm{tr}}\|_2^2
        \|X\Sigma^{1/2}\|_{\mathrm{op}}^2.
    \end{aligned}
\]
Write \(X=Z\Sigma^{1/2}\), where \(Z\in\mathbb R^{n\times d}\) has independent standard Gaussian entries. Proportional scaling and the covariance model give
\[
    \|Z\|_{\mathrm{op}}=O_P(\sqrt n),
    \qquad
    \|\Sigma\|_{\mathrm{op}}=O(n^{2\nu}),
\]
and therefore
\[
    \|X\Sigma^{1/2}\|_{\mathrm{op}}
    =
    \|Z\Sigma\|_{\mathrm{op}}
    =
    O_P(\sqrt n\,n^{2\nu}).
\]
Using \(\|r_{\mathrm{tr}}\|_2=O_P(\sqrt n)\) and taking square roots yields
\[
    \left(
    \frac1m\mathbb E_{\widetilde x}
    \bigl\|(W_1-\rho W_0)\widetilde x\bigr\|_2^2
    \right)^{1/2}
    =
    O_P(\eta\gamma_m n^{2\nu})
    =
    O_P(n^{-\kappa}),
\]
where the last relation follows from proportional scaling and the definition of \(\kappa\).
\end{proof}

\begin{proof}[Proof of Proposition~\ref{prop:inner-layer-mup}]
    Write $w_i=w_i^{(0)}$ and $a=a_{\mathrm{out}}$. For the training input $x_k=x_{B,k}+n^\nu z_kq$, set
    \[
        b_i=n^\nu w_i^\top q, \qquad
        \xi_k=q^\top x_{B,k}, \qquad
        H_{ki}=w_i^\top x_k=w_i^\top x_{B,k}+b_i z_k.
    \]
    Spherical concentration and a union bound over $m\asymp n$ initial weights give
    \[
        \max_{i\le m}|b_i|
        =O_P\!\left(n^{\nu-1/2}\sqrt{\log n}\right)
        =o_P(1),
    \]
    since $d\asymp n$ and $\nu<1/2$.

    \medskip
    \noindent\textit{Initial prediction and training residual.} Conditional on $W_0$, each $H_{ki}$ is centered Gaussian with variance $1+b_i^2$, since $\Sigma_B=I_d$ and $\|w_i\|_2=1$. A Gaussian tail bound over the $nm$ entries gives $\max_{k,i}|H_{ki}|=O_P(\sqrt{\log n})$. As $\sigma$ is Lipschitz, the same bound holds for $M_n=\max_{k,i}|\sigma(H_{ki})|$. Conditional on $H=(H_{ki})$, the outer weights are independent Rademacher variables. By Hoeffding's inequality, $f_{W_0}(x_k)=m^{-1}\sum_i a_i\sigma(H_{ki})$ is conditionally subgaussian with scale at most $M_n/\sqrt m$. A union bound over $k$ gives
    \begin{equation}\label{eq:mup-initial-prediction-bound}
        \max_{k\le n}|f_{W_0}(x_k)|
        =O_P\!\left(\frac{\log n}{\sqrt m}\right)
        =o_P(1).
    \end{equation}
    For squared loss with $y=z$, we have $r_k=z_k-f_{W_0}(x_k)$. Hence $\|r_{\mathrm{tr}}-z\|_\infty=o_P(1)$ and $\|r_{\mathrm{tr}}\|_2=O_P(\sqrt n)$. Lemma~\ref{lem:inner-layer-coordinate-bound} thus gives the $O_P(1)$ bound on the root-mean-square gradient contribution to the preactivation change on a fresh input at the critical scale.

    \medskip
    \noindent\textit{Gradient along the spike.} Row $i$ of the negative gradient is
    \[
        G_{i,:}
        =\frac{\gamma_m a_i}{n}\sum_{k=1}^n r_k\sigma'(H_{ki})x_k^\top.
    \]
    Taking its inner product with $n^\nu q$ gives two terms, since $x_k^\top q=\xi_k+n^\nu z_k$. At the critical step size, $\eta\gamma_m n^{2\nu}=(\eta_0 m n^{-2\nu})m^{-1}n^{2\nu}=\eta_0$. Consequently,
    \begin{equation}\label{eq:mup-direct-spike-update}
        \begin{aligned}
            [\eta n^\nu Gq]_i
            &=\frac{\eta\gamma_m n^\nu a_i}{n}
              \sum_{k=1}^n r_k\sigma'(H_{ki})(\xi_k+n^\nu z_k)\\
            &=\eta_0 a_i\left(
                  \frac{1}{n}\sum_{k=1}^n r_k z_k\sigma'(H_{ki})
                  +n^{-\nu}\frac{1}{n}\sum_{k=1}^n r_k\xi_k\sigma'(H_{ki})
              \right).
        \end{aligned}
    \end{equation}
    Replacing $r_k$ by $z_k$ inside the parentheses incurs an error bounded, uniformly in $i$, by
    \[
        \|\sigma'\|_\infty\,\|r_{\mathrm{tr}}-z\|_\infty
        \frac{1}{n}\sum_{k=1}^n\bigl(|z_k|+n^{-\nu}|\xi_k|\bigr)
        =o_P(1).
    \]
    Here $n^{-\nu}\le 1$, and both averages of absolute values are $O_P(1)$.

    \medskip
    \noindent\textit{Conditional means and concentration.} After this replacement the two summands are
    \[
        S_{ki}=z_k^2\sigma'(H_{ki}), \qquad
        T_{ki}=z_k\xi_k\sigma'(H_{ki}).
    \]
    To compute their conditional means, take a generic observation $(x_B,z)$ independent of $W_0$, and write $U_i=w_i^\top x_B$ and $\xi=q^\top x_B$. Conditional on $W_0$, $U_i$ is standard Gaussian and $z$ is independent of the pair $(U_i,\xi)$. Thus Gaussian integration by parts gives $\E[\sigma'(U_i)\mid W_0]=\E[U_i\sigma(U_i)\mid W_0]=c_1^1$. Since $\E z^2=1$ and $\E z=0$, the corresponding weighted means are $\E[z^2\sigma'(U_i)\mid W_0]=c_1^1$ and $\E[z\xi\sigma'(U_i)\mid W_0]=0$.

    For general $b_i$, Lipschitz continuity gives $|\sigma'(U_i+b_i z)-\sigma'(U_i)|\le L_\partial |b_i z|$, where $L_\partial=\operatorname{Lip}(\sigma')$. Multiplying this bound by $z^2$ and $|z\xi|$, respectively, gives
    \[
        \begin{aligned}
            \bigl|\E[S_{ki}\mid W_0]-c_1^1\bigr|
            &\le L_\partial |b_i|\,\E|z|^3,\\
            \bigl|\E[T_{ki}\mid W_0]\bigr|
            &\le L_\partial |b_i|\,\E[z^2|\xi|].
        \end{aligned}
    \]
    Both Gaussian moments are finite, so both errors are $o_P(1)$ uniformly in $i$. In particular, the second mean vanishes asymptotically even at $\nu=0$, when its prefactor $n^{-\nu}$ equals one.

    Conditional on $W_0$, the observations are independent across $k$. Both summands have uniformly bounded subexponential norms, since
    \[
        |S_{ki}|\le\|\sigma'\|_\infty z_k^2, \qquad
        |T_{ki}|\le\tfrac12\|\sigma'\|_\infty(z_k^2+\xi_k^2).
    \]
    Thus, for $V=S$ or $V=T$, conditional Bernstein and a union bound give, for a constant $c>0$ and every $t>0$,
    \[
        \Pr\!\left(
            \max_{i\le m}\left|
                \frac{1}{n}\sum_{k=1}^n
                \bigl(V_{ki}-\E[V_{ki}\mid W_0]\bigr)
            \right|>t \,\middle|\, W_0
        \right)
        \le 2m\exp\!\bigl(-cn\min\{t^2,t\}\bigr).
    \]
    Taking $t=C\sqrt{\log n/n}$ with $C$ sufficiently large makes this probability tend to zero for both averages. Combining their conditional means with \eqref{eq:mup-direct-spike-update} and the residual bound gives
    \[
        \bigl\|\eta n^\nu Gq-\eta_0 c_1^1 a\bigr\|_\infty=o_P(1).
    \]

    \medskip
    \noindent\textit{The normalized weight change.} By spherical symmetry, $\E[(w_i^\top q)^2]=1/d$, so
    \[
        \E\!\left[\frac{\|n^\nu W_0q\|_2^2}{m}\right]
        =\frac{n^{2\nu}}{d}.
    \]
    Since $\rho=O(1)$, Markov's inequality yields $\|(\rho-1)n^\nu W_0q\|_2/\sqrt m=O_P(n^{\nu-1/2})=o_P(1)$. Now $(W_1-W_0)n^\nu q=(\rho-1)n^\nu W_0q+\eta n^\nu Gq$. Using $\|v\|_2/\sqrt m\le\|v\|_\infty$ and $\|a\|_2=\sqrt m$, we obtain
    \[
        \frac{\|(W_1-W_0)n^\nu q\|_2}{\sqrt m}
        \longrightarrow_P \eta_0|c_1^1|,
    \]
    as claimed in \eqref{eq:inner-layer-mup-witness}.

    Finally, let $\eta_{\mathrm c}=mn^{-2\nu}$. The gradient $G$ is evaluated at initialization, so the same $G$ occurs at every step size. The result for the gradient at $\eta_0=1$ gives $\|\eta_{\mathrm c}n^\nu Gq\|_2/\sqrt m\longrightarrow_P |c_1^1|>0$. For fixed $\kappa<0$, mean-field scaling gives $\eta/\eta_{\mathrm c}\asymp n^{-\kappa}\to\infty$. Multiplying by this ratio shows that $\|\eta n^\nu Gq\|_2/\sqrt m$ diverges in probability. The weight-decay contribution is still $o_P(1)$ for bounded $\rho$, which proves the same divergence for the normalized weight change.
\end{proof}

\subsection{Proof of Proposition~\ref{prop:moniri-counterexample}}
\label{app:moniri-counterexample}
\begin{proof}
The proof follows the conditional feature mean through the update. We first compute its leading change from the derivative fluctuations, then show that the empirical column average has the same leading size. Write $a_i=(a_{\mathrm{out}})_i$, $w_i=w_i^{(0)}$, and $t_n=\eta/n=n^{\alpha-1/2}$. In this example the input spike is absent, $X,\widetilde X$ have independent standard Gaussian entries, and the labels are $y=\varepsilon\sim\mathcal N(0,I_n)$. The initial prediction on the gradient sample is $f_0=n^{-1}\sigma(XW_0^\top)a$ and the squared-loss residual is $r=\varepsilon-f_0$. Set
\[
    \begin{gathered}
        \mu=c_1=0.1,\qquad c_2=-\tfrac12e^{-1/2},\qquad Z\sim\mathcal N(0,1),\\
        v_\partial=\operatorname{Var}(\sigma'(Z))
                 =\E\left[\sin^2(Z)\right]=\tfrac12(1-e^{-2}).
    \end{gathered}
\]
Let $x_k^\top$ be the $k$-th row of $X$, and regard each initial weight $w_i$ as a column vector. Since $m=n$ and $\gamma_m=1/n$, the prediction on the $k$-th training input at initialization is
\[
    (f_0)_k=\frac1n\sum_{s=1}^n a_s\sigma(w_s^\top x_k).
\]
Differentiating with respect to $w_i$ gives $\nabla_{w_i}(f_0)_k=(a_i/n)\sigma'(w_i^\top x_k)x_k$. For the squared loss, the residual is $r_k=\varepsilon_k-(f_0)_k$. Thus the negative gradient of the empirical risk with respect to $w_i$ at initialization is
\[
    \frac1n\sum_{k=1}^n r_k\,\nabla_{w_i}(f_0)_k
    =\frac{a_i}{n}\,g_i,
    \qquad
    g_i\coloneqq\frac1n\sum_{k=1}^n
        r_k\,\sigma'(w_i^\top x_k)x_k.
\]
Since $\rho=1$ and $t_n=\eta/n$, the weight update is therefore
\[
    w_{1,i}=w_i+t_n a_i g_i.
\]

To identify the part of this update shared across hidden units, write $\sigma'(w_i^\top x_k)=\mu+(\sigma'(w_i^\top x_k)-\mu)$. Adding and subtracting $\mu$ inside the sum gives
\[
\begin{aligned}
    g_i
    &= \frac1n\sum_{k=1}^n r_k
       \bigl[\mu+(\sigma'(w_i^\top x_k)-\mu)\bigr]x_k \\
    &= \mu\underbrace{\left(\frac1n\sum_{k=1}^n r_k x_k\right)}_{\beta}
       + \underbrace{\frac1n\sum_{k=1}^n
           r_k\bigl(\sigma'(w_i^\top x_k)-\mu\bigr)x_k}_{h_i}.
\end{aligned}
\]
Thus $g_i=\mu\beta+h_i$. Since the $k$-th row of $X$ is $x_k^\top$, we have $X^\top v=\sum_{k=1}^n v_k x_k$ for any $v\in\R^n$. Applying this identity to the two sums gives
\[
    \beta=\frac1n X^\top r,
    \qquad
    h_i=\frac1n X^\top
        \bigl[r\circ\bigl(\sigma'(Xw_i)-\mu\mathbf1_n\bigr)\bigr].
\]
The vector $\beta$ is the same for every $i$. On a fresh input $\widetilde x_j$, the preactivation change is
\[
    (w_{1,i}-w_i)^\top\widetilde x_j
    = t_n\mu a_i\,\beta^\top\widetilde x_j
      + t_n a_i\,h_i^\top\widetilde x_j.
\]
The first term is $(P_B)_{ij}$. Collecting it over all hidden units and evaluation inputs gives
\[
    P_B=t_n\mu\,a(\widetilde X\beta)^\top,
\]
an outer product and hence a matrix of rank at most one.

For the gradient direction $g_i=\mu\beta+h_i$, we need its component $w_i^\top g_i$ along the initial weight. The inner product $\beta^\top h_i$ measures the alignment of the shared direction with the derivative fluctuation, and $\|h_i\|_2^2$ gives the size of that fluctuation. We will show that
\begin{equation}\label{eq:moniri-gradient-moments}
    \|\beta\|_2=O_P(1),\qquad
    \max_{i\le n}\Bigl\{
       |w_i^\top g_i|+|\beta^\top h_i|
       +\bigl|\|h_i\|_2^2-v_\partial\bigr|
    \Bigr\}=\widetilde O_P(n^{-1/2}).
\end{equation}
Here $\widetilde O_P$ allows a fixed power of $\log n$. Throughout this calculation write $s_n=\sqrt{\log n/n}$.

\medskip\noindent\textit{First use the noise labels.}
Write $\beta_\varepsilon,h_{i,\varepsilon},g_{i,\varepsilon}$ for the three vectors obtained by using $\varepsilon$ in place of $r$. Since $\sigma'(t)-\mu=-\sin t$, their definitions give
\[
    \beta_\varepsilon=\frac1n\sum_{k=1}^n\varepsilon_k x_k,
    \qquad
    h_{i,\varepsilon}
        =-\frac1n\sum_{k=1}^n\varepsilon_k\sin(w_i^\top x_k)x_k,
    \qquad
    g_{i,\varepsilon}=\mu\beta_\varepsilon+h_{i,\varepsilon}.
\]
Fix $i$ and condition on $w_i$. Split each input into its projection on $w_i$ and its projection on $w_i^\perp$:
\[
    u_k=w_i^\top x_k,\qquad
    \xi_k=x_k-u_kw_i,\qquad
    x_k=u_kw_i+\xi_k .
\]
Since $d=n$, $x_k\sim\mathcal N(0,I_n)$ and $\|w_i\|_2=1$. Thus $u_k$ is standard normal and $\xi_k$ is Gaussian with covariance $I_n-w_iw_i^\top$. The two projections are independent, as their cross-covariance is zero. The pairs $(u_k,\xi_k)$ are independent over $k$ and independent of the noise labels.

\medskip\noindent\textit{Components parallel to $w_i$.}
Taking the inner product with $w_i$ gives the scalar sums
\[
    w_i^\top\beta_\varepsilon=\frac1n\sum_{k=1}^n\varepsilon_k u_k,
    \qquad
    w_i^\top h_{i,\varepsilon}
        =-\frac1n\sum_{k=1}^n\varepsilon_k u_k\sin u_k .
\]
Both summands have mean zero because $\varepsilon_k$ is centered and independent of $u_k$. Both have bounded subexponential norm because $\varepsilon_k u_k$ is a product of standard Gaussians and $|\sin u_k|\le1$. For either average the Bernstein tail bound at threshold $t>0$ is $2\exp[-cn\min(t^2,t)]$, uniformly in $w_i$. Take $t=Cs_n$ with $C$ large enough that this probability is at most $2n^{-3}$. A union bound over the $n$ hidden units and the two averages gives
\[
    \max_{i\le n}
    \bigl(|w_i^\top\beta_\varepsilon|
          +|w_i^\top h_{i,\varepsilon}|\bigr)=O_P(s_n).
\]
Since $g_{i,\varepsilon}=\mu\beta_\varepsilon+h_{i,\varepsilon}$, this also bounds $\max_i|w_i^\top g_{i,\varepsilon}|$.

\medskip\noindent\textit{Components perpendicular to $w_i$.}
For fixed $i$, write the perpendicular components as follows, suppressing $i$ on these vectors and their conditional moments.
\[
    b_\perp=\frac1n\sum_{k=1}^n\varepsilon_k\xi_k,
    \qquad
    h_\perp=-\frac1n\sum_{k=1}^n\varepsilon_k\sin u_k\,\xi_k .
\]
Let $\mathcal H_i$ be the $\sigma$-field generated by $w_i$ and $(u_k,\varepsilon_k)_{k\le n}$. Conditional on $\mathcal H_i$, the scalar weights in both sums are fixed. In any orthonormal basis of $w_i^\perp$, the coordinates of $\xi_k$ are independent standard Gaussians. Thus, for each coordinate $j$, the pair $(b_{\perp,j},h_{\perp,j})$ is centered Gaussian, and the pairs are independent across $j$. For a fixed $j$, $\E[\xi_{k,j}\xi_{\ell,j}\mid\mathcal H_i]$ is one for $k=\ell$ and zero otherwise. Expanding the squares and product of the coordinate sums gives
\[
\begin{aligned}
    s_{bb}
    &\coloneqq \E[b_{\perp,j}^2\mid\mathcal H_i]
     =\frac1{n^2}\sum_{k=1}^n\varepsilon_k^2,\\
    s_{hh}
    &\coloneqq \E[h_{\perp,j}^2\mid\mathcal H_i]
     =\frac1{n^2}\sum_{k=1}^n\varepsilon_k^2\sin^2 u_k,\\
    s_{bh}
    &\coloneqq \E[b_{\perp,j}h_{\perp,j}\mid\mathcal H_i]
     =-\frac1{n^2}\sum_{k=1}^n\varepsilon_k^2\sin u_k .
\end{aligned}
\]
To determine their sizes, multiply each expression by $n$. This gives three sample means. Since $\varepsilon_k$ and $u_k$ are independent, their expectations are $1$, $\E\left[\sin^2(Z)\right]=v_\partial$, and $-\E[\sin Z]=0$, respectively. The summands are bounded in absolute value by $\varepsilon_k^2$, which is subexponential. Bernstein's inequality and the same union bound over $i$ therefore give, uniformly in $i$,
\[
    ns_{bb}=1+O_P(s_n),\qquad
    ns_{hh}=v_\partial+O_P(s_n),\qquad
    ns_{bh}=O_P(s_n).
\]

There are $n-1$ coordinates in $w_i^\perp$. Summing their conditional moments gives $(n-1)s_{bb}$ for $\|b_\perp\|_2^2$, $(n-1)s_{hh}$ for $\|h_\perp\|_2^2$, and $(n-1)s_{bh}$ for $b_\perp^\top h_\perp$. To bound the fluctuations about these means, consider the three vectors $b_\perp$, $h_\perp$, and $b_\perp+h_\perp$. Their coordinate variances are $s_{bb}$, $s_{hh}$, and $s_{bb}+2s_{bh}+s_{hh}$, respectively. For each vector with coordinate variance $s$, its squared norm has conditional law $s\chi^2_{n-1}$. A chi-square tail bound gives $|\chi^2_{n-1}-(n-1)|\le C\sqrt{n\log n}$ except on an event of probability at most $2n^{-3}$ for sufficiently large $C$. The three variances are $O_P(1/n)$ uniformly in $i$, so multiplication by $s$ gives an error of order $s_n$. For each $i$ the conditional tail bound holds given $\mathcal H_i$. Averaging that bound and taking a union over the $3n$ choices gives an $O_P(s_n)$ error uniformly for all three squared norms. The identity
\[
    2b_\perp^\top h_\perp
    =\|b_\perp+h_\perp\|_2^2-\|b_\perp\|_2^2-\|h_\perp\|_2^2
\]
then gives the same error for the inner product. For each $s\in\{s_{bb},s_{hh},s_{bh}\}$, the estimates above give $s=O_P(n^{-1})$ uniformly in $i$. Hence $(n-1)s=ns-s=ns+O_P(n^{-1})$. Since $n^{-1}=o(s_n)$, the estimates for $ns_{bb},ns_{hh},ns_{bh}$ yield, uniformly in $i$,
\[
    \|b_\perp\|_2^2=1+O_P(s_n),\qquad
    \|h_\perp\|_2^2=v_\partial+O_P(s_n),\qquad
    b_\perp^\top h_\perp=O_P(s_n).
\]
For example, the full inner product is
\[
    \beta_\varepsilon^\top h_{i,\varepsilon}
    =(w_i^\top\beta_\varepsilon)(w_i^\top h_{i,\varepsilon})
      +b_\perp^\top h_\perp .
\]
The parallel product is $O_P(s_n^2)$ uniformly, and the parallel contribution to each squared norm is also $O_P(s_n^2)$. Together with the bound on $w_i^\top g_{i,\varepsilon}$, this proves \eqref{eq:moniri-gradient-moments} with $r$ replaced by $\varepsilon$.

\medskip\noindent\textit{Return to the training residual.}
Recall that $r=\varepsilon-f_0$, where $f_0=n^{-1}\sigma(XW_0^\top)a$. Conditional on $X,W_0$, the outer weights have mean zero and covariance $I_n$. Expanding the square and averaging over $a$ therefore gives
\[
    \E[\|f_0\|_2^2\mid X,W_0]
       =\frac1{n^2}\sum_{k=1}^n\sum_{i=1}^n
         \sigma(w_i^\top x_k)^2 .
\]
Each $w_i^\top x_k$ is marginally standard Gaussian, so $\E\|f_0\|_2^2=\E[\sigma(Z)^2]<\infty$. Hence $\|f_0\|_2=O_P(1)$. Substitution of $r-\varepsilon=-f_0$ into the two vector definitions gives
\[
\begin{aligned}
    \beta-\beta_\varepsilon
       &=-n^{-1}X^\top f_0,\\
    h_i-h_{i,\varepsilon}
       &=n^{-1}X^\top\bigl(f_0\circ\sin(Xw_i)\bigr).
\end{aligned}
\]
Since $|\sin t|\le1$, each difference has norm at most $n^{-1}\|X\|_{\mathrm{op}}\|f_0\|_2$, the same bound for every $i$. The standard Gaussian matrix norm bound gives $\|X\|_{\mathrm{op}}=O_P(\sqrt n)$, so both differences are $O_P(n^{-1/2})$ uniformly. The identity $g_i-g_{i,\varepsilon}=\mu(\beta-\beta_\varepsilon) +(h_i-h_{i,\varepsilon})$ gives the same bound for $\max_i\|g_i-g_{i,\varepsilon}\|_2$.

It remains to see how these vector errors enter the scalar estimates. First, $|w_i^\top(g_i-g_{i,\varepsilon})| \le\|g_i-g_{i,\varepsilon}\|_2$. For the other two quantities, the triangle and Cauchy--Schwarz inequalities give
\[
\begin{aligned}
 \bigl|\|h_i\|_2^2-\|h_{i,\varepsilon}\|_2^2\bigr|
 &\le (\|h_i\|_2+\|h_{i,\varepsilon}\|_2)
       \|h_i-h_{i,\varepsilon}\|_2,\\
 |\beta^\top h_i-\beta_\varepsilon^\top h_{i,\varepsilon}|
 &\le \|\beta-\beta_\varepsilon\|_2\|h_i\|_2
       +\|\beta_\varepsilon\|_2\|h_i-h_{i,\varepsilon}\|_2 .
\end{aligned}
\]
The noise estimates give $\|\beta_\varepsilon\|_2=O_P(1)$ and $\max_i\|h_{i,\varepsilon}\|_2=O_P(1)$. The vector difference bounds then give $\|\beta\|_2=O_P(1)$ and $\max_i\|h_i\|_2=O_P(1)$ as well. Each scalar error on the left is consequently $O_P(n^{-1/2})$ uniformly. Adding these errors to the $O_P(s_n)$ noise bounds proves \eqref{eq:moniri-gradient-moments} for the training residual $r$.

\medskip\noindent\textit{The change in preactivation variance.}
Let $\mathcal H$ be the $\sigma$-field generated by $X,W_0,a,\varepsilon$. Conditional on $\mathcal H$, both $w_i$ and $w_{1,i}$ are fixed, and a fresh evaluation input $x$ has law $\mathcal N(0,I_n)$. Hence
\[
    \operatorname{Var}(w_i^\top x\mid\mathcal H)
       =w_i^\top I_n w_i=\|w_i\|_2^2=1,
    \qquad
    \operatorname{Var}(w_{1,i}^\top x\mid\mathcal H)
       =\|w_{1,i}\|_2^2.
\]
Write $\Delta_i$ for the difference between these two variances. Substituting the update $w_{1,i}=w_i+t_n a_i g_i$ gives
\[
\begin{aligned}
    \Delta_i
    &=\|w_i+t_n a_i g_i\|_2^2-\|w_i\|_2^2\\
    &=2t_n a_i w_i^\top g_i+t_n^2a_i^2\|g_i\|_2^2.
\end{aligned}
\]
Since $g_i=\mu\beta+h_i$, the last squared norm is
\[
    \|g_i\|_2^2
    =\mu^2\|\beta\|_2^2+2\mu\beta^\top h_i+\|h_i\|_2^2.
\]

To see which part of $\Delta_i$ is already represented in the proxy, write $p_i(x)=t_n\mu a_i\beta^\top x$ for the retained rank-one preactivation in row $i$. Conditional on $\mathcal H$, the scalar $\beta^\top x$ is centered Gaussian with variance $\|\beta\|_2^2$. Thus
\[
    \E[p_i(x)^2\mid\mathcal H]
    =t_n^2\mu^2a_i^2\|\beta\|_2^2.
\]
The quadratic term of the proxy contains $c_2p_i(x)^2$. We therefore subtract this second moment from $\Delta_i$ and denote the remaining variance change by $\delta_i$. The expansion above gives
\[
\begin{aligned}
    \delta_i
    &\coloneqq \Delta_i-t_n^2\mu^2a_i^2\|\beta\|_2^2\\
    &=2t_n a_i w_i^\top g_i
      +t_n^2a_i^2\bigl(2\mu\beta^\top h_i+\|h_i\|_2^2\bigr).
\end{aligned}
\]

Recall that $s_n=\sqrt{\log n/n}$. In proving \eqref{eq:moniri-gradient-moments}, we obtained, uniformly over $i$, that $w_i^\top g_i=O_P(s_n)$, $\beta^\top h_i=O_P(s_n)$, and $\|h_i\|_2^2=v_\partial+O_P(s_n)$. The last of these estimates gives the leading term $t_n^2a_i^2v_\partial$ in $\delta_i$. To control the error across all rows, subtract this term before taking the Euclidean norm:
\[
\begin{aligned}
 \|\delta-t_n^2v_\partial a^{\circ2}\|_2
 &\le 2t_n\|a\|_2\max_i|w_i^\top g_i|\\
 &\qquad\qquad+t_n^2\|a^{\circ2}\|_2
   \left(2|\mu|\max_i|\beta^\top h_i|
       +\max_i\bigl|\|h_i\|_2^2-v_\partial\bigr|\right).
\end{aligned}
\]
Here $\|a\|_2^2=\sum_i a_i^2$ and $\|a^{\circ2}\|_2^2=\sum_i a_i^4$. Since the $a_i$ are independent standard Gaussians, the law of large numbers gives
\[
    \frac{\|a\|_2}{\sqrt n}\longrightarrow_P1,
    \qquad
    \frac{\|a^{\circ2}\|_2}{\sqrt n}\longrightarrow_P\sqrt3.
\]
It follows that
\[
    \|\delta-t_n^2v_\partial a^{\circ2}\|_2
    =O_P\bigl((t_n+t_n^2)\sqrt n\,s_n\bigr).
\]
Dividing by $t_n^2\sqrt n$ gives $O_P(s_n/t_n+s_n)$. Because $t_n=n^{\alpha-1/2}$, we have $s_n/t_n=n^{-\alpha}\sqrt{\log n}\to0$. Consequently,
\[
    \|\delta-t_n^2v_\partial a^{\circ2}\|_2=o_P(t_n^2\sqrt n).
\]

For the Taylor expansion below, we also need to control the squares $\Delta_i^2$. First, $g_i=\mu\beta+h_i$ and the gradient moment bounds give $\max_i\|g_i\|_2=O_P(1)$. A Gaussian tail bound and a union bound over the outer weights give $\max_i|a_i|=O_P(\sqrt{\log n})$. Returning to the expansion for $\Delta_i$, we obtain
\[
\begin{aligned}
    \|\Delta\|_\infty
    &\le 2t_n\max_i|a_i|\max_i|w_i^\top g_i|
       +t_n^2\max_i a_i^2\max_i\|g_i\|_2^2\\
    &=O_P\bigl(t_n s_n\sqrt{\log n}+t_n^2\log n\bigr)
      =o_P(1),
\end{aligned}
\]
since $t_n$ decays polynomially for $\alpha<1/3$. Second, the estimate on $\delta-t_n^2v_\partial a^{\circ2}$ gives $\|\delta\|_2=O_P(t_n^2\sqrt n)$. Adding back the subtracted variance term yields
\[
    \|\Delta\|_2
    \le \|\delta\|_2
       +t_n^2\mu^2\|\beta\|_2^2\|a^{\circ2}\|_2
    =O_P(t_n^2\sqrt n).
\]
Combining these two bounds gives
\[
    \|\Delta^{\circ2}\|_2
    =\left(\sum_i\Delta_i^4\right)^{1/2}
    \le \|\Delta\|_\infty\left(\sum_i\Delta_i^2\right)^{1/2}
    =o_P(t_n^2\sqrt n).
\]

\medskip\noindent\textit{The conditional mean of one column.}
Let $D=F_1-F_{\mathrm M,2}$. For a fresh input $x$, the $i$-th entry of the corresponding column of $D$ is
\[
    d_i(x)=\sigma(w_{1,i}^\top x)-\sigma(w_i^\top x)
           -c_1p_i(x)-c_2p_i(x)^2.
\]
Write $b_i=\E[d_i(x)\mid\mathcal H]$. We compute the expectation of each term. For fixed $w$, the Gaussian characteristic function gives $\E[\cos(w^\top x)]=e^{-\|w\|_2^2/2}$. Since $\E[w^\top x]=0$ and $\sigma(t)=0.1t+\cos t-e^{-1/2}$, it follows that
\[
    \E[\sigma(w^\top x)]=e^{-\|w\|_2^2/2}-e^{-1/2}.
\]
Conditional on $\mathcal H$, we may apply this identity first to $w_i$ and then to $w_{1,i}$. The initial feature has mean zero because $\|w_i\|_2^2=1$. The updated feature has mean $e^{-1/2}(e^{-\Delta_i/2}-1)$ because $\|w_{1,i}\|_2^2=1+\Delta_i$. Finally, $p_i(x)$ has mean zero and second moment $t_n^2\mu^2a_i^2\|\beta\|_2^2$. Substituting all four expectations gives
\[
    b_i=e^{-1/2}(e^{-\Delta_i/2}-1)
         -c_2t_n^2\mu^2a_i^2\|\beta\|_2^2.
\]

With probability tending to one, $\max_i|\Delta_i|\le1$. On this event, the second derivative of $u\mapsto e^{-u/2}$ is bounded on every interval between $0$ and $\Delta_i$. Taylor's formula therefore gives
\[
    e^{-1/2}(e^{-\Delta_i/2}-1)
    =-\tfrac12e^{-1/2}\Delta_i+R_i
    =c_2\Delta_i+R_i,
    \qquad |R_i|\le C\Delta_i^2,
\]
with the same constant $C$ for all $i$. Hence
\[
    b_i
    =c_2\bigl(\Delta_i-t_n^2\mu^2a_i^2\|\beta\|_2^2\bigr)+R_i
    =c_2\delta_i+R_i.
\]
Taking Euclidean norms and using the bounds on $\delta$ and $\Delta^{\circ2}$ gives
\[
\begin{aligned}
    \|b-c_2t_n^2v_\partial a^{\circ2}\|_2
    &\le |c_2|\,\|\delta-t_n^2v_\partial a^{\circ2}\|_2
       +C\|\Delta^{\circ2}\|_2\\
    &=o_P(t_n^2\sqrt n).
\end{aligned}
\]
The reverse triangle inequality now yields
\[
    \left|
    \frac{\|b\|_2}{t_n^2\sqrt n}
    -|c_2|v_\partial
      \left(\frac1n\sum_i a_i^4\right)^{1/2}
    \right|=o_P(1).
\]
Using $n^{-1}\sum_i a_i^4\to_P3$, $c_2=-e^{-1/2}/2$, and $v_\partial=(1-e^{-2})/2$, we conclude that
\[
    \frac{\|b\|_2}{t_n^2\sqrt n}
    \longrightarrow_P
    \sqrt3\,|c_2|v_\partial
    =\frac{\sqrt3}{4}e^{-1/2}(1-e^{-2}).
\]

\medskip\noindent\textit{The empirical column average.}
It remains to compare $b$ with the average of the $n$ observed columns of $D$. We first bound the conditional second moment of one column. Since $\sigma'(t)=0.1-\sin t$, the activation is Lipschitz with constant at most $1.1$. Thus
\[
    |\sigma(w_{1,i}^\top x)-\sigma(w_i^\top x)|
    \le 1.1\,|(w_{1,i}-w_i)^\top x|
    =1.1\,t_n|a_i|\,|g_i^\top x|.
\]
Conditional on $\mathcal H$, we have $\E[(g_i^\top x)^2\mid\mathcal H]=\|g_i\|_2^2$. For the other two terms in $d_i(x)$, the Gaussian second and fourth moments give
\[
\begin{aligned}
    \E[p_i(x)^2\mid\mathcal H]
       &=t_n^2\mu^2a_i^2\|\beta\|_2^2,\\
    \E[p_i(x)^4\mid\mathcal H]
       &=3t_n^4\mu^4a_i^4\|\beta\|_2^4.
\end{aligned}
\]
The square of a sum of three real numbers is at most three times the sum of their squares. Applying this inequality to the activation difference, $c_1p_i(x)$, and $c_2p_i(x)^2$ gives
\[
    \E[d_i(x)^2\mid\mathcal H]
    \le C t_n^2a_i^2\bigl(\|g_i\|_2^2+\|\beta\|_2^2\bigr)
       +C t_n^4a_i^4\|\beta\|_2^4.
\]
Summing over $i$ and using $\max_i\|g_i\|_2=O_P(1)$, $\|\beta\|_2=O_P(1)$, and $\sum_i a_i^2,\sum_i a_i^4=O_P(n)$ yields
\[
    \E[\|D_{:,1}\|_2^2\mid\mathcal H]
    =O_P(nt_n^2+nt_n^4)=O_P(nt_n^2).
\]

Conditional on $\mathcal H$, the evaluation inputs are independent and identically distributed. Thus the columns $D_{:,j}-b$ are conditionally independent and centered. When we expand the squared norm of their average, the cross terms have conditional expectation zero. The $n$ diagonal terms have the same conditional expectation, so
\[
\begin{aligned}
    \E\!\left[
      \left\|\frac1nD\mathbf1_n-b\right\|_2^2
      \,\middle|\,\mathcal H\right]
    &=\frac{1}{n^2}\sum_{j=1}^n
       \E[\|D_{:,j}-b\|_2^2\mid\mathcal H]\\
    &=\frac1n\E[\|D_{:,1}-b\|_2^2\mid\mathcal H]\\
    &\le\frac1n\E[\|D_{:,1}\|_2^2\mid\mathcal H]
     =O_P(t_n^2).
\end{aligned}
\]
On the event that this conditional mean square is at most $M t_n^2$, conditional Markov's inequality bounds the probability of a deviation larger than $K t_n$ by $M/K^2$. Taking $M$ and then $K$ sufficiently large gives
\[
    \left\|\frac1nD\mathbf1_n-b\right\|_2=O_P(t_n).
\]
This error is $o_P(t_n^2\sqrt n)$ because $t_n/(t_n^2\sqrt n)=n^{-\alpha}\to0$.

Finally, $L_n=\|n^{-1}D\mathbf1_n\|_2$, so the reverse triangle inequality gives
\[
    |L_n-\|b\|_2|
    \le \left\|\frac1nD\mathbf1_n-b\right\|_2
    =o_P(t_n^2\sqrt n).
\]
Since $t_n^2\sqrt n=n^{2\alpha-1/2}$, the limit for $\|b\|_2$ implies
\[
    n^{1/2-2\alpha}L_n
    \longrightarrow_P \frac{\sqrt3}{4}e^{-1/2}(1-e^{-2}).
\]
Testing the operator norm on the unit vector $\mathbf1_n/\sqrt n$ gives
\[
    \frac{\|D\|_{\mathrm{op}}}{\sqrt n}
    \ge \frac1{\sqrt n}
       \left\|D\frac{\mathbf1_n}{\sqrt n}\right\|_2
    = L_n.
\]
The limit constant is positive and $2\alpha-1/2>0$, so this lower bound diverges in probability.
\end{proof}

\section{Singular-Subspace Alignment}\label{app:alignment-proof}

We show how the operator-norm approximation in Theorem \ref{thm:feature-hierarchy} controls the leading singular subspaces. The key condition is that the approximation error is small relative to the singular-value gap separating the selected subspace from the remaining spectrum.

\begin{corollary}[Singular-subspace alignment]
\label{cor:alignment}

Suppose that Theorem~\ref{thm:feature-hierarchy} applies. Let $F=F_1^{(L,\tau)}$, with proxy $\widehat F=F_B^{(L,\tau)}+\mathcal P_{\ell_\kappa}(P_S,P_B)$ for $1\le\ell_\kappa\le L$, and $\widehat F=F_B^{(L,\tau)}$ for $\kappa>1/2$. Assume
\begin{equation*}
    F=\widehat F+E_n,
    \qquad
    \norm{E_n}_{\operatorname{op}}\leq\varepsilon_n,
    \qquad
    \varepsilon_n=o(\sqrt n).
\end{equation*}
Let $\widehat\sigma_1\geq\widehat\sigma_2\geq\cdots$ be the singular values of $\widehat F$. Suppose that, for a fixed $k$,
\begin{equation*}
    \widehat\sigma_k-\widehat\sigma_{k+1}\geq g_n,
    \qquad
    \frac{\varepsilon_n}{g_n}\to_P0.
\end{equation*}
Let $U_k,V_k$ and $\widehat U_k,\widehat V_k$ have orthonormal columns spanning the leading left and right rank-$k$ singular subspaces of $F$ and $\widehat F$, respectively. Then
\begin{equation}
    \norm{U_kU_k^\top-\widehat U_k\widehat U_k^\top}_{\operatorname{op}}
    +\norm{V_kV_k^\top-\widehat V_k\widehat V_k^\top}_{\operatorname{op}}
    \to_P0.
    \label{eq:alignment-conclusion}
\end{equation}
\end{corollary}

\begin{proof}
We use the $m\times n$ orientation and the fixed-$L$ matrices $F,\widehat F$ in the theorem statement. Set
\[
    A\coloneqq\widehat F,\qquad
    \widetilde A\coloneqq F=A+E_n,\qquad E_n=F-\widehat F.
\]
Theorem \ref{thm:feature-hierarchy} gives
\begin{equation*}
    \|E_n\|_{\operatorname{op}}=o_P(\sqrt n).
\end{equation*}
In the notation of Corollary \ref{cor:alignment}, we work on the high-probability event on which \( \|E_n\|_{\operatorname{op}}\leq\varepsilon_n \) and use the assumed gap condition
\begin{equation*}
    \widehat\sigma_k-\widehat\sigma_{k+1}\geq g_n,
    \qquad
    \frac{\varepsilon_n}{g_n}\to_P0.
\end{equation*}
Here \( \widehat\sigma_1\geq\widehat\sigma_2\geq\cdots\geq0 \) are the singular values of \(A\), with \( \widehat\sigma_{(n\wedge m)+1}=0 \), and \( \sigma_1\geq\sigma_2\geq\cdots\geq0 \) are the singular values of \(\widetilde A\).

Hermitian dilation converts the singular-subspace problem into an eigenspace problem for symmetric matrices. Consider
\[
    \mathcal H(A)
    \coloneqq
    \begin{bmatrix}
        0&A\\
        A^\top&0
    \end{bmatrix},
    \qquad
    \mathcal H(\widetilde A)
    \coloneqq
    \begin{bmatrix}
        0&\widetilde A\\
        \widetilde A^\top&0
    \end{bmatrix}.
\]
Their difference is
\[
    \mathcal H(E_n)
    =
    \begin{bmatrix}
        0&E_n\\
        E_n^\top&0
    \end{bmatrix},
    \qquad
    \|\mathcal H(E_n)\|_{\operatorname{op}}
    =\|E_n\|_{\operatorname{op}}.
\]

Let
\[
    A=\widehat U\widehat\Sigma\widehat V^\top,
    \qquad
    \widetilde A=U\Sigma V^\top
\]
be singular value decompositions.  Orthonormal bases for the positive eigenspaces of the two dilations associated with their leading \(k\) singular values are
\[
    \widehat Z_k
    \coloneqq
    \frac1{\sqrt2}
    \begin{bmatrix}
        \widehat U_k\\
        \widehat V_k
    \end{bmatrix},
    \qquad
    Z_k
    \coloneqq
    \frac1{\sqrt2}
    \begin{bmatrix}
        U_k\\
        V_k
    \end{bmatrix}.
\]

We next verify the spectral separation required by the Davis--Kahan theorem. Comparing the proxy gap with the perturbation error quantifies this separation. Weyl's singular-value inequality gives
\[
    |\sigma_j-\widehat\sigma_j|
    \leq\|E_n\|_{\operatorname{op}}
    \qquad\text{for every }j.
\]
Consequently,
\begin{align*}
    \widehat\sigma_k-\sigma_{k+1}
    &\geq
    \widehat\sigma_k-\widehat\sigma_{k+1}
       -\|E_n\|_{\operatorname{op}}\\
    &\geq g_n-\|E_n\|_{\operatorname{op}}.
\end{align*}
The separation bound also covers the zero and negative eigenvalues in the complementary spectrum of \(\mathcal H(\widetilde A)\). Indeed, \(g_n\leq\widehat\sigma_k\), because \(\widehat\sigma_{k+1}\geq0\).  Hence, on the event \(\|E_n\|_{\operatorname{op}}<g_n\), the distance between the unperturbed target cluster \( \{\widehat\sigma_1,\ldots,\widehat\sigma_k\} \) and the perturbed complementary spectrum is at least
\[
    \delta_n
    \coloneqq
    g_n-\|E_n\|_{\operatorname{op}}>0.
\]

The Davis--Kahan \(\sin\Theta\) theorem therefore yields
\begin{equation}
    \|Z_kZ_k^\top-\widehat Z_k\widehat Z_k^\top\|_{\operatorname{op}}
    =
    \|\sin\Theta(Z_k,\widehat Z_k)\|_{\operatorname{op}}
    \leq
    \frac{\|E_n\|_{\operatorname{op}}}
         {g_n-\|E_n\|_{\operatorname{op}}}.
    \label{eq:alignment-dilated-projector-bound}
\end{equation}

We recover the left and right singular-subspace projectors from the diagonal blocks of the dilated eigenspace projectors. Their block forms are
\[
    Z_kZ_k^\top
    =\frac12
    \begin{bmatrix}
        U_kU_k^\top&U_kV_k^\top\\
        V_kU_k^\top&V_kV_k^\top
    \end{bmatrix}
\]
and
\[
    \widehat Z_k\widehat Z_k^\top
    =\frac12
    \begin{bmatrix}
        \widehat U_k\widehat U_k^\top
        &\widehat U_k\widehat V_k^\top\\
        \widehat V_k\widehat U_k^\top
        &\widehat V_k\widehat V_k^\top
    \end{bmatrix}.
\]
The operator norm of a principal block is at most the operator norm of the full matrix.  Thus, \eqref{eq:alignment-dilated-projector-bound} implies
\begin{align*}
    \|U_kU_k^\top-\widehat U_k\widehat U_k^\top\|_{\operatorname{op}}
    &\leq
    \frac{2\|E_n\|_{\operatorname{op}}}
         {g_n-\|E_n\|_{\operatorname{op}}},\\
    \|V_kV_k^\top-\widehat V_k\widehat V_k^\top\|_{\operatorname{op}}
    &\leq
    \frac{2\|E_n\|_{\operatorname{op}}}
         {g_n-\|E_n\|_{\operatorname{op}}}.
\end{align*}
In particular, on the event \(\|E_n\|_{\operatorname{op}}<g_n\),
\begin{align*}
    &\|U_kU_k^\top-\widehat U_k\widehat U_k^\top\|_{\operatorname{op}}
    +
    \|V_kV_k^\top-\widehat V_k\widehat V_k^\top\|_{\operatorname{op}}\\
    &\hspace{3cm}\leq
    \frac{4\|E_n\|_{\operatorname{op}}}
         {g_n-\|E_n\|_{\operatorname{op}}}.
\end{align*}
Since
\[
    \frac{\|E_n\|_{\operatorname{op}}}{g_n}
    \leq
    \frac{\varepsilon_n}{g_n}
    \to_P0,
\]
the event \(\|E_n\|_{\operatorname{op}}<g_n\) has probability tending to one and the final right-hand side converges to zero in probability.  This is exactly \eqref{eq:alignment-conclusion}.
\end{proof}

\section{Proofs of the Power-Law Spectra Results}
\label{app:power-law-proofs}

In this appendix, we prove the results in Section \ref{sec:power-law-hermite-coefficients}. We first establish the exact sensitivity of the initial Hermite coefficients $c_k^{\tau_i}$ to the power-law decay exponent $\alpha_B$.

\begin{proposition}[Sensitivity of the Hermite coefficients]
\label{prop:power-law-hermite-sensitivity}
\setlength{\emergencystretch}{1em} Assume part~\textnormal{(G)} of Assumption~\ref{assumption:activation}. For the power-law bulk family $\Sigma_B(\alpha_B) = \lambda_* \sum_{j=1}^d j^{-\alpha_B} e_j e_j^\top$, fix $\lambda_* > 0$, the orthonormal eigenvectors $e_j$, the initialization $W_0$, and the input spike as $\alpha_B > 0$ varies. Write $w_i = w_i^{(0)}$. Then, for every $k \ge 0$,
\begin{equation}
\label{eq:power-law-hermite-sensitivity}
	\frac{\partial c_k^{\tau_i}}{\partial \alpha_B}
	= -\frac{(k+1)(k+2)}{2}\, c_{k+2}^{\tau_i}\, J_i, \qquad
	J_i = \lambda_* \sum_{j=1}^d j^{-\alpha_B} \log j\, \langle w_i, e_j \rangle^2.
\end{equation}
Under spherical initialization,
\[
	\E[J_i] = \frac{\lambda_*}{d} \sum_{j=1}^d j^{-\alpha_B} \log j
	\asymp
	\begin{cases}
		d^{-\alpha_B} \log d, & 0 < \alpha_B < 1, \\
		d^{-1} (\log d)^2, & \alpha_B = 1, \\
		d^{-1}, & \alpha_B > 1.
	\end{cases}
\]
\end{proposition}
Notice that whenever $J_i > 0$, the sign of $\partial c_k^{\tau_i} / \partial \alpha_B$ is opposite to that of $c_{k+2}^{\tau_i}$. In particular, if $c_{k+2}^{\tau_i} > 0$, then $c_k^{\tau_i}$ decreases as $\alpha_B$ increases.

\begin{proof}
Let $C_k(u) = c_k^{\sqrt{u}}$ and let $\phi_u$ be the $\mathcal{N}(0, u)$ density for $u > 0$. By the Rodrigues formula in Definition~\ref{def:gen-he},
\[
	C_k(u)
	= \frac{(-1)^k}{k!} \int_{\R} \sigma(x)\, \partial_x^k \phi_u(x)\, dx.
\]
By part~\textnormal{(G)} of Assumption~\ref{assumption:activation}, $\sigma$ has at most linear growth, so we can differentiate in $u > 0$ under the integral sign. Using the heat-equation identity $\partial_u \phi_u = \tfrac{1}{2}\partial_x^2 \phi_u$, we get
\begin{equation}
\label{eq:power-law-heat-recurrence}
	C_k'(u)
	= \frac{(-1)^k}{2\,k!} \int_{\R} \sigma(x)\, \partial_x^{k+2} \phi_u(x)\, dx
	= \frac{(k+1)(k+2)}{2}\, C_{k+2}(u).
\end{equation}
For $\Sigma_B(\alpha_B) = \lambda_* \sum_{j=1}^d j^{-\alpha_B} e_j e_j^\top$, we have
\[
	u_i = \tau_i^2 = w_i^\top \Sigma_B(\alpha_B) w_i + n^{2\nu} \langle w_i, q \rangle^2 > 0,
\]
and differentiating with respect to $\alpha_B$ gives $\partial_{\alpha_B} u_i = -J_i$. Applying the chain rule to $c_k^{\tau_i} = C_k(u_i)$ gives \eqref{eq:power-law-hermite-sensitivity}.

Finally, since $w_i$ is uniform on $\mathbb{S}^{d-1}$, we have $\E[\langle w_i, e_j \rangle^2] = 1/d$ for each $j$, so
\[
	\E[J_i] = \frac{\lambda_*}{d} \sum_{j=1}^d j^{-\alpha_B} \log j.
\]
Comparing this sum with $\int_2^d x^{-\alpha_B} \log x\, dx$ shows that it scales as $d^{1-\alpha_B}\log d$ for $0 < \alpha_B < 1$, as $(\log d)^2$ for $\alpha_B = 1$, and as a positive constant for $\alpha_B > 1$. Dividing by $d$ gives the three rates.
\end{proof}

\begin{proof}[Proof of Corollary~\ref{cor:power-law-hierarchy-refinement}]
    Write $u_i = \tau_i^2$ and $s_i = (v_{\mathrm{tot}})_i^2$. Each variance contraction in row $i$ contributes one factor $s_i-u_i$. We first bound this difference uniformly over the rows.

    \medskip
    \noindent\textit{Initial and trained row variances.} Represent $w_i = w_i^{(0)}$ as $g_i/\|g_i\|_2$ with $g_i \sim \mathcal{N}(0,I_d)$. Set $H_d = \Tr(\Sigma_B)$. Summing the bulk eigenvalues gives
    \[
        H_d \asymp
        \begin{cases}
            d^{1-\alpha_B}, & 0 < \alpha_B < 1,\\
            \log d,         & \alpha_B = 1,\\
            1,              & \alpha_B > 1.
        \end{cases}
    \]
    For a symmetric matrix $M$ and a standard Gaussian vector $g$, the Hanson--Wright inequality gives
    \[
        \Pr\!\left(
            \left|g^\top M g - \Tr M\right|
            > C\bigl(\|M\|_{\mathrm{F}}\sqrt{t} + \|M\|_{\mathrm{op}}t\bigr)
        \right)
        \le 2e^{-t}, \qquad t > 0.
    \]
    Apply this with $t = 3\log n$ to $M = \Sigma_B$ and $M = I_d$. For the first application, $\|\Sigma_B\|_{\mathrm{F}}^2 = \Tr(\Sigma_B^2) \le \|\Sigma_B\|_{\mathrm{op}}H_d = O(H_d)$. Also $\langle g_i,q\rangle$ is standard Gaussian since $\|q\|_2 = 1$. Taking a union bound over $m \asymp n$ rows gives the simultaneous bounds below with failure probability $O(mn^{-3})$.
    \[
        \begin{aligned}
            \bigl|g_i^\top \Sigma_B g_i - H_d\bigr|
                &\lesssim \sqrt{H_d\log n} + \log n,\\
            \bigl|\|g_i\|_2^2 - d\bigr|
                &\lesssim \sqrt{d\log n} + \log n,\\
            \bigl|\langle g_i,q\rangle\bigr|
                &\le \sqrt{6\log n}.
        \end{aligned}
    \]
    Thus $\|g_i\|_2^2 = (1+o(1))d$ uniformly. Since $u_i = w_i^\top\Sigma_Bw_i+n^{2\nu}\langle w_i,q\rangle^2$, the inequality $2\sqrt{H_d\log n} \le H_d+\log n$ and $d \asymp n$ give
    \begin{align}
        \max_i w_i^\top \Sigma_B w_i
            &\lesssim \frac{H_d + \log n}{d}
             \le n^{-\min\{\alpha_B,1\}+o(1)},
            \label{eq:power-law-bulk-row}\\
        \max_i u_i
            &\lesssim \frac{H_d + \log n + n^{2\nu}\log n}{d}
             \le n^{-T_B+o(1)},
            \label{eq:power-law-initial-variance}
    \end{align}
    where $T_B = \min\{\alpha_B,1-2\nu\}$.

    Conditional on $\mathscr{F}_{\mathrm{fix}}$, the Gaussian part of the trained preactivation in row $i$ is the inner product of $A_{i,:}+B_{i,:}+C_{i,:}$ with a fresh standard Gaussian vector. Its variance therefore satisfies
    \[
        \begin{aligned}
            s_i &= \|A_{i,:} + B_{i,:} + C_{i,:}\|_2^2\\
                &\le 3\bigl(\|A_{i,:}\|_2^2 + \|B_{i,:}\|_2^2
                           + \|C_{i,:}\|_2^2\bigr).
        \end{aligned}
    \]
    By Lemma~\ref{lem:hierarchy-gradient-size-bounds}, \eqref{eq:hierarchy-ABC-bounds} bounds $\|A_{i,:}\|_2$ and $\|B_{i,:}\|_2 \le \|B\|_{\mathrm{op}}$ by $n^{-\chi+o(1)}$. The remaining term is $\|C_{i,:}\|_2^2 = \rho^2w_i^\top\Sigma_Bw_i$. Applying \eqref{eq:power-law-bulk-row} and $|\rho| = O(1)$ gives $\max_i s_i \le n^{-\min\{\alpha_B,1,2\chi\}+o(1)}$. Together with \eqref{eq:power-law-initial-variance}, this gives
    \[
        \max_i |s_i-u_i|
            \le \max_i(s_i+u_i)
            \le n^{-B_{\alpha_B}+o(1)},
        \qquad B_{\alpha_B} = \min\{\alpha_B,1-2\nu,2\chi\}.
    \]

    \medskip
    \noindent\textit{Part 1.} Fix $(a,r,p)$ as in the statement and set $k = a+r$. By \eqref{eq:hierarchy-coefficient-definition}, the coefficient vector of this summand has entries
    \[
        b_i^{(p)}
        = \frac{(k+2p)!}{a!\,r!\,2^p p!}\,
          c_{k+2p}^{\tau_i}(s_i-u_i)^p.
    \]
    Since $k+2p \le L$, part~\textnormal{(F)} of Assumption~\ref{assumption:activation} bounds $|c_{k+2p}^{\tau_i}|$ uniformly. Hence $\|b^{(p)}\|_\infty \le n^{-pB_{\alpha_B}+o(1)}$. For an $m\times n$ matrix the operator norm is at most the Frobenius norm, which is at most $\sqrt{mn}$ times the largest absolute entry. Thus \eqref{eq:hierarchy-spike-entry-bound} and \eqref{eq:PB-Wick-max-bound} give
    \[
        \begin{aligned}
            \bigl\|\Diag(b^{(p)})
                \bigl(P_S^{\circ a} \circ \wick{P_B^{\circ r}}\bigr)
            \bigr\|_{\mathrm{op}}
            &\le \sqrt{mn}\,\|b^{(p)}\|_\infty
                 \|P_S\|_{\max}^{a}\,\|\wick{P_B^{\circ r}}\|_{\max}\\
            &\le n^{1-a\kappa-r\chi-pB_{\alpha_B}+o(1)}.
        \end{aligned}
    \]
    These estimates hold together with probability $1-o(1)$. If $a\kappa+r\chi+pB_{\alpha_B} > 1/2$, the exponent is strictly below $1/2$ for all sufficiently large $n$. This proves part~1.

    \medskip
    \noindent\textit{Part 2.} We now use the vanishing derivatives to bound even the coefficients with $p < h$. As in Proposition~\ref{prop:power-law-hermite-sensitivity}, write $C_j(u) = c_j^{\sqrt{u}}$ and let $\phi_u$ be the $\mathcal{N}(0,u)$ density. For $1 \le j \le k+2h$, Rodrigues' formula and $j$ integrations by parts give
    \[
        \begin{aligned}
            C_j(u)
            &= \frac{(-1)^j}{j!}
               \int_{\R}\sigma(x)\,\partial_x^j\phi_u(x)\,dx\\
            &= \frac{1}{j!}\int_{\R}\sigma^{(j)}(x)\phi_u(x)\,dx.
        \end{aligned}
    \]
    The boundary terms vanish by Gaussian decay, since $\sigma$ has at most linear growth and its derivatives through order $j$ are bounded. For $Z \sim \mathcal{N}(0,1)$ the last integral equals $\E[\sigma^{(j)}(\sqrt{u} Z)]/j!$. Bounded convergence thus extends $C_j$ continuously to $u = 0$, with $C_j(0) = \sigma^{(j)}(0)/j!$.

    For $0 \le p < h$, the assumption gives $C_{k+2p}(0) = 0$. Integrating the heat recurrence \eqref{eq:power-law-heat-recurrence} from zero to $u$ therefore gives
    \[
        C_{k+2p}(u)
        = \frac{(k+2p+1)(k+2p+2)}{2}
          \int_0^u C_{k+2p+2}(t)\,dt.
    \]
    At $p = h$ we have $C_{k+2h}(u) = \sigma^{(k+2h)}(0)/(k+2h)!+o(1)$. Starting here and integrating downwards, each step raises the power of $u$ by one. More explicitly, if $C_{k+2p+2}(t) = A t^{h-p-1} +o(t^{h-p-1})$, its integral is $A u^{h-p}/(h-p)+o(u^{h-p})$. It follows that $C_{k+2p}(u) = O(u^{h-p})$ for $0 \le p < h$. At $p = 0$ the recurrence factors multiply to $(k+2h)!/(2^h k!)$ and the $h$ integrations supply $1/h!$, so
    \begin{equation}
        \label{eq:power-law-vanishing-coefficient}
        C_k(u) = \frac{\sigma^{(k+2h)}(0)}{2^h h!\,k!}\,u^h + o(u^h)
        \qquad (u \downarrow 0).
    \end{equation}

    Since $\max_i u_i\to0$ on the event above, for $p < h$ we obtain
    \[
        |b_i^{(p)}|
            \lesssim u_i^{h-p}|s_i-u_i|^p
            \le (s_i+u_i)^h
            \le n^{-hB_{\alpha_B}+o(1)}.
    \]
    For $p \ge h$, part~1 already bounds the coefficient by $n^{-pB_{\alpha_B}+o(1)} \le n^{-hB_{\alpha_B}+o(1)}$. There are at most $\lfloor(L-k)/2\rfloor+1$ summands, with $L$ fixed. Summing their coefficient bounds and applying the matrix norm estimate from part~1 bounds the entire $(a,r)$ term by $n^{1-a\kappa-r\chi-hB_{\alpha_B}+o(1)}$. This is $o_P(\sqrt{n})$ under the condition in \eqref{eq:power-law-whole-term-cutoff}.
\end{proof}

\begin{proof}[Proof of Corollary~\ref{cor:power-law-full-activation}] 
    Here $C_L$ depends only on $L$ and may change between equations. For $\tau > 0$, write $R_{L,\tau} = \sigma-\sigma_L^\tau$. We first bound $R_{L,\tau}'$ near zero, keeping the dependence on $\tau$ explicit because the initial scales $\tau_i$ shrink with $n$.

    \medskip
    \noindent\textit{The derivative of the truncation error.} Let $\Pi_L^\tau$ be the orthogonal projection onto polynomials of degree at most $L$ in $L^2(\mathcal{N}(0,\tau^2))$, so $\sigma_L^\tau = \Pi_L^\tau\sigma$. Let $T_L$ be the Taylor polynomial of $\sigma$ at zero through degree $L$ and put $r_L = \sigma-T_L$. Since $\Pi_L^\tau T_L = T_L$, we have the exact identity
    \[
        R_{L,\tau} = r_L - \Pi_L^\tau r_L.
    \]
    Write $M_{L+1} = \|\sigma^{(L+1)}\|_\infty$. Taylor's theorem applied to $\sigma$ and to $\sigma'$ gives
    \[
        |r_L(x)| \le \frac{M_{L+1}}{(L+1)!}|x|^{L+1},
        \qquad
        |r_L'(x)| \le \frac{M_{L+1}}{L!}|x|^L.
    \]
    To bound the derivative of the projection, let $Z \sim \mathcal{N}(0,1)$. By Propositions~\ref{prop:inner-generalized} and~\ref{prop:rel}, the squared norm of $\he_j^\tau$ is $j!\tau^{2j}$ and $\he_j^\tau(\tau Z) = \tau^j\he_j^1(Z)$. The coefficient of $\he_j^\tau$ in $\Pi_L^\tau r_L$ is therefore
    \[
        \begin{aligned}
            c_j^\tau(r_L)
            &= \frac{\E[r_L(\tau Z)\he_j^\tau(\tau Z)]}{j!\,\tau^{2j}}\\
            &= \frac{\E[r_L(\tau Z)\he_j^1(Z)]}{j!\,\tau^j}.
        \end{aligned}
    \]
    Substituting the Taylor bound gives
    \[
        \begin{aligned}
            |c_j^\tau(r_L)|
            &\le M_{L+1}\tau^{L+1-j}
                 \frac{\E[|Z|^{L+1}|\he_j^1(Z)|]}{(L+1)!\,j!}\\
            &\le C_L M_{L+1}\tau^{L+1-j}.
        \end{aligned}
    \]
    The Gaussian moment is finite for each $0 \le j \le L$, so one constant $C_L$ works for all these degrees and all $\tau > 0$.

    For $1 \le j \le L$, Proposition~\ref{prop:appell} gives $(\he_j^\tau)' = j\he_{j-1}^\tau$. Each monomial in the explicit formula \eqref{eq:generalized-Hermite-explicit} for $\he_{j-1}^\tau$ is a constant times $\tau^{2p}x^{j-1-2p}$. Its absolute value, apart from that constant, is at most $(|x|+\tau)^{j-1}$. Hence
    \[
        \begin{aligned}
            \bigl|c_j^\tau(r_L)(\he_j^\tau)'(x)\bigr|
            &\le C_L M_{L+1}\tau^{L+1-j}(|x|+\tau)^{j-1}\\
            &\le C_L M_{L+1}(|x|+\tau)^L.
        \end{aligned}
    \]
    The $j = 0$ term has derivative zero. Summing over $1 \le j \le L$ and adding the bound on $|r_L'(x)|$ yields
    \[
        |R_{L,\tau}'(x)| \le C_L M_{L+1}(|x|+\tau)^L.
    \]

    \medskip
    \noindent\textit{Application to the two preactivations.} Put $V = W_1\widetilde X^\top$, $U = \rho W_0\widetilde X_B^\top$, and $T_B = \min\{\alpha_B,1-2\nu\}$. By \eqref{eq:power-law-initial-variance}, $\max_i\tau_i \le n^{-T_B/2+o(1)}$ with probability $1-o(1)$. Since $\lambda_d(\Sigma_B) > 0$, each $\tau_i$ is positive. Conditional on $W_0$, each $U_{ij}$ is centered Gaussian with variance $\rho^2w_i^\top\Sigma_Bw_i \le \rho^2\tau_i^2$. A Gaussian tail bound at $3\sqrt{\log n}$ standard deviations and a union bound over $mn = O(n^2)$ entries give
    \[
        \|U\|_{\max}
        \le 3|\rho|\max_i \tau_i \sqrt{\log n}
        \le n^{-T_B/2+o(1)}
    \]
    with probability $1-o(1)$, since $|\rho| = O(1)$. Intersect this event with the event of \eqref{eq:preactivation-entrywise-bound}, on which $\|V-U\|_{\max} \le n^{-\kappa+o(1)}$. The triangle inequality now gives
    \[
        \max\{\|V\|_{\max},\|U\|_{\max}\} + \max_i\tau_i
        \le n^{-b+o(1)},
        \qquad b = \min\{\kappa,T_B/2\}.
    \]
    In row $i$, both feature matrices use the same truncation scale $\tau_i$. Thus the $(i,j)$ entry of their difference of truncation errors is $R_{L,\tau_i}(V_{ij})-R_{L,\tau_i}(U_{ij})$. The mean value theorem and the derivative bound give
    \[
        \begin{aligned}
            \bigl|R_{L,\tau_i}(V_{ij}) - R_{L,\tau_i}(U_{ij})\bigr|
            &\le C_L M_{L+1}|V_{ij}-U_{ij}|
                 \bigl(\max\{|V_{ij}|,|U_{ij}|\}+\tau_i\bigr)^L\\
            &\le n^{-\kappa-Lb+o(1)}
        \end{aligned}
    \]
    simultaneously for all $i,j$. Multiplying by $\sqrt{mn} = O(n)$ gives the operator-norm bound \eqref{eq:power-law-full-tail-change}. When $\kappa+Lb > 1/2$, this error is $o(\sqrt{n})$. Adding it to \eqref{eq:hierarchy-no-spike-regime} for $\kappa > 1/2$, or to \eqref{eq:truncated-polynomial-hierarchy-expansion-main} for $0 < \kappa\le1/2$, gives the two full-activation conclusions.
\end{proof}

%% file: appendix-experiments.tex
\section{Experimental Details}\label{app:experiment-details}\label{app:experiments}
Throughout this appendix, MF refers to mean-field scaling.
\subsection{Finite Polynomial Feature Expansion}
\label{app:feature-comparison}
Figure \ref{fig:feature-comparison} examines the approximation as successive polynomial degrees are included. We use two diagnostics: matrix error measures overall approximation accuracy, and leading singular values describe the leading spectral structure. The proxy is constructed from Theorem \ref{thm:feature-hierarchy}. The gradient step uses $n=1200$ observations, and the features are evaluated on an independent sample of the same size. The ambient dimension and network width are $d=m=1400$.

The covariate model is
\begin{equation}
    x=x_B+\zeta zq,
    \qquad
    x_B\sim N(0,\Sigma_B),
    \qquad
    z\sim \mathcal N(0,1),
    \qquad
    \zeta=n^\nu,
    \label{eq:data-model}
\end{equation}
where $q$ is a random unit vector and
\begin{equation*}
    \Sigma_B=\operatorname{Diag}(1^{-0.15},2^{-0.15},\ldots,d^{-0.15}).
\end{equation*}
An independent random unit vector $\beta$ specifies the teacher direction. We divide its input projection by its standard deviation under the full covariance to obtain the teacher coordinate:
\begin{equation*}
    T=\frac{x^\top\beta}{\tau_*},
    \qquad
    \tau_*^2=\beta^\top\Sigma_B\beta
                 +\zeta^2(\beta^\top q)^2.
\end{equation*}
The response is
\begin{equation}
    y=\operatorname{He}_1(T)+0.50\operatorname{He}_2(T)+0.30\operatorname{He}_3(T)+0.20\varepsilon,
    \qquad \varepsilon\sim \mathcal N(0,1),
    \label{eq:main-teacher}
\end{equation}
with $\operatorname{He}_j$ denoting the probabilists' Hermite polynomial.

\begin{table}[htbp]
    \centering
    \begin{tabular}{@{}lp{.57\linewidth}@{}}
\toprule
Quantity & Value \\
\midrule
Dimensions & $(n,d,m)=(1200,1400,1400)$ \\
Network normalization & MF: $\gamma_{\mathrm{sc}}=1/2$, $\gamma_m=m^{-1}$ \\
Step size & $\delta=0.60$, $\eta=m^{0.60}$ \\
Weight-decay carry-over & $\rho=0.30$ \\
Data spike & $\nu=0.125$, $\zeta=n^{0.125}$ \\
Bulk covariance & $(\Sigma_{B})_{jj}=j^{-0.15}$ \\
Activation and truncation & Uncentered mixed activation in \eqref{eq:activation}; $L=4$ \\
Teacher coefficients & $(c_1,c_2,c_3)=(1,0.50,0.30)$ \\
Label-noise standard deviation & $0.20$ \\
Hierarchy parameters & $\kappa=0.15$, $\ell_\kappa=3$ \\
Replications & One instance; independent gradient and evaluation samples \\
\bottomrule
\end{tabular}
    \caption{Experimental design for Figure \ref{fig:feature-comparison}.}
    \label{tab:fig-1-setup}
\end{table}

Here
\begin{equation*}
    \kappa=\frac12+\gamma_{\mathrm{sc}}-\delta-2\nu=0.15,
    \qquad
    \ell_\kappa=\left\lfloor\frac{1}{2\kappa}\right\rfloor\wedge L=3.
\end{equation*}
For each cutoff $h\in\{0,1,2,3,4\}$, the experiment constructs
\begin{equation*}
    \widehat F_{1,h}
      =F_B^{(L,\tau)}+\mathcal P_h(P_S,P_B),
\end{equation*}
where $\mathcal P_h$ collects the polynomial terms through degree $h$. The matrices have the $m\times n$ orientation of the feature-expansion theorem: rows correspond to hidden units and columns to observations. The spike component uses ordinary powers, and the Gaussian bulk component uses variance-matched Wick powers. The proxy also includes the degree-zero variance correction. At $h=0$, this constant term is the correction added to the reference features.

The left panel measures approximation accuracy against two targets, using a logarithmic scale. The first error is
\[
\frac{\left\|F_1^{(L,\tau)}-\widehat F_{1,h}\right\|_{\mathrm F}}{\left\|F_1^{(L,\tau)}\right\|_{\mathrm F}},
\]
which measures the proxy error for the fixed-truncation target in Theorem \ref{thm:feature-hierarchy}. The second error is
\[
\frac{\left\|F_1-\widehat F_{1,h}\right\|_{\mathrm F}}{\|F_1\|_{\mathrm F}},
\]
which measures error against the full nonlinear features and thus includes the effect of truncating the activation at $L=4$. The logarithmic scale displays the smaller errors after degree one. The right panel shows the leading 35 singular values, divided by $\sqrt n$, of $F_1$, $F_1^{(L,\tau)}$, and the active proxy $\widehat F_{1,3}$ as three scatter series. The leading singular values are computed by randomized range finding with one subspace iteration.

The activation's mean contributes a leading singular direction in all three matrices. At the predicted degree cutoff, the relative Frobenius errors are $0.00947$ against the fixed-$L$ target and $0.01335$ against the nonlinear features. These normalizations include the mean contribution. The operator error against the fixed-$L$ target, divided by $\sqrt n$, is $0.06586$. The degree-one term accounts for the sharp reduction in matrix error. The higher retained degrees further refine the approximation, and its leading singular values are close to those of the target. These comparisons describe both the shared mean direction and the spectral structure associated with the learned polynomial terms.

\subsection{Error of the Truncated Feature Expansion}
\label{app:stepsize-sweep}

\begin{figure}[t]
\centering
\includegraphics[width=.78\linewidth]{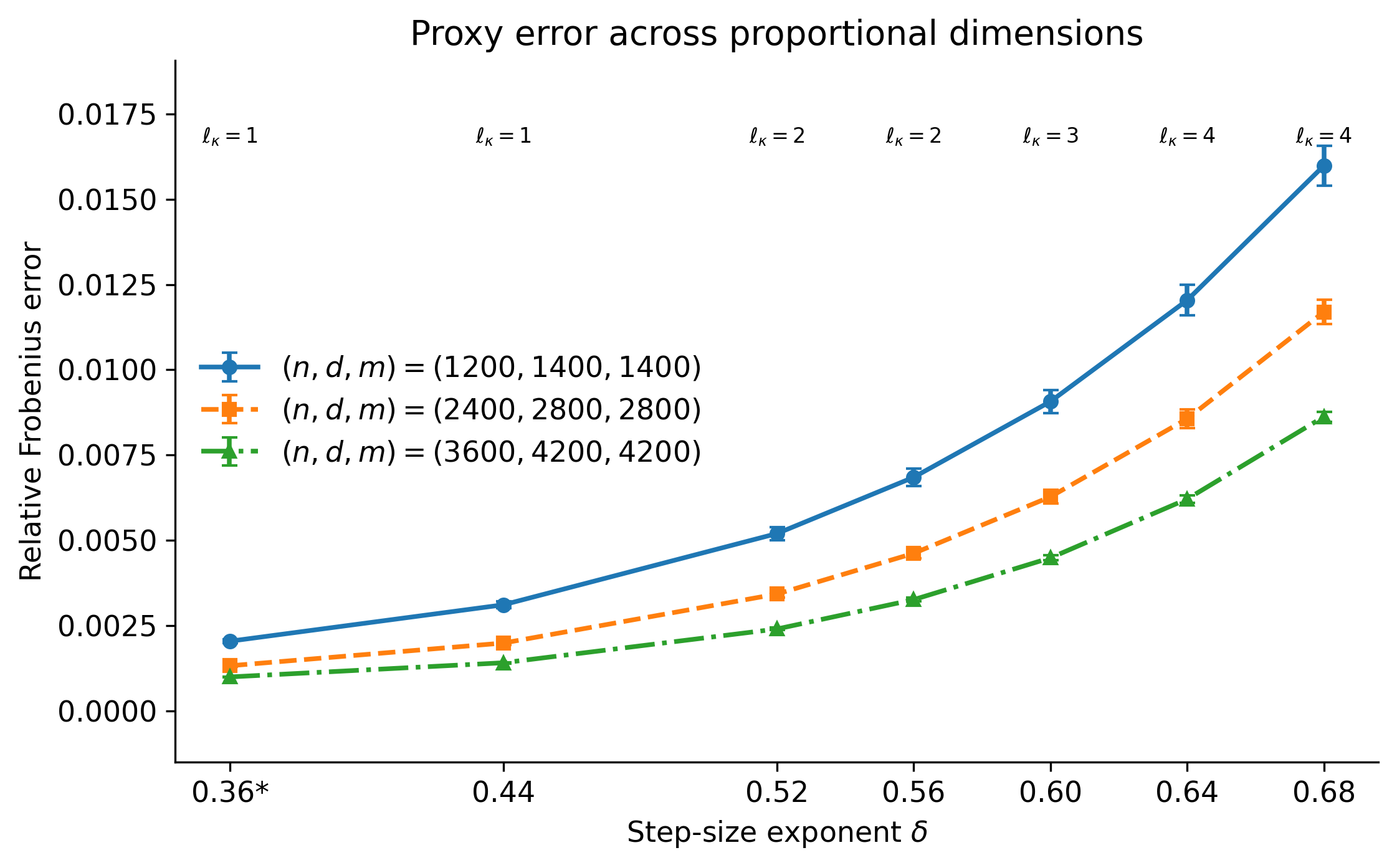}
\caption{Relative Frobenius error of the polynomial proxy as the step-size exponent varies, at increasing proportional dimensions. The degree cutoff is recomputed at each step size. Points show means and error bars show standard errors across independent repetitions.}
\label{fig:stepsize-sweep}
\end{figure}

We vary the step size and the overall dimension to examine their effect on approximation accuracy. Figure \ref{fig:stepsize-sweep} reports relative matrix error for the expansion in Theorem \ref{thm:feature-hierarchy} at three dimension triples. The smallest triple uses the dimensions in Figure \ref{fig:feature-comparison}:
\begin{equation*}
    (n,d,m)\in\{(1200,1400,1400),(2400,2800,2800),(3600,4200,4200)\}.
\end{equation*}
Equivalently, the Figure \ref{fig:feature-comparison} dimensions are multiplied by $s\in\{1,2,3\}$, so $n/d=6/7$ and $m/d=1$ in every regime. Across the three regimes we keep $L=4$, $\nu=1/8$, $\rho=0.30$, the power-law bulk covariance $\Sigma_B=\operatorname{Diag}(1^{-0.15},\ldots,d^{-0.15})$, the uncentered mixed activation in \eqref{eq:activation}, the teacher in \eqref{eq:main-teacher}, and the label-noise standard deviation of $0.20$ fixed. Within each dimension regime, only the step-size exponent $\delta$, and hence $\eta=m^\delta$, is varied.

For each dimension triple and each of 10 independent repetitions, we generate an initialization, a gradient sample, a teacher direction, and an independent evaluation sample. We reuse these quantities across step sizes, so changing $\eta$ isolates the effect of the update size within each repetition. Problem instances are independent across repetitions and dimension triples. At each step size, we recompute the update as
\begin{equation*}
    W_1(\eta)=\rho W_0+\eta(G_{\mathrm{lr}}+E_{\mathrm{bulk}}),
\end{equation*}
and recompute the variance-dependent hierarchy coefficients and degree-zero contraction at every $\eta$. Since $\gamma_{\mathrm{sc}}=1/2$ and $\nu=1/8$,
\begin{equation*}
    \kappa=\frac12+\gamma_{\mathrm{sc}}-\delta-2\nu
           =\frac34-\delta,
    \qquad
    \ell_\kappa=\left\lfloor\frac{1}{2\kappa}\right\rfloor\wedge L.
\end{equation*}
Changing the step size therefore changes both the magnitude of the preactivation perturbation and the number of degrees retained in its approximation.

The first setting, $\delta=0.36$, has $\kappa=0.39$. With fixed $\rho$ and $\nu=1/8$, the theorem's inherited-spike condition requires $\kappa\le3/8$, or $\delta\ge3/8$. We include this first point as an exploratory test of approximation accuracy beyond the stated condition. The remaining step-size settings satisfy this exponent condition.

At each step size the plotted statistic is
\begin{equation*}
    \mathcal E_{\mathrm F}(\eta)
      \coloneqq
      \frac{\left\|F_1^{(L,\tau)}(\eta)
            -\widehat F_{1,\ell_\kappa}(\eta)\right\|_{\mathrm F}}
           {\left\|F_1^{(L,\tau)}(\eta)\right\|_{\mathrm F}}.
\end{equation*}
This statistic measures approximation of the degree-four generalized-Hermite target. Comparing that target with the nonlinear $F_1$ measures the additional activation-truncation error. The denominator includes the activation mean and its spectral contribution. The horizontal axis displays $\delta$ on a linear scale. The points are sample means and the error bars are standard errors across the 10 repetitions.

\begin{table}[htbp]
    \centering
    \small
    \setlength{\tabcolsep}{4pt}
    \begin{tabular}{@{}cccccc@{}}
        \toprule
        $\delta$ & $\kappa$ & $\ell_\kappa$
        & $(1200,1400,1400)$
        & $(2400,2800,2800)$
        & $(3600,4200,4200)$ \\
        \midrule
        $0.36$ & $0.39$ & $1$ & $0.00204\ (0.00005)$ & $0.00132\ (0.00002)$ & $0.00100\ (0.00001)$ \\
        $0.44$ & $0.31$ & $1$ & $0.00311\ (0.00010)$ & $0.00199\ (0.00005)$ & $0.00141\ (0.00002)$ \\
        $0.52$ & $0.23$ & $2$ & $0.00520\ (0.00019)$ & $0.00343\ (0.00010)$ & $0.00240\ (0.00004)$ \\
        $0.56$ & $0.19$ & $2$ & $0.00685\ (0.00025)$ & $0.00462\ (0.00014)$ & $0.00326\ (0.00005)$ \\
        $0.60$ & $0.15$ & $3$ & $0.00907\ (0.00034)$ & $0.00628\ (0.00020)$ & $0.00449\ (0.00007)$ \\
        $0.64$ & $0.11$ & $4$ & $0.01204\ (0.00045)$ & $0.00856\ (0.00027)$ & $0.00621\ (0.00010)$ \\
        $0.68$ & $0.07$ & $4$ & $0.01598\ (0.00059)$ & $0.01170\ (0.00036)$ & $0.00862\ (0.00014)$ \\
        \bottomrule
    \end{tabular}
    \caption{Mean relative Frobenius error $\mathcal E_{\mathrm F}$ (standard error) underlying Figure \ref{fig:stepsize-sweep}. Column headers give $(n,d,m)$.}
    \label{tab:stepsize-sweep}
\end{table}

Within each dimension regime, the error increases smoothly across the sweep, including where $\ell_\kappa$ increases. The cutoff determines which polynomial degrees enter the proxy. Their amplitudes and the approximation remainder together determine its finite-size accuracy. Theorem \ref{thm:feature-hierarchy} identifies the degrees that can contribute at the feature-bulk scale and controls the asymptotic operator remainder. The curves report how relative Frobenius error depends on the step size at the tested dimensions.

Increasing $n$, $d$, and $m$ proportionally lowers the mean error at every exponent. The three curves remain ordered and visibly separated across the full sweep, including where the predicted cutoff changes. This ordering is consistent with the asymptotic approximation. A larger sequence of dimensions would support estimation of a convergence rate.

\subsection{Comparison of the Quadratic Approximations}
\label{app:moniri-experiment}
Figure~\ref{fig:moniri-operator-norm-comparison} uses the pure-noise model of Proposition~\ref{prop:moniri-counterexample}, with independent isotropic Gaussian gradient and evaluation samples, spherical inner weights, Gaussian outer weights, $d=m=n$, $\rho=1$, and exact mean-field normalization $\gamma_m=1/m$. The activation is $\sigma(t)=0.1t+\cos t-e^{-1/2}$, and the learning-rate exponent is $\alpha=0.32$.

Both approximations are compared with the same untruncated feature matrix $F_1$. The ordinary-power approximation is $F_{\mathrm M,2}=F_B+c_1P_B+c_2P_B^{\circ2}$, and the variance-matched approximation is $F_B+\mathcal P_2(0,P_B)$. The plotted errors are divided by $\sqrt n$. Points average ten independent repetitions and error bars give 95\% confidence intervals. Operator norms are estimated by 15 power iterations. The reference curve is $C_0n^{2\alpha-1/2}$, where $C_0=\frac{\sqrt3}{4}e^{-1/2}(1-e^{-2})$.

\subsection{Image Covariance and One-Step Feature Spectra}
\label{app:realdata-two-layer}
The image experiments examine the input covariance and the feature spectra after one update. We use the official train and test splits of MNIST~\citep{lecun1998gradient} and Fashion-MNIST~\citep{xiao2017fashion}. The balanced binary tasks are MNIST digits 3 and 8, with 11,702 training and 1,948 test images, and Fashion-MNIST classes 0 and 6, with 12,000 training and 2,000 test images. Labels are encoded as $-1$ and $1$.

Each $28\times28$ image is flattened to $d=784$ coordinates and divided by 255. For each selected training set, we subtract its coordinatewise empirical mean and apply a common scalar so that
\[
 \frac1n\sum_{i=1}^n\|x_i\|_2^2=d.
\]
The test images use the same training mean and scalar. Sample sizes and widths are
\[
 n\in\{128,512,2048,8192\},\qquad
 m\in\{16,64,256,1024\}.
\]
The samples are nested across $n$ within a repetition. A single width-1024 spherical initialization is restricted to its first $m$ rows, and the outer weights are Rademacher signs. Ten independent repetitions share their samples, weights, and signs across the paired MF and NTK runs.

\begin{figure}[t]
 \centering
 \includegraphics[width=.90\linewidth]{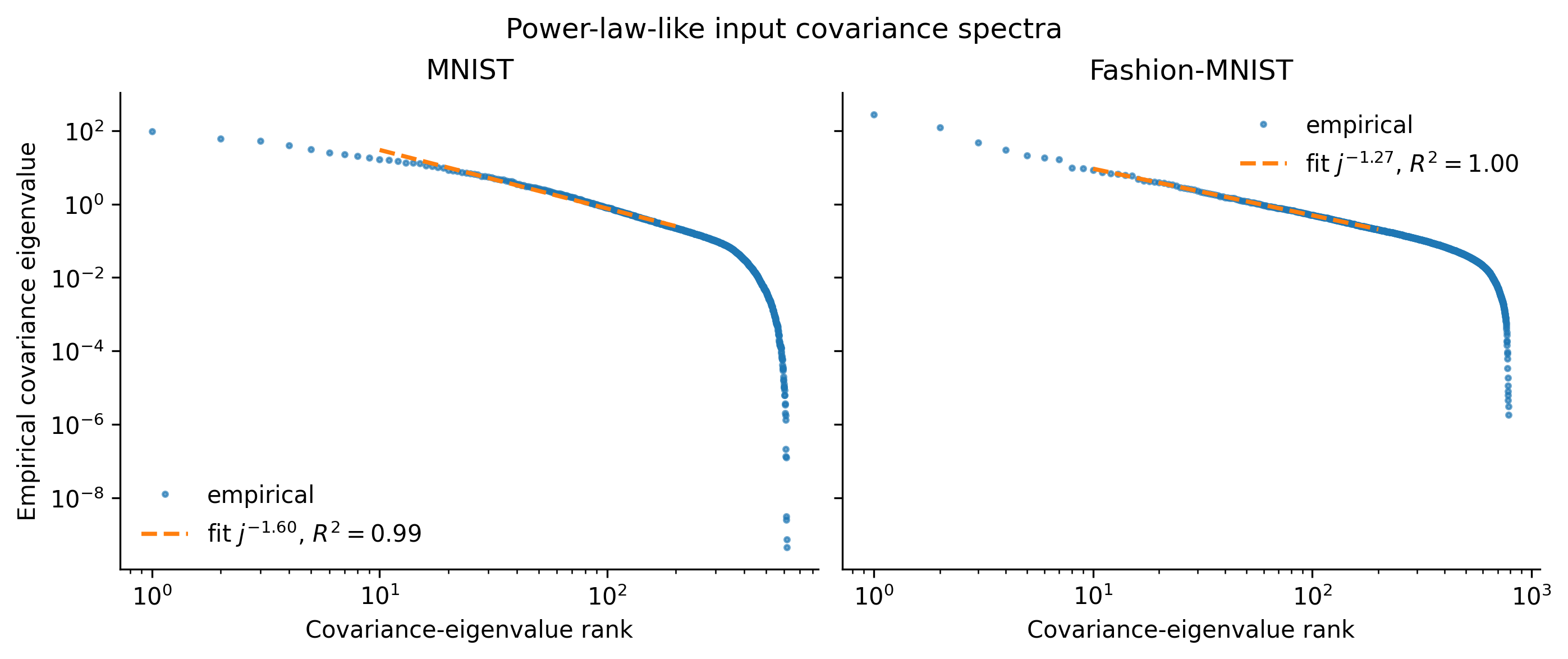}
 \caption{Ordered empirical covariance eigenvalues for balanced MNIST 3-versus-8 and Fashion-MNIST class-0-versus-6 tasks. Dashed lines are log--log least-squares fits over ranks 10--200.}
 \label{fig:realdata-powerlaw}
\end{figure}

\paragraph{Input covariance.}
Let $\widehat\lambda_j$ denote the ordered positive eigenvalues of the covariance computed from all balanced training images. The least-squares fit
\[
 \log\widehat\lambda_j=a-\alpha_B\log j,\qquad 10\le j\le200,
\]
gives $\alpha_B=1.596$ for MNIST and $\alpha_B=1.269$ for Fashion-MNIST. Figure~\ref{fig:realdata-powerlaw} displays the eigenvalues and fitted curves. The variation across eigenvalues provides an empirical setting in which to examine the spectral effect of anisotropic inputs.

\paragraph{Matched normalization and update size.}
The smooth uncentered activation is \eqref{eq:activation}, and both runs use $\rho=.30$. Their normalizations and step sizes satisfy
\begin{equation}\label{eq:realdata-scaling-match}
 \begin{array}{c|cc}
 \text{normalization}&\gamma_m&\eta\\\hline
 \text{MF}&m^{-1}&m^{.75}\\
 \text{NTK}&m^{-1/2}&m^{.25}
 \end{array}
 \qquad \eta\gamma_m=m^{-1/4}.
\end{equation}
This match sets the same nominal first-layer update scale and the same degree parameter $\kappa=1/4$ at $\nu=0$. The initialized network predictions enter the two gradient residuals at their respective output normalizations. The empirical inputs preserve their measured covariance structure. The gradient is formed on the selected training observations, and the sample-by-hidden-unit feature matrices in this experiment are
\[
 F_0=\sigma(\rho XW_0^\top),\qquad
 F_1=\sigma(XW_1^\top).
\]
In these image experiments, rows index observations and columns index hidden units. Both matrices use the full processed input and the full activation. The spectral plots scale each matrix by $1/\sqrt n$.

\paragraph{Spectral deformation.}
The proportional sample--width sequence is
\[
 (n,m)\in\{(128,16),(512,64),(2048,256),(8192,1024)\},
 \qquad n/m=8.
\]
Figure~\ref{fig:realdata-feature-spectra} reports the ordered feature singular values. The common reference is identical in each paired MF/NTK run. Both updates create leading spectral deformations, and the visible deformation broadens as width increases. The mean spectra are close over the intermediate ranks, with the largest MF/NTK differences concentrated in the leading direction. These observations examine the spectral mechanism on empirical image distributions at fixed input dimension. The prediction calculations associated with these image representations are developed in a companion paper.

\subsection{First-Layer Spectra in Deeper Networks}
\label{app:deep-first-layer-spectra}

We examine the effect of depth by comparing the spectra of the first-layer update and the complete first-layer weight matrix in fully connected networks. These spectra describe the concentration of the initial gradient. The accompanying subspace statistics describe its alignment with the prediction task.

We use the balanced MNIST 3-versus-8 and Fashion-MNIST class-0-versus-6 tasks with the preprocessing of Section~\ref{app:realdata-two-layer}. Each repetition contains $n=4096$ observations in dimension $d=784$. Every hidden layer has width $m=256$, and we compare networks of depth
\begin{equation*}
    D\in\{2,3,5\},
\end{equation*}
where $D$ counts every affine map, including the scalar output layer. Thus, these models have one, two, and four hidden layers, respectively. If $H=D-1$ is the number of hidden layers, the initialization forward map is
\begin{align*}
    H_1
      &=\sigma\!\left(
          X(W_{\mathrm{init}}^{(1)})^\top
        \right),\\
    H_\ell
      &=\sigma\!\left(
          m^{-1/2}H_{\ell-1}(W_{\mathrm{init}}^{(\ell)})^\top
        \right),
        \qquad 2\leq\ell\leq H,\\
    f_{\mathrm{init}}
      &=\gamma_m H_Ha_{\mathrm{out}}.
\end{align*}
The first-layer rows are independent Gaussian vectors normalized to unit length. The later hidden matrices have independent standard Gaussian entries and use the displayed fan-in factor. The outer weights $a_{\mathrm{out}}\in\{-1,1\}^m$ are fixed after initialization. All layers use the uncentered activation in \eqref{eq:activation}, and backpropagation differentiates these forward maps directly.

Training uses MF output scaling $\gamma_m=m^{-1}$ and one full-batch step with
\begin{equation*}
    \eta=0.02m^{0.75},
    \qquad
    \rho=0.30.
\end{equation*}
The exponent agrees with the MF real-data experiment above. The fixed prefactor keeps the post-step first-layer spectrum on the same visual scale as the initialization. Frobenius normalization cancels this prefactor in the update spectrum. We compute gradients through every hidden layer and analyze the first-layer component. Each gradient is evaluated at initialization, so the first-layer component is also the first-layer contribution to a simultaneous step of the whole network.

Define the \emph{first-layer learned update}, or \emph{first-layer displacement}, by
\begin{equation}
    \Delta W^{(1)}
      \coloneqq
      W_{\mathrm{step}}^{(1)}
      -\rho W_{\mathrm{init}}^{(1)}
      =\eta G^{(1)}.
    \label{eq:deep-first-layer-displacement}
\end{equation}

\begin{figure}[t]
    \centering
    \includegraphics[width=\linewidth]{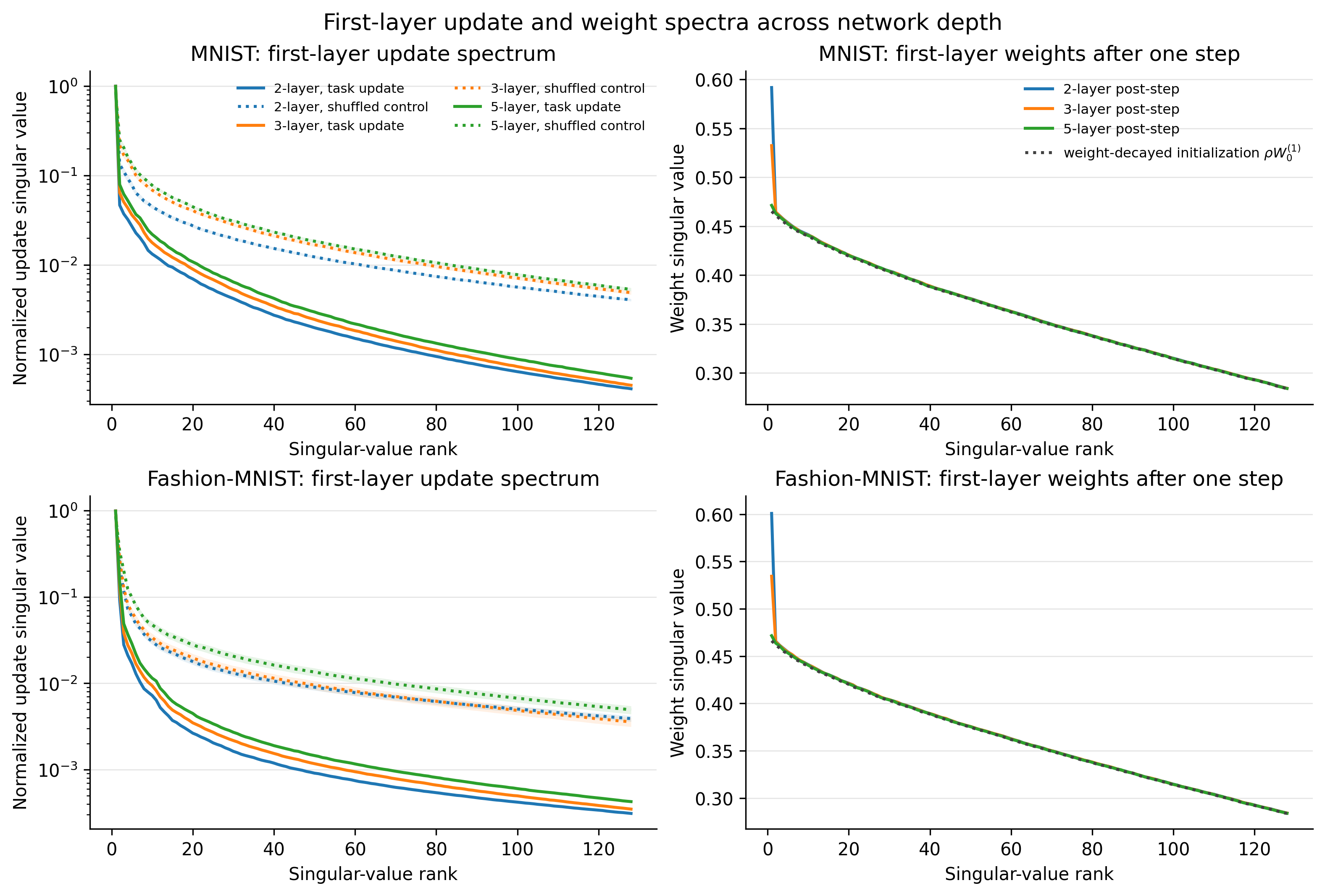}
    \caption{\textbf{First-layer update and weight spectra across network depth.} Left: ordered singular values of the first-layer learned update \eqref{eq:deep-first-layer-displacement}, normalized by its Frobenius norm.  Solid curves use the task labels and dotted curves use the paired shuffled-label control.  Right: singular values of the complete task-trained first-layer matrix after one step, together with the weight-decayed initialization.  Curves and shaded regions are means and standard errors over 10 paired repetitions.  The task-trained update is more concentrated than the shuffled control in both datasets. The complete weight spectra show a lifted leading direction at depths two and three; at depth five they are close to the weight-decayed initialization.}
    \label{fig:deep-first-layer-spectra}
\end{figure}
Thus $\Delta W^{(1)}$ is the supervised gradient contribution. The left panels of Figure~\ref{fig:deep-first-layer-spectra} plot
\begin{equation*}
    \frac{\sigma_j(\Delta W^{(1)})}
         {\norm{\Delta W^{(1)}}_{\mathrm F}},
\end{equation*}
which divides out the overall gradient magnitude and thus compares spectral shape across depths. The right panels show the unnormalized singular values of the complete post-step matrix
\begin{equation*}
    W_{\mathrm{step}}^{(1)}
      =\rho W_{\mathrm{init}}^{(1)}+\Delta W^{(1)}
\end{equation*}
and of the weight-decayed initialization $\rho W_{\mathrm{init}}^{(1)}$.

\begin{table}[htbp]
    \centering
    \begin{tabular}{@{}p{.27\linewidth}p{.66\linewidth}@{}}
\toprule
Quantity & Value \\
\midrule
Datasets & Balanced MNIST 3 versus 8 and Fashion-MNIST 0 versus 6 \\
Dimensions & $(n,d,m)=(4096,784,256)$ \\
Architectures & $D\in\{2,3,5\}$ affine layers; all hidden widths equal $m$ \\
Network normalization & MF output scaling $\gamma_m=m^{-1}$; fan-in factor $m^{-1/2}$ after the first layer \\
Step size & $\eta=0.02m^{0.75}$ \\
Weight-decay carry-over & $\rho=0.30$ \\
Activation & Uncentered softplus--tanh activation in \eqref{eq:activation} at every hidden layer \\
Control & Paired shuffle of the balanced labels across the same observations \\
Replications & 10 paired repetitions \\
\bottomrule
\end{tabular}
    \caption{Setup for the deeper-network first-layer spectrum experiment.  Network depth counts the scalar output layer.}
    \label{tab:deep-first-layer-setup}
\end{table}

We use shuffled labels to assess the spectral structure associated with the initialized network and empirical input geometry. Within each repetition, this paired control randomly reassigns the balanced labels across the same inputs and recomputes the gradient. The data matrix, initial network, output signs, learning rate, and label counts are shared by the task and control runs. The resulting spectral comparison measures the additional structure associated with the original input--label pairing.

Across depths, we share the initial first-layer weights and output signs and nest the later hidden matrices: each shallower model uses the initial segment of the matrices in the deeper model. The balanced sample and label shuffle are also shared, so changes with $D$ are attributable to the additional backpropagation factors.

\begin{figure}[t]
    \centering
    \includegraphics[width=\linewidth]{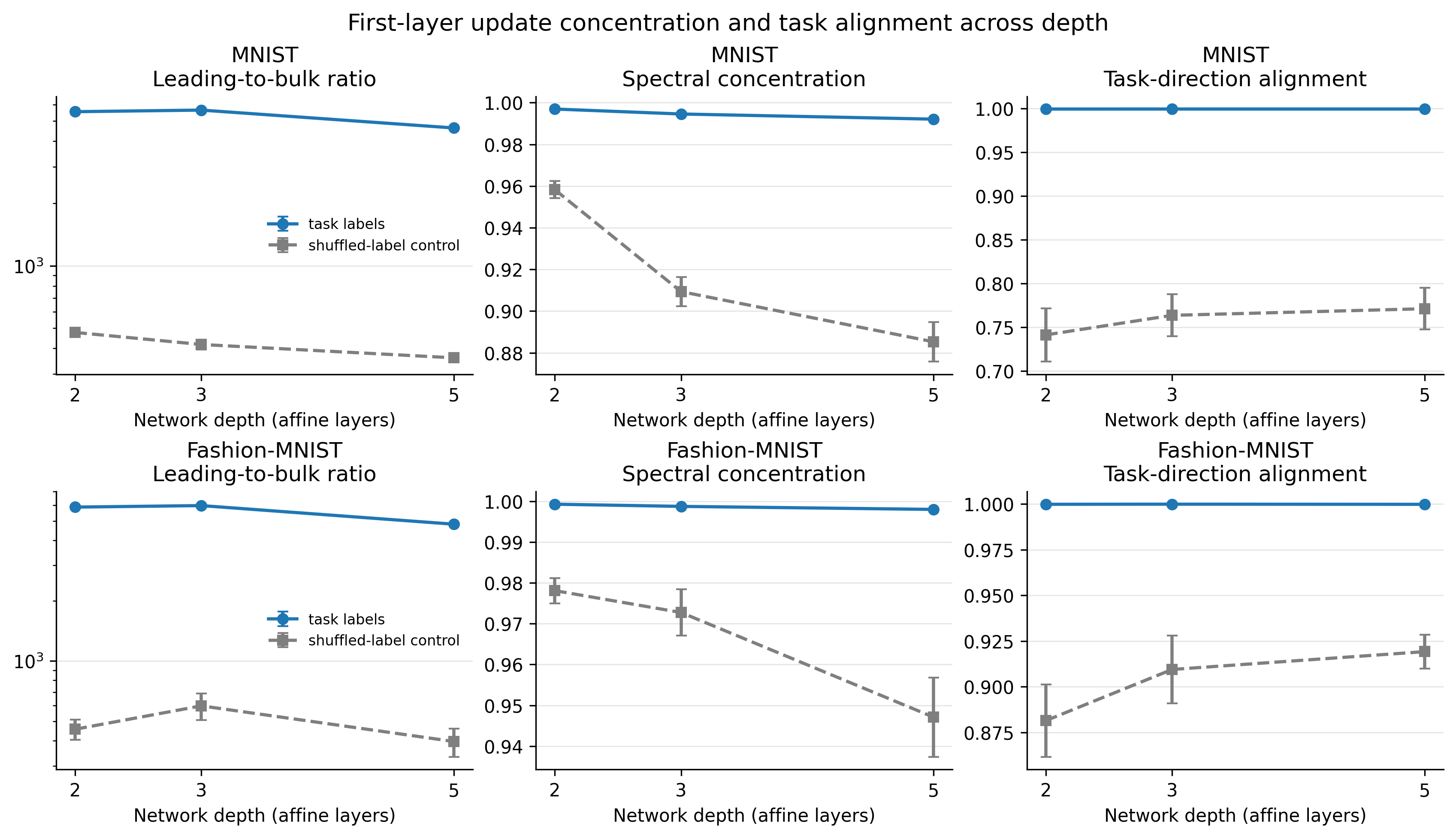}
    \caption{\textbf{Concentration and task alignment of the first-layer update.} The panels show, from left to right, the leading-to-bulk singular-value ratio, the fraction of update energy in the first five singular directions, and the squared alignment of their right-singular subspace with $X^\top y$. The common five-direction cutoff is defined in the text. Points and error bars are means and standard errors over 10 paired repetitions. Task-trained updates remain sharply concentrated and nearly completely aligned with the empirical task direction at depths two, three, and five. The shuffled-label controls have systematically lower concentration and alignment.}
    \label{fig:deep-first-layer-summary}
\end{figure}

To summarize concentration and task alignment, let $s_1\geq\cdots\geq s_m$ and $v_1,\ldots,v_m$ be the singular values and right singular vectors of $\Delta W^{(1)}$, and let
\begin{equation*}
    u_{\mathrm{task}}
      =\frac{X^\top y}{\norm{X^\top y}_2}.
\end{equation*}
Figure~\ref{fig:deep-first-layer-summary} reports three statistics. The concentration and alignment statistics use the first five singular directions. The leading-to-bulk ratio compares the largest singular value with the median over the lower half of the spectrum:
\begin{equation*}
    \frac{s_1}{\operatorname{median}
      \{s_j:\lfloor m/2\rfloor<j\leq m\}}.
\end{equation*}
The spectral concentration measures the fraction of squared Frobenius norm captured by the first five directions:
\begin{equation*}
    \frac{\sum_{j=1}^{5}s_j^2}
         {\sum_{j=1}^{m}s_j^2}.
\end{equation*}
The task-direction alignment measures the squared projection of the empirical task direction onto their right-singular subspace:
\begin{equation*}
    \sum_{j=1}^{5}\langle v_j,u_{\mathrm{task}}\rangle^2.
\end{equation*}

Across datasets and depths, the task-trained leading-to-bulk ratios are considerably larger than those of the shuffled controls. The task-trained leading five-dimensional subspace contains most of the update energy and captures almost all of the empirical direction $X^\top y$. The shuffled-label controls with the uncentered activation also have concentrated spectra. The task--control separation therefore quantifies the additional concentration and alignment associated with the true labels within an already structured random network. The separation persists at depth five. The overall update magnitude decreases with depth.

The complete post-step spectra show the combined effect of the initialization and the update. Beyond the first singular value, the trained spectra nearly coincide with the broad spectrum of $\rho W_{\mathrm{init}}^{(1)}$. A lifted leading direction is visible at depths two and three. At depth five, the complete weight spectrum is close to the initialization spectrum. The update itself remains concentrated and task aligned. Additional random layers attenuate the first gradient reaching the input layer. Spectral separation consequently depends on both the normalized update spectrum and its magnitude relative to initialization.

\FloatBarrier

The concentration of the initial update in a small task-aligned subspace supports studying the two-layer model as a tractable setting for the first gradient step. Extending the polynomial-degree description to deeper networks would require tracking the additional backpropagation factors and their covariance contractions. At later steps, downstream updates also affect the first-layer gradient, so the relevant description would follow their coupled evolution.